\documentclass[10pt,twocolumn,letterpaper]{article}

\usepackage[pagenumbers]{cvpr} 

\usepackage{amsmath,amssymb,amsthm,amsfonts,bm,xcolor,makecell,float}
\usepackage{booktabs,multirow,algorithm,graphicx}
\usepackage{comment,caption,wrapfig,natbib}

\usepackage{longtable}
\usepackage{setspace}
\usepackage{algorithmic}
\definecolor{cvprblue}{rgb}{0.21,0.49,0.74}
\usepackage[pagebackref,breaklinks,colorlinks,allcolors=cvprblue]{hyperref}
\hypersetup{
  colorlinks=true,
  linkcolor=cvprblue,
  citecolor=cvprblue,
  urlcolor=cvprblue
}
\definecolor{cvprblue}{rgb}{0.21,0.49,0.74}
\usepackage[pagebackref,breaklinks,colorlinks,allcolors=cvprblue]{hyperref}

\theoremstyle{definition}
\newtheorem{definition}{Definition}[section]

\theoremstyle{plain}
\newtheorem{theorem}{Theorem}[section]
\newtheorem{proposition}{Proposition}[section]   
\newtheorem{lemma}{Lemma}[section]              
\newtheorem{corollary}{Corollary}[section]      

\theoremstyle{remark}
\newtheorem{remark}{Remark}[section]            

\newcommand{\R}{\mathbb{R}}

\newcommand{\KL}{\mathrm{KL}}
\newcommand{\Gcal}{\mathcal{G}}
\newcommand{\eff}{\ensuremath{\mathrm{eff}}} 
\newcommand{\src}{x_{\mathrm{src}}}

\def\confName{CVPR}
\def\confYear{2027}

\title{FaithEdit: Faithful, Fast, and Training-free Image Editing via Conditional Source-to-Target Schr\"odinger Bridge Transition}

\author{\href{https://orcid.org/0009-0006-0907-0533}{\textcolor{black}{Shaoliang Xu}}$^{1}$, 
\href{https://orcid.org/}{\textcolor{black}{Zehua Chen}}$^{1\dag}$, 
\href{https://orcid.org/}{\textcolor{black}{Andong Wang}}$^{1,2}$, 
\href{https://orcid.org/}{\textcolor{black}{Jianfei Chen}}$^{1}$, 
\href{https://orcid.org/}{\textcolor{black}{Jun S.Liu}}$^{1}$, 
\href{https://orcid.org/}{\textcolor{black}{Jun Zhu}}$^{1}$\\
$^{1}$Tsinghua University\quad
$^{2}$Renmin University of China}

\begin{document}
\maketitle
\vspace{-1em}
\begin{abstract}
Faithful image editing requires precise modification of instruction-relevant content while preserving instruction-irrelevant source information, including global image characteristics. Balancing these competing objectives remains challenging for fast training-free methods, often resulting in suboptimal editing performance. We present FaithEdit, which boosts editing performance by inherently strengthening the alignment between the generative process and image editing task, at both the framework and dynamics levels. At the generative framework level, FaithEdit models editing as an instruction-conditioned Schrödinger bridge from the source image to the target, with the source defining the boundary prior and the instruction guiding the transition. At the generative dynamics level, our designed Ornstein--Uhlenbeck reference dynamics jointly steers instruction-relevant content toward the target and regularizes instruction-irrelevant content to remain consistent with the source. To further improve sample-level fidelity, FaithEdit introduces a guided, shallow diffusion reverse process that refines the first-stage bridge result with a high-quality edit mask derived from its accumulated edit field at no additional computational cost. Unlike recent refinement strategies that treat the result independently of the source image, this mask anchors unedited regions to the source trajectory while allowing edited regions to gain detail and plausibility. Experiments on PIE-Bench show state-of-the-art performance in few-step editing, with substantial gains over ChordEdit in the fast setting. Our advantage can be extended to multi-step editing across pretrained models against strong baselines like FlowEdit and FlowAlign.
\begingroup
\renewcommand\thefootnote{} 
\footnotetext{$^{\dag}$ Corresponding author. Email: zhc23thuml@tsinghua.edu.cn}
\endgroup
\end{abstract}

\section{Introduction}
\label{sec:intro}
With the progress of pretrained visual generation models, such as SD3~\cite{esser2024sd3} and Flux~\cite{black2024flux1dev}, training-free image editing has received growing attention~\cite{hertz2022prompt,luo2023irsde,chen2026scalable,zhang2025semantic}.
Recent methods, such as ChordEdit~\cite{lu2026chordedit}, have further accelerated this process by compressing the generative editing trajectory to few steps using distilled models~\cite{sauer2024sdturbo,lin2024dist,kim2024consistency,song2026editbridge,dressED2026}. 
However, these fast and training-free editing methods still fail to ensure faithful results, as their formulations have not been inherently aligned with the image editing task. 
At the beginning, we present the two important and complementary requirements of faithful editing.
\begin{itemize}
    \item \textit{Prompt adherence}: Instruction-relevant content should be modified precisely as indicated.
    \item \textit{Source preservation}: Instruction-irrelevant source information should be preserved precisely, including not only regions outside the edit but also global source characteristics unrelated to the instruction.
\end{itemize}
Hence, faithful image editing naturally involves balancing two~\textit{competing} demands: steering instruction-relevant content toward the ground-truth (GT) target while keeping instruction-irrelevant source information as close as possible to the source image.

\begin{figure*}[t]
\centering
\includegraphics[width=1.0\textwidth]{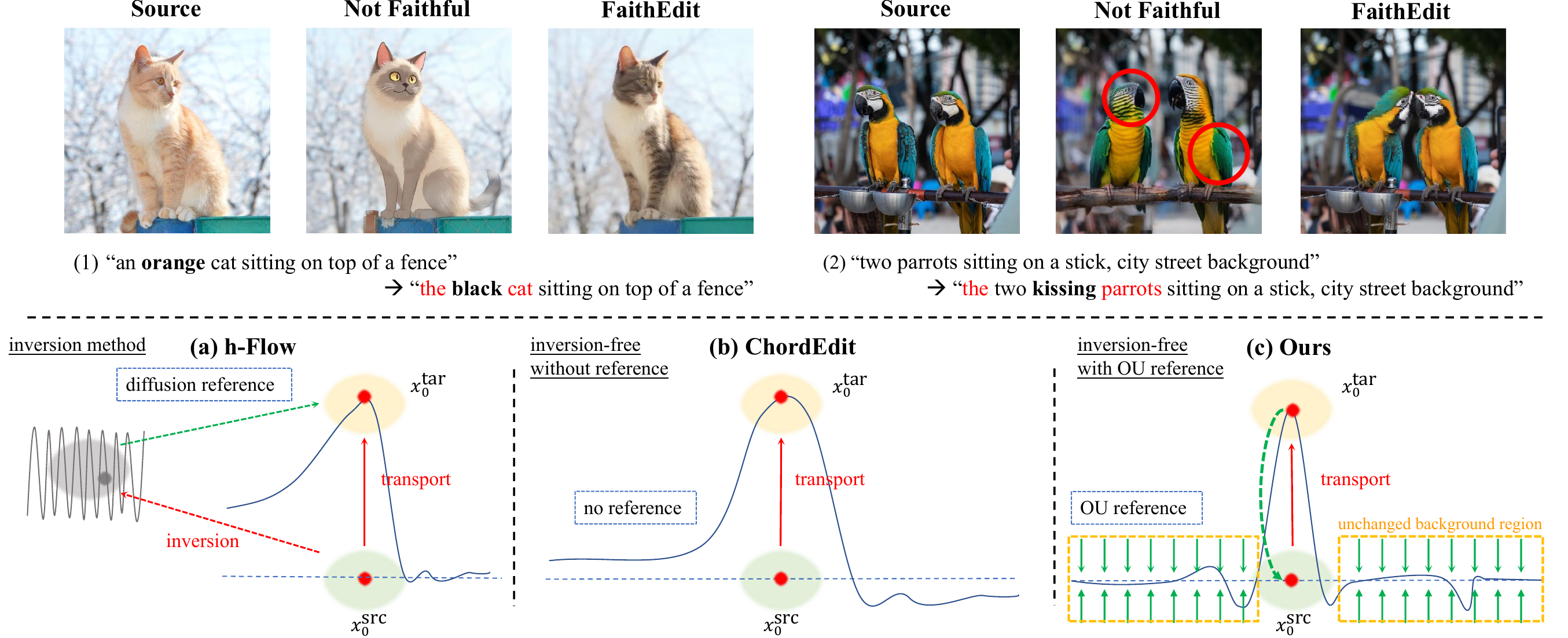}
\caption{\textbf{Comparisons}. The upper example (1)\&(2) vividly illustrates what faithful in image editing means. What we pursue is not \textbf{a} black cat or two parrots totally new from the source image only in the same place, but \textbf{that} cat and \textbf{the} parrots in the same pose, expression, fur, and size, called a faithful target. The lower part demonstrates a 1D spatial slice schematic comparing sampled image profiles under different editing transport paradigms. The horizontal axis denotes spatial pixel coordinates along a slice of the image, and the vertical axis denotes pixel intensity. The dashed line denotes the source image, and the curve is a sampled edited image from the conditional target distribution. Only pixels within the target region are required to move toward the target value. (a) \textbf{h-Flow}: the source image is first inverted into a noisy diffusion prior sample, then transported to generate the edited sample, disrupting background pixels. (b) \textbf{ChordEdit}: without anchoring references, pixels in unconstrained background regions drift freely away from the source profile. (c) \textbf{Our FaithEdit}: source pullback given by OU process is applied in both background and target region, constraining background pixels to stay close to the source profile while transporting the target region toward the desired faithful target.}
\label{fig:methods}
\end{figure*}

Recent training-free methods for fast image editing, including ChordEdit~\cite{lu2026chordedit}, focus on estimating an accurate source-to-target editing direction with fewer sampling steps. 
This design improves efficiency but does not fully address the competing demands of faithful editing, which limits the quality of its results.
Concurrently, multi-step methods,~\textit{e.g.}, SR-Edit~\cite{wang2026sredit}, consider both prompt adherence and source preservation, while their preservation mechanisms primarily protect instruction-irrelevant regions and have not explicitly considered global source characteristics ~\cite{guo2026hflow,nguyen2025hedit,couairon2023diffedit}. 
In this work, we propose \textit{FaithEdit}, a faithful, fast, and training-free editing method that models both requirements with few sampling steps.
The same formulation extends naturally to multi-step editing, enabling the two requirements to be considered across different sampling budgets.

In FaithEdit, we strengthen training-free image editing by enhancing the alignment between the generative editing process and the image editing task.
Specifically, at the generative framework level, we model each editing task as an instruction-conditioned Schrödinger bridge from a source image to a target image~\cite{de2021sdgbridge1,liu2022sdgbridge2,yue2024goub}.
The source image defines the boundary prior, while the instruction steers the generative transition toward the target. Then, the image-to-image transformation is modeled with a data-to-data generative framework. At the generative dynamics level, we further design the Ornstein–Uhlenbeck (OU) process to capture both faithful editing objectives: transforming instruction-relevant information toward the target while regularizing instruction-irrelevant information consistent with the source. 
This formulation explicitly aligns the generative dynamics with the competing demands of faithful image editing. By considering the alignment between generative editing method and image editing task at both framework and dynamics levels, FaithEdit naturally improves editing quality across diverse inference speed settings.

\begin{figure*}[t]
\centering
\includegraphics[width=1.0\textwidth]{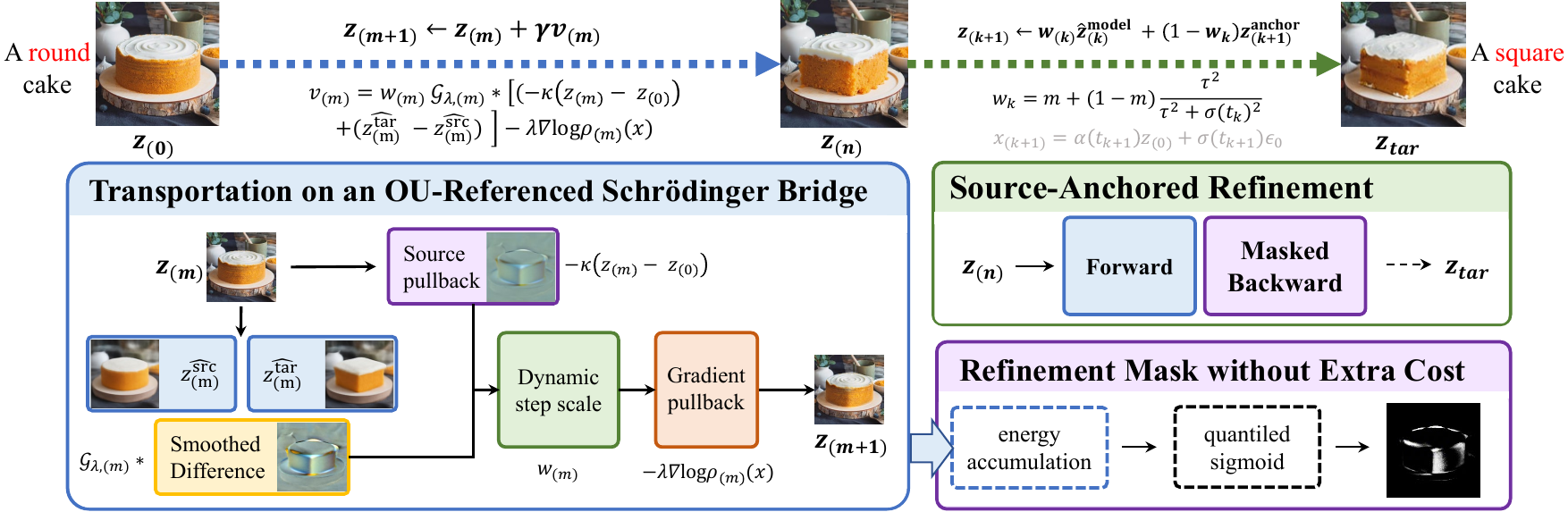}
\caption{\textbf{Overview of FaithEdit}. Our pipeline has two stages: transportation and refinement. The inquiry time $s=1-t$ reconstructs structures first and details next. The prior acts from $s=s_\mathrm{start}$ to $s=s_\mathrm{end}$, incorporating source information via \textit{source pullback}. It uses dynamic step scales with smoothed difference for faithfulness. $z_{(n)}$ denotes the latent variable at iteration $n$. The second refine stage denoises between $s_\mathrm{end}$ and $0$ for sample-level fidelity, using a free mask derived from $z_{s_\mathrm{end}}$ and omitting difference terms and projects latents back to the real data manifold. The purple modules improve faithfulness for background preservation.}
\label{fig:overview}
\vspace{-1.5em}
\end{figure*}

The designed Schrödinger bridge has aligned the generative editing process with the task at the distribution level, guiding samples toward the target distribution. 
To further improve the fidelity of individual results, we apply a guided, shallow diffusion reverse process, inspired by prior refinement methods~\cite{lu2026chordedit,li2026erchord,yi2026rrls}. 
The first-stage Schr\"odinger bridge yields both a high-quality edit and, from its accumulated edit field, a mask at no extra computational cost. 
This mask can anchor the second-stage refinement to the source trajectory in instruction-irrelevant regions, while allowing the model to improve the detail and plausibility of edited regions. See Figure~\ref{fig:overview} for overview.

We test our method on PIE-Bench~\cite{ju2024piebench}, a well-known benchmark across different model parameterization methods such as noise prediction method SD-Turbo~\cite{sauer2024sdturbo} and velocity prediction model InstaFlow~\cite{liu2023instaflow} for few-step editing while using Stable Diffusion 3 / 3.5~\cite{esser2024sd3} \& Flux~\cite{black2024flux1dev} for multi-step editing. 
The results show that our method performs state-of-the-art in few-step situations, outperforming ChordEdit~\cite{lu2026chordedit} by a large margin in fast editing. Our advantage can be extended to multi-step editing tasks across several popular backbones, and beat strong baselines such as FlowEdit~\cite{kulikov2025flowedit} and FlowAlign~\cite{flowalign2026}.

\section{Related Work}
\label{relatedwork}

Recent advances in text-to-image (T2I) models have enabled training-free image editing with increasingly capable generative backbones~\cite{Dao2025SwiftBrushV2,kim2024consistency,sauer2024sdturbo,liu2023instaflow,esser2024sd3}. 
Existing methods typically use inversion-based approaches~\cite{brooks2023instructpix2pix,mokady2023null,wallace2023edict,deng2025icml-fireflow,rout2025rf-inv,jiao2026unieditflow,gong2025instantedit} or inversion-free transport methods~\cite{zou2024instdiffedit,kulikov2025flowedit,flowalign2026}. Since these generative processes are not inherently designed to transform a given source while preserving its instruction-irrelevant content, many methods rely on accurate inversion or additional masks for source preservation~\cite{couairon2023diffedit,Avrahami2022blendeddiffusion,wang2026sredit,freesonic}. 
These dependencies can result in sub-optimal editing quality, particularly in few-step generative editing.

Recent work has improved editing efficiency and refinement~\cite{lu2026chordedit,yi2026rrls,Nguyen2025swiftedit}, but the competing objectives of prompt adherence and source preservation remain insufficiently integrated into the generative process. FaithEdit addresses this gap by formulating editing as an instruction-conditioned Schrödinger bridge from source to target. Its data-to-data framework~\cite{framebridge,audiolbm,guidedbridge} and reference dynamics jointly guide instruction-relevant content toward the target while preserving instruction-irrelevant source information, aligning both the generative framework and its dynamics with the requirements of faithful editing.

\vspace{-1em}
\section{FaithEdit}
\label{methods}

\vspace{-0.5em}
\subsection{Editing as Conditional Schr\"odinger Bridge}

\vspace{-0.5em}
\label{sec:bridge}
Image editing seeks to transform a source image $x_{\mathrm{src}}$ under source prompt $c_{\mathrm{src}}$ to adhere to the target prompt $c_{\mathrm{tar}}$, while instruction-irrelevant source information should be preserved precisely. Thus, it is fundamentally different from image generation whose framework originates from noise. The editing task can be formulated as a distribution transportation problem following ChordEdit~\cite{lu2026chordedit} and FlowEdit~\cite{kulikov2025flowedit}. Moreover, faithful editing should preserve the source globally rather than regionally. Thus from $\rho_0=p(\cdot\mid c_{\mathrm{src}})$ to $\rho_1=p(\cdot\mid c_{\mathrm{tar}})$, simple optimal transport (OT) is insufficient for the task, giving way to Schr\"odinger Bridge between $\rho_0$ and $\rho_1$ to meet the needs.

The Schr\"odinger Bridge problem seeks a path measure $\mathbb{P}^\star$ over the full trajectory  \(X^\star=(X_t^\star)_{t\in[0,1]}\), where \(X_t^\star\in\mathbb R^d\) denotes the latent at time \(t\). This measure should be closest to a designed reference measure $\mathbb{P}^{\mathrm{ref}}$, which encodes the behavior we consider natural, while satisfying the two endpoint conditions above. The distance is measured by Kullback--Leibler (KL) divergence, thus the editing problem is restated as seeking
\begin{equation}
\label{eq:sb-problem}
\mathbb P^\star
=
\arg\min_{\mathbb P:\ \rho_0^{\mathbb{P}}=\rho_0,\ \rho_1^{\mathbb{P}}=\rho_1}
\operatorname{KL}\bigl(\mathbb P\,\|\,\mathbb P_{\mathrm{ref}}\bigr).
\end{equation}

The measures $\mathbb{P}^\star,\mathbb{P}^{\mathrm{ref}}$ are induced by a feedback control \(u^\star=\{u_t^\star(\cdot)\}\) and \(b=\{b_t(\cdot)\}\) respectively. With these, the target and reference process \(X^\star,X^r\) are governed by
\begin{equation}
\begin{aligned}
    dX_t^\star &= u_t^\star(X_t^\star)\,dt+\Sigma\,dW_t,\\
    dX_t^r &= b_t(X_t^r)\,dt+\Sigma\,dW_t,
\end{aligned}
\label{eq:ref}
\end{equation}
where \(\sigma\in\mathbb R^{d\times d}\) is the diffusion matrix, and \(W_t\) is a standard Brownian motion under the corresponding path measure. We write \(\rho_t^\cdot\) for the time-\(t\) marginal density of \(X_t^\cdot\). It can be shown the KL divergence between the two path measures $\operatorname{KL}\bigl(\mathbb P \,\|\, \mathbb P_{\mathrm{ref}}\bigr)$ equals the control energy
\begin{equation}
\label{eq:girsanov-kl}
\frac{1}{2}
\int_0^1\int_{\mathbb R^d}
\bigl(u_t-b_t\bigr)^T
(\Sigma\Sigma^T)^{-1}
\bigl(u_t-b_t\bigr)
\rho_t
\,dx\,dt.
\end{equation}
To obtain a formulation over marginals, we apply It\^o's formula to test functions, showing that the marginal density
$\rho_t$ of this process $\mathbb{P}$ evolves as
\begin{equation}
\label{eq:fp}
\partial_t\rho_t+\nabla\cdot(\rho_t u_t)
=
\frac{1}{2}\nabla\cdot(\Sigma\Sigma^T\nabla\rho_t),
\end{equation}
Together, the optimal drift of the Schr\"odinger bridge problem is given by
\begin{equation}
\label{eq:u-star}
u_t^\star(x)
=
b_t(x)+\Sigma\Sigma^T\nabla\log h_t(x),
\end{equation}
where $h_t$ solves backward Kolmogorov equation $\partial_t h_t+\bigl(b_t\cdot\nabla
+
\frac12\operatorname{Tr}(\Sigma\Sigma^T\nabla^2)\bigr) h_t=0$
with terminal condition
$h_1\propto\frac{\rho_{\mathrm{tar}}}{\rho_1^{\mathrm{ref}}}$.
Here $\rho_1^{\mathrm{ref}}$ is the time-$1$ marginal of reference process.

We will not integrate this SDE directly but realize it deterministically through its marginals as follows, restricted by the few-step, training-free and ODE-based regime we target. In this formulation, the Brownian noise is a device that makes the path-measure KL well defined. The object we consume is only the marginal flow toward $\rho_{\mathrm{tar}}$. We define the probability-flow velocity
\begin{equation}
\label{eq:vt}
v_t=u_t-\frac{1}{2}\Sigma\Sigma^T\nabla\log\rho_t .
\end{equation}
Then $\rho_t$ solves the continuity equation $\partial_t\rho_t=-\nabla\cdot(\rho_t v_t)$, and the deterministic flow $\dot{X}_t=v_t(X_t)$ shares every marginal with the SDE in \eqref{eq:ref}. In particular, the optimal bridge SDE with drift $u_t^\star$ in \eqref{eq:u-star} can be realized deterministically by integrating the vector field $\dot{X}_t=v_t^\star(X_t)$ with $v_t^\star=u_t^\star-\lambda\nabla\log\rho_t$.

Few-step backbones such as SD-Turbo~\cite{sauer2024sdturbo} are themselves distilled from the probability-flow ODE, so their $\hat{x}_0$ estimates are reliable precisely along ODE trajectories. Thus at the level of generative framework, conditional Schr\"odinger Bridge is best suited for image editing. The remaining question is
what reference drift $b_t$ to choose, and how to approximate $h_t$ under this $b_t$, which we address next.

\subsection{Ornstein-Uhlenbeck Process As a Reference}
The choice of the reference process in \eqref{eq:ref} determines how the two goals of precise editing, source preservation and prompt adherence, are realized. Unlike inversion-based methods which take diffusion as their reference process since editing pursues data-to-data~\cite{bridgesr,refinebridge,HiFiGSR} rather than noise-to-data generation, or pure transport like ChordEdit~\cite{lu2026chordedit} which does not even have a reference, here we take a mean-reverting process, the source-anchored Ornstein-Uhlenbeck process as the reference dynamics:
\begin{equation}
dX_t = -\kappa(X_t-x_{\mathrm{src}})\,dt + \sigma\,dW_t
\label{eq:ou}
\end{equation}
where $\kappa$ denotes a scalar drift coefficient and $\sigma$ denotes the diffusion coefficient. \(x_{\mathrm{src}}\) is the asymptotically stable equilibrium point for the stochastic process~\eqref{eq:ou}. Thus the drift coefficient \(b_t(x)=-\kappa(x-x_{\text{src}})\). 

Such choice is ideally aligned with the source preservation requirements. Most editing tasks do not ask for a completely new object generated from the target prompt, but for transforming the object in the source image into a state consistent with the target semantics. As shown in Figure~\ref{fig:methods}(1)\&(2), the desired result is typically not an unrelated black cat placed at the same location, but a black cat whose pose, expression, texture and other features remain unchanged. Since $x_{src}$ is the global mean-reversion center across the edited and unedited part, this design naturally avoids unfaithful changes below, as these changes $u_t^{\star}$ in \eqref{eq:u-star}, far from the ground truth, are easier to be cancelled out by the drift coefficient compared with faithful changes.

Another advantage is that with this choice, the two competing requirements of editing are decoupled by design: source preservation is carried out by drift coefficient \(b_t\), which pulls the latent back toward the source even inside the edited region, while prompt adherence is carried by the Doob's $h-$ function \(h_t\). This separation makes both components easier to design and to analyze. Thus at the level of generative dynamics, our method best fits the image editing task.

We take $\Sigma\Sigma^T=2\lambda I$ since the lack of samplings, simplifying the optimal drift in \eqref{eq:u-star} as $2\lambda\nabla\log h_t(x)$. We estimate this term by introducing an auxiliary function $h_t^{\mathrm{Heat}}$, the solution to the Heat equation $\partial_t h_t^{\mathrm{Heat}}+\lambda\Delta h_t^{\mathrm{Heat}}=0$, since this relation holds:
\begin{equation}
    h_t(x) \simeq h_t^{\mathrm{Heat}}(x) + \kappa(1-t)\,(x_{\mathrm{src}}-x)\cdot\nabla h_t^{\mathrm{Heat}}(x)
\label{equ:taylor}
\end{equation}

To estimate this term, we can only query the pre-trained generative model with the prompt pairs $(c_{\text{src}},c_{\text{tar}})$ at a synthetic noisy proxy $z$, which is drawn from a forward noising kernel $K_t(\cdot|x)$. We denote the difference of the output by $R(t,x)=\mathbb{E}_{z\sim K_t(\cdot\mid x)}\bigl[\hat{x}_0(z;c_{\mathrm{tar}},t)-\hat{x}_0(z;c_{\mathrm{src}},t)\bigr],$. From the classic assumption
\begin{equation}
\label{Rtx}
    R(t,x) = 2\lambda\nabla\log h_t^{\mathrm{Heat}}(x) +\eta_t(x),
\end{equation}
where $\mathbb{E}[\eta_t(x)]=0$, a rough estimate of $u_t^{\star}$ is $u_t^{\star}=-\kappa(x-\src)+R(t,x)$.

\subsection{Technical Approaches of Approximation to Transportation Stage}
\label{sec:proxy}
\textbf{Double Smoothing of the Estimated Field}. The rough estimate of $u_t^{\star}$ in \eqref{Rtx} is mismatched with the target marginal $2\lambda\nabla\log h_t^{\mathrm{Heat}}(x)$ on frequency. It can be proved that $\nabla h_t^{\mathrm{Heat}}$ carries only low-frequency content, but there lies no constraints in $R(t,x)$. Aligning this requires a total smoothing increment of $4\lambda s$. We realize it through two operators acting at both input and output of the model. Denote $s=1-t$, the first is to change the model's input nonlinearly from $t$ to $t_{\mathrm{eff}}$ by solving
\begin{equation}
\sigma(t_{\mathrm{eff}})^2=\sigma(t)^2+\delta\lambda s,
\label{eq:efftime}
\end{equation}
which contributes an incremental smoothing of $H_{\mathrm{imp}}(\xi)=e^{-\frac{1}{2}\delta\lambda s\|\xi\|^2}$. Here \(H_{\mathrm{imp}}(\xi)\) denotes the transfer function of implicit smoothing in the frequency domain, so that the model sees the bridge scale rather than its own. The second is to apply an explicit Gaussian kernel $\Gcal_{\beta\lambda s}$ directly on the observation $R(t,x)$,
contributing the remainder $H_{\mathrm{exp}}(\xi)=e^{-\frac{1}{2}\beta\lambda s\|\xi\|^2}$, where $\delta+\beta=4$.~\cite{davies1989heat,grigoryan2009heat}

\textbf{Dynamic Step Scale.} Now we consider the scale of the present editing vector field $u_t^\star$. Assume that $u_t^\star=l+\varepsilon,\mathbb{E}[\varepsilon]=0,\varepsilon\perp l,$ where $l$ is the true edit field, $\epsilon$ collects the errors, and $\hat l=au_t^\star$. Then $\mathrm{MSE}(a)=(1-a)^2\sigma_{\eff}^2(t)+a^2\sigma_0^2$, where $\sigma_{\eff}^2(t),\sigma_0^2$ denote the variance of $l,\varepsilon$, with a unique minimizer $a^{*}=\frac{\sigma_{\eff}^2(t)}{\sigma_{\eff}^2(t)+\sigma_0^2}.$ By \eqref{eq:vt}, the bridge is realized by the ODE $v_t=u_t^\star-\lambda\nabla\log\rho_t$. By Tweedie's Theorem, the term $\nabla\log\rho_t$ can be estimated by $-\frac{\epsilon_{\theta}(z,t_{\text{eff}},c_{\text{tar}})}{\sigma(t_{\text{eff}})}$. For velocity prediction, this is $\frac{\alpha(t_{\text{eff}})v_{\theta}(z,t_{\text{eff}},c_{\text{tar}})-\sigma(t_\text{eff})x}{\sigma(t_\text{eff})^2}$. The final vector field is
\begin{equation}
\tilde v_t(x)
=
a^{*}\bigl(-\kappa(x-\src)+\Gcal_{\beta\lambda s}*R(t_{\text{eff}},x)\bigr)+\lambda\frac{\epsilon_{\theta}(z,t_{\text{eff}},c_{\text{tar}})}{\sigma(t_{\text{eff}})}
\label{eq:field}
\end{equation}
The single-step updating formula is $x\leftarrow x+\gamma\cdot\tilde v_t(x)$, where $\gamma$ is the step scale, an engineering scaling constant.

\textbf{Self masking Editing Field}. Equation~\eqref{eq:field} separates the edited region from the background on its own. In the edited region where two prompts disagree, $R$ is strong while pullback is weak, thus dominates. In the background region the prompts agree, so $R\approx0$ and $v_t^\star$ reduces to the mean-reverting pullback $-\kappa(x-\src)$ as $\lambda$ is set small, which returns accumulated drift to the source trajectory. The editing field is thus naturally self-masked while making faithful overall source preservation. 
\begin{table}
\setlength{\abovecaptionskip}{0.4em}
\small
  \caption{Results on the toy experiment. Our method substantially reduces the mmd score while at reasonable detour cost compared with diffusion-referenced methods(e.g. $h$-Flow~\cite{guo2026hflow}) and no-referenced methods(e.g. ChordEdit~\cite{lu2026chordedit}). \textbf{Best} in bold.}
  \label{tab:toy}
  \centering
  \begin{tabular}{@{}lcccc@{}}
    \toprule
    Method & $\mathcal{L}_{\text{mean}}$ $\uparrow$ & $\mathcal{L}_{\text{10}}$ $\uparrow$ & MMD2 $\downarrow$ & Detour $\downarrow$ \\
    \midrule
    h-Flow~\cite{guo2026hflow} & -5.174 & -16.344 & 0.067 & 35.803 \\
    ChordEdit~\cite{lu2026chordedit} & -4.846 & -12.573 & 0.099 & \textbf{1.001} \\
    Ours & \textbf{0.851} & \textbf{-0.541} & \textbf{0.028} & 6.822 \\
    \bottomrule
  \end{tabular}
  \vspace{-1em}
\end{table}

\vspace{-0.5em}
\begin{figure}[ht]
\centering
\includegraphics[width=0.48\textwidth]{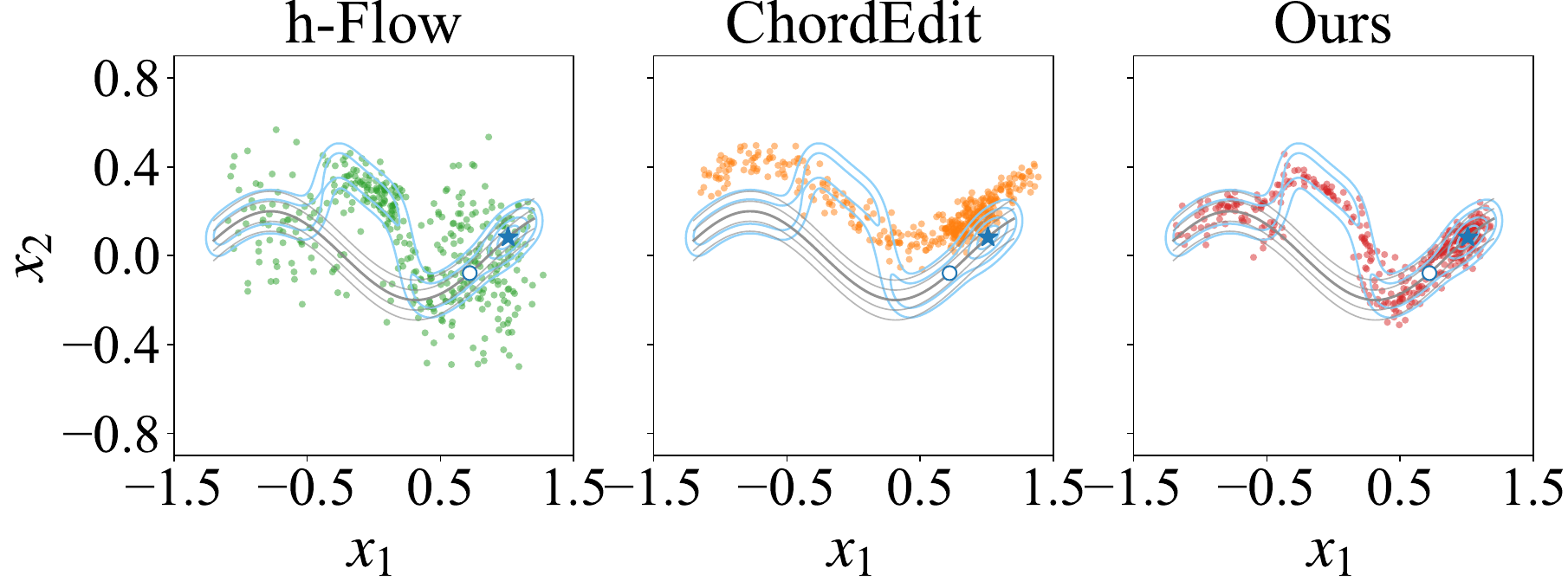}
\caption{\textbf{Toy experiment results of reconstruction using different methods}. Source and target distribution of points are in grey and blue, respectively. \textbf{h-Flow} roughly reconstructs the distribution, while \textbf{ChordEdit} fails to preserve the source region. \textbf{Ours} reconstructs the best result.}
\label{figure_toy}
\vspace{-1em}
\end{figure}
\textbf{Toy Experiment}. We carry out a toy experiment to prove that our method based on OU-referenced Schr\"odinger Bridge performs best in transport between distributions. We test on a 2D situation where both source and target distributions are known, presented in grey and blue in Figure~\ref{figure_toy}, and the ideal transportation is to lift the particles in the middle while keeping the left particles fixed. Each point stands for an image in editing task and the similarity between transport result and target distribution measures the position properties of target images in the manifold of target prompt.

We compare our methods with diffusion-referenced methods $h$-flow~\cite{guo2026hflow} and no-reference methods ChordEdit~\cite{lu2026chordedit} along distributional fidelity and transport geometry. Fidelity is measured by three statistics: MMD2 detects the similarity of distributions between the result and target. $\mathcal{L}_{\mathrm{mean}}$ measures the average placement of particles in the target manifold. $\mathcal{L}_{10}$ stands for the 10\% quantile of the same values per-particle. Transport geometry is summarized by the detour ratio, the trajectory path length normalized by net displacement. Formal definitions and implementation details are given in Appendix~\ref{app:toy-details}.

Our main results in Table~\ref{tab:toy} show that our method transports the source distribution to the target best, and performs extremely well even on the worst 10\% particles, enhancing robustness of editing. And from Figure~\ref{figure_toy}, it is intuitively shown that the advantage of ChordEdit in detour mainly results from invalid transportation.

\vspace{-0.5em}
\subsection{Source-anchored Refinement}
\vspace{-0.5em}
\label{sec:refinement}
Editing through transport on a Schr\"odinger bridge has already performed well. To further improve sample-level fidelity and to pursue better details, we introduce a refinement stage reflecting on existing methods such as \cite{lu2026chordedit,li2026erchord,yi2026rrls}, which ignores the two competing requirements of image editing, especially preservation outside editing region. The first stage of transportation has already prepared ideal refine mask at no extra computational cost for this stage, which is different from other mask-related editing methods~\cite{wang2026sredit,zou2024instdiffedit,Avrahami2022blendeddiffusion}, which need additional denoising process to build mask. 

\begin{table*}[t]
\setlength{\abovecaptionskip}{0.6em}
\centering
\small
\caption{Quantitative comparison on PIE-Bench~\cite{ju2024piebench}. \textbf{Best} and \underline{Second Best} are remarked in the table. All experiments are conducted on NVIDIA GeForce RTX 4080 SUPER. SwiftEdit serves as a training-based baseline. Other methods, all training-free, are evaluated under official parameter settings. Our ChordEdit reproduction agrees with the independent reproduction of~\cite{li2026rethinkingchordedit}.}
\label{tab:few}
\setlength{\tabcolsep}{4pt}
\begin{tabular}{@{}llccccccc@{}}
\toprule
Backbone & Method & SD$_{\times10^3}\downarrow$ & PSNR$\uparrow$ & MSE$_{10^3}\downarrow$ & LPIPS$_{\times10^3}\downarrow$ & CLIP-wh.$\uparrow$ & CLIP-ed.$\uparrow$ & Runtime(s) \\
\midrule
\multirow{1}{*}{SwiftBrush-v2~\cite{Dao2025SwiftBrushV2}}
 & SwiftEdit~\cite{Nguyen2025swiftedit} & 15.12 & 24.21 & 5.41 & 76.38 & 24.48 & 21.54 & 0.66 \\
\midrule
\multirow{2}{*}{InstaFlow~\cite{liu2023instaflow}}
 & ChordEdit~\cite{lu2026chordedit} & 38.28 & \textbf{26.09} & \textbf{3.76} & 114.96 & 23.98 & 20.75 & 0.53 \\
 & \textbf{FaithEdit} & \textbf{13.70} & 25.61 & 4.23 & \textbf{59.40} & \textbf{24.97} & \textbf{21.89} & \textbf{0.49} \\
\midrule
\multirow{4}{*}{SD-Turbo~\cite{sauer2024sdturbo}}
 & ChordEdit~\cite{lu2026chordedit} & 28.80 & 22.63 & 7.99 & 122.66 & \underline{24.82} & \underline{22.16} & \textbf{0.34} \\
 & ER-Chord~\cite{li2026erchord} & 28.85 & 22.64 & 7.98 & 122.57 & \underline{24.82} & 22.14 & \textbf{0.34} \\
 & RRLS~\cite{yi2026rrls} & \underline{28.40} & \underline{22.70} & \underline{7.90} & \underline{122.20} & 24.76 & 22.02 & 0.38 \\
 & \textbf{FaithEdit} & \textbf{19.95} & \textbf{24.45} & \textbf{5.52} & \textbf{82.06} & \textbf{25.02} & \textbf{22.42} & \textbf{0.34} \\
\bottomrule
\end{tabular}
\end{table*}

\begin{figure*}[h]
\centering
\includegraphics[width=1.0\textwidth]{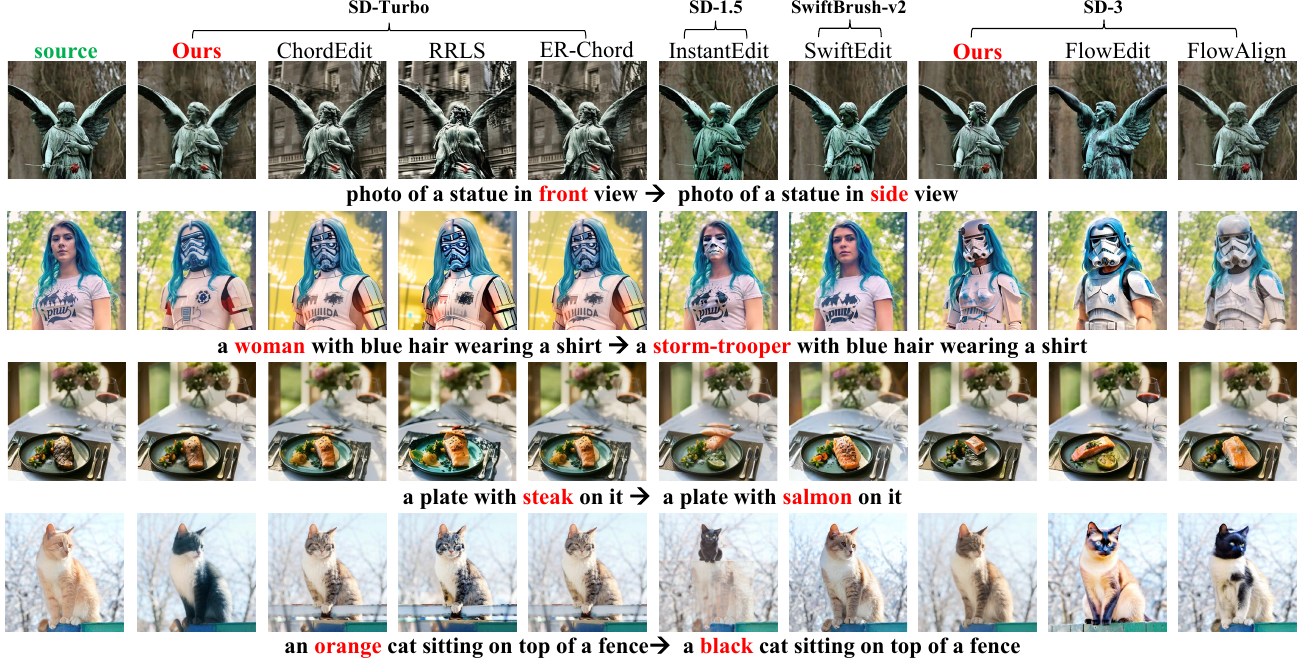}
\caption{\textbf{Comparisons of edited results}. Source images are in the first column and prompts are listed under each row. SD-Turbo is distilled from SD-1.5, so the first five methods are comparable. SwiftBrush-v2 is a training-based backbone, acting as a reference. The last three columns are compared using SD3. Our method with both backbones best preserves the background information while adhering to the target prompt compared with other baselines.}
\label{fig:result}
\vspace{-1em}
\end{figure*}

We use a guided shallow diffusion reverse process for refinement. We build a point on the source forward trajectory via $z_\mathrm{anchor}(t)=\alpha(t)x_\mathrm{src}+\sigma(t)\varepsilon_0 ,$ where $\varepsilon_0$ is the single noise used at $t_\mathrm{end}$, and then solve for $z$ at $t=0$ through a masked reverse process of $K$ steps. The mask here is constructed during the
transport loop, by accumulating the per-step edit field into an edit energy $e=\sum_{k}|\tilde{v}_{k}|,$ which is available without any additional forward pass.
We then average it over channels and optionally smooth it with a Gaussian standard
deviation blur to smooth irregular edges. The mask is obtained by quantile normalization $q$ and sharpening parameter $q_0$ as
\begin{equation}
r=\frac{e}{q(e, q_{\mathrm{\gamma}})},
\qquad
m=\frac{r^{2q_0}}{r^{2q_0}+1},
\qquad q_0\ge 1 ,
\label{eq:release-mask}
\end{equation}
With the mask, denote $\hat{z}_{k}^{\mathrm{model}}$ be the latent obtained from model prediction after one reverse Euler update. We use
\begin{equation}
\begin{aligned}
z_{k+1} &= w\,\hat{z}_{k}^{\mathrm{model}}+(1-w)\,z_{\mathrm{anchor}}(t_{k+1}), \\
w &= m+(1-m)\frac{\tau^2}{\tau^2+\sigma(t_k)^2},
\end{aligned}
\label{eq:anchor}
\end{equation}
for backward process, where $\tau$ serves a purpose analogous to $a^*$ in the dynamic step scale \ref{eq:field}. In edited regions ($m\approx1$),
\eqref{eq:anchor} reduces to the standard Euler step. Otherwise,
at high noise, $w\to m$, so background pixels follow the source trajectory.
As denoising proceeds, $\sigma(t_k)\to0$ and $w\to1$, and the model is progressively trusted with residual detail. This soft-mask design
effectively prevents failure on global editing tasks such as style transfer. Detailed proof is in Appendix~\ref{app:theory}.

\vspace{-0.5em}

\section{Experiments}
\label{sec:exp-4}
\vspace{-0.2em}

\textbf{Experimental Setup.}
We evaluate our proposed method and all baselines on PIE-Bench~\cite{ju2024piebench}, a 700 image editing cases spanning nine editing types and distributed across natural and synthetic scenes, each annotated with source and target prompts and an edit-region mask used only for evaluation. Specifically, we utilize Structure Distance (SD)~\cite{ju2023directinv} to assess structure retention. To evaluate the background fidelity of the generated images, we
employ Mean Squared Error (MSE), Peak Signal-to-Noise Ratio (PSNR), Structural Similarity Index Measure (SSIM)~\cite{wang2004image} and Learned Perceptual ImagePatch Similarity (LPIPS)~\cite{Zhang2018lpips}. We adopt CLIP Similarity~\cite{alec2021clip} to quantify the semantic consistency between the target prompt and the edited image, computed in both the whole picture (CLIP-wh.) and the edited part (CLIP-ed.). 

\subsection{Few-step experiments}
\label{sec:few-step-exp}
\begin{table*}[t]
\centering
\small
\caption{Quantitative comparison on PIE-Bench. NFE counts the number of denoiser forward calls for editing one image. Calls batched into a single pass (e.g., the source- and target-conditioned queries, or the uncond/cond pair of cfg) count as one NFE, whereas calls issued separately are counted individually. Every forward pass inside optimization loops is counted while backward passes are not. All NFEs of the baselines are recomputed from their official implementations under this definition. \textbf{Best} and \underline{second-best} are marked in the table.}
\label{tab:multi}
\setlength{\tabcolsep}{8pt}
\begin{tabular}{@{}llcccccccc@{}}
\toprule
Backbone & Method & SD$\downarrow$ & PSNR$\uparrow$ & MSE$\downarrow$ & LPIPS$\downarrow$ & SSIM$\uparrow$ & CLIP-W.$\uparrow$ & CLIP-E.$\uparrow$ & NFE$\downarrow$ \\
\midrule
\multirow{5}{*}{SD3~\cite{esser2024sd3}}
 & iRFDS~\cite{yang2025irfds} & 0.063 & 19.61 & 0.018 & 0.186 & - & - & 21.67 & 2816 \\
 & FlowEdit~\cite{kulikov2025flowedit} & 0.036 & 23.02 & 0.007 & 0.082 & 0.842 & \underline{25.98} & \underline{22.81} & 33 \\
 & UniEdit-Flow~\cite{jiao2026unieditflow} & 0.021 & 24.96 & 0.005 & 0.090 & \underline{0.861} & \textbf{26.39} & 22.72 & 28 \\
 & FlowCycle~\cite{wang2026flowcycle} & \textbf{0.014} & \underline{26.83} & \textbf{0.003} & \textbf{0.063} & - & - & 22.46 & 6633 \\
 & \textbf{FaithEdit} & \textbf{0.014} & \textbf{27.00} & \textbf{0.003} & \underline{0.076} & \textbf{0.869} & 25.86 & \textbf{22.94} & \textbf{14} \\
\midrule
\multirow{4}{*}{SD3.5}
 & FTEdit~\cite{Xu2025ftedit} & 0.021 & 23.49 & 0.006 & 0.090 & 0.862 & 25.21 & 21.78 & 120 \\
 & FlowAlign~\cite{flowalign2026} & 0.033 & 24.06 & 0.005 & \underline{0.069} & 0.863 & 25.64 & 22.40 & 66 \\
 & DirectEdit~\cite{directedit2026} & \underline{0.015} & \underline{26.18} & \underline{0.003} & \textbf{0.067} & \textbf{0.887} & \textbf{26.13} & \underline{22.50} & 60 \\
 & \textbf{FaithEdit} & \textbf{0.012} & \textbf{27.94} & \textbf{0.002} & \underline{0.069} & \underline{0.878} & \underline{25.65} & \textbf{22.57} & \textbf{14} \\
 \midrule
 \multirow{4}{*}{FLUX~\cite{black2024flux1dev}}
 & RF-Inv~\cite{rout2025rf-inv} & 0.046 & 20.82 & 0.010 & 0.160 & 0.719 & 25.20 & 22.11 & 56 \\
 & h-Flow~\cite{guo2026hflow} & \underline{0.026} & \underline{23.88} & \textbf{0.006} & \underline{0.110} & - & \textbf{25.80} & \underline{22.80} & 52 \\
 & FlowEdit~\cite{kulikov2025flowedit} & 0.028 & 21.96 & 0.009 & 0.112 & \underline{0.834} & 25.26 & 22.60 & \underline{48} \\
 & \textbf{FaithEdit} & \textbf{0.023} & \textbf{24.16} & \textbf{0.006} & \textbf{0.101} & \textbf{0.836} & \underline{25.61} & \textbf{22.89} & \textbf{20} \\
\bottomrule
\end{tabular}
\end{table*}

We use SD-Turbo~\cite{sauer2024sdturbo} and InstaFlow~\cite{liu2023instaflow} as the backbone models for few-step editing. They respectively represent noise and velocity prediction models. We primarily benchmark FaithEdit against prior state-of-the-art training-free, inversion-free one-step image editing approaches ChordEdit~\cite{lu2026chordedit}, RRLS~\cite{yi2026rrls} and ER-Chord~\cite{li2026erchord}. SwiftEdit~\cite{Nguyen2025swiftedit} is also reported as a training-based baseline. All of them are evaluated using their officially recommended hyperparameters. 
To present the best overall performance and to align our runtime to other methods, our method ( $t_{\text{start}}=0.7$, $t_{\text{end}}=0.45$, $\lambda=0.03$, $\kappa=0.25$, $\sigma_0=0.6$, $\text{scale}=1.7$, $q_0=3$, $\beta=2$ , $\tau=0.25$, $q_{\gamma}=0.7$, $\text{blur}=2$, $n_{\text{steps}}=2$, $K=1$) is equal on computational cost and runtime to ChordEdit. All experiments are conducted on NVIDIA GeForce RTX 4080 SUPER.

\begin{figure}[H]
\vspace{-0.5em}
  \centering
  \includegraphics[width=0.48\textwidth]{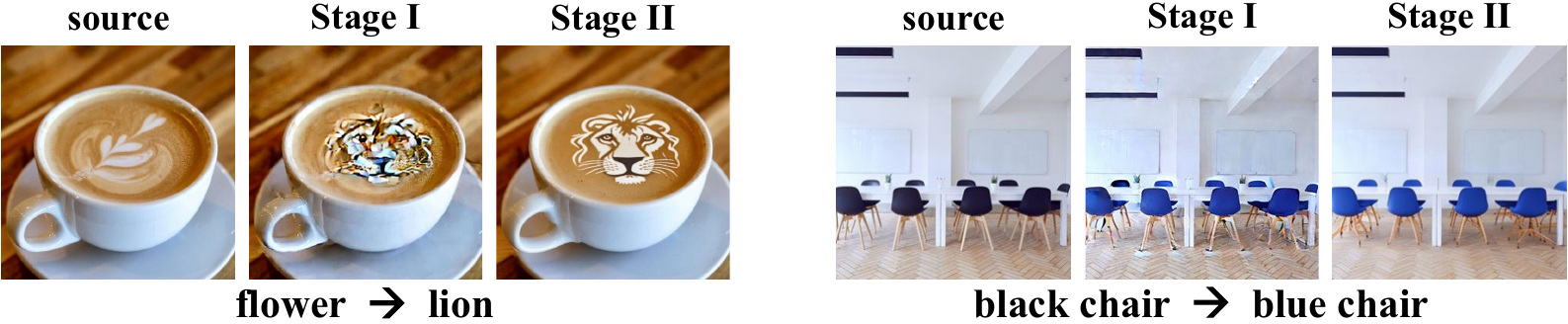}
  \caption{\textbf{Results after two stages}. After transport stage, the image adheres with the prompt yet lacks details. This shows necessities of the refinement stage.}
\label{figure_twostage}
\vspace{-0.5em}
\end{figure}

\textbf{Experiment results}. As shown in Table~\ref{tab:few}, on SD-Turbo, our method performs well in both source preservation and prompt adherence, especially in LPIPS. Figure~\ref{fig:result} gives a clear example. On velocity-prediction model InstaFlow, our method also evidently decreases the Structure Distance, LPIPS and CLIP at slight cost of the PSNR decrease. Figure~\ref{figure_twostage} shows the performance between the two stages. 

\subsection{Multi-step experiments}

We also find our algorithm works well for multi-step editing tasks based on multi-step generative models such as SD3 \& 3.5~\cite{esser2024sd3} and FLUX.1-dev~\cite{black2024flux1dev} (both $1024\times1024$). Appendix~\ref{experiment_details} lists all settings. Our method achieves similar and even better results compared with \cite{flowalign2026,jiao2026unieditflow,directedit2026,kulikov2025flowedit,Xu2025ftedit,rout2025rf-inv,wang2026flowcycle,yang2025irfds} in Table~\ref{tab:multi} with fewer steps. Noting that our CLIP-Edited reaches the peak while CLIP-Whole does not, it is evidence that our method does not regenerate the objects in background region to better satisfy prompts that do not change between source and target. The modest-high CLIP-Whole results mainly from CLIP-Edited, which is exactly what editing needs. 

\begin{figure}[H]
  \setlength{\abovecaptionskip}{0.2em}
  \centering
  \includegraphics[width=0.48\textwidth]{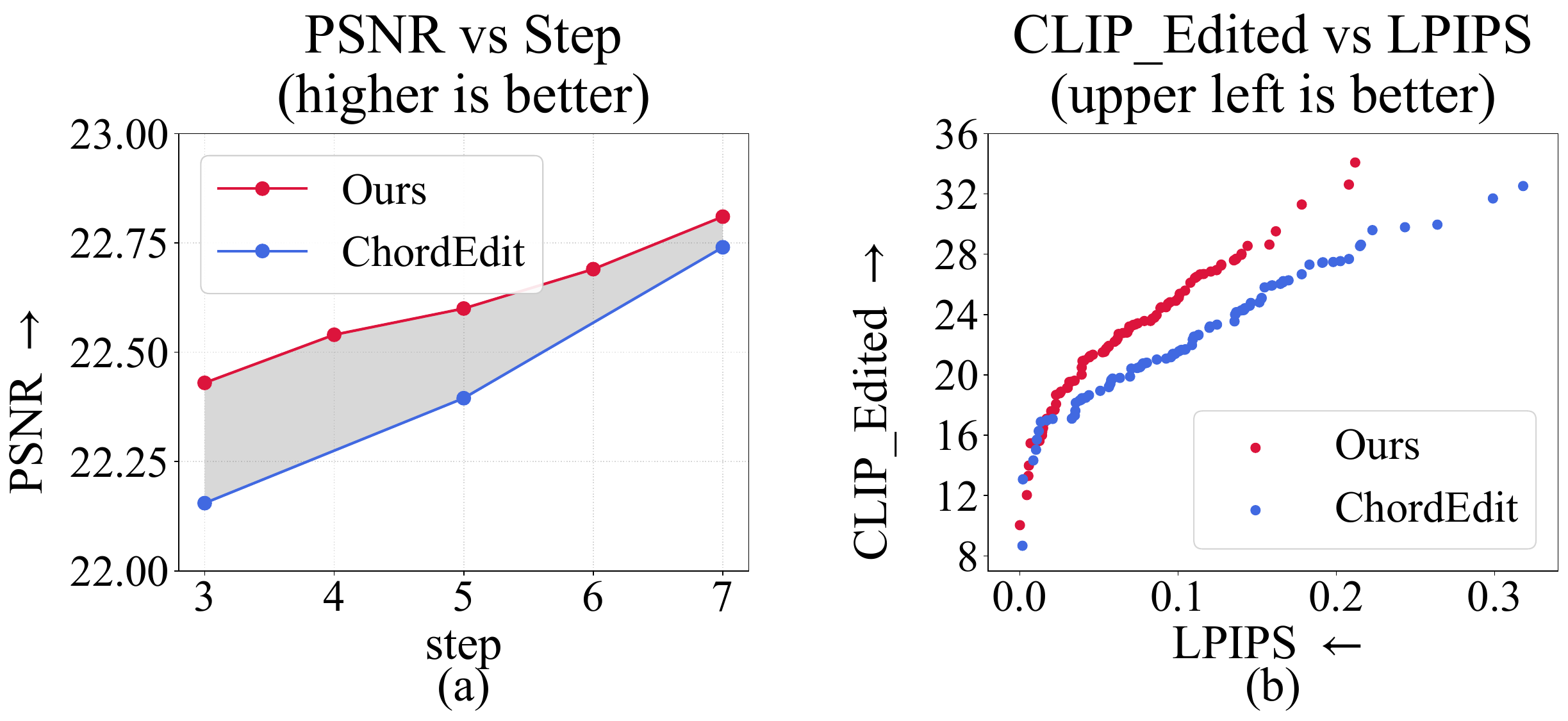}
  \caption{\textbf{Quantitative comparison with no referenced transport (e.g. ChordEdit)}. (a) PSNR of the edited results as a function of the number of editing steps. The shaded region between curves highlights the improvement. (b) Scatter plot of per-image LPIPS on unedited regions versus CLIP
  similarity on edited regions. Ours (red) is closer to the upper-left corner, indicating a better trade-off between preservation fidelity and editing strength.}
  \label{figure_step}
\end{figure}
\subsection{Ablation Study}
\label{sec:ablation-study-4.3}
\textbf{Analysis on reference process}.
We validate our editing field based on OU reference by ablating the $b_t$ term in \eqref{eq:ref}. Setting $b_t\equiv 0$ degenerates our stochastic optimal transportation referenced by Ornstein-Uhlenbeck process into deterministic optimal transportation without any reference process, like ChordEdit~\cite{lu2026chordedit}. Results in Table~\ref{tab:ablation} show that our boosting in final experiments results not only in source-anchored preservation during refinement period, but also the faithful transportation on the OU-referenced bridge. Both contribute better source preservation and prompt adherence, and show good stackability. Figure~\ref{figure_pareto} shows the impact of the OU-pullback $\kappa$ on them. 

\textbf{Analysis on refinement mask design}.
We also test the performance of our OU-referenced internally source preserved transportation method associated with other kinds of mask designs in the refinement stage in the lower part of Table~\ref{tab:ablation}. Our method demonstrates high extensibility to different mask designs and high efficiency of generating mask from energy based on transportation stage, compared with state-of-the-art ISAM in MIEdit~\cite{wei2026miedit}. Classic attention-based methods need additional computational cost.
\begin{table}[h]
\setlength{\abovecaptionskip}{0.8em}
\centering
\small
\setlength{\tabcolsep}{4pt}
\renewcommand{\arraystretch}{1}
\caption{\textbf{Ablation of OU-reference and refinement mask}. Both source-based transport and source-based refinement make contributions to both source preservation and prompt adherence, and their combination further boosts the results.}
\label{tab:ablation}
  \begin{tabular}{@{}cccccc@{}}
    \toprule
    Mask Method 
      & \makecell{SD\\ $_{\times10^3}\downarrow$} 
      & PSNR $\uparrow$ 
      & \makecell{LPIPS\\ $_{\times10^3}\downarrow$}
      & \makecell{CLIP-\\Edit$\uparrow$} 
      & \makecell{Cost\\free} \\
    \midrule
    \makecell[l]{w/o ref or mask}
      & 28.80 & 22.63 & 122.66 & 22.16 & - \\
    \makecell[l]{w/o reference}
      & 22.46 & 24.09 & 85.67 & 22.32 & - \\
    \makecell[l]{w/o refine mask}
      & 22.94 & 23.78 & 110.00 & 22.23 & - \\
    \makecell[l]{w Attention mask} 
      & 24.51 & \textbf{25.43} & 90.74 & 22.40 & $\times$ \\
    \makecell[l]{w ISAM mask~\cite{wei2026miedit}} 
      & 22.92 & 24.58 & 84.61 & 22.33 & $\checkmark$ \\
    \makecell[l]{w Our mask} 
      & \textbf{19.95} & 24.45 & \textbf{82.06} & \textbf{22.42} & $\checkmark$ \\
    \bottomrule
  \end{tabular}
\end{table}

\textbf{Analysis of overall Pareto-domination}. 
Since editing quality involves an inherent trade-off between source preservation and target semantics, we plot per-image LPIPS on the unedited regions in Figure~\ref{figure_step}(b), measuring how well the irrelevant content is preserved, against the CLIP similarity on the edited regions, which measures how faithfully the target edit is realized. This provides a superior perceptual-semantic trade-off, as our method strictly Pareto-dominates ChordEdit, the no-reference and no refine-mask baseline, rather than trading one metric for another. 

\textbf{Analysis of step stability}.
We also find our method robust for the number of steps. As shown in Figure~\ref{figure_step}(a), the PSNR score doesn't collapse with the decrease of steps, indicating that FaithEdit gains better robustness compared with other fast editing methods.
\begin{figure}[ht]
  \setlength{\abovecaptionskip}{0.2em}
  \centering
  \includegraphics[width=0.45\textwidth]{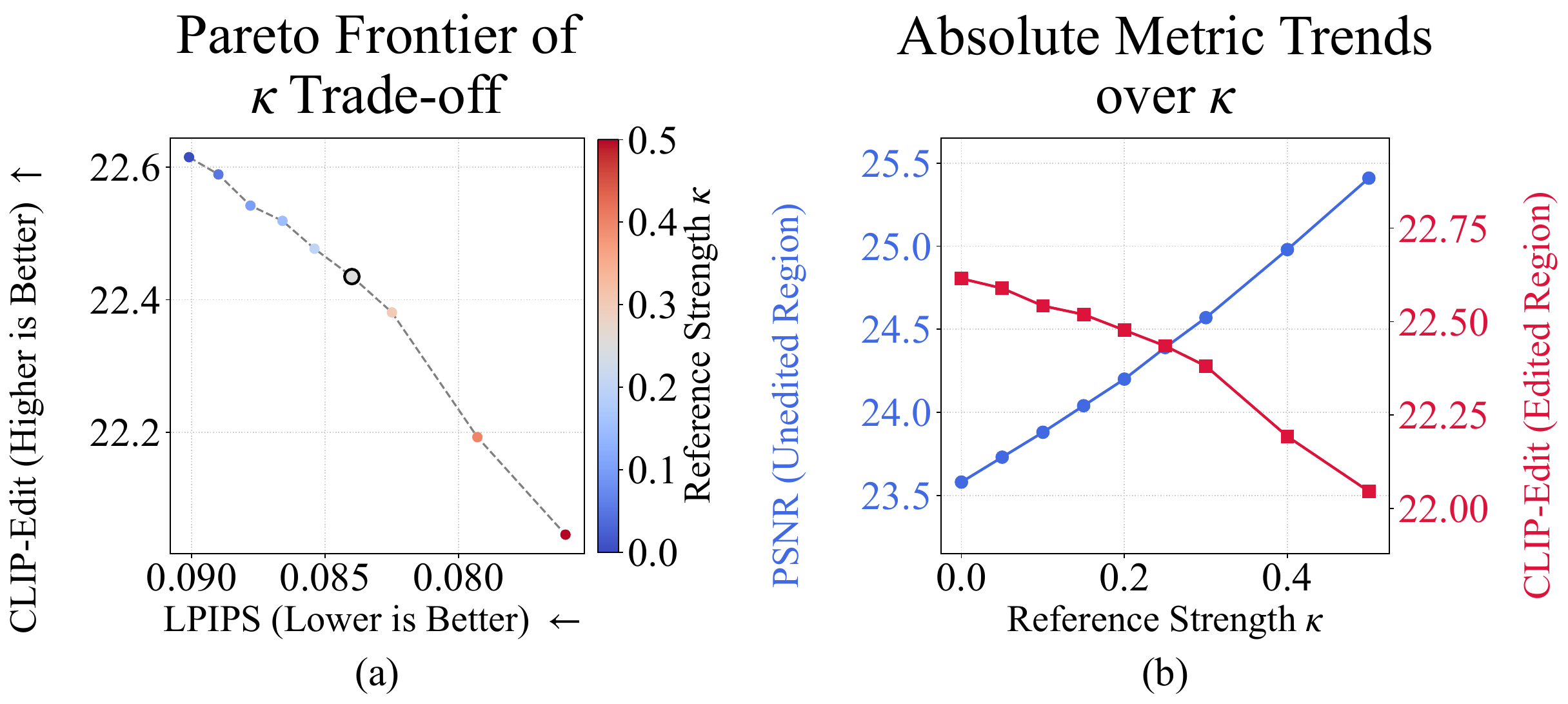}
  \caption{\textbf{Pareto frontier trade-off}. We find that there exists a Pareto frontier trade-off between the source preservation (e.g. PSNR, LPIPS) and prompt adherence (e.g. CLIP) as $\kappa$ changes. We conduct experiments to find one which balances both.}
  \label{figure_pareto}
  \vspace{-1em}
\end{figure}

\begin{figure}[ht]
  \centering
  \includegraphics[width=0.45\textwidth]{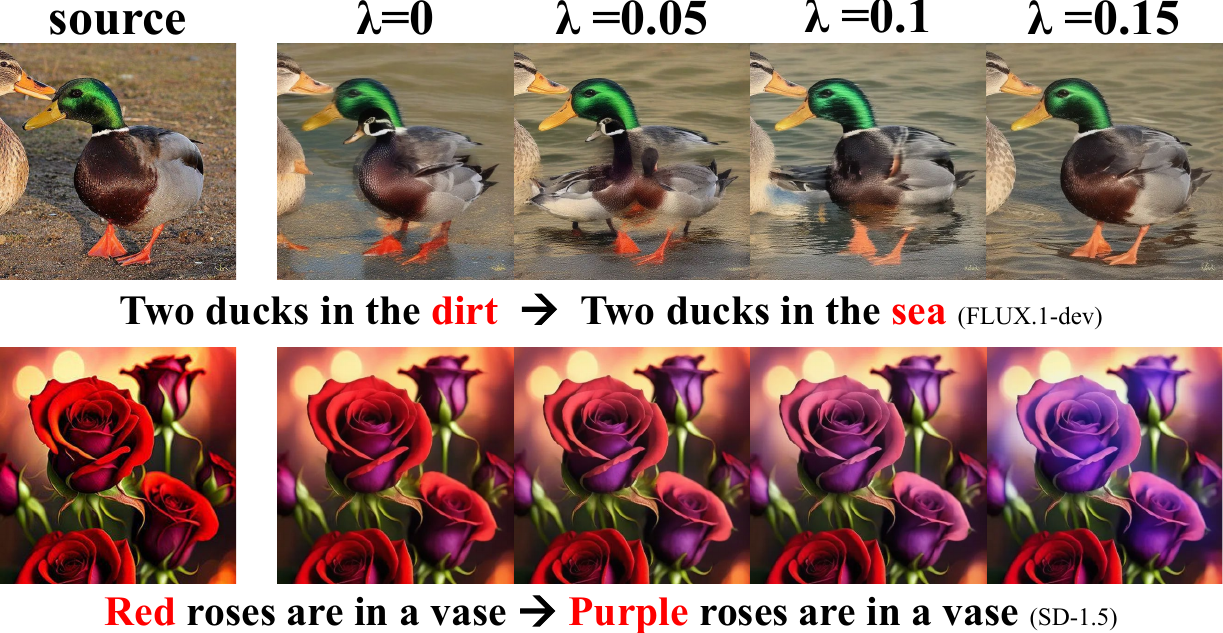}
  
  \caption{\textbf{Comparisons of different levels of smoothing $\lambda$}. This qualitatively confirms that the Gaussian kernel $\mathcal{G}_{\beta\lambda s}$ and implicit smoothing in the frequency domain indeed filter the editing field.}
  \label{figure_smooth}
\end{figure}

\textbf{Analysis of smoothing strategy}.
As shown in Figure~\ref{figure_smooth}, our smoothing strategy sufficiently reduces the high-frequency term $\eta_t(x)$ in \eqref{Rtx}, especially hallucination structures generated by diffusion models.
Without smoothing ($\lambda\to0$), the editing field directly follows the raw model drift, and spurious high-frequency structures emerge in the synthesized region, e.g., distorted contours and phantom textures on the ducks.
Increasing $\lambda$ widens the Gaussian kernel $\mathcal{G}_{\beta\lambda s}$, thus strengthening implicit low-pass filtering in the frequency domain, which suppresses these unreliable components and yields results that faithfully match the target prompt while preserving the source identity.

\vspace{-1em}

\section{Conclusion}
We presented FaithEdit, a training-free and inversion-free image editing framework that models editing as an instruction-conditioned Schrödinger bridge from source to target. 
Its data-to-data framework and OU reference dynamics jointly address prompt adherence and source preservation, reducing reliance on external preservation mechanisms. 
A guided, shallow diffusion refinement further improves sample-level fidelity using a source-preserving mask derived from the bridge transport at no extra computational cost. 
Experiments show state-of-the-art performance in fast editing and demonstrate that the benefits of our design extend to multi-step settings across multiple backbones. 
FaithEdit offers an efficient Schrödinger bridge approach to faithful image editing. 
We acknowledge the potential for misuse and intend this work for appropriate applications.

\appendix

{
    \small
    \bibliographystyle{ieeenat_fullname}
    \bibliography{main}

@String(CVPR = {CVPR})

@String(ICCV = {ICCV})

@String(ECCV = {ECCV})

@String(NeurIPS = {NeurIPS})

@String(ICLR = {ICLR})

@String(ICML = {ICML})

@String(AAAI = {AAAI})

@String(ICASSP = {ICASSP})

@inproceedings{ju2024piebench,
  title={Pnp inversion: Boosting diffusion-based editing with 3 lines of code},
  author={Ju, Xuan and Zeng, Ailing and Bian, Yuxuan and Liu, Shaoteng and Xu, Qiang},
  booktitle=ICLR,
  year={2024}
}

@inproceedings{sauer2024sdturbo,
  title={Adversarial diffusion distillation},
  author={Sauer, Axel and Lorenz, Dominik and Blattmann, Andreas and Rombach, Robin},
  booktitle=ECCV,
  year={2024},
}

@inproceedings{alec2021clip,
    author = {Alec Radford and Jong Wook Kim and Chris Hallacy and Aditya Ramesh and Gabriel Goh and Sandhini Agarwal and Girish Sastry and Amanda Askell and Pamela Mishkin and Jack Clark and Gretchen Krueger and Ilya Sutskever},
    title = {Learning transferable visual models from natural language supervision},
    booktitle = ICML,
    year={2021},
}

@inproceedings{esser2024sd3,
  title={Scaling rectified flow transformers for high-resolution image synthesis},
  author={Esser, Patrick and Kulal, Sumith and Blattmann, Andreas and Entezari, Rahim and M{\"u}ller, Jonas and Saini, Harry and Levi, Yam and Lorenz, Dominik and Sauer, Axel and Boesel, Frederic and others},
  booktitle=ICML,
  year={2024}
}

@article{yi2026rrls,
  title={Bridging the Manifold Gap: Riemannian Residual Line Search for One-Step Image Editing},
  author={Yi, Hongzhu and Luo, Zhongtian and Li, Tong and Fan, Yiyan and Xu, Jungang},
  journal={arXiv preprint arXiv:2606.24844},
  year={2026}
}

@inproceedings{liu2023instaflow,
  title={Instaflow: One step is enough for high-quality diffusion-based text-to-image generation},
  author={Liu, Xingchao and Zhang, Xiwen and Ma, Jianzhu and Peng, Jian and Liu, Qiang},
  booktitle=ICLR,
  year={2023}
}

@inproceedings{Dao2025SwiftBrushV2,
  title={Swiftbrush v2: Make your one-step diffusion model better than its teacher},
  author={Dao, Trung and Nguyen, Thuan Hoang and Le, Thanh and Vu, Duc and Nguyen, Khoi and Pham, Cuong and Tran, Anh},
  booktitle=ECCV,
  year={2024},
}

@article{chen2026scalable,
  title={Scalable Minimal-Change Learning for Controllable Image Editing},
  author={Chen, Shuo and Huang, Fengming and Yao, Yu and Gong, Mingming and Liu, Tongliang},
  journal={arXiv preprint arXiv:2610.06021},
  year={2026}
}

@article{wang2004image,
  title={Image quality assessment: from error visibility to structural similarity},
  author={Wang, Zhou and Bovik, Alan C and Sheikh, Hamid R and Simoncelli, Eero P},
  journal={IEEE transactions on image processing},
  year={2004},
}

@inproceedings{zhang2025semantic,
  title={Semantic Editing with Coupled Stochastic Differential Equations},
  author={Zhang, Jianxin and Scott, Clayton},
  booktitle=ICML,
  year={2025}
}

@inproceedings{kim2024consistency,
  title={Consistency trajectory models: Learning probability flow ode trajectory of diffusion},
  author={Kim, Dongjun and Lai, Chieh-Hsin and Liao, WeiHsiang and Murata, Naoki and Takida, Yuhta and Uesaka, Toshimitsu and He, Yutong and Mitsufuji, Yuki and Ermon, Stefano},
  booktitle=ICLR,
  year={2024}
}

@article{song2026editbridge,
  title={EDITBRIDGE: Towards Faithful and Efficient Ultra-High-Resolution Image Editing},
  author={Song, Jiayi and Huang, Shijie and Wu, Fangtai and Huang, Yubo and Tan, Zhenxiong and Liu, Songhua and Liu, Jiaming and Huang, Ruihua},
  journal={arXiv preprint arXiv:2608.18063},
  year={2026}
}

@inproceedings{dressED2026,
  title={Dress-ED: Instruction-Guided Editing for Virtual Try-On and Try-Off},
  author={Lobba, Davide and Sanguigni, Fulvio and Ren, Bin and Cornia, Marcella and Cucchiara, Rita and Sebe, Nicu},
  booktitle=ECCV,
  year={2026},
}

@InProceedings{Nguyen2025swiftedit,
  title={Swiftedit: Lightning fast text-guided image editing via one-step diffusion},
  author={Nguyen, Trong-Tung and Nguyen, Quang and Nguyen, Khoi and Tran, Anh and Pham, Cuong},
  booktitle=CVPR,
  year={2025},
}

@article{lin2024dist,
  title={Sdxl-lightning: Progressive adversarial diffusion distillation},
  author={Lin, Shanchuan and Wang, Anran and Yang, Xiao},
  journal={arXiv preprint arXiv:2402.13929},
  year={2024}
}

@inproceedings{yang2025irfds,
  title={Text-to-image rectified flow as plug-and-play priors},
  author={Yang, Xiaofeng and Chen, Cheng and Liu, Fayao and Lin, Guosheng and others},
  booktitle=ICLR,
  year={2025}
}

@inproceedings{Zhang2018lpips,
  title={The unreasonable effectiveness of deep features as a perceptual metric},
  author={Zhang, Richard and Isola, Phillip and Efros, Alexei A and Shechtman, Eli and Wang, Oliver},
  booktitle=CVPR,
  year={2018},
}

@inproceedings{hertz2022prompt,
  title     = {Prompt-to-Prompt Image Editing with Cross Attention Control},
  author    = {Hertz, Amir and Mokady, Ron and Tenenbaum, Jay and Aberman, Kfir and Pritch, Yael and Cohen-Or, Daniel},
  booktitle = ICLR,
  year      = {2023}
}

@inproceedings{mokady2023null,
  title={Null-text inversion for editing real images using guided diffusion models},
  author={Mokady, Ron and Hertz, Amir and Aberman, Kfir and Pritch, Yael and Cohen-Or, Daniel},
  booktitle=CVPR,
  year={2023},
}

@inproceedings{wallace2023edict,
  title={Edict: Exact diffusion inversion via coupled transformations},
  author={Wallace, Bram and Gokul, Akash and Naik, Nikhil},
  booktitle=CVPR,
  year={2023},
}

@inproceedings{couairon2023diffedit,
  title     = {DiffEdit: Diffusion-based Semantic Image Editing with Mask Guidance},
  author    = {Couairon, Guillaume and Verbeek, Jakob and Schwenk, Holger and Cord, Matthieu},
  booktitle = ICLR,
  year      = {2023}
}

@inproceedings{wang2026flowcycle,
  title={FlowCycle: Target-Aware Image Editing via Cycle-Consistent Constraints},
  author={Wang, Yanghao and Wang, Zhen and Chen, Long},
  booktitle=ECCV,
  year={2026},
}

@inproceedings{wei2026miedit,
  title={Multi-History-Step SDE Inversion for Image Editing with Superior Regional Awareness},
  author={Haiyan Wei and Yunlong Wang and Huaibo Huang and Zhenan Sun and Kunbo Zhang},
  booktitle=ECCV,
  year={2026}
}

@inproceedings{deng2025icml-fireflow,
  title     = {FireFlow: Fast Inversion of Rectified Flow for Image Semantic Editing},
  author    = {Deng, Yingying and He, Xiangyu and Mei, Changwang and Wang, Peisong and Tang, Fan},
  booktitle = ICML,
  year      = {2025},
}

@inproceedings{brooks2023instructpix2pix,
  title     = {InstructPix2Pix: Learning to Follow Image Editing Instructions},
  author    = {Brooks, Tim and Holynski, Aleksander and Efros, Alexei A.},
  booktitle = CVPR,
  year      = {2023}
}

@article{ju2023directinv,
  title   = {Direct Inversion: Boosting Text-to-Image Diffusion Models for Precise Image Editing},
  author  = {Ju, Xuan and Zeng, Ailing and Bian, Yuxuan and Liu, Shaoteng and Xu, Qiang},
  journal = {arXiv preprint arXiv:2312.07161},
  year    = {2023}
}

@inproceedings{kulikov2025flowedit,
  title     = {FlowEdit: Inversion-Free Text-Based Editing Using Pre-Trained Flow Models},
  author    = {Kulikov, Vladimir and Kleiner, Matan and Huberman-Spiegelglas, Inbar and Michaeli, Tomer},
  booktitle = ICCV,
  year      = {2025},
}

@inproceedings{flowalign2026,
  title     = {FlowAlign: Trajectory-Regularized, Inversion-Free Flow-based Image Editing},
  author    = {Kim, Jeongsol and Hong, Yeobin and Park, Jonghyun and Ye, Jong Chul},
  booktitle = ICLR,
  year      = {2026}
}

@inproceedings{gong2025instantedit,
  title     = {InstantEdit: Text-Guided Few-Step Image Editing with Piecewise Rectified Flow},
  author    = {Gong, Yiming and Zhu, Zhen and Zhang, Minjia},
  booktitle = ICCV,
  year      = {2025}
}

@inproceedings{rout2025rf-inv,
  title     = {Semantic Image Inversion and Editing using Rectified Stochastic Differential Equations},
  author    = {Rout, Litu and Chen, Yujia and Ruiz, Nataniel and Caramanis, Constantine and Shakkottai, Sanjay and Chu, Wen-Sheng},
  booktitle = ICLR,
  year      = {2025},
}

@inproceedings{Xu2025ftedit,
  author    = {Xu, Pengcheng and Jiang, Boyuan and Hu, Xiaobin and Luo, Donghao and He, Qingdong and Zhang, Jiangning and Wang, Chengjie and Wu, Yunsheng and Ling, Charles and Wang, Boyu},
  title     = {Unveil Inversion and Invariance in Flow Transformer for Versatile Image Editing},
  booktitle = CVPR,
  year      = {2025},
}

@inproceedings{lu2026chordedit,
  title     = {ChordEdit: One-Step Low-Energy Transport for Image Editing},
  author    = {Lu, Liangsi and Chen, Xuhang and Guo, Minzhe and Li, Shichu and Wang, Jingchao and Shi, Yang},
  booktitle = CVPR,
  year      = {2026}
}

@article{li2026rethinkingchordedit,
  title = {Rethinking One-Step Image Editing through ChordEdit: Reproduction, Simplification, and New Insights},
  author = {Li, Minghan and Moebel, Jeremy and Wang, Mengyu},
  journal = {arXiv preprint arXiv:2606.14042},
  year = {2026},
}

@inproceedings{de2021sdgbridge1,
  title={Diffusion Schr{\"o}dinger bridge with applications to score-based generative modeling},
  author={De Bortoli, Valentin and Thornton, James and Heng, Jeremy and Doucet, Arnaud},
  booktitle=NeurIPS,
  year={2021}
}

@article{wu2026tfinv,
  title={Training-free image inversion for one-step diffusion models},
  author={Wu, Tao and Li, Senmao and Wang, Yaxing and Yang, Shiqi and Wang, Kai and van de Weijer, Joost},
  journal={Pattern Recognition},
  year={2026},
}

@inproceedings{liu2022sdgbridge2,
  title={Deep generalized Schr{\"o}dinger bridge},
  author={Liu, Guan-Horng and Chen, Tianrong and So, Oswin and Theodorou, Evangelos},
  booktitle=NeurIPS,
  year={2022}
}

@article{li2026erchord,
  title={ER-Chord: Spatially Consistent One-Step Image Editing via Equal-Energy Reliability Redistribution}, 
  author={Peize Li and Hanzhen Zhao and Xingguo Xu and Yilong Fan and Zhen Tao and Bo Yin and Zhifei Liu and Qingdong He and Xiaobin Hu},
  journal = {arXiv preprint arXiv:2610.29248},
  year = {2026},
}

@misc{black2024flux1dev,
    author = {Black Forest Labs},
    title = {{Flux}},
    year = {2024},
    howpublished = {\url{https://github.com/black-forest-labs/flux}},
    note = {Accessed: 2024-11-14}
}

@inproceedings{jiao2026unieditflow,
  title     = {UniEdit-Flow: Unleashing Inversion and Editing in the Era of Flow Models},
  author    = {Jiao, Guanlong and Huang, Biqing and Wang, Kuan-Chieh and Liao, Renjie},
  booktitle = ICLR,
  year      = {2026}
}

@inproceedings{directedit2026,
  title     = {DirectEdit: Step-Level Accurate Inversion for Flow-Based Image Editing},
  author    = {Yang, Desong and Ye, Mang},
  booktitle = ICML,
  year      = {2026}
}

@inproceedings{nguyen2025hedit,
  title     = {h-Edit: Effective and Flexible Diffusion-Based Editing via Doob's h-Transform},
  author    = {Nguyen, Toan and Do, Kien and Kieu, Duc and Nguyen, Thin},
  booktitle = CVPR,
  year      = {2025}
}

@inproceedings{guo2026hflow,
    author = {Guo, Zehui and Wang, Zhen and Shu, Junwei and Li, Yang and Wang, Changbo and Chen, Long},
    title = {h-Flow: Flexible Flow-based Image Editing via Doob's h-Transform},
    booktitle = ECCV,
    year = {2026},
}

@inproceedings{wang2026sredit,
  title     = {SR-Edit: Region-Aware Image Editing via Self-Refinement},
  author    = {Wang, Andong and Chen, Zehua and Jiang, Yuxuan and Zhu, Jun},
  booktitle = ECCV,
  year      = {2026}
}

@inproceedings{yue2024goub,
  title     = {Image Restoration Through Generalized Ornstein-Uhlenbeck Bridge},
  author    = {Yue, Conghan and Peng, Zhengwei and Ma, Junlong and Du, Shiyan and Wei, Pengxu and Zhang, Dongyu},
  booktitle = ICML,
  year      = {2024}
}

@inproceedings{luo2023irsde,
  title     = {Image Restoration with Mean-Reverting Stochastic Differential Equations},
  author    = {Luo, Ziwei and Gustafsson, Fredrik K. and Zhao, Zheng and Sj{\"o}lund, Jens and Sch{\"o}n, Thomas B.},
  booktitle = ICML,
  year      = {2023}
}

@article{hu2026whereedit,
  title={WhereEdit: Mask-aware Local Latent Editing for One-Step Image Editing},
  author={Hu, Ming and Dou, Mingyu and Yin, Jianfu and Zhang, Miaomiao and Hu, Cong and Wang, Yao and Hu, Bingliang and Wang, Quan},
  journal={arXiv preprint arXiv:2607.20883},
  year={2026}
}

@inproceedings{zou2024instdiffedit,
  title={Towards efficient diffusion-based image editing with instant attention masks},
  author={Zou, Siyu and Tang, Jiji and Zhou, Yiyi and He, Jing and Zhao, Chaoyi and Zhang, Rongsheng and Hu, Zhipeng and Sun, Xiaoshuai},
  booktitle=AAAI,
  year={2024}
}

@InProceedings{Avrahami2022blendeddiffusion,
    author    = {Avrahami, Omri and Lischinski, Dani and Fried, Ohad},
    title     = {Blended Diffusion for Text-Driven Editing of Natural Images},
    booktitle = CVPR,
    year      = {2022},
}

@inproceedings{huang2024piebenchpp,
  title={Paralleledits: Efficient multi-aspect text-driven image editing with attention grouping},
  author={Huang, Mingzhen and Cai, Jialing and Jia, Shan and Lokhande, Vishnu S and Lyu, Siwei},
  booktitle=NeurIPS,
  year={2024}
}

@book{davies1989heat,
  title     = {Heat Kernels and Spectral Theory},
  author    = {Davies, Edward Brian},
  publisher = {Cambridge University Press},
  address   = {Cambridge},
  year      = {1989}
}

@book{grigoryan2009heat,
  title     = {Heat Kernel and Analysis on Manifolds},
  author    = {Grigoryan, Alexander and others},
  publisher = {American Mathematical Society, Providence},
  volume    = {47},
  year      = {2009}
}

@inproceedings{zhang2023magicbrush,
  title     = {Magicbrush: A manually annotated dataset for instruction-guided image editing},
  author    = {Zhang, Kai and Mo, Lingbo and Chen, Wenhu and Sun, Huan and Su, Yu},
  booktitle = NeurIPS,
  year      = {2023}
}

@inproceedings{framebridge,
  title = {FrameBridge: Improving Image-to-Video Generation with Bridge Models},
  author = {Wang, Yuji and Chen, Zehua and Chen , Xiaoyu and Wei, Yixiang and Zhu, Jun and Chen, Jianfei},
  booktitle = {ICML},
  year = {2025}
}

@inproceedings{audiolbm,
  title     = {Audio Super-Resolution with Latent Bridge Models},
  author    = {Li, Chang and Chen, Zehua and Wang, Liyuan and Zhu, Jun},
  booktitle = {NeurIPS},
  year      = {2025}
}

@inproceedings{bridgesr,
  title={{Bridge-SR}: {S}chr{\"o}dinger Bridge for Efficient {SR}},
  author={Li, Chang and Chen, Zehua and Bao, Fan and Zhu, Jun},
  booktitle={ICASSP},
  year={2025}
}

@inproceedings{refinebridge,
  author    = {Bolton, Anthony and Zhou, Wuyang and Chen, Zehua and Iacovides, Giorgos and Mandic, Danilo},
  title     = {RefineBridge: Generative Bridge Models Improve Financial Forecasting by Foundation Models},
  booktitle = {ICASSP},
  year      = {2026}
}

@inproceedings{guidedbridge,
  title     = {GuidedBridge: Training-freely Improving Bridge Models with Prior Guidance},
  author    = {Chen, Zehua and Yang, Yucheng and Yuan, Binjie and Zheng, Kaiwen and Liu, Jun S. and Zhu, Jun},
  booktitle = {ICML},
  year      = {2026}
}

@inproceedings{HiFiGSR,
  title     = {HiFiGSR: High-fidelity General Speech Restoration via Augment-and-Condense Bridge Models},
  author    = {Ye, Haoxing and Zhu, Jun and Chen, Zehua},
  booktitle = {AAAI},
  year      = {2027}
}

@inproceedings{freesonic,
  title     = {{FreeSonic: Training-Free Temporal-Aware Decoupled Attention for Precise Audio Editing}},
  author    = {Jiang, Yuxuan and Han, Mingyang and Dai, Yusheng and Wang, Andong and Zhou, Tianhong and Ye, Jiaxin and Wang, Dongxiao and Shi, Haoxiang and Li, Boyu and Song, Jun and Yu, Cheng and Zheng, Bo and Dou, Weibei and Chen, Zehua and Zhu, Jun},
  booktitle = {Interspeech},
  year      = {2026}
}
}

\newpage
\numberwithin{equation}{subsection}

\tableofcontents

\section{Theoretical Proofs}
\label{app:theory}

\subsection{Notation and Setup}\label{app:setup}

\begin{definition}[Ornstein--Uhlenbeck process]\label{def:ou}
The Ornstein--Uhlenbeck (OU) process is the mean-reverting diffusion
\begin{equation}\label{eq:ou-sde}
dX_t=-\kappa\left(X_t-\mu\right)dt+\sqrt{2\lambda}\,dW_t,
\end{equation}
where $\mu$ is the long-time mean (the reversion center), $\kappa>0$ is the reversion rate, $\sqrt{2\lambda}$ is the diffusion strength, and $dW_t$ is a standard Brownian motion. Throughout, we take $\mu=x_{\mathrm{src}}$.
\end{definition}

Let $\mathbb{P}_{\mathrm{ref}}^{\mathrm{OU}}$ denote the law of the reference OU process
\begin{equation}\label{eq:ref-sde}
dX_t = b_t(X_t)\,dt+\sqrt{2\lambda}\,d\widetilde{W}_t,
\end{equation}
where $d\widetilde{W}_t$ is a Brownian motion under $\mathbb{P}_{\mathrm{ref}}^{\mathrm{OU}}$, and let $\mathbb{P}$ denote the law of the controlled process
\begin{equation}\label{eq:ctrl-sde}
dX_t = u_t(X_t)\,dt+\sqrt{2\lambda}\,dW_t,
\end{equation}
where $dW_t$ is a Brownian motion under $\mathbb{P}$. We seek the optimal controlled law
\begin{equation}\label{eq:kl-min}
\mathbb{P}^*=\arg\min_{\mathbb{P}\text{ with matching marginals}}\KL\bigl(\mathbb{P}\,\|\,\mathbb{P}_{\mathrm{ref}}^{\mathrm{OU}}\bigr),
\end{equation}
where the marginal constraints are $\rho_0=\rho_{\mathrm{src}}:=p(\cdot\mid c_{\mathrm{src}})$ and $\rho_1=\rho_{\mathrm{tar}}:=p(\cdot\mid c_{\mathrm{tar}})$. 
Both processes are initialized with the same law,
$X_0\sim\rho_{\mathrm{src}}$. This shared initial law
is required for the Girsanov equivalence between
$\mathbb{P}$ and $\mathbb{P}_{\mathrm{ref}}^{\mathrm{OU}}$,
and hence for \eqref{eq:kl-energy}, to hold without
an initial-density factor. The initial law is therefore
shared by every admissible law, so the initial boundary
condition is a structural property of the
parametrization rather than an extra constraint on
the control.

It is nevertheless a genuine requirement on the
resulting law, and it is worth separating it from
the terminal condition. The terminal datum
$h_1\propto\rho_{\mathrm{tar}}/\rho_1^{\mathrm{ref}}$
used in the main text closes the terminal endpoint
only up to a normalization. We make this distinction
explicit in Section~\ref{app:boundary}.

There we show that the Doob normalization built into
the drift $b+2\lambda\nabla\log h_t$ preserves
$\rho_0=\rho_{\mathrm{src}}$ exactly for every
admissible terminal datum. The terminal marginal,
however, is generally a mean-one tilt of
$\rho_{\mathrm{tar}}$, whose magnitude is characterized
by the function $m$ in Proposition~\ref{prop:terminal-tilt}.
We do not assume that this tilt is uniformly bounded
or negligible.

Exact terminal matching is characterized algebraically
by a fixed-point equation of the corresponding
Schr\"odinger system. The existence of an admissible
positive terminal factor satisfying this equation
requires additional conditions and is not asserted
in general. The datum used in the main text is its
first update, $\rho_{\mathrm{tar}}/\rho_1^{\mathrm{ref}}$
(Corollary~\ref{cor:sinkhorn}).

Throughout the appendix, we distinguish the
first-iterate construction used by the practical
estimator from the fixed-point characterization of
the fully constrained bridge.

\begin{remark}
    The reversion center $\mu=x_{\mathrm{src}}$ is an explicit design choice: it encodes a per-image anchoring bias of the reference path measure and is not a statistical statement about $\rho_{\mathrm{src}}$. We need to point out that choosing $\rho_0=\delta_{x_{\src}}$ rather than $\rho_0=p(\cdot\mid c_{\mathrm{src}})$ is not a right implementation of training-free faithful image editing. The faithfulness is implemented from the OU-process and the start of our editing task, rather than abandoning the source prompt information and the ability of the model in generation. Another reason is that the differential term $R(t,x)$, which will be explained in Section~\ref{app:boundary}, reduces the generation error on a same backbone between the generations under $c_{\text{src}}$ and $c_{\text{tar}}$ due to training limitations. This is why the famous paper, ChordEdit and FlowEdit, both choose $\rho_0=p(\cdot\mid c_{\mathrm{src}})$ rather than $\rho_0=\delta_{x_{\src}}$, but both start at $\src$.
\end{remark}

\subsection{Relative Entropy Minimization and the Optimal Drift}\label{app:girsanov}

Observe that
\begin{equation}\label{eq:rn-relation}
dX_t = u_t\,dt+\sqrt{2\lambda}\Bigl(d\widetilde{W}_t-\frac{u_t-b_t}{\sqrt{2\lambda}}\,dt\Bigr)
= b_t\,dt+\sqrt{2\lambda}\,d\widetilde{W}_t,
\end{equation}
so that $d\widetilde{W}_t = dW_t+\frac{u_t-b_t}{\sqrt{2\lambda}}\,dt$, and upon integration,
\begin{equation}\label{eq:wt-transport}
\widetilde{W}_t = W_t+\int_{0}^{t}\frac{u_s-b_s}{\sqrt{2\lambda}}\,ds.
\end{equation}
Consider a new measure $\mathbb{Q}$ defined by
\begin{equation}\label{eq:q-density}
\frac{d\mathbb{Q}}{d\mathbb{P}}=\exp\Bigl(-\int_{0}^{1}\frac{u_s-b_s}{\sqrt{2\lambda}}\,dW_s-\frac12\int_{0}^{1}\Bigl\|\frac{u_s-b_s}{\sqrt{2\lambda}}\Bigr\|^{2}ds\Bigr).
\end{equation}
Under $\mathbb{Q}$, the process $\widetilde{W}_t$ is a standard Brownian motion. By uniqueness of weak solutions this implies $\mathbb{Q}=\mathbb{P}_{\mathrm{ref}}^{\mathrm{OU}}$. The following theorem justifies this construction.

\begin{theorem}[Girsanov]\label{thm:girsanov}
Let $(\Omega,\mathcal{F},\{\mathcal{F}_t\},\mathbb{P})$ be a filtered probability space and let $W_t$ be a $d$-dimensional standard Brownian motion on it. Let $\theta_t$ be a $d$-dimensional adapted process satisfying the Novikov condition
\begin{equation}\label{eq:novikov}
\mathbb{E}\left[\exp\left(\frac12\int_0^T\|\theta_t\|^2dt\right)\right]<\infty.
\end{equation}
Define the exponential martingale
\begin{equation}\label{eq:expmart}
\frac{d\mathbb{Q}}{d\mathbb{P}}\bigg|_{\mathcal{F}_T}=\exp\left(\int_0^T\theta_t\cdot dW_t-\frac12\int_0^T\|\theta_t\|^2dt\right).
\end{equation}
Then, under the measure $\mathbb{Q}$, the process $\widetilde W_t=W_t-\int_0^t\theta_s\,ds$ is a $d$-dimensional Brownian motion.
\end{theorem}

Applying Theorem~\ref{thm:girsanov} with $\theta_t=\frac{u_t-b_t}{\sqrt{2\lambda}}$ yields
\begin{equation}\label{eq:rn-density}
\frac{d\mathbb{P}_{\mathrm{ref}}^{\mathrm{OU}}}{d\mathbb{P}}=\exp\Bigl(-\int_{0}^{1}\theta_t\cdot dW_t-\frac12\int_{0}^{1}\|\theta_t\|^{2}dt\Bigr).
\end{equation}

\begin{proposition}[Control energy]\label{prop:kl-energy}
The relative entropy between the controlled law and the reference OU law is
\begin{equation}\label{eq:kl-energy}
\KL\bigl(\mathbb{P}\,\|\,\mathbb{P}_{\mathrm{ref}}^{\mathrm{OU}}\bigr)=\frac{1}{4\lambda}\int_{0}^{1}\int_{\R^d}\|u_t(x)-b_t(x)\|^{2}\,\rho_t(x)\,dx\,dt,
\end{equation}
where $\rho_t$ is the marginal density of $\mathbb{P}$ at time $t$.
\end{proposition}

\begin{proof}
By definition,
\begin{equation}\label{eq:kl-def}
\KL\bigl(\mathbb{P}\,\|\,\mathbb{P}_{\mathrm{ref}}^{\mathrm{OU}}\bigr)=\mathbb{E}_{\mathbb{P}}\Bigl[\log\frac{d\mathbb{P}}{d\mathbb{P}_{\mathrm{ref}}^{\mathrm{OU}}}\Bigr].
\end{equation}
Taking the logarithm of the Radon--Nikodym derivative in \eqref{eq:rn-density},
\begin{equation}\label{eq:log-rn}
\log\frac{d\mathbb{P}}{d\mathbb{P}_{\mathrm{ref}}^{\mathrm{OU}}}=\int_{0}^{1}\theta_t\,dW_t+\frac12\int_{0}^{1}\|\theta_t\|^{2}dt.
\end{equation}
Taking expectation under $\mathbb{P}$, the first term is an It\^o integral and has zero expectation. Hence
\begin{equation}\label{eq:kl-theta}
\begin{aligned}
    \KL\bigl(\mathbb{P}\,\|\,\mathbb{P}_{\mathrm{ref}}^{\mathrm{OU}}\bigr)&=\frac12\,\mathbb{E}_{\mathbb{P}}\Bigl[\int_{0}^{1}\|\theta_t\|^{2}dt\Bigr]\\
&=\frac{1}{4\lambda}\,\mathbb{E}_{\mathbb{P}}\Bigl[\int_{0}^{1}\|u_t-b_t\|^{2}dt\Bigr].
\end{aligned}
\end{equation}
Furthermore,
\begin{equation}\label{eq:expect-density}
\mathbb{E}_{\mathbb{P}}\bigl[\|u_t(X_t)-b_t(X_t)\|^{2}\bigr]=\int_{\R^d}\|u_t(x)-b_t(x)\|^{2}\,\rho_t(x)\,dx,
\end{equation}
and \eqref{eq:kl-energy} follows.
\end{proof}

\begin{lemma}[Weak Fokker--Planck equation]\label{lem:fp}
Let $dX_t=u_t(X_t)\,dt+\sqrt{2\lambda}\,dW_t$ with marginal density $\rho_t$. Then $\rho_t$ satisfies the Fokker--Planck equation
\begin{equation}\label{eq:fp2}
\partial_t\rho_t = -\nabla\cdot(\rho_t u_t)+\lambda\Delta\rho_t.
\end{equation}
\end{lemma}

\begin{proof}
Let $\varphi\in C_c^\infty(\R^d)$. Applying It\^o's formula to $\varphi(X_t)$,
\begin{equation}\label{eq:ito}
\begin{aligned}
d\varphi(X_t) &= \nabla\varphi(X_t)\cdot dX_t+\frac12\sum_{i,j=1}^d\frac{\partial^2}{\partial x_i\partial x_j}\varphi(X_t)\cdot d[X^i,X^j]\\
&=\big(\nabla\varphi(X_t)\cdot u_t(X_t)+\lambda\Delta\varphi(X_t)\big)dt\\&+\sqrt{2\lambda}\,\nabla\varphi(X_t)\cdot dW_t.
\end{aligned}
\end{equation}
Integrating over $(0,T)$ and taking expectations, the martingale term vanishes:
\begin{equation}\label{eq:ito-exp}
\mathbb{E}\big[\varphi(X_T)-\varphi(X_0)\big]=\int_0^T\mathbb{E}\big[\nabla\varphi(X_t)\cdot u_t(X_t)+\lambda\Delta\varphi(X_t)\big]\,dt,
\end{equation}
i.e.,
\begin{equation}\label{eq:weak-1}
\begin{aligned}
    \frac{d}{dt}\int_{\R^d}\varphi(x)\,\rho_t(x)\,dx
=&\int_{\R^d}\nabla\varphi(x)\cdot u_t(x)\,\rho_t(x)\,dx\\&+\lambda\int_{\R^d}\Delta\varphi(x)\,\rho_t(x)\,dx.
\end{aligned}
\end{equation}
Integrating by parts in $x$ on the right-hand side,
\begin{equation}\label{eq:weak-2}
\begin{aligned}
    \int_{\R^d}\varphi(x)\,\frac{\partial}{\partial t}\rho_t(x)\,dx
=&-\int_{\R^d}\varphi(x)\,\nabla\cdot\big(u_t(x)\,\rho_t(x)\big)\,dx\\&+\lambda\int_{\R^d}\varphi(x)\,\Delta\rho_t(x)\,dx,
\end{aligned}
\end{equation}
or equivalently,
\begin{equation}\label{eq:weak-3}
\int_{\R^d}\varphi(x)\Big[\partial_t\rho_t+\nabla\cdot\big(u_t(x)\,\rho_t(x)\big)-\lambda\Delta\rho_t(x)\Big]dx=0
\end{equation}
for all $\varphi\in C_c^\infty(\R^d)$. Hence $\partial_t\rho_t+\nabla\cdot(u_t\rho_t)-\lambda\Delta\rho_t=0$ a.e., which is \eqref{eq:fp2}.
\end{proof}

By Proposition~\ref{prop:kl-energy}, $\KL(\mathbb{P}\|\mathbb{P}_{\mathrm{ref}}^{\mathrm{OU}})$ is exactly the control energy. Since multiplication by a positive constant does not change the optimizer, we equivalently solve
\begin{equation}\label{eq:constrained-min}
\min_{u,\rho}\;\int_{0}^{1}\int_{\R^d}\frac{1}{2}\lVert u_{t}(x)-b_{t}(x)\rVert^2\,\rho_{t}(x)\,dx\,dt
\end{equation}
subject to
\begin{equation}\label{eq:constraint}
\begin{aligned}
\partial_{t}\rho_{t}+\nabla\cdot\big(u_{t}\rho_{t}\big)=\lambda\Delta\rho_{t},\\
\rho_{0}=\rho_{\mathrm{src}}:=p(\cdot\mid c_{\mathrm{src}}),\\
\rho_1=\rho_{\mathrm{tar}}:=p(\cdot\mid c_{\mathrm{tar}}).
\end{aligned}
\end{equation}

\subsection{First Variation and the Hamilton--Jacobi--Bellman Equation}\label{app:hjb}

Introduce the Lagrange multiplier $\phi_{t}(x)$ for the constraint \eqref{eq:constraint}:
\begin{equation}\label{eq:lagrangian}
\begin{aligned}
    \mathcal{L}&=\int_{0}^{1}\!\!\int_{\R^d}\frac{1}{2}\lVert u_{t}(x)-b_{t}(x)\rVert^2\rho_{t}(x)\\
&+\phi_{t}\Big[\partial_{t}\rho_{t}+\nabla\cdot\big(u_{t}\rho_{t}\big)-\lambda\Delta\rho_{t}\Big]\,dx\,dt.
\end{aligned}
\end{equation}

\begin{proposition}[Optimization over the drift]\label{prop:u-variation}
The first-order stationarity of $\mathcal{L}$ with respect to $u_t$ gives
\begin{equation}\label{eq:ustar-phi}
u_{t}^{*}(x)=b_{t}(x)+\nabla\phi_{t}(x),
\end{equation}
and with $b_t(x)=-\kappa(x-x_{\mathrm{src}})$, the mean-reverting drift toward the source image,
\begin{equation}\label{eq:ustar-explicit}
u_{t}^{*}(x)=-\kappa(x-x_{\mathrm{src}})+\nabla\phi_{t}(x).
\end{equation}
\end{proposition}

\begin{proof}
Fix $\rho_t$ and perturb $u_t\to u_t+\varepsilon v$ with an arbitrary test field $v$:
\begin{equation}\label{eq:u-var}
\begin{aligned}
\delta\mathcal{L}
&=\int_0^1\!\!\int_{\R^d} (u_t-b_t)\cdot v\,\rho_t\,dx\,dt+\int_0^1\!\!\int_{\R^d} \phi_t\,\nabla\cdot(v\,\rho_t)\,dx\,dt\\
&=\int_0^1\!\!\int_{\R^d} (u_t-b_t)\cdot v\,\rho_t\,dx\,dt-\int_0^1\!\!\int_{\R^d} v\cdot\nabla\phi_t\,\rho_t\,dx\,dt\\
&=\int_0^1\!\!\int_{\R^d} v\cdot\big[(u_t-b_t)-\nabla\phi_t\big]\rho_t\,dx\,dt,
\end{aligned}
\end{equation}
where the second step integrates by parts in $x$ (the boundary term vanishes because $\phi_t$ decays on $\partial\R^d$). Since $v$ is arbitrary and $\rho_t>0$, stationarity requires \eqref{eq:ustar-phi}.
\end{proof}

\begin{proposition}[Adjoint equation]\label{prop:rho-variation}
Fixing $u_t$ and perturbing $\rho_t\to\rho_t+\varepsilon\eta$ with $\eta(0)=\eta(1)=0$ (as required by the endpoint constraints), the first-order stationarity of $\mathcal{L}$ gives
\begin{equation}\label{eq:adjoint}
\partial_t\phi_t+u_t\cdot\nabla\phi_t+\lambda\Delta\phi_t=\frac12\lVert u_t-b_t\rVert^2.
\end{equation}
\end{proposition}

\begin{proof}
The first variation of the data term is $\int_0^1\!\!\int_{\R^d}\frac12\lVert u_t-b_t\rVert^2\eta\,dx\,dt$. For the constraint term, integrate by parts successively in $t$ and $x$:
\begin{equation}\label{eq:rho-var}
\begin{aligned}
&\int_0^1\!\!\int_{\R^d} \phi_t\Big[\partial_t\eta+\nabla\cdot(u_t\eta)-\lambda\Delta\eta\Big]dx\,dt\\
&=\int_0^1\!\!\int_{\R^d} \eta\Big[-\partial_t\phi_t-u_t\cdot\nabla\phi_t-\lambda\Delta\phi_t\Big]dx\,dt\\
&\quad+\Big[\int_{\R^d}\phi_t\,\eta\,dx\Big]_{t=0}^{t=1}.
\end{aligned}
\end{equation}
The boundary term vanishes because $\eta(0)=\eta(1)=0$, so first-order stationarity requires \eqref{eq:adjoint}.
\end{proof}

\begin{proposition}[Hamilton--Jacobi--Bellman equation]\label{prop:hjb}
Substituting $u_t^*=b_t+\nabla\phi_t$ into \eqref{eq:adjoint} to eliminate $u_t$ yields
\begin{equation}\label{eq:hjb}
-\partial_{t}\phi_t-b\cdot\nabla\phi_t-\frac{1}{2}\|\nabla\phi_t\|^{2}-\lambda\Delta\phi_t=0,
\end{equation}
the Hamilton--Jacobi--Bellman (HJB) equation.
\end{proposition}

\begin{proof}
Substituting $u_t=b_t+\nabla\phi_t$ into \eqref{eq:adjoint},
\begin{equation}\label{eq:hjb-derive}
\partial_t\phi_t+b\cdot\nabla\phi_t+\lVert\nabla\phi_t\rVert^2+\lambda\Delta\phi_t=\frac12\lVert\nabla\phi_t\rVert^2,
\end{equation}
hence $\partial_t\phi+b\cdot\nabla\phi+\frac12\lVert\nabla\phi\rVert^2+\lambda\Delta\phi=0$, which is \eqref{eq:hjb}.
\end{proof}

\begin{remark}[Global optimality]
\label{rem:convexity}

The energy integrand
\[
\frac{1}{2}\|u_t-b_t\|^2\rho_t
\]
is not jointly convex in $(\rho_t,u_t)$.
We therefore introduce the mass-flux variable
\[
m_t:=\rho_t u_t.
\]
For $\rho_t>0$, the integrand can be rewritten as
\begin{equation}
\label{eq:perspective-objective}
\frac{1}{2}\|u_t-b_t\|^2\rho_t
=
\frac{\|m_t-\rho_t b_t\|^2}{2\rho_t}
=:\mathcal{I}_t(\rho_t,m_t).
\end{equation}

For fixed $(t,x)$, this is the perspective
of the convex function
\[
f_t(y)=\frac{1}{2}\|y-b_t(x)\|^2.
\]
Consequently, $\mathcal{I}_t$ is jointly
convex in $(\rho_t,m_t)$ on the positive-density
domain $\rho_t>0$.

To include zero-density points, we use the
lower-semicontinuous perspective extension
\[
\mathcal{I}_t(0,m)=
\begin{cases}
0, & m=0,\\
+\infty, & m\neq 0.
\end{cases}
\]
This extension is convex and lower
semicontinuous.

In the mass-flux variables, the
Fokker--Planck constraint becomes
\begin{equation}
\label{eq:linear-fp-flux}
\partial_t\rho_t+\nabla\cdot m_t
=
\lambda\Delta\rho_t,
\end{equation}
which is linear in $(\rho_t,m_t)$.
The endpoint constraints are affine in
$\rho_t$. Therefore, the admissible set
of density-flux pairs is convex.

It follows that the path-space energy,
written as the integral of
$\mathcal{I}_t(\rho_t,m_t)$, is a convex
functional over this convex feasible set.

On the positive-density domain, the
transformation
\[
(\rho_t,u_t)\longleftrightarrow
(\rho_t,m_t=\rho_tu_t)
\]
is invertible. Thus, the first-order
stationarity conditions derived from
\eqref{eq:ustar-phi} and
\eqref{eq:adjoint}, together with the
prescribed endpoint conditions, are
equivalent to the first-order conditions
of the convex density-flux problem.

Consequently, any admissible positive-density
stationary solution satisfying these
conditions is a global minimizer of the
convex reformulation.

This statement does not by itself establish
the existence or uniqueness of such a
stationary solution. Nor does convexity
alone imply uniqueness of the minimizing
density-flux pair.

\end{remark}

\begin{proposition}[Log transform]\label{prop:log-transform}
Set $\phi_{t}(x)=2\lambda\log\psi_{t}(x)$. Then the HJB equation \eqref{eq:hjb} reduces to the backward Kolmogorov equation of the reference OU process,
\begin{equation}\label{eq:psi-bke}
\partial_{t}\psi_{t}+b\cdot\nabla\psi_{t}+\lambda\Delta\psi_{t}=0,
\end{equation}
and the quadratic gradient terms cancel exactly.
\end{proposition}

\begin{proof}
Computing term by term,
\begin{equation}\label{eq:log-terms}
\begin{aligned}
    \partial_t\phi_t&=\frac{2\lambda}{\psi_t}\partial_t\psi_t,\\
b\cdot\nabla\phi_t&=\frac{2\lambda}{\psi_t}\,b\cdot\nabla\psi_t,\\
\Delta\phi_t&=2\lambda\Big(\frac{\Delta\psi_t}{\psi_t}-\frac{\lVert\nabla\psi_t\rVert^2}{\psi_t^2}\Big),
\end{aligned}
\end{equation}
so that
\begin{equation}\label{eq:log-cancel}
\begin{aligned}
    \frac12\lVert\nabla\phi_t\rVert^2+\lambda\Delta\phi_t
&=\frac{2\lambda^2}{\psi_t^2}\lVert\nabla\psi_t\rVert^2+\frac{2\lambda^2}{\psi_t}\Delta\psi_t-\frac{2\lambda^2}{\psi_t^2}\lVert\nabla\psi_t\rVert^2\\
&=\frac{2\lambda^2}{\psi_t}\Delta\psi_t.
\end{aligned}
\end{equation}
The gradient-square terms cancel exactly. Substituting back into the HJB equation and dividing by $2\lambda/\psi_t$,
\begin{equation}\label{eq:log-final}
\begin{aligned}
    -\frac{2\lambda}{\psi_t}\Big(\partial_t\psi_t+b\cdot\nabla\psi_t+\lambda\Delta\psi_t\Big)&=0\\
\quad\Longrightarrow\quad
\partial_{t}\psi_{t}+b\cdot\nabla\psi_{t}+\lambda\Delta\psi_{t}&=0.
\end{aligned}
\end{equation}
\end{proof}

\begin{corollary}[Optimal drift]\label{cor:ustar}
Substituting the log transform back into $u_{t}^{*}$,
\begin{equation}\label{eq:ustar-final}
u_{t}^{*}(x)=-\kappa(x-x_{\mathrm{src}})+2\lambda\nabla\log\psi_{t}(x),
\end{equation}
where $\psi_{t}(x)$ satisfies the backward Kolmogorov equation consistent with the generator of the reference OU process,
\begin{equation}\label{eq:bke-generator}
\frac{\partial\psi_{t}}{\partial t}+\mathcal{A}\psi_{t}=0,\qquad
\mathcal{A}:=-\kappa\left(x-x_{\mathrm{src}}\right)\cdot\nabla+\lambda\Delta,
\end{equation}
i.e.,
\begin{equation}\label{eq:bke-explicit}
\frac{\partial\psi_{t}}{\partial t}-\kappa\left(x-x_{\mathrm{src}}\right)\cdot\nabla\psi_{t}+\lambda\Delta\psi_{t}=0.
\end{equation}
\end{corollary}

\begin{remark}[The boundary datum is not produced by the first variation]\label{rem:bc-gap}
Because the admissible perturbations of $\rho$ vanish at $t=0$ and $t=1$, the stationarity condition \eqref{eq:adjoint} determines $\phi_t$, equivalently $\psi_t$ through \eqref{eq:psi-bke}, only on the open interval $(0,1)$ and leaves the two boundary data free. The endpoint conditions of \eqref{eq:constraint} are therefore additional requirements on the solution, not consequences of stationarity. Section~\ref{app:boundary} shows how they are met. The initial condition $\rho_0=\rho_{\mathrm{src}}$ holds automatically for \emph{every} positive terminal datum $\psi_1$, because the Doob normalization $\psi_t(X_t)/\psi_0(X_0)$ is conditional on $X_0$ (Lemma~\ref{lem:doob}). The terminal condition $\rho_1=\rho_{\mathrm{tar}}$ restricts the datum, and the datum $\psi_1\propto\rho_{\mathrm{tar}}/\rho_1^{\mathrm{ref}}$ displayed in the main text is the first iterate of the resulting Schr\"odinger system (Proposition~\ref{prop:schrodinger-fp}). 
The initial marginal is preserved for every positive
terminal datum by the Doob normalization. The terminal
marginal, however, depends on the chosen datum. For
the first-iterate datum used in the main text, it is
given by the explicit mean-one tilt in
Proposition~\ref{prop:terminal-tilt}. If an admissible positive fixed-point datum exists, both endpoint constraints are satisfied exactly.

The log-transform and probability-flow derivations
apply to either choice of terminal datum, but the
resulting function $\psi_t$ and the corresponding
drift $u_t^*$ generally differ. We therefore distinguish
the exact fixed-point bridge from the first-iterate
construction used by the practical estimator.

\end{remark}

\begin{theorem}[Transition density of the OU process]\label{thm:ou-trans}
For the OU process
\begin{equation}\label{eq:ou-trans-sde}
dX_s=-\kappa\left(X_s-x_{\mathrm{src}}\right)ds+\sqrt{2\lambda}\,dW_s,
\end{equation}
conditioned on $X_0=x$, one has
\begin{equation}\label{eq:ou-trans}
\begin{aligned}
    X_s&\sim\mathcal{N}\big(m_s(x),\,\Sigma_s\,I\big),\\
m_s(x)&=x_{\mathrm{src}}+e^{-\kappa s}\big(x-x_{\mathrm{src}}\big),\\
\Sigma_s&=\frac{\lambda}{\kappa}\big(1-e^{-2\kappa s}\big).
\end{aligned}
\end{equation}
\end{theorem}
\begin{proof}
Write the reference process as
\begin{equation*}
\quad dX_s=-\kappa\,(X_s-x_{\mathrm{src}})\,ds+\sqrt{2\lambda}\;dW_s,
\qquad X_0=x.
\end{equation*}
Let $Y_s:=e^{\kappa s}\bigl(X_s-x_{\mathrm{src}}\bigr)$. By It\^o's formula,
\begin{align*}
dY_s
&=\kappa e^{\kappa s}\bigl(X_s-x_{\mathrm{src}}\bigr)ds
+e^{\kappa s}\,dX_s\\
&=\kappa e^{\kappa s}\bigl(X_s-x_{\mathrm{src}}\bigr)ds\\
&+e^{\kappa s}\Bigl[-\kappa\bigl(X_s-x_{\mathrm{src}}\bigr)ds+\sqrt{2\lambda}\,dW_s\Bigr]\\
&=\sqrt{2\lambda}\,e^{\kappa s}\,dW_s .
\end{align*}
Integrating from $0$ to $s$ and multiplying by $e^{-\kappa s}$,
\begin{align*}
X_s-x_{\mathrm{src}}
&=e^{-\kappa s}\bigl(x-x_{\mathrm{src}}\bigr)
+\sqrt{2\lambda}\int_0^s e^{-\kappa(s-u)}\,dW_u .
\end{align*}
The stochastic integral is Gaussian with mean $0$ and, by It\^o isometry,
\begin{align*}
\mathbb{E}\Bigl\|\int_0^s e^{-\kappa(s-u)}\,dW_u\Bigr\|^2
&=\int_0^s e^{-2\kappa(s-u)}\,du\\
&=\frac{1-e^{-2\kappa s}}{2\kappa},
\end{align*}
so the noise term contributes variance
$2\lambda\cdot\frac{1-e^{-2\kappa s}}{2\kappa}=\Sigma_s$ per coordinate, independently across coordinates. Collecting,
\begin{equation*}
\begin{aligned}
    X_s\mid X_0&=x
\;\sim\;
\mathcal{N}\!\bigl(m_s(x),\,\Sigma_s I\bigr),
\\
m_s(x)&=x_{\mathrm{src}}+e^{-\kappa s}\bigl(x-x_{\mathrm{src}}\bigr),
\\
\Sigma_s&=\frac{\lambda}{\kappa}\bigl(1-e^{-2\kappa s}\bigr),
\end{aligned}
\end{equation*}
with density
\begin{equation*}
p^{\mathrm{ref}}_s(y\mid x)
=(2\pi\Sigma_s)^{-d/2}
\exp\!\Bigl(-\frac{\bigl\|y-m_s(x)\bigr\|^2}{2\Sigma_s}\Bigr).
\end{equation*}
For $\kappa\to0$, $\Sigma_s\to2\lambda s$ by l'H\^opital, recovering the variance of the noise-predicted diffusion kernel. The mean converges accordingly. Hence the claimed transfer density holds for all $\kappa\ge0$.
\end{proof}

\subsection{Exact Solution via Feynman--Kac and the Small $\kappa$ Expansion}\label{app:fk}

By the Feynman--Kac formula (zero-potential case), the solution of \eqref{eq:bke-explicit} corresponding to a prescribed positive terminal datum $\psi_1$ is
\begin{equation}
\label{eq:fk-integral}
\begin{aligned}
    \psi_{t}^{\mathrm{Exact}}(x)&=\mathbb{E}\big[\,\psi_1(X_1)\,\big|\,X_t=x\,\big]=\mathbb{E}_{x}\big[\,\psi_1(X_s)\,\big],\\
&=\int_{\R^d}\psi_1(y)\,\mathcal{N}\big(y;\,m_s(x),\,\Sigma_s I\big)\,dy\\
&\stackrel{z=y-x}{=}\int_{\R^d}\psi_1(x+z)\,\Gcal_{\,\Sigma_s}\big(z-\delta_s(x)\big)\,dz,
\end{aligned}
\end{equation}
where
\begin{equation}\label{eq:delta-sigma}
\begin{aligned}
s:&=1-t\\
    \delta_s(x):&=m_s(x)-x=\big(x_{\mathrm{src}}-x\big)\big(1-e^{-\kappa s}\big),
\\
\Gcal_{\,\Sigma}(z)&=\frac{1}{\big(2\pi\,\Sigma\big)^{d/2}}\exp\left(-\frac{\|z\|^2}{2\Sigma}\right).
\end{aligned}
\end{equation}

\begin{theorem}[First-order expansion of the Schr\"odinger factor]\label{thm:small-kappa}
Let $\psi_t^{\mathrm{Heat}}$ denote the exact solution of the heat-type equation $\frac{\partial\psi_{t}}{\partial t}+\lambda\Delta\psi_{t}=0$. Then, pointwise,
\begin{equation}\label{eq:small-kappa}
\psi_{t}^{\mathrm{Exact}}(x)=\psi_{t}^{\mathrm{Heat}}(x)+\kappa A_{t}(x)
+\mathcal{O}\big(\kappa^{2}(1-t)^{2}\big),
\end{equation}
where
\begin{equation}\label{eq:As-def}
A_{t}(x):=(1-t)\left(x_{\mathrm{src}}-x\right)\cdot\nabla\psi_{t}^{\mathrm{Heat}}(x)
-\lambda(1-t)^{2}\Delta\psi_{t}^{\mathrm{Heat}}(x),
\end{equation}
with the pointwise bound
\begin{equation}\label{eq:small-kappa-bound}
\begin{aligned}
    &\quad\left|\psi_{t}^{\mathrm{Exact}}(x)-\psi_{t}^{\mathrm{Heat}}(x)-\kappa A_{t}(x)\right|\\
&\leq C\,\lVert\psi_1\rVert_{C^4}\bigl(1+\lVert x_{\mathrm{src}}-x\rVert^{2}\bigr)\,\kappa^{2}(1-t)^{2}.
\end{aligned}
\end{equation}
All remainders below are understood pointwise: they are estimated on bounded regions intersecting the data manifold, may carry spatial factors of the form $(1+\lVert x_{\mathrm{src}}-x\rVert^{2})$, and the constants depend only on $\lVert\psi_1\rVert_{C^4}$ and $\lambda$. Throughout, $\psi_{t}^{\mathrm{Heat}}\ge\bar c>0$ on the region of interest.
\end{theorem}

\begin{proof}
Expand $\delta_{s}$ and $\Sigma_{s}$ to first order in $\varepsilon\triangleq \kappa s$:
\begin{equation}\label{eq:expand-delta}
\begin{aligned}
    1-e^{-\kappa s}&=\kappa s+O\big((\kappa s)^{2}\big)=\varepsilon+O(\varepsilon^{2})\\
\quad\Longrightarrow\quad
\delta_{s}(x)&=\varepsilon\,(x_{\mathrm{src}}-x)+O(\varepsilon^{2}),
\end{aligned}
\end{equation}
and
\begin{equation}\label{eq:expand-sigma}
\begin{aligned}
\Sigma_{s}&=\frac{\lambda}{\kappa}\big(1-e^{-2\kappa s}\big)\\
&=\frac{\lambda}{\kappa}\big(2\kappa s-2(\kappa s)^{2}+O\big((\kappa s)^{3}\big)\big)\\
&=2\lambda s\big(1-\kappa s+O\big((\kappa s)^{2}\big)\big)\\
&=2\lambda s-2\lambda s\cdot\varepsilon+O(\varepsilon^{2}).
\end{aligned}
\end{equation}
Write $\Delta\Sigma:=\Sigma_{s}-2\lambda s$, so that $\Gcal_{\Sigma_{s}}\big(\delta-\delta_{s}\big)=\Gcal_{2\lambda s+\Delta\Sigma}\big(\delta-\delta_{s}\big)$. First expand in $\delta$:
\begin{equation}\label{eq:taylor-delta}
\Gcal_{\Sigma}\big(\delta-\delta_s\big)=\Gcal_{\Sigma}(\delta)-\delta_s\cdot\nabla_{\delta}\Gcal_{\Sigma}(\delta)+O\big(|\delta_s|^{2}\big),
\end{equation}
then in $\Sigma=2\lambda s+\Delta\Sigma$:
\begin{equation}\label{eq:taylor-sigma}
\Gcal_{2\lambda s+\Delta\Sigma}(\delta)=\Gcal_{2\lambda s}(\delta)+\Delta\Sigma\cdot\partial_{\Sigma}\Gcal_{2\lambda s}(\delta)+O\big((\Delta\Sigma)^{2}\big).
\end{equation}
Combining the two expansions,
\begin{equation}\label{eq:taylor-combined}
\begin{aligned}
\Gcal_{2\lambda s+\Delta\Sigma}\big(\delta-\delta_{s}\big)
&=\Gcal_{2\lambda s}(\delta)-\delta_{s}\cdot\nabla_{\delta}\Gcal_{2\lambda s}(\delta)\\
&+\Delta\Sigma\cdot\partial_{\Sigma}\Gcal_{2\lambda s}(\delta)\\
&+O\big(|\delta_{s}|^{2}+|\delta_{s}||\Delta\Sigma|+|\Delta\Sigma|^{2}\big).
\end{aligned}
\end{equation}
Substituting into \eqref{eq:fk-integral},
\begin{equation}\label{eq:fk-substitute}
\begin{aligned}
\psi_{s}^{\mathrm{Exact}}(x)
&=\int\psi_{1}(x+\delta)\,\Gcal_{2\lambda s}(\delta)\,d\delta\\
&\quad-\delta_{s}\cdot\int\psi_{1}(x+\delta)\,\nabla_{\delta}\Gcal_{2\lambda s}(\delta)\,d\delta\\
&\quad+\Delta\Sigma\cdot\int\psi_{1}(x+\delta)\,\partial_{\Sigma}\Gcal_{2\lambda s}(\delta)\,d\delta\\
&\quad+O\big(|\delta_{s}|^{2}+|\delta_{s}||\Delta\Sigma|+|\Delta\Sigma|^{2}\big)\\
&=\psi_{s}^{\mathrm{Heat}}(x)+\delta_{s}\cdot\nabla_{x}\psi_{s}^{\mathrm{Heat}}(x)\\
&\quad+\Delta\Sigma\int\tfrac12\,\psi_{1}(x+\delta)\,\Delta_{\delta}\Gcal_{2\lambda s}(\delta)\,d\delta\\
&=\psi_{s}^{\mathrm{Heat}}(x)+\delta_{s}\cdot\nabla_{x}\psi_{s}^{\mathrm{Heat}}(x)\\
&\quad+\frac{\Delta\Sigma}{2}\,\Delta_{x}\psi_{s}^{\mathrm{Heat}}(x)\\
&\quad+O\big(|\delta_{s}|^{2}+|\delta_{s}||\Delta\Sigma|+|\Delta\Sigma|^{2}\big)\\
&=\psi_{s}^{\mathrm{Heat}}(x)\\
&\quad+\big(\varepsilon(x_{\mathrm{src}}-x)+O(\varepsilon^{2})\big)\cdot\nabla_{x}\psi_{s}^{\mathrm{Heat}}(x)\\
&\quad-\lambda\frac{\varepsilon^{2}}{\kappa}\,\Delta\psi_{s}^{\mathrm{Heat}}(x)\\
&=\psi_{s}^{\mathrm{Heat}}(x)\\
&\quad+\kappa\Big[s\,(x_{\mathrm{src}}-x)\cdot\nabla\psi_{s}^{\mathrm{Heat}}(x)\\
&\quad-\lambda s^{2}\,\Delta\psi_{s}^{\mathrm{Heat}}(x)\Big]\\
&\quad+O\Big(\kappa^{2}s^{2}\big(1+\lVert x_{\mathrm{src}}-x\rVert^{2}\big)\Big),
\end{aligned}
\end{equation}
where the second line uses $\partial_{\Sigma}\Gcal_{\Sigma}=\frac12\Delta_{\delta}\Gcal_{\Sigma}$, the third line integrates by parts twice against the symmetric kernel, and $\Delta\Sigma/2=-\lambda\varepsilon^{2}/\kappa+O(\varepsilon^{3})$ by \eqref{eq:expand-sigma}. The remaining terms $O(\varepsilon^{2})$, $|\delta_{s}|\,|\Delta\Sigma|$, $|\Delta\Sigma|^{2}$ and the $\Sigma$-Taylor remainder are all absorbed into the final $O$-term with constants depending on $\lambda$. Replacing $s$ by $1-t$ gives \eqref{eq:small-kappa} with $A_{t}$ as in \eqref{eq:As-def} and the bound \eqref{eq:small-kappa-bound}.
\end{proof}
Equation~\ref{equ:taylor} omits the term $-\kappa (1-t)^2\Delta h_t^{\text{Heat}}(x)$. The first-order OU expansion contains both a displacement correction and a Laplacian correction. To maintain a training-free implementation based on paired denoiser queries, we retain the displacement term while omitting the Laplacian term.
The resulting approximation introduces a first-order error in $\kappa(1-t)$, which we quantify in Appendix~\ref{app:validation-heat}

\begin{proposition}[Drift approximation]\label{prop:drift-approx}
With $A_{t}$ as in \eqref{eq:As-def} and $\varepsilon':=\kappa(1-t)$, Theorem~\ref{thm:small-kappa} gives $\psi_{t}^{\mathrm{Exact}}(x)=\psi_{t}^{\mathrm{Heat}}(x)+\kappa A_{t}(x)+\mathcal{O}(\varepsilon'^{2})$, and the optimal drift satisfies
\begin{equation}\label{eq:drift-approx}
\begin{aligned}
    u_{t}^{*}(x)&=-\kappa\left(x-x_{\mathrm{src}}\right)+2\lambda\nabla\log\psi_{t}^{\mathrm{Heat}}(x)\\&+2\lambda\kappa\,\nabla\!\Big(\frac{A_{t}}{\psi_{t}^{\mathrm{Heat}}}\Big)(x)+\mathcal{O}\big(\lambda\varepsilon'^{2}\big)
\;\\
&\simeq\;-\kappa\left(x-x_{\mathrm{src}}\right)+2\lambda\nabla\log\psi_{t}^{\mathrm{Heat}}(x),
\end{aligned}
\end{equation}
where the displayed approximation discards the explicit $\kappa$-correction, at a cost of $\mathcal{O}(\lambda\varepsilon')$ pointwise.
\end{proposition}

\begin{proof}
Since $\psi_{t}^{\mathrm{Heat}}\ge\bar c>0$, expanding the log-gradient of $\psi_{t}^{\mathrm{Exact}}=\psi_{t}^{\mathrm{Heat}}+\kappa A_{t}$,
\begin{equation}\label{eq:log-grad-expand}
\nabla\log\big(\psi_{t}^{\mathrm{Heat}}+\kappa A_{t}\big)=\nabla\log\psi_{t}^{\mathrm{Heat}}+\kappa\,\nabla\!\Big(\frac{A_{t}}{\psi_{t}^{\mathrm{Heat}}}\Big)+\mathcal{O}\big(\kappa^{2}\big),
\end{equation}
so that, substituting into \eqref{eq:ustar-final},
\begin{equation}\label{eq:log-grad-2lambda}
\begin{aligned}
    2\lambda\nabla\log\psi_{t}^{\mathrm{Exact}}(x)
&=2\lambda\nabla\log\psi_{t}^{\mathrm{Heat}}(x)\\
&+2\lambda\kappa\,\nabla\!\Big(\frac{A_{t}}{\psi_{t}^{\mathrm{Heat}}}\Big)(x)+\mathcal{O}\big(\lambda\varepsilon'^{2}\big),
\end{aligned}
\end{equation}
and \eqref{eq:drift-approx} follows.
\end{proof}

\subsection{Probability-Flow ODE and Marginal Equivalence}\label{app:pfode}

The drift $u_t^*$ in \eqref{eq:drift-approx}
defines the controlled SDE associated with
the selected terminal datum,
\begin{equation}\label{eq:optimal-sde}
dX_t=u_t^*(X_t)\,dt+\sqrt{2\lambda}\,dW_t,
\qquad \rho_0=\rho_{\mathrm{src}}.
\end{equation}
When the terminal datum is an admissible
Schr\"odinger fixed-point factor, this SDE
realizes the endpoint-constrained optimal bridge.
For the first-iterate datum used in the main text,
it instead defines a Doob-transformed law whose
terminal marginal retains the mean-one tilt.

The marginal distributions of this SDE are reproduced exactly by a deterministic ODE. Let $\rho_t$ be its density, solving the Fokker--Planck equation
\begin{equation}\label{eq:fp-optimal}
\partial_t\rho_t=-\nabla\cdot(u_t^*\rho_t)+\lambda\Delta\rho_t.
\end{equation}

\begin{proposition}[Probability-flow velocity]\label{prop:pf-velocity}
Using $\nabla\log\rho_t=\nabla\rho_t/\rho_t$, the diffusion term can be rewritten in divergence form,
\begin{equation}\label{eq:divergence-form}
\lambda\Delta\rho_t=\lambda\,\nabla\cdot\big(\rho_t\,\nabla\log\rho_t\big),
\end{equation}
and with the probability-flow velocity
\begin{equation}\label{eq:pf-velocity}
v_t:=u_t^*-\lambda\nabla\log\rho_t,
\end{equation}
the Fokker--Planck equation becomes the continuity equation
\begin{equation}\label{eq:continuity}
\partial_t\rho_t=-\nabla\cdot(v_t\rho_t).
\end{equation}
\end{proposition}

\begin{proof}
Substituting \eqref{eq:divergence-form} into \eqref{eq:fp-optimal},
\begin{equation}\label{eq:continuity-proof}
\begin{aligned}
\partial_t\rho_t
&=-\nabla\cdot(u_t^*\rho_t)+\lambda\,\nabla\cdot\big(\rho_t\nabla\log\rho_t\big)\\
&=-\nabla\cdot\Big(\big[u_t^*-\lambda\nabla\log\rho_t\big]\rho_t\Big)
=-\nabla\cdot(v_t\rho_t),
\end{aligned}
\end{equation}
using $\nabla\cdot(\rho_t\nabla\log\rho_t)=\nabla\cdot(\nabla\rho_t)=\Delta\rho_t$.
\end{proof}

\begin{theorem}[Marginal equivalence]\label{thm:pfode}
Consider the deterministic ODE
\begin{equation}\label{eq:pfode}
\dot{X}_t=v_t(X_t),\qquad X_0\sim\rho_{\mathrm{src}},
\end{equation}
with flow $\Phi_t$ and induced density $\tilde\rho_t=(\Phi_t)_\#\rho_{\mathrm{src}}$. If $v_t$ is $C^1$ in $x$ with $\sup_{t\in[0,1]}\|D_xv_t\|_{L^\infty}<\infty$ (hence globally Lipschitz, uniformly in $t$), then
\begin{equation}\label{eq:marginal-equality}
\tilde\rho_t=\rho_t,\qquad \forall\, t\in[0,1].
\end{equation}
In particular, the terminal marginal of the ODE
coincides with that of the SDE generating $v_t$.
It equals $\rho_{\mathrm{tar}}$ when an admissible
positive Schr\"odinger fixed-point datum
characterized by Proposition~\ref{prop:schrodinger-fp}
exists and is used. When the first-iterate datum
of the main text is used, the terminal marginal
instead has the mean-one tilt described by
\eqref{eq:tilt-factor}. In both cases,
\eqref{eq:marginal-equality} is unaffected,
since it only compares the ODE with the SDE
that generates $v_t$.

\end{theorem}

\begin{proof}
We first derive the Liouville formula. Let $J_t(x):=\det D_x\Phi_t(x)$ be the Jacobian determinant of the flow. Differentiating the flow equation $\partial_t\Phi_t(x)=v_t\big(\Phi_t(x)\big)$ with respect to the initial condition $x$ yields the variational equation
\begin{equation}\label{eq:variational}
\begin{aligned}
    \frac{\partial}{\partial t}D_x\Phi_t(x)&=\big(Dv_t\big)\big(\Phi_t(x)\big)\,D_x\Phi_t(x),\\ 
    D_x\Phi_0(x)&=I.
\end{aligned}
\end{equation}
Applying Jacobi's formula $\frac{d}{dt}\det B_t=\det B_t\cdot\mathrm{tr}\big(B_t^{-1}\dot{B}_t\big)$ to the determinant,
\begin{equation}\label{eq:jacobi-apply}
\begin{aligned}
    \frac{d}{dt}J_t(x)&=J_t(x)\cdot\mathrm{tr}\Big(\big(D_x\Phi_t\big)^{-1}\big(Dv_t\big)\big(\Phi_t(x)\big)\,D_x\Phi_t\Big)\\
    &=J_t(x)\,\big(\nabla\cdot v_t\big)\big(\Phi_t(x)\big),
\end{aligned}
\end{equation}
where the last step uses cyclicity of the trace, $\mathrm{tr}\big((D_x\Phi_t)^{-1}BD_x\Phi_t\big)=\mathrm{tr}(B)$, together with $J_0(x)=1$. Hence
\begin{equation}\label{eq:liouville}
J_t(x)=\exp\Big(\int_0^t\big(\nabla\cdot v_s\big)\big(\Phi_s(x)\big)\,ds\Big).
\end{equation}
By the change-of-variables formula with $y=\Phi_t(x)$ and $dy=J_t(x)\,dx$, for any measurable set $A$,
\begin{equation}\label{eq:change-var}
\mathbb{P}(X_t\in A)=\int_{\Phi_t^{-1}(A)}\rho_{\mathrm{src}}(x)\,dx
=\int_A\frac{\rho_{\mathrm{src}}\big(\Phi_t^{-1}(y)\big)}{J_t\big(\Phi_t^{-1}(y)\big)}\,dy,
\end{equation}
which gives the explicit expression of the induced marginal density,
\begin{equation}\label{eq:induced-density}
\tilde\rho_t(y)=\frac{\rho_{\mathrm{src}}\big(\Phi_t^{-1}(y)\big)}{J_t\big(\Phi_t^{-1}(y)\big)}.
\end{equation}
We now show that $\tilde\rho_t$ satisfies the same continuity equation as $\rho_t$. For any test function $\varphi$, using the change of variables and the flow equation,
\begin{equation}\label{eq:weak-chain}
\begin{aligned}
\frac{d}{dt}\int\varphi(x)\,\tilde\rho_t(x)\,dx
&=\frac{d}{dt}\int\varphi\big(\Phi_t(x)\big)\,\rho_{\mathrm{src}}(x)\,dx\\
&=\int\nabla\varphi\big(\Phi_t(x)\big)\cdot\partial_t\Phi_t(x)\,\rho_{\mathrm{src}}(x)\,dx\\
&=\int\nabla\varphi\big(\Phi_t(x)\big)\cdot v_t\big(\Phi_t(x)\big)\,\rho_{\mathrm{src}}(x)\,dx\\
&=\int\nabla\varphi(y)\cdot v_t(y)\,\tilde\rho_t(y)\,dy\\
&=-\int\varphi(y)\,\nabla\cdot\big(v_t\tilde\rho_t\big)(y)\,dy,
\end{aligned}
\end{equation}
where the last step integrates by parts in $y$. By arbitrariness of $\varphi$,
\begin{equation}\label{eq:tilde-continuity}
\partial_t\tilde\rho_t=-\nabla\cdot(v_t\tilde\rho_t).
\end{equation}
Thus $\tilde\rho_t$ and $\rho_t$ satisfy the same continuity equation with the same initial value ($\tilde\rho_0=\rho_{\mathrm{src}}=\rho_0$). When $v_t$ is uniformly $C^1$ in $x$, the solution of the continuity equation for a given initial value is unique, whence \eqref{eq:marginal-equality}.
\end{proof}

\begin{corollary}[Stability of the realized marginals]\label{cor:stability}
Let $v_t^\star=u_t^\star-\lambda\nabla\log\rho_t^\star$ denote the probability-flow velocity of the optimal bridge, and let $\tilde\rho_t$ solve the continuity equation \eqref{eq:tilde-continuity} for a realized field $v_t$ with $\tilde\rho_0=\rho_{\mathrm{src}}$. Suppose $v_t^\star$ is $L$-Lipschitz in $x$ uniformly in $t$ and $\|v_t-v_t^\star\|_{L^\infty}\le\varepsilon$ on $[0,1]$. Then
\begin{equation}\label{eq:w1-stability}
W_1\big(\tilde\rho_t,\rho_t^\star\big)\ \le\ \int_0^t e^{L(t-s)}\,\varepsilon\,\mathrm{d}s\ =\ \frac{e^{Lt}-1}{L}\,\varepsilon .
\end{equation}
\end{corollary}
\begin{proof}
Let $\Phi_t,\Phi_t^\star$ denote the flows of $v_t$ and $v_t^\star$ and couple $(\tilde\rho_t,\rho_t^\star)$ through $(\Phi_t(x),\Phi_t^\star(x))$ for $x\sim\rho_{\mathrm{src}}$. Both marginals are correct by \eqref{eq:marginal-equality}. For the displacement $e_t(x)=\Phi_t(x)-\Phi_t^\star(x)$, integrating both ODEs from the same initial point and applying the triangle inequality, using only the $L$-Lipschitzness of $v_t^\star$ and $\|v_t-v_t^\star\|_{L^\infty}\le\varepsilon$,
\begin{equation}
\begin{aligned}
\|e_t(x)\|&\le\int_0^t\big\|v_s\big(\Phi_s(x)\big)-v_s^\star\big(\Phi_s^\star(x)\big)\big\|\,\mathrm{d}s\\
&\le\int_0^t\Big(\big\|v_s\big(\Phi_s(x)\big)-v_s^\star\big(\Phi_s(x)\big)\big\|\\&+\big\|v_s^\star\big(\Phi_s(x)\big)-v_s^\star\big(\Phi_s^\star(x)\big)\big\|\Big)\mathrm{d}s\\
&\le\int_0^t\big(\varepsilon+L\,\|e_s(x)\|\big)\,\mathrm{d}s,
\end{aligned}
\end{equation}
and Gr\"onwall's inequality yields $\|e_t(x)\|\le\varepsilon\,(e^{Lt}-1)/L$. Taking the expectation over $x\sim\rho_{\mathrm{src}}$ bounds $W_1$ by this quantity.
\end{proof}

The stability estimate is conditional on
the uniform drift-error assumption.
The empirical probes reported later provide
finite-grid and finite-sample evidence for
the tested configurations, but do not
establish this uniform bound over the full
image latent space.

The marginal-equivalence theorem above
applies to a deterministic probability-flow
ODE generated by the same population-level
velocity field as the reference SDE.
It should not be interpreted as an exact
equivalence for the fixed-anchor deterministic
sampler used by FaithEdit.

In particular, the implementation conditions
on the realized source latent and uses an
estimated editing field. Its deterministic
trajectory is therefore not established to
reproduce the conditional marginal evolution
of the corresponding anchor-conditioned SDE.

The relationship between the anchor-conditioned
dynamics and their population mixture is
clarified in Proposition~\ref{prop:population-pf}.
The approximation between the practical
editing field and the exact bridge construction
is examined empirically in
Sections~\ref{app:validation-bridge}
and~\ref{app:validation-sb}.

Accordingly, the probability-flow result
provides a population-level theoretical
characterization, while the fidelity of the
fixed-anchor numerical sampler is evaluated
through the controlled approximation probes
reported in the validation section.

\subsection{Boundary Conditions: Doob Invariance and the Schr\"odinger System}\label{app:boundary}

Let $\mathbb{P}_{\mathrm{ref}}\equiv\mathbb{P}_{\mathrm{ref}}^{\mathrm{OU}}$ be the reference law of \eqref{eq:ref-sde}, with generator $\mathcal{A}=b\cdot\nabla+\lambda\Delta$ and initial law $\rho_{\mathrm{src}}$, let $q_s(y\mid x)$ be its transition density over the horizon $s=1-t$ (Theorem~\ref{thm:ou-trans}), and let $P_1^{\mathrm{ref}}$ denote the time-one semigroup acting on densities,
\begin{equation}\label{eq:pref-op}
\big(P_1^{\mathrm{ref}}\nu\big)(y)=\int_{\R^d}q_1(y\mid x)\,\nu(x)\,dx,\qquad
\rho_1^{\mathrm{ref}}=P_1^{\mathrm{ref}}\rho_{\mathrm{src}} .
\end{equation}
For a positive terminal datum $\psi_1$ we write $\psi_t(x)=\mathbb{E}_{\mathrm{ref}}\big[\psi_1(X_1)\mid X_t=x\big]$ for the corresponding solution of the backward equation \eqref{eq:bke-explicit}. The factor $\psi_t^{\mathrm{Exact}}$ of \eqref{eq:fk-integral} is this object for the datum supplied by the main text.

\begin{lemma}[Doob invariance of the initial law]\label{lem:doob}
Define the path measure $\mathbb{P}^{\psi}$ by
\begin{equation}\label{eq:doob-ratio}
\frac{d\mathbb{P}^{\psi}}{d\mathbb{P}_{\mathrm{ref}}}\bigg|_{\mathcal{F}_t}
=\frac{\psi_t(X_t)}{\psi_0(X_0)},\qquad t\in[0,1].
\end{equation}
Then $\psi_t(X_t)$ is a positive $\mathbb{P}_{\mathrm{ref}}$-martingale, $\mathbb{P}^{\psi}$ is the law of \eqref{eq:ctrl-sde} with drift $u_t=b_t+2\lambda\nabla\log\psi_t$ started from $\rho_{\mathrm{src}}$, its initial marginal is $\rho_0=\rho_{\mathrm{src}}$ for \emph{every} positive datum $\psi_1$, and its terminal marginal is
\begin{equation}\label{eq:terminal-tilt}
\rho_1^{\psi}(y)=\psi_1(y)\,\big(P_1^{\mathrm{ref}}(\rho_{\mathrm{src}}/\psi_0)\big)(y).
\end{equation}
\end{lemma}

\begin{proof}
By the tower property and \eqref{eq:fk-integral}, $\mathbb{E}_{\mathrm{ref}}\big[\psi_t(X_t)\mid X_0\big]=\psi_0(X_0)$, so \eqref{eq:doob-ratio} is a nonnegative martingale of unit expectation and defines a probability. Because it equals $1$ on $\sigma(X_0)$, the law of $X_0$ is untouched. For the drift, It\^o's formula applied to $\psi_t(X_t)$ under the reference dynamics gives $d\psi_t(X_t)=\sqrt{2\lambda}\,\nabla\psi_t(X_t)\cdot d\widetilde W_t$, the drift term vanishing by \eqref{eq:bke-explicit}. Thus $\psi_t(X_t)$ is the stochastic exponential generated by $\theta_t=\sqrt{2\lambda}\,\nabla\log\psi_t(X_t)$, and Theorem~\ref{thm:girsanov} produces the drift $b_t+2\lambda\nabla\log\psi_t$, which after the log transform of Proposition~\ref{prop:log-transform} is \eqref{eq:u-star}. Finally, \eqref{eq:doob-ratio} gives the conditional density $q_1(y\mid x)\,\psi_1(y)/\psi_0(x)$ of $X_1$ given $X_0=x$. Marginalizing against $\rho_{\mathrm{src}}$ yields \eqref{eq:terminal-tilt}.
\end{proof}

The denominator $\psi_0(X_0)$ is thus exactly the factor that protects the initial marginal, and it is supplied automatically by the drift $b+2\lambda\nabla\log\psi_t$ through its value at $t=0$. What a single terminal factor cannot do is to align the terminal law: it leaves the tilt below, which is removed only at the Schr\"odinger fixed point.

\begin{proposition}[Terminal compatibility and the residual tilt]\label{prop:terminal-tilt}
Take the datum of the main text, $\psi_1=\rho_{\mathrm{tar}}/\rho_1^{\mathrm{ref}}$, and recall that multiplicative constants are irrelevant for $\nabla\log\psi_t$. Then $\rho_1^{\psi}=\rho_{\mathrm{tar}}$ if and only if $\psi_0$ is constant. In general
\begin{equation}\label{eq:tilt-factor}
\begin{aligned}
    \rho_1^{\psi}(y)&=m(y)\,\rho_{\mathrm{tar}}(y),\\
m:&=\frac{P_1^{\mathrm{ref}}\big(\rho_{\mathrm{src}}/\psi_0\big)}{\rho_1^{\mathrm{ref}}},\\
\mathbb{E}_{\rho_{\mathrm{tar}}}[m]&=1,
\end{aligned}
\end{equation}
with $\KL\big(\rho_1^{\psi}\,\|\,\rho_{\mathrm{tar}}\big)=\mathbb{E}_{\rho_{\mathrm{tar}}}[m\log m]$.
\end{proposition}

\begin{proof}
Substituting $\psi_1=\rho_{\mathrm{tar}}/\rho_1^{\mathrm{ref}}$ into \eqref{eq:terminal-tilt} gives \eqref{eq:tilt-factor}. Since $\rho_{\mathrm{src}}$ is a density and $q_1$ is a strictly positive Gaussian density (Theorem~\ref{thm:ou-trans}), $P_1^{\mathrm{ref}}$ is injective on $L^2(\rho_{\mathrm{src}})$, hence $P_1^{\mathrm{ref}}(\rho_{\mathrm{src}}/\psi_0)=\rho_1^{\mathrm{ref}}$ if and only if $1/\psi_0$ is constant. Both sides of \eqref{eq:tilt-factor} integrate to one, so $\mathbb{E}_{\rho_{\mathrm{tar}}}[m]=1$, and the displayed identity for the relative entropy is the definition of the entropy of a mean-one tilt.
\end{proof}

\begin{proposition}[Algebraic characterization and conditional existence of the Schr\"odinger bridge]
\label{prop:schrodinger-fp}

Define the Sinkhorn map on positive terminal data
for which the displayed integrals are finite:
\begin{equation}
\label{eq:sinkhorn-map}
\begin{aligned}
    (\mathcal{T}\psi)(y)
    &=
    \frac{\rho_{\mathrm{tar}}(y)}
    {\big(P_1^{\mathrm{ref}}
    (\rho_{\mathrm{src}}/\psi_0)\big)(y)},\\
    \psi_0(x)
    &=
    \mathbb{E}_{\mathrm{ref}}
    \big[\psi(X_1)\mid X_0=x\big].
\end{aligned}
\end{equation}

For any admissible positive datum, both endpoint
conditions of \eqref{eq:kl-min} hold for the
corresponding Doob law $\mathbb{P}^{\psi}$ if and
only if $\psi=\mathcal{T}\psi$.

This is an algebraic characterization of the
Schr\"odinger system. It does not assert the existence
of a positive fixed-point factor or convergence of
the Sinkhorn iteration.

To characterize the existence and uniqueness of
the optimal endpoint coupling, define the reference
coupling
\begin{equation}
R(\mathrm{d}x,\mathrm{d}y)
=
\rho_{\mathrm{src}}(x)
q_1(y\mid x)\,
\mathrm{d}x\,\mathrm{d}y.
\end{equation}
Let $\Pi(\rho_{\mathrm{src}},\rho_{\mathrm{tar}})$
be the set of probability couplings with the
prescribed source and target marginals.

If there exists at least one coupling
$\pi\in\Pi(\rho_{\mathrm{src}},\rho_{\mathrm{tar}})$
such that
\[
\mathrm{KL}(\pi\|R)<\infty,
\]
then the endpoint Schr\"odinger minimization
admits a unique minimizing coupling
\begin{equation}
\pi^\star
=
\arg\min_{\pi\in
\Pi(\rho_{\mathrm{src}},\rho_{\mathrm{tar}})}
\mathrm{KL}(\pi\|R).
\end{equation}

The existence of this minimizing coupling alone
does not establish that it admits finite positive
Schr\"odinger factors of the form used in
\eqref{eq:sinkhorn-map}, nor does it imply
convergence of the Sinkhorn iterates.

The datum used in the main text is the first update,
\[
\frac{\rho_{\mathrm{tar}}}{\rho_1^{\mathrm{ref}}}
=
\mathcal{T}\mathbf{1}.
\]
\end{proposition}

\begin{proof}
By Lemma~\ref{lem:doob}, the initial condition
holds for every admissible datum. By
\eqref{eq:terminal-tilt}, the terminal condition
reads
\[
\psi_1
P_1^{\mathrm{ref}}
(\rho_{\mathrm{src}}/\psi_0)
=
\rho_{\mathrm{tar}},
\]
which is exactly the fixed-point equation
\eqref{eq:sinkhorn-map}.

We next consider the existence and uniqueness
of the optimal endpoint coupling. Write
\[
R(\mathrm{d}x,\mathrm{d}y)
=
\rho_{\mathrm{src}}(x)
q_1(y\mid x)\,
\mathrm{d}x\,\mathrm{d}y.
\]
A useful sufficient condition for finite-entropy
feasibility is obtained from the independent coupling
\[
\pi_0(\mathrm{d}x,\mathrm{d}y)
=
\rho_{\mathrm{src}}(x)
\rho_{\mathrm{tar}}(y)
\,\mathrm{d}x\,\mathrm{d}y.
\]
Since the Gaussian transition density is strictly
positive, $\pi_0$ is absolutely continuous with
respect to $R$ whenever $\rho_{\mathrm{tar}}$
has a Lebesgue density. In that case,
\[
\mathrm{KL}(\pi_0\|R)
=
\int
\mathrm{KL}\big(
\rho_{\mathrm{tar}}
\|q_1(\cdot\mid x)
\big)
\,\rho_{\mathrm{src}}(\mathrm{d}x).
\]
Thus, finiteness of this integral provides
a concrete sufficient condition for the existence
of a finite-entropy feasible coupling. Finite
second moments alone do not guarantee this
condition.

More generally, whenever the feasible coupling
set contains at least one finite-relative-entropy
element, the fixed-marginal coupling set is tight
and weakly closed. Relative entropy is weakly
lower semicontinuous and strictly convex on its
finite domain. Therefore, the minimum is attained
and its minimizing coupling is unique.

This argument establishes uniqueness at the level
of probability couplings. It does not establish
factorization into positive Schr\"odinger potentials
or convergence of alternating scaling iterations.

In particular, strict positivity of $q_1$ on
$\mathbb{R}^d\times\mathbb{R}^d$ does not imply
a finite Hilbert projective diameter. The Gaussian
OU kernel has unbounded likelihood ratios over
the noncompact domain, so the Birkhoff--Hopf
theorem does not furnish a strict contraction here.
The hypotheses required for a separate IPFP
convergence or factor-existence theorem are not
established in this appendix. We therefore make
no general convergence claim.

Finally,
\[
\mathcal{T}\mathbf{1}
=
\frac{\rho_{\mathrm{tar}}}
{\rho_1^{\mathrm{ref}}},
\]
because $\psi_0\equiv1$ when $\psi\equiv1$.
\end{proof}

\begin{corollary}[The Sinkhorn correction]
\label{cor:sinkhorn}

Let $\psi^{(0)}\equiv1$ and define
\[
\psi^{(k+1)}
=
\mathcal{T}\psi^{(k)}
\]
whenever the update is finite and positive.

Every defined iterate is a one-potential
(Doob) construction. Its initial marginal is
exactly $\rho_{\mathrm{src}}$, and its terminal
marginal has the form
\[
\rho_1^{(k)}
=
m^{(k)}\rho_{\mathrm{tar}},
\qquad
\mathbb{E}_{\rho_{\mathrm{tar}}}
[m^{(k)}]=1.
\]

Under the assumptions stated here, no general
convergence of the iterates, the terminal tilts,
or the Schr\"odinger factors is asserted.

If, under additional hypotheses, the terminal
marginals converge in total variation to
$\rho_{\mathrm{tar}}$, then
\[
m^{(k)}
\longrightarrow1
\quad\text{in }
L^1(\rho_{\mathrm{tar}}).
\]

The correction is driven by the normalizers
\[
P_1^{\mathrm{ref}}
\left(
\rho_{\mathrm{src}}/\psi_0^{(k)}
\right),
\]
and the chain \eqref{eq:log-fk-chain}
applies at each defined iterate.

\end{corollary}

\begin{proof}
Apply Proposition~\ref{prop:terminal-tilt}
to each defined iterate. The mean-one property
follows from normalization of the terminal
marginal.

For the conditional $L^1$ statement, observe that
\[
\begin{aligned}
\left\|
\rho_1^{(k)}-\rho_{\mathrm{tar}}
\right\|_{L^1}
&=
\int
\left|m^{(k)}(y)-1\right|
\rho_{\mathrm{tar}}(y)\,\mathrm{d}y.
\end{aligned}
\]
Thus, total-variation convergence of the terminal
marginals implies convergence of the tilts
in $L^1(\rho_{\mathrm{tar}})$.

No convergence conclusion follows without
the additional total-variation convergence
premise.
\end{proof}

\begin{remark}[What the correction costs]
The fixed-point correction is a theoretical
consistency construction rather than a runtime
component. Each iteration requires evaluating
$P_1^{\mathrm{ref}}$ on a density ratio, which
involves a non-local integration under the
high-dimensional OU transition kernel. These
quantities are not available from the pretrained
backbone and are not evaluated by the practical
estimator. The correction changes the terminal factor and
therefore changes the corresponding Feynman--Kac
propagation, conditional endpoint means, and exact
bridge drift. In contrast, the paired denoiser
observation $R(t,x)$ is defined entirely through
the pretrained backbone and its forward noising
process. It is unchanged by the Sinkhorn iteration. Consequently, the barycentric identity remains
exact for either terminal datum, while the empirical
relationship between the backbone observation
and the exact bridge correction is not implied by
the fixed-point construction.
\end{remark}

\paragraph{The datum at $k=1$ and the size of the truncation.}
Two observations fix what the truncation at $k=1$ leaves. 
The first observation concerns a distinct
single-anchor problem, in which one fixes
a source anchor $a$ and imposes the target
marginal $\rho_{\mathrm{tar}}$ separately
on that branch. In this case, choosing
\[
\psi_1^a(y)=\frac{\rho_{\mathrm{tar}}(y)}
{q_1^a(y\mid a)}
\]
gives $\psi_0^a(a)=1$, and hence the
terminal tilt vanishes exactly.

This single-anchor identity should be
distinguished from the population bridge
used to model the editing task. In the
population formulation, all source anchors
share a common terminal potential, and
only the anchor-averaged terminal marginal
is constrained to equal $\rho_{\mathrm{tar}}$.
The exact potential is therefore determined
by the anchor-averaged Sinkhorn fixed point
of Corollary~\ref{cor:pop-sinkhorn}.
Consequently, the first iterate generally
leaves a nontrivial population terminal tilt.
The single-anchor identity does not imply
that this population tilt vanishes. Take the source law to be the Dirac mass at the source image, $\rho_{\mathrm{src}}=\delta_{a}$. The reference terminal law of \eqref{eq:pref-op} is then the transition density itself,
\begin{equation}
\label{eq:single-anchor-ref}
\rho_1^{\mathrm{ref}}(y)=q_1(y\mid a),
\end{equation}
and the datum of the main text is its ratio to the target,
\begin{equation}
\label{eq:single-anchor-datum}
\psi_1(y)=\frac{\rho_{\mathrm{tar}}(y)}{q_1(y\mid a)} .
\end{equation}
Its normalizer is one,
\begin{equation}
\label{eq:single-anchor-normalizer}
\begin{aligned}
\psi_0(a)
&= \int q_1(y\mid a)\,\frac{\rho_{\mathrm{tar}}(y)}{q_1(y\mid a)}\,dy \\
&= \int \rho_{\mathrm{tar}}(y)\,dy = 1 ,
\end{aligned}
\end{equation}
so \eqref{eq:tilt-factor} gives $m\equiv1$ and $\rho_1^{\psi}=\rho_{\mathrm{tar}}$ exactly. Equivalently $\mathcal{T}\psi_1=\psi_1$, so the first iterate is already the fixed point of \eqref{eq:sinkhorn-map}. The correction of Corollary~\ref{cor:sinkhorn} is therefore a property of the population form of the terminal constraint, in which many anchors share one terminal law, and not of a single edit.

The second observation is the size of that population correction. We measure it by running the full iteration in the two-dimensional curved-tube setting of Appendix~\ref{app:toy-details}, where the source and target densities, the OU kernel, and hence both $P_1^{\mathrm{ref}}$ and $\rho_1^{\mathrm{ref}}$, are available exactly. The $400$ anchors play the role of $\rho_{\mathrm{src}}$, the terminal constraint is imposed on their common marginal, and the parameters are those of the toy transport, $\kappa=0.25$ and $\lambda=0.05$, at horizon $S=1$, where $\Sigma_S=0.0787$. The terminal law \eqref{eq:terminal-tilt} is computed on the grid at every iterate, so the distances below carry no Monte-Carlo error.

\begin{figure*}[t]
\centering
\includegraphics[width=\textwidth]{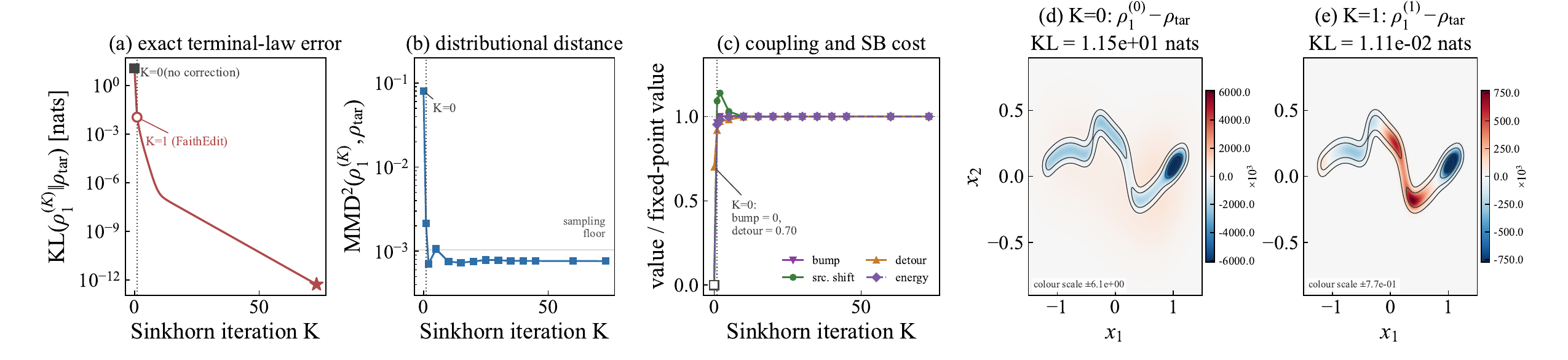}
\caption{Sinkhorn iteration at the population level, in the setting of Appendix~\ref{app:toy-details} and with the parameters of Table~\ref{tab:sinkhorn-toy}. (a) $\KL(\rho_1^{(k)}\|\rho_{\mathrm{tar}})$ against $k$, with the first iterate marked. (b) $\mathrm{MMD}^2$ against the target, with the measured sampling floor shaded. (c) Conditional-mean source shift, detour and control energy, each normalized by its fixed-point value, for $k\geq1$. (d) Signed difference $\rho_1^{(1)}-\rho_{\mathrm{tar}}$ at $k=1$, with the target contours overlaid. The residual of the first iterate concentrates at the marker and along the flanks of the bump.}
\label{fig:sinkhorn-toy}
\end{figure*}

At the bare reference the terminal law is $\rho_1^{\mathrm{ref}}$, which lies $11.5$ nats and $\mathrm{MMD}^2=0.080$ away from the target. The reference alone is thus not a usable terminal law, and supplying one is precisely the role of the datum $\psi$. One application of $\mathcal{T}$ moves the law to
\begin{equation}
\label{eq:k1-numbers}
\begin{aligned}
\KL\big(\rho_1^{(1)}\,\|\,\rho_{\mathrm{tar}}\big)
&= 1.1\times10^{-2}\ \text{nats}, \\
\mathrm{MMD}^2\big(\rho_1^{(1)},\rho_{\mathrm{tar}}\big)
&= 2.1\times10^{-3},
\end{aligned}
\end{equation}
against a sampling floor of $1.0\times10^{-3}$ obtained by drawing from the exact target law itself. This residual is $0.10\%$ of the correction that the first application performs. The next iterate reaches $1.6\times10^{-3}$ nats and $k=5$ reaches $2.9\times10^{-5}$ nats, the residual falling by roughly a factor of four per iteration over that range, and the fixed point is reached at $k^{\star}=73$ with $\KL=5.2\times10^{-13}$. Table~\ref{tab:sinkhorn-toy} lists the iterates and Figure~\ref{fig:sinkhorn-toy} locates the residual of $k=1$.

Removing the residual costs more than the residual is worth. The control energy \eqref{eq:kl-energy} of the first iterate is $1.639$ nats and that of the fixed point is $1.720$ nats, so $95\%$ of the total is already spent at $k=1$ and the remaining $0.08$ nats buy $1.1\times10^{-2}$ nats of terminal accuracy. The coupling-level quantities point the same way. From $k=1$ to $k^{\star}$ the conditional-mean lift of the bump moves from $0.723$ to $0.750$ of its target value, the conditional-mean slide of the marker from $0.141$ to $0.196$, the conditional-mean displacement of the unchanged anchors from $0.083$ to $0.076$, and the detour from $15.75$ to $17.15$. The first iterate is therefore not the conservative end of the sequence. These coupling-level numbers are set by the width of the horizon-one kernel, whose standard deviation $0.28$ is comparable to the marker displacement $0.33$, and not by the iteration count. They describe the bridge law of Appendix~\ref{app:toy-details} rather than the windowed deterministic transport of the sampler.

The conclusion is stable in the horizon, which is the only free parameter of the test. Repeating the experiment at $S=0.5$, where $\Sigma_S=0.0442$ is close to the value that $\lambda=0.03$ and $\kappa=0.25$ imply at horizon one, leaves $3.0\times10^{-2}$ nats at $k=1$. At $S=0.22$, where $\Sigma_S=0.0208$, it leaves $7.5\times10^{-2}$ nats. Over this range the residual of the first iterate is between $0.1\%$ and $1.2\%$ of the correction it performs, and it keeps decreasing with $k$ in every case. The first iterate is exact for the separate
single-anchor problem with its own
anchor-dependent terminal potential.
For the population problem used by FaithEdit,
it is an approximation whose residual is
quantified by the anchor-averaged toy
experiment.

\begin{table*}[t]
\setlength{\abovecaptionskip}{0.6em}
\centering
\small
\setlength{\tabcolsep}{4pt}
\caption{Sinkhorn iteration in the two-dimensional curved-tube setting of Appendix~\ref{app:toy-details}. $k=0$ is the bare OU reference, $k=1$ is the datum used by the estimator, and $k^{\star}$ is the fixed point of \eqref{eq:view-sinkhorn}. $\mathrm{KL}$ and $\mathrm{MMD}^2$ are computed on the exact terminal law \eqref{eq:terminal-tilt} against $\rho_{\mathrm{tar}}$. The bump, slide and shift columns are the conditional-mean displacement of the edited, marker and unchanged anchors respectively, i.e.\ the deterministic part of the coupling. The detour is measured on sampled bridge trajectories. The energy column is the control energy \eqref{eq:kl-energy}, i.e.\ the objective of \eqref{eq:kl-min}. The horizon is $S=1.00$, the number of anchors is $400$, and the sampling floor of $\mathrm{MMD}^2$ is $1.0\times10^{-3}$.}
\label{tab:sinkhorn-toy}
\begin{tabular}{@{}lccccccccc@{}}
\toprule
$k$ & KL $\downarrow$ & MMD$^2\downarrow$ & $\mathcal{L}_{\mathrm{mean}}\uparrow$ & $\mathcal{L}_{10}\uparrow$ & bump$\uparrow$ & slide$\uparrow$ & \makecell{src.\ shift\\$\downarrow$} & detour $\downarrow$ & \makecell{energy\\$\downarrow$} \\
\midrule
$k=0$ (OU reference) & $1.15\times10^{1}$ & 0.0800 & $-156.744$ & $-690.776$ & 0.000 & 0.000 & 0.000 & 11.99 & 0.000 \\
$k=1$ (datum of the estimator) & $1.11\times10^{-2}$ & 0.0021 & 0.743 & $-0.387$ & 0.723 & 0.141 & 0.083 & 15.75 & 1.639 \\
$k=2$ & $1.62\times10^{-3}$ & 0.0007 & 0.776 & $-0.384$ & 0.750 & 0.176 & 0.086 & 16.66 & 1.689 \\
$k=5$ & $2.86\times10^{-5}$ & 0.0011 & 0.808 & $-0.370$ & 0.753 & 0.194 & 0.078 & 16.82 & 1.717 \\
Converged ($k^{\star}=73$) & $5.25\times10^{-13}$ & 0.0008 & 0.810 & $-0.350$ & 0.750 & 0.196 & 0.076 & 17.15 & 1.720 \\
\bottomrule
\end{tabular}
\end{table*}

\begin{remark}[Effect of changing the terminal datum]
The first-iterate datum and the fixed-point datum
are related through the terminal tilt
$\varepsilon_t=\psi_t^\star/\psi_t$, giving
\begin{equation}
\nabla\log\psi_t^\star
=
\nabla\log\psi_t+\nabla\log\varepsilon_t.
\end{equation}
Thus, changing the terminal datum generally
changes the corresponding bridge drift.

The barycentric identity remains valid for both
constructions because it holds for every positive
terminal factor satisfying the required
integrability and differentiability conditions.
However, we do not assume that the induced drift
difference is uniformly bounded or negligible.

The paired denoiser observation $R(t,x)$ is
constructed independently from the pretrained
backbone. Its definition is therefore unchanged
when the terminal datum is replaced. This does
not establish an exact correspondence between
$R(t,x)$ and either bridge correction.
\end{remark}

\subsection{Barycentric Identity and the Observation Proxy}
\label{app:barycentric}

The optimal drift of the Schr\"odinger bridge admits an exact
representation in terms of conditional endpoint means under the
reference dynamics. This representation provides a useful
characterization of the target-directed correction and motivates
the paired denoiser estimator used in FaithEdit.

Let $s=1-t$ denote the remaining time, and consider the
source-anchored OU reference process
\begin{equation}
dX_t=-\kappa(X_t-x_{\mathrm{src}})\,dt
+\sqrt{2\lambda}\,dW_t.
\end{equation}
Its transition density over duration $s$ is
\begin{equation}
q_s(y\mid x)
=
\mathcal N\big(y;m_s(x),\Sigma_s I\big),
\end{equation}
where
\begin{equation}
\label{eq:ou-params}
\begin{aligned}
m_s(x)
&=x_{\mathrm{src}}
+e^{-\kappa s}(x-x_{\mathrm{src}}),\\
\Sigma_s
&=\frac{\lambda}{\kappa}
(1-e^{-2\kappa s}),\\
A_s
&:=\nabla_x m_s(x)=e^{-\kappa s}.
\end{aligned}
\end{equation}

For an arbitrary positive terminal factor $g$, define its
Feynman--Kac propagation by
\begin{equation}
\label{eq:fk-objects}
\begin{aligned}
\psi_s^g(x)
&=\int q_s(y\mid x)g(y)\,dy,\\
\nu_{g,s}(dy\mid x)
&=\frac{q_s(y\mid x)g(y)\,dy}{\psi_s^g(x)},\\
\mu_{g,s}(x)
&=\int y\,\nu_{g,s}(dy\mid x).
\end{aligned}
\end{equation}
Here, $\nu_{g,s}(\cdot\mid x)$ is the terminal distribution
induced by weighting the OU transition kernel with $g$, and
$\mu_{g,s}(x)$ is its conditional mean.

Since the mean of the Gaussian kernel depends linearly on $x$,
differentiating its logarithm gives
\begin{equation}
\nabla_x q_s(y\mid x)
=
\frac{A_s}{\Sigma_s}
\big(y-m_s(x)\big)q_s(y\mid x).
\end{equation}
Consequently,
\begin{equation}
\label{eq:log-fk-chain}
\begin{aligned}
\nabla_x\log\psi_s^g(x)
&=
\frac{\int \nabla_x q_s(y\mid x)g(y)\,dy}
{\psi_s^g(x)}\\
&=
\frac{A_s}{\Sigma_s}
\int\big(y-m_s(x)\big)\nu_{g,s}(dy\mid x)\\
&=
\frac{A_s}{\Sigma_s}
\big(\mu_{g,s}(x)-m_s(x)\big).
\end{aligned}
\end{equation}

\begin{theorem}[Barycentric identity]
\label{thm:barycentric}
For any positive terminal factor $g$ for which the above
integrals and derivatives are well-defined, the logarithmic
gradient of its Feynman--Kac propagation satisfies
\begin{equation}
\label{eq:barycentric}
2\lambda\nabla\log\psi_s^g(x)
=
a_s\big(\mu_{g,s}(x)-m_s(x)\big),
\end{equation}
where
\begin{equation}
a_s
=
\frac{2\lambda A_s}{\Sigma_s}
=
\frac{\kappa}{\sinh(\kappa s)}.
\end{equation}
In the limit $\kappa\rightarrow0$, $a_s\rightarrow1/s$.
\end{theorem}

\begin{proof}
The result follows directly from
\eqref{eq:log-fk-chain} and the expressions of $A_s$
and $\Sigma_s$ in \eqref{eq:ou-params}.
\end{proof}

The optimal drift associated with the terminal factor $g$
is therefore
\begin{equation}
\label{eq:barycentric-drift}
u_g^*(x)
=
-\kappa(x-x_{\mathrm{src}})
+
a_s\big(\mu_{g,s}(x)-m_s(x)\big).
\end{equation}
This identity separates the reference drift from the
target-dependent correction. The OU drift attracts the
state toward the source anchor, while the conditional
endpoint mean determines the correction induced by the
terminal factor.

To characterize the target-directed component, we further
consider two terminal factors under the same reference
dynamics:
\begin{equation}
g_{\mathrm{tar}}
=
\frac{\rho_{\mathrm{tar}}}{\rho_1^{\mathrm{ref}}},
\qquad
g_{\mathrm{src}}
=
\frac{\rho_{\mathrm{src}}}{\rho_1^{\mathrm{ref}}}.
\end{equation}
These factors define the target and source tilts of the
same OU transition kernel. We denote their corresponding
conditional endpoint means by
$\mu_{\mathrm{tar},s}$ and $\mu_{\mathrm{src},s}$.

\begin{corollary}[Paired bridge difference]
\label{cor:paired}
The difference between the two logarithmic corrections is
\begin{equation}
\label{eq:paired-diff}
2\lambda\nabla
\log\frac{\psi_s^{g_{\mathrm{tar}}}(x)}
{\psi_s^{g_{\mathrm{src}}}(x)}
=
a_s\big(
\mu_{\mathrm{tar},s}(x)
-
\mu_{\mathrm{src},s}(x)
\big).
\end{equation}
In particular, the target drift admits the decomposition
\begin{equation}
\label{eq:utar-decomp}
\begin{aligned}
u_{\mathrm{tar}}^*(x)
={}&-\kappa(x-x_{\mathrm{src}})\\
&+a_s\big(
\mu_{\mathrm{tar},s}(x)
-\mu_{\mathrm{src},s}(x)
\big)
+r_{\mathrm{src}}(x),
\end{aligned}
\end{equation}
where
\begin{equation}
r_{\mathrm{src}}(x)
=
u_{\mathrm{src}}^*(x)
+\kappa(x-x_{\mathrm{src}}).
\end{equation}
\end{corollary}

\begin{proof}
Applying \eqref{eq:barycentric} to the two terminal factors
and subtracting the resulting identities cancels the
common reference mean $m_s(x)$, yielding
\eqref{eq:paired-diff}. Adding and subtracting the source
correction in the target drift gives
\eqref{eq:utar-decomp}.
\end{proof}

The paired bridge difference gives an exact expression
for the target-dependent correction under the chosen
OU reference dynamics. The source residual
$r_{\mathrm{src}}$ accounts for the fact that the source
tilt may itself induce a nonzero correction. It vanishes
when the source distribution is stationary under the
reference process, but it is not assumed to vanish
in general.

\paragraph{Paired denoiser observation.}
The conditional endpoint mean difference in
\eqref{eq:utar-decomp} is generally intractable for
high-dimensional image distributions. FaithEdit therefore
uses a pretrained diffusion backbone to construct a
training-free observation of the target-directed change.

Let
\begin{equation}
\label{eq:Ft}
F_t(z)
=
\hat{x}_0(z;c_{\mathrm{tar}},t)
-
\hat{x}_0(z;c_{\mathrm{src}},t),
\end{equation}
where $\hat{x}_0$ denotes the backbone's denoised
prediction under the corresponding prompt.

For an ideal denoiser associated with the forward
noising process
\begin{equation}
z=\alpha(t)x_0+\sigma(t)\epsilon,
\qquad
\epsilon\sim\mathcal N(0,I),
\end{equation}
Tweedie's formula gives
\begin{equation}
D_c(z,t)
=
\mathbb E[x_0\mid z,c]
=
\frac{z+\sigma(t)^2\nabla_z
\log\rho_t(z\mid c)}{\alpha(t)}.
\end{equation}
Consequently, the ideal paired prediction difference
satisfies
\begin{equation}
\label{eq:Ft-tweedie}
F_t(z)
=
\frac{\sigma(t)^2}{\alpha(t)}
\nabla_z\log
\frac{\rho_t(z\mid c_{\mathrm{tar}})}
{\rho_t(z\mid c_{\mathrm{src}})}.
\end{equation}
In practice, the pretrained network provides an
approximation of this ideal denoiser.

We define the observation proxy by averaging the paired
difference over the forward noising kernel:
\begin{equation}
\label{eq:R-intro}
R(t,x)
=
\mathbb E_{z\sim K_t(\cdot\mid x)}
[F_t(z)],
\end{equation}
where
\begin{equation}
K_t(z\mid x)
=
\mathcal N\big(
z;\alpha(t)x,\sigma(t)^2I
\big).
\end{equation}

The two constructions above arise from different
transition kernels. The barycentric identity is exact
for the source-anchored OU reference process, whereas
Tweedie's formula characterizes the conditional
denoiser under the backbone's forward noising process.
Thus, \eqref{eq:Ft-tweedie} does not establish an exact
identity between $R(t,x)$ and the OU bridge mean
difference in \eqref{eq:utar-decomp}.

Instead, $R(t,x)$ serves as a training-free observation
proxy for the target-dependent editing information.
Its directional consistency, magnitude behavior, and
sensitivity to the noise level are evaluated
empirically in Appendix~\ref{app:validation-bridge}.
The smoothing and shrinkage operations introduced in
the main text further regulate this observation before
it is used to construct the transport velocity.

\begin{proposition}[Monte Carlo estimation error]
\label{prop:mc-observation}
Let $z_1,\ldots,z_M$ be independent samples from
the forward noising kernel $K_t(\cdot\mid x)$, and
define the empirical paired observation by
\begin{equation}
\widehat R_M(t,x)
=
\frac{1}{M}\sum_{i=1}^{M}F_t(z_i).
\end{equation}
If the single-query observation has finite covariance
$C_t(x)$, then $\widehat R_M(t,x)$ is an unbiased
estimator of $R(t,x)$ and satisfies
\begin{equation}
\label{eq:mc-variance}
\mathbb E\left[
\left\|\widehat R_M(t,x)-R(t,x)\right\|^2
\right]
=
\frac{\operatorname{tr}(C_t(x))}{M}.
\end{equation}
\end{proposition}

\begin{proof}
By definition,
\begin{equation}
\mathbb E[F_t(z_i)]=R(t,x).
\end{equation}
Since the samples are independent,
the covariance of their average is
$C_t(x)/M$. Taking the trace gives
\eqref{eq:mc-variance}.
\end{proof}

This result characterizes the sampling variability
of the paired observation independently of its
relationship to the exact OU bridge correction.
Increasing the number of paired queries reduces
the Monte Carlo variance at rate $O(M^{-1})$,
while the systematic discrepancy between the
pretrained denoiser observation and the ideal
editing direction is not covered by this bound.

\subsection{Deviation--Variance Decomposition and Smoothing of the Residual}\label{app:deviation}

The query field $R$ is related to the heat-kernel log-potential through a deviation--variance decomposition. Define the residual field
\begin{equation}\label{eq:eta-def}
\begin{aligned}
    \eta_t(x):&=R(t,x)-2\lambda\nabla\log\psi_t^{\mathrm{Heat}}(x),
\\\text{i.e.}\quad
R(t,x)&=2\lambda\nabla\log\psi_t^{\mathrm{Heat}}(x)+\eta_t(x).
\end{aligned}
\end{equation}
The residual $\eta_t$ collects the denoiser approximation, the kernel mismatch, and the fluctuations of finitely many queries. It is modeled as a zero-mean noise field,
\begin{equation}\label{eq:eta-model}
\mathbb{E}[\eta_t(x)]=0,\qquad
\mathrm{Cov}\big[\eta_t(x),\,\eta_t(y)\big]=P_\eta(x-y),
\end{equation}
where $P_\eta$ is an isotropic covariance kernel whose Fourier transform $P_\eta(\xi)$ is the noise power spectrum. Under this model, $2\lambda\nabla\log\psi_t^{\mathrm{Heat}}(x)=R(t,x)-\eta_t(x)$: the heat-kernel log-potential is the signal to be recovered from the observed field $R$.

The two components of the residual $\eta_t$ can be quantified. The first is the smoothing--reweighting effect. Let $\mathcal{G}_{\tau^2}*$ denote Gaussian smoothing with variance $\tau^2$. The exact weighted-ratio identity is
\begin{equation}\label{eq:weighted-ratio}
\nabla\log\big(\mathcal{G}_{\tau^2}*\vartheta\big)(x)=\frac{\mathcal{G}_{\tau^2}*\big(\vartheta\,\nabla\log\vartheta\big)(x)}{\mathcal{G}_{\tau^2}*\vartheta(x)},
\end{equation}
i.e., smoothing reweights the log-gradient field with weight $\vartheta/\mathcal{G}_{\tau^2}*\vartheta$. Taking $\vartheta=\psi_1$ and $\tau^2=2\lambda s$ gives
\begin{equation}\label{eq:heat-ratio}
2\lambda\nabla\log\psi_t^{\mathrm{Heat}}(x)=\frac{2\lambda\,\mathcal{G}_{2\lambda s}*\big(\psi_1\nabla\log\psi_1\big)(x)}{\psi_t^{\mathrm{Heat}}(x)}.
\end{equation}
Under the weak-tilt condition $\vartheta=e^{\varepsilon f}$ with small tilt amplitude $\varepsilon$, first expand $e^{\varepsilon f}=1+\varepsilon f+\frac{\varepsilon^2}{2}f^2+O(\varepsilon^3)$. After smoothing and taking logarithms,
\begin{equation}\label{eq:tilt-log}
\log\big(\mathcal{G}_{\tau^2}*e^{\varepsilon f}\big)=\varepsilon\,\mathcal{G}_{\tau^2}*f+\frac{\varepsilon^2}{2}\Big[\mathcal{G}_{\tau^2}*f^2-\big(\mathcal{G}_{\tau^2}*f\big)^2\Big]+O(\varepsilon^3),
\end{equation}
and taking the gradient (using $\nabla\,\mathcal{G}_{\tau^2}*f=\mathcal{G}_{\tau^2}*\nabla f$),
\begin{equation}\label{eq:tilt-grad}
\begin{aligned}
    \nabla\log\big(\mathcal{G}_{\tau^2}*e^{\varepsilon f}\big)&=\varepsilon\,\mathcal{G}_{\tau^2}*\nabla f\\&+\frac{\varepsilon^2}{2}\nabla\Big[\mathcal{G}_{\tau^2}*f^2-\big(\mathcal{G}_{\tau^2}*f\big)^2\Big]+O(\varepsilon^3),
\end{aligned}
\end{equation}
where the $O(\varepsilon^3)$ term requires uniform derivative bounds on the relevant neighborhood. The discrepancy between reweighting and direct smoothing is therefore controlled by the tilt amplitude and is of second order.

The second is the input-averaging effect at the query point. By \eqref{eq:R-conv}, $R(t,\cdot)=\mathcal{G}_{\bar r_t}*\widetilde{F}_t$ with $\bar r_t=\sigma(t)^2/\alpha(t)^2$, so $R$ is the spatial average of $\widetilde{F}_t$ under the input noise. By a second-order Taylor expansion with $\mathbb{E}\,\epsilon=0$ and $\mathbb{E}\|\epsilon\|^2=d$,
\begin{equation}\label{eq:input-average}
\Big\|\mathbb{E}_{\epsilon}\big[\widetilde{F}_t(x+\sqrt{\bar r_t}\,\epsilon)\big]-\widetilde{F}_t(x)\Big\|\le \frac{d\bar r_t\Lambda_t}{2}
\end{equation}
where $\Lambda_t$ is an upper bound on the Hessian norm of $\widetilde{F}_t$ on the neighborhood. $\Lambda_t=0$ when $\widetilde{F}_t$ is affine.

\subsection{Wiener Filtering and the Effective Query Time}\label{app:wiener}

Under the linearized approximation, the high-frequency envelope of the power spectral density of $\nabla\log\psi_t^{\mathrm{Heat}}(x)$ is
\begin{equation}\label{eq:ps}
P_s(\xi)\propto e^{-2\lambda s\|\xi\|^2},\qquad s=1-t.
\end{equation}
Indeed, by \eqref{eq:tilt-grad}, the signal is $\varepsilon\,\Gcal_{2\lambda s}*\nabla f$ under the weak-tilt model, whose power spectrum is $\varepsilon^2 e^{-2\lambda s\|\xi\|^2}\|\xi\|^2 P_f(\xi)$. the Gaussian factor is the high-frequency envelope.
Under the observation model of \eqref{eq:eta-model}, which is a stationary signal observed in zero-mean additive noise uncorrelated with the signal, the Wiener filter is the optimal linear estimator in the MMSE sense, with energy form
\begin{equation}\label{eq:wiener}
H^{*}(\xi)=\frac{P_s(\xi)}{P_s(\xi)+P_\eta(\xi)}.
\end{equation}
In the high-frequency regime, where $\|\xi\|$ is sufficiently large and $P_s(\xi)\ll P_\eta(\xi)$,
\begin{equation}\label{eq:wiener-hf}
H^{*}(\xi)\approx\frac{P_s(\xi)}{P_\eta(\xi)}\propto e^{-2\lambda s\|\xi\|^2}.
\end{equation}
Hence, in the high-frequency regime, provided $P_\eta(\xi)$ varies slowly relative to the signal envelope, the optimal filter inherits the Gaussian decay $e^{-2\lambda s\|\xi\|^2}$ of the envelope, up to the slowly varying factor $1/P_\eta(\xi)$.

The total effective filter consists of two parts. the Wiener target $e^{-2\lambda s\|\xi\|^2}$ corresponds to a total smoothing variance of $4\lambda s$:
\begin{enumerate}
\item Implicit observation smoothing: the query point is moved from $t$ to $t_{\mathrm{eff}}$, with variance increment $\sigma(t_{\mathrm{eff}})^2-\sigma(t)^2=\delta\lambda s$ and transfer function
$e^{-\frac12\left(\sigma(t_{\mathrm{eff}})^2-\sigma(t)^2\right)\|\xi\|^2}=e^{-\frac12\delta\lambda s\|\xi\|^2}$;
\item Explicit kernel smoothing: variance $\sigma^2=\beta\lambda s$, transfer function $e^{-\frac12\beta\lambda s\|\xi\|^2}$.
\end{enumerate}
The total filter is
\begin{equation}\label{eq:htotal}
\begin{aligned}
    H_{\mathrm{total}}(\xi)&=e^{-\frac12\delta\lambda s\|\xi\|^2}\cdot e^{-\frac12\beta\lambda s\|\xi\|^2}\\
    &=e^{-\frac12(\delta+\beta)\lambda s\|\xi\|^2}\\
&\xrightarrow{\ \delta+\beta=4\ }e^{-2\lambda s\|\xi\|^2},
\end{aligned}
\end{equation}
hence $\sigma^2=\beta\lambda s$.

We now derive $\sigma(t_{\mathrm{eff}})^2=\sigma(t)^2+\delta\lambda s$. With the Fourier convention $\mathcal{F}[f](\xi) = \int f(x)\,e^{-i\xi\cdot x}dx$, the Fourier transform of the heat kernel is
\begin{equation}\label{eq:heat-ft}
\widehat{\mathcal{G}}_{\sigma^2}(\xi) = \exp\left(-\frac{\sigma^2 \|\xi\|^2}{2}\right).
\end{equation}
Substituting into
\begin{equation}\label{eq:psi-conv}
\hat{\psi}_t(\xi) = \hat{\mathcal{G}}_{\Sigma_{\mathrm{SOT}}^2}(\xi) \cdot \hat{\psi}_1(\xi)
\end{equation}
yields
\begin{equation}\label{eq:psi-ft}
\hat{\psi}_t(\xi) = e^{-\frac{\Sigma_{\mathrm{SOT}}^2}{2} \|\xi\|^2} \cdot \hat{\psi}_1(\xi).
\end{equation}
On the other hand, taking the Fourier transform of $\psi_t = e^{\lambda (1-t) \Delta} \psi_1$,
\begin{equation}\label{eq:semigroup-ft}
\hat{\psi}_t(\xi) = e^{-\lambda (1-t) \|\xi\|^2} \cdot \hat{\psi}_1(\xi).
\end{equation}
Therefore
\begin{equation}\label{eq:match}
-\frac{\Sigma_{\mathrm{SOT}}^2}{2} \|\xi\|^2 = -\lambda (1-t) \|\xi\|^2,
\end{equation}
and simplifying gives
\begin{equation}\label{eq:sigma-sot}
\Sigma_{\mathrm{SOT}}^2 = 2\lambda (1-t).
\end{equation}
That is, the explicit kernel variance is $\beta\lambda s=2\lambda s$ and the implicit variance increment is $\delta\lambda s=2\lambda s$ (the implementation takes $\delta=\beta=2$).

The observation proxy $R(t, x)$ is defined through the paired difference $F_t$:
\begin{equation}\label{eq:R-def}
R(t, x) = \mathbb{E}_{z \sim K_t(\cdot | x)} \big[ F_t(z) \big],
\end{equation}
where $K_t$ is the forward noising kernel of the diffusion model. For the VP (variance-preserving) schedule,
\begin{equation}\label{eq:Kt}
K_t(z | x) = \mathcal{N}\left(z;\ \alpha(t) x,\ \sigma(t)^2 I \right),
\end{equation}
with $\alpha(t)^2 + \sigma(t)^2 = 1$ (or an analogous energy-preserving relation) and $\sigma(t)$ strictly increasing in $t$. Writing \eqref{eq:R-def} as an integral,
\begin{equation}\label{eq:R-integral}
R(t, x) = \int_{\R^d} F_t(z) \cdot \mathcal{N}\left(z;\ \alpha(t)x,\ \sigma(t)^2 I\right) dz.
\end{equation}
With $z = \alpha(t)x + y$,
\begin{equation}\label{eq:R-shift}
R(t, x) = \int_{\R^d} F_t(\alpha(t)x + y) \cdot \Gcal_{\sigma(t)^2}(y) \, dy.
\end{equation}
Viewed as a function of $x$, this is a convolution:
\begin{equation}\label{eq:R-conv}
R(\,\cdot\,, t) = \left( \Gcal_{\sigma(t)^2/\alpha(t)^2} * \widetilde{F}_t \right)(\,\cdot\,),\qquad
\widetilde{F}_t(x) := F_t(\alpha(t) x),
\end{equation}
where, due to the scaling $x\mapsto\alpha(t)x$, the variance of the convolution kernel is $\sigma(t)^2/\alpha(t)^2$.

Thus the observation proxy $R$ is the convolution of the underlying function $\widetilde{F}_t$ with the Gaussian kernel $\mathcal{G}_{\sigma(t)^2/\alpha(t)^2}$. When querying at $t_{\mathrm{eff}}$, the variance increment of the observational kernel smoothing is
\begin{equation}\label{eq:sigma-obs}
\Sigma_{\mathrm{obs}}^2 = \Delta\!\left(\sigma(\cdot)^2/\alpha(\cdot)^2\right) \Big|_{t\to t_{\mathrm{eff}}}.
\end{equation}
By \eqref{eq:sigma-obs}, the exact increment of the convolution variance is $\Sigma_{\mathrm{obs}}^2=\Delta(\sigma^2/\alpha^2)$. A  pproximating it by $\Delta\sigma^2$, the ratio between the two depends only on the schedule and is calibrated by the constant $\delta$. This yields the defining equation of $t_{\mathrm{eff}}$: the implicit smoothing contributes $\delta\lambda s$ of the total smoothing variance $4\lambda s$, i.e.,
\begin{equation}\label{eq:teff}
\sigma(t_{\mathrm{eff}})^2 = \sigma(t)^2 + \delta\lambda(1-t).
\end{equation}
The explicit kernel contributes the remaining $\beta\lambda s=2\lambda s$ (see \eqref{eq:sigma-sot}), with $\delta+\beta=4$. Concerning the solution of \eqref{eq:teff}, we have the following guarantee.

\begin{theorem}[Existence and uniqueness of the effective query time]\label{thm:teff}
Let the noise schedule $\sigma: [0,1] \to [0, \sigma_{\max}]$ be strictly increasing and continuous, and suppose $\sigma(t)^2+\delta\lambda(1-t)\le\sigma(1)^2$. Then for any given $t \in [0,1)$ and $\lambda > 0$, equation \eqref{eq:teff} has a unique solution $t_{\mathrm{eff}} \in (t, 1]$. If the target variance exceeds $\sigma(1)^2$, it is clipped to $t_{\mathrm{eff}}=1$ as in the implementation.
\end{theorem}

\subsection{MMSE Shrinkage and the Realized Velocity Field}\label{app:mmse}
Motivated by scalar MMSE shrinkage under an isotropic Gaussian signal-residual model, we adopt a noise-level-dependent gain to regulate the editing field. The resulting schedule is used as a practical shrinkage rule rather than an exact MMSE estimator of the backbone-induced editing residual. Its overall amplitude is calibrated through the fidelity-strength trade-off, and its effectiveness is further evaluated across different backbones.

Let $\widetilde{R}(t,\cdot):=\mathcal{G}_{2\lambda(1-t)}*R(t,\cdot)$. The observation field to be shrunk is
\begin{equation}\label{eq:Y-field}
Y(x)=-\kappa\left(x-x_{\mathrm{src}}\right)+\widetilde{R}(t,x).
\end{equation}
Write $Y=V+E$, where $V(x)$ is the true signal and $E(x)$ is the residual high-frequency error after processing. Acknowledging that the statistics of the true edit field are a modeling assumption rather than a consequence of the bridge dynamics, we adopt a Gaussian-prior-based MMSE shrinkage. By normalization, assume $V\simeq\mathcal{N}(0,\sigma_{\mathrm{eff}}(t)^2I)$: the noise level at $t_{\mathrm{eff}}$ determines the variance of the queried signal, and larger $t$ implies a stronger noise level, a stronger editing force, and a larger variance. Assume further an observation noise $E\simeq\mathcal{N}(0,\sigma_0^2I)$ independent of the true signal.

Two remarks delimit the scope of these moment assumptions. First, $w_t$ depends on the two variances only through the ratio
$\sigma_0^2/\sigma_{\mathrm{eff}}(t)^2$: scaling both by a common constant leaves \eqref{eq:astar} unchanged, so the pair $(\sigma_{\mathrm{eff}}(t)^2,\sigma_0^2)$ parameterizes a \emph{relative error level} rather than two separately measurable moments. The schedule factor $\sigma_{\mathrm{eff}}(t)^2$ serves as the anchor: the realized error level follows the query noise level (Appendix~\ref{app:validation-endtoend}), and with a fixed $\sigma_0$ the relative level stays in a narrow band,
$\sigma_0^2/\sigma_{\mathrm{eff}}(t)^2\in[0.39,0.52]$ over the operating window for $\sigma_0=0.6$. Second, the operating value of $\sigma_0$ is a calibrated constant: replacing $\sigma_0^2$ by any directly measured moment re-prices the weight substantially, because the realized variance depends on what is counted as the signal. The low-frequency component of the single-step paired field carries $\approx\!0.02$ per coordinate, the accumulated edit displacement $\approx\!0.20$, against $\sigma_{\mathrm{eff}}(t)^2=0.69$--$0.93$, so no empirical moment reproduces the calibrated ratio. Appendix~\ref{app:validation-endtoend} certifies the resulting policy end-to-end: the
default amplitude sits in the editing-strength plateau of the fidelity--strength trade-off, the trade-off is governed by the amplitude rather than the schedule shape, and the schedule-derived form re-targets the same scalar across backbones.

We seek the optimal estimate $\hat{V}$ of the true signal $V$ from the observation $Y$ minimizing the mean squared error:
\begin{equation}\label{eq:mmse}
\hat{V} = \arg\min_{\tilde{V}} \mathbb{E}\left[ \|V - \tilde{V}\|^2 \mid Y \right].
\end{equation}
For a jointly Gaussian distribution, the MMSE estimate equals the posterior mean:
\begin{equation}\label{eq:posterior-mean}
\hat{V} = \mathbb{E}[V \mid Y].
\end{equation}
By Gaussian conjugacy, the posterior distribution is
\begin{equation}\label{eq:posterior}
V \mid Y \sim \mathcal{N}\left( \frac{\sigma_{\mathrm{eff}}(t)^2}{\sigma_{\mathrm{eff}}(t)^2 + \sigma_0^2}\, Y,\ \frac{\sigma_{\mathrm{eff}}(t)^2 \sigma_0^2}{\sigma_{\mathrm{eff}}(t)^2 + \sigma_0^2} I \right),
\end{equation}
hence
\begin{equation}\label{eq:posterior-estimate}
\hat{V} = \frac{\sigma_{\mathrm{eff}}(t)^2}{\sigma_{\mathrm{eff}}(t)^2 + \sigma_0^2}\, Y.
\end{equation}
Define the noise-adaptive weight
\begin{equation}\label{eq:wt}
w_t := \frac{\sigma_{\mathrm{eff}}(t)^2}{\sigma_{\mathrm{eff}}(t)^2 + \sigma_0^2},
\end{equation}
so that the optimal estimate is $\hat{V} = w_t \cdot Y$.

\begin{proposition}[Optimality by risk minimization]\label{prop:risk}
The gain $w_t$ also follows directly from risk minimization. Impose the per-coordinate second-moment conditions $\mathbb{E}\langle V_i,E_i\rangle=0$, $\mathbb{E}V_i^2=\sigma_{\mathrm{eff}}(t)^2$, $\mathbb{E}E_i^2=\sigma_0^2$ for every coordinate $i$, and $\mathbb{E}\langle V,E\rangle=0$ across coordinates. For the scalar linear estimate $\hat{V}=aY$, the risk is
\begin{equation}\label{eq:risk}
\mathcal{R}(a)=\mathbb{E}\|(a-1)V+aE\|^2=(a-1)^2\sigma_{\mathrm{eff}}(t)^2+a^2\sigma_0^2.
\end{equation}
The risk below is per-coordinate. The total risk differs by the factor $d$ and shares the same minimizer.
Setting $\mathcal{R}'(a)=2(a-1)\sigma_{\mathrm{eff}}(t)^2+2a\sigma_0^2=0$ yields the unique minimizer
\begin{equation}\label{eq:astar}
a^*=\frac{\sigma_{\mathrm{eff}}(t)^2}{\sigma_{\mathrm{eff}}(t)^2+\sigma_0^2},\qquad \mathcal{R}''(a)=2\big(\sigma_{\mathrm{eff}}(t)^2+\sigma_0^2\big)>0.
\end{equation}
Hence the weight $w_t$ in \eqref{eq:wt} is the unique optimal gain of scalar linear shrinkage, determined by second moments alone. In the Gaussian setting it also yields the posterior mean.
\end{proposition}

We have therefore established that
\begin{equation}\label{eq:utilde}
\begin{aligned}
    \widetilde{u}_{t}(x)&=w_t\left(-\kappa\left(x-x_{\mathrm{src}}\right)+\left(\mathcal{G}_{2\lambda(1-t)}*R(t,\cdot)\right)(x)\right)\\
    &=w_t\,Y(x)
\end{aligned}
\end{equation}
is a valid editing vector field (the SDE drift field). Here $w_t$ acts as a uniform gain on the estimated update: it preserves the direction of the estimated correction and scales its magnitude by the Wiener factor $\sigma_{\mathrm{eff}}^2/(\sigma_{\mathrm{eff}}^2+\sigma_0^2)$. As $\sigma_0\to0$, the shrinkage weight
$w_t\to1$, recovering the unsuppressed
proxy-based observation field. This limit
removes the attenuation introduced by the
shrinkage operation, but does not imply an
exact equality with the OU bridge decomposition
\eqref{eq:utar-decomp}.

Since the optimal SDE is realized deterministically through the probability-flow ODE, the velocity field actually integrated is
\begin{equation}\label{eq:vfield}
v_{t}(x)=\widetilde{u}_{t}(x)-\lambda\nabla\log\rho_{t}(x),
\end{equation}
where the score of the marginal distribution, $\nabla\log\rho_t$, is approximated by the Tweedie score of the pretrained denoiser at the matched noise level $t_{\mathrm{eff}}$:
\begin{equation}\label{eq:tweedie-score}
\nabla\log\rho_{t}\approx-\frac{\epsilon_\theta(z;\,t_{\mathrm{eff}},c_{\mathrm{tar}})}{\sigma(t_{\mathrm{eff}})},
\end{equation}
whose induced bias is included in $\eta_t(x)$ and suppressed by the smoothing above.

Finally, for the linear function $x-x_{\mathrm{src}}$, $\mathcal{G}_{2\lambda(1-t)}*(x-x_{\mathrm{src}})=x-x_{\mathrm{src}}$, so the ODE velocity field actually integrated is
\begin{equation}\label{eq:vtilde}
\begin{aligned}
\widetilde{v}_{t}(x)&=\frac{\sigma(t_{\mathrm{eff}})^2}{\sigma(t_{\mathrm{eff}})^2 + \sigma_0^2}\\&\cdot\mathcal{G}_{2\lambda(1-t)}*\bigg(-\kappa\left(x-x_{\mathrm{src}}\right)+R(t,x)\bigg)\\
&+\lambda\frac{\epsilon_\theta(z;\,t_{\mathrm{eff}},c_{\mathrm{tar}})}{\sigma(t_{\mathrm{eff}})}.
\end{aligned}
\end{equation}

\subsection{MMSE Derivation of the Refinement Weight}\label{app:refine}

We derive the blend weight in \eqref{eq:anchor}. At reverse step $k$, let $Z$ be the latent at $t_{k+1}$, let $\hat z_k^{\mathrm{model}}$ be the one-step model prediction, and let $z_{\mathrm{anchor}}(t_{k+1})=\alpha(t_{k+1})x_{\mathrm{src}}+\sigma(t_{k+1})\varepsilon_0$ be the source-anchor point. 
Write $m\in[0,1]$ for the release mask of \eqref{eq:release-mask}.
It is used as a soft mixing coefficient
representing the estimated degree of editing
activity at each coordinate. In the following
two-component model, it parameterizes the
mixture weight between the edited and
background components, rather than being
assumed to be a calibrated posterior
probability obtained from a probabilistic
segmentation model. Conditionally on the component, the prior is flat on the edited part and Gaussian on the background part, while the observation is Gaussian,
\begin{equation}\label{eq:refine-model}
\begin{aligned}
\text{edited:}&\quad \pi(Z)\propto1,\\
\text{background:}&\quad Z\sim\mathcal{N}\big(z_{\mathrm{anchor}}(t_{k+1}),\,\tau^2 I\big),\\
\text{observation:}&\quad \hat z_k^{\mathrm{model}}=Z+\eta,\qquad \eta\sim\mathcal{N}\big(0,\sigma(t_k)^2 I\big),
\end{aligned}
\end{equation}
with $\eta$ independent of $Z$. The flat prior on the edited component encodes that no source information should be imposed there. The variance $\tau^2$ is the prior uncertainty of the background latent around the source trajectory, and $\sigma(t_k)^2$ is the observation noise of the one-step model prediction at the current noise level.

\begin{proposition}[Refinement blend as a mixture posterior mean]\label{prop:refine}
Under \eqref{eq:refine-model}, the MMSE estimate of $Z$ given $\hat z_k^{\mathrm{model}}$ and the mask $m$ is
\begin{equation}\label{eq:refine-estimate}
\hat Z=w^{\mathrm{ref}}_k\,\hat z_k^{\mathrm{model}}+(1-w^{\mathrm{ref}}_k)\,z_{\mathrm{anchor}}(t_{k+1}),
\end{equation}
with
\begin{equation}\label{eq:refine-weight}
w^{\mathrm{ref}}_k=m+(1-m)\frac{\tau^2}{\tau^2+\sigma(t_k)^2}.
\end{equation}
This is the weight denoted $w$ in \eqref{eq:anchor} and $\omega$ in Algorithms~\ref{alg:noise}--\ref{alg:velocity}.
\end{proposition}

\begin{proof}
By the tower property over the two components,
\begin{equation}\label{eq:refine-tower}
\begin{aligned}
    \mathbb{E}\big[Z\mid \hat z_k^{\mathrm{model}},m\big]
&=m\,\mathbb{E}\big[Z\mid \hat z_k^{\mathrm{model}},\text{edited}\big]\\
&+(1-m)\,\mathbb{E}\big[Z\mid \hat z_k^{\mathrm{model}},\text{background}\big].
\end{aligned}
\end{equation}
On the edited component the prior is flat, so the posterior mean is the observation itself,
\begin{equation}\label{eq:refine-edited}
\mathbb{E}\big[Z\mid \hat z_k^{\mathrm{model}},\text{edited}\big]=\hat z_k^{\mathrm{model}}.
\end{equation}
On the background component, $Z\sim\mathcal{N}(z_{\mathrm{anchor}},\tau^2 I)$ and $\hat z_k^{\mathrm{model}}\mid Z\sim\mathcal{N}(Z,\sigma(t_k)^2 I)$. Gaussian conjugacy gives
\begin{equation}\label{eq:refine-background}
\begin{aligned}
    \mathbb{E}\big[Z\mid \hat z_k^{\mathrm{model}},\text{background}\big]
&=z_{\mathrm{anchor}}\\
&+\frac{\tau^2}{\tau^2+\sigma(t_k)^2}\big(\hat z_k^{\mathrm{model}}-z_{\mathrm{anchor}}\big).
\end{aligned}
\end{equation}
Substituting \eqref{eq:refine-edited} and \eqref{eq:refine-background} into \eqref{eq:refine-tower} and collecting the coefficients of $\hat z_k^{\mathrm{model}}$ and $z_{\mathrm{anchor}}$ gives \eqref{eq:refine-estimate} with \eqref{eq:refine-weight}.
\end{proof}

The limits reproduce the design in the main text. For $m=1$ the weight is $w^{\mathrm{ref}}_k=1$ and \eqref{eq:refine-estimate} is the standard Euler step. For $m=0$ it reduces to the conjugate-prior weight $\tau^2/(\tau^2+\sigma(t_k)^2)$. At high noise $\sigma(t_k)\to\infty$ with $m$ fixed, $w^{\mathrm{ref}}_k\to m$, so background coordinates follow the source trajectory. As $\sigma(t_k)\to0$, $w^{\mathrm{ref}}_k\to1$, and the model is progressively trusted with residual detail. 
The resulting formula is the exact
posterior-mean estimator under the stipulated
two-component prior model and the assumed
Gaussian observation noise. Its optimality
is conditional on these modeling assumptions.
In particular, it does not imply that the
data-dependent release mask is a calibrated
posterior probability, or that the resulting
refinement is the globally MMSE-optimal
estimator for the underlying image editing
problem.

\subsection{Stability of Background Regions}\label{app:background}

\begin{proposition}[Background stability]\label{prop:background}
Let $h$ denote the per-step multiplier of the realized field (the step scale $\gamma $ in the algorithms), and let $x_k^{\mathrm{bg}}$ denote the background coordinate component of the iterate at step $k$, with $\zeta_k$ the residual semantic force acting on this component. Since at step $k$ the OU component of the realized field \eqref{eq:vtilde} contributes $-w_{t_k}\kappa\,(x-x_{\mathrm{src}})$, with the gain $w_{t_k}$ of \eqref{eq:wt} varying along the schedule, the background dynamics (absent cross-coordinate blur mixing) obey the vector recursion
\begin{equation}\label{eq:recursion}
\begin{aligned}
    x_{k+1}^{\mathrm{bg}}-x_{\mathrm{src}}^{\mathrm{bg}}
&=(1-h\,w_{t_k}\kappa)\,\bigl(x_k^{\mathrm{bg}}-x_{\mathrm{src}}^{\mathrm{bg}}\bigr)+h\,\zeta_k,
\\
w_{\min}:&=\min_k w_{t_k},\qquad w_{\max}:=\max_k w_{t_k},\\
0<w_{\min}&\le w_{\max}\le1 .
\end{aligned}
\end{equation}
Taking norms and writing $d_k:=\|x_k^{\mathrm{bg}}-x_{\mathrm{src}}^{\mathrm{bg}}\|$, if $\|\zeta_k\|\le\delta_{\mathrm{bg}}$ and the step satisfies $0<h\,w_{\max}\kappa\le1$, then
\begin{equation}\label{eq:background-bound}
\|x_n^{\mathrm{bg}}-x_{\mathrm{src}}^{\mathrm{bg}}\|\le(1-h\,w_{\min}\kappa)^n\,d_0+\frac{\delta_{\mathrm{bg}}}{w_{\min}\kappa}\big[1-(1-h\,w_{\min}\kappa)^n\big].
\end{equation}
\end{proposition}

\begin{proof}
Since $w_{\min}\le w_{t_k}\le w_{\max}$ and $0<h\,w_{\max}\kappa\le1$, every step coefficient is nonnegative and bounded by its minimum-weight counterpart,
\begin{equation*}
0\le 1-h\,w_{t_k}\kappa\le 1-h\,w_{\min}\kappa\le 1 .
\end{equation*}
Taking norms of \eqref{eq:recursion} by the triangle inequality, and using the nonnegativity of the coefficient,
\begin{align*}
d_{k+1}
&=\bigl\|(1-h\,w_{t_k}\kappa)\,\bigl(x_k^{\mathrm{bg}}-x_{\mathrm{src}}^{\mathrm{bg}}\bigr)+h\,\zeta_k\bigr\|\\
&\le(1-h\,w_{t_k}\kappa)\,d_k+h\,\|\zeta_k\|\\
&\le(1-h\,w_{\min}\kappa)\,d_k+h\,\delta_{\mathrm{bg}} .
\end{align*}
Introduce the comparison sequence $D_0:=d_0$, $D_{k+1}:=(1-h\,w_{\min}\kappa)D_k+h\,\delta_{\mathrm{bg}}$. The map $D\mapsto(1-h\,w_{\min}\kappa)D+h\,\delta_{\mathrm{bg}}$ is nondecreasing on $[0,\infty)$, so $d_k\le D_k$ for all $k$ by induction. Unrolling $D_n$ and summing the geometric series,
\begin{align*}
d_n\le D_n
&=(1-h\,w_{\min}\kappa)^n d_0\\
&+h\,\delta_{\mathrm{bg}}\sum_{k=0}^{n-1}(1-h\,w_{\min}\kappa)^k\\
&=(1-h\,w_{\min}\kappa)^n d_0\\
&+\frac{\delta_{\mathrm{bg}}}{w_{\min}\kappa}\bigl[1-(1-h\,w_{\min}\kappa)^n\bigr],
\end{align*}
which is \eqref{eq:background-bound}. In
particular, letting $n\to\infty$ gives the
steady-state bound
\begin{equation}
\limsup_{n\to\infty}d_n
\leq \frac{\delta_{\mathrm{bg}}}
{w_{\min}\kappa}.
\end{equation}
The step size $h$ determines the convergence
rate but cancels from the steady-state
residual bound. For a finite number of steps,
the transient bound in \eqref{eq:background-bound}
provides a sharper estimate, especially when
the process starts from the source image
($d_0=0$).

\end{proof}

\subsection{The Source-Anchored View and the Derivation Chain}\label{app:view}

The preceding subsections carry out the derivation for one Ornstein--Uhlenbeck reference whose reversion center is the realized source latent $x_{\mathrm{src}}$, while the initial law of both the reference and the controlled process is the population density $\rho_{\mathrm{src}}=p(\cdot\mid c_{\mathrm{src}})$. The implementation, however, holds the source latent of each edit instance fixed, starts the transport from it, and passes it to every estimator call. The mathematical object that matches this description is not a single reference shared by all inputs, but a population of source-conditioned Ornstein--Uhlenbeck processes, one per source latent, with the source latent acting as a static anchor. This subsection presents that view, follows the entire derivation chain through it, and records what changes and what does not. The conditional OU transition, Feynman--Kac,
Doob-transform, and barycentric identities
remain valid when conditioned on a fixed
anchor $A=a$. However, the probability-flow
equivalence requires a separate population-level
argument: it cannot be transferred directly
to an individual branch initialized at
$X_0=a$. We therefore distinguish the
conditional bridge dynamics from the
anchor-averaged marginal dynamics throughout
this subsection.

The view is built on the augmented state $(A,X_t)$, where $A$ is the source latent of the instance, kept static over the whole interval, with law $A\sim\rho_{\mathrm{src}}$. In this view the process of \eqref{eq:ou-sde} becomes
\begin{equation}\label{eq:view-state}
\begin{aligned}
    dX_t&=-\kappa\left(X_t-A\right)dt+\sqrt{2\lambda}\,dW_t,\\ X_0&=A,\qquad A\sim\rho_{\mathrm{src}},
\end{aligned}
\end{equation}
so the sentence of Definition~\ref{def:ou} that fixes $\mu=x_{\mathrm{src}}$ is read as $\mu=A$, the anchor of the instance, whose realization is $x_{\mathrm{src}}$. The reversion center is therefore no longer a constant shared by the whole derivation but a random variable carried by the state, which is precisely the per-image anchoring bias that the remark after Definition~\ref{def:ou} describes as a design choice. The reference law \eqref{eq:ref-sde} becomes the mixture over anchors
\begin{equation}\label{eq:view-ref}
\mathbb{P}^{\mathrm{ref}}(\mathrm{d}a,\mathrm{d}X)
=\rho_{\mathrm{src}}(\mathrm{d}a)\,\delta_a(\mathrm{d}X_0)\,
\mathbb{P}^{a}_{\mathrm{OU}}(\mathrm{d}X),
\end{equation}
where $\mathbb{P}^{a}_{\mathrm{OU}}$ is the law of \eqref{eq:view-state} with $A=a$, and the controlled law \eqref{eq:ctrl-sde} becomes the conditioned dynamics
\begin{equation}\label{eq:view-ctrl}
\mathrm{d}X_t=u_t(X_t\mid A)\,\mathrm{d}t+\sqrt{2\lambda}\,\mathrm{d}W_t,
\qquad X_0=A\ \text{a.s.}
\end{equation}
An admissible editing law is a path measure on the augmented space with anchor marginal $\rho_{\mathrm{src}}$, with $X_0=A$ almost surely, and with a controlled component of the form \eqref{eq:view-ctrl}. The objective \eqref{eq:kl-min} is unchanged in form, $\mathbb{P}^*=\arg\min\KL\bigl(\mathbb{P}\,\|\,\mathbb{P}^{\mathrm{ref}}\bigr)$, and the marginal constraints become
\begin{equation}\label{eq:view-marginals}
\mathbb{P}_A=\rho_{\mathrm{src}},
\qquad X_0=A\ \text{a.s.},
\qquad \mathbb{P}_{X_1}=\rho_{\mathrm{tar}} .
\end{equation}

Two endpoint consequences of \eqref{eq:view-state} deserve emphasis before the derivation proceeds. First, the initial endpoint is exact at both levels at once. At the population level the initial latent is distributed as $\rho_{\mathrm{src}}$, and at the instance level the initial latent equals the anchor $a$ almost surely, because both are true statements about the same object \eqref{eq:view-ref}. The bookkeeping paragraph after \eqref{eq:kl-min}, which must require the two laws to share $X_0\sim\rho_{\mathrm{src}}$ for the Girsanov equivalence to hold without an initial-density factor, is thereby satisfied by construction rather than imposed on the parametrization. This is also the formal content of the observation in the same remark that ChordEdit and FlowEdit choose the population initial law $p(\cdot\mid c_{\mathrm{src}})$ while starting every trajectory at $x_{\mathrm{src}}$. The view realizes exactly this pair of statements, with no tension between them. Second, the terminal constraint in \eqref{eq:view-marginals} is a constraint on the population marginal alone. The conditional terminal law of a single branch is not required to reproduce $\rho_{\mathrm{tar}}$, and imposing that per branch would be wrong. A bridge that ends at $\rho_{\mathrm{tar}}$ for every anchor would couple each source latent to the whole target distribution and would erase the source-specific pairing that the editing task needs, and the per-branch problem would in fact be overdetermined, since a Dirac initial law cannot be transported onto a fixed density by a control of finite energy alone. The optimal branch has instead a tilted terminal law, displayed below, and the branches couple only through the population constraint, whose fixed-point form is the anchor-averaged Sinkhorn system derived at \eqref{eq:view-sinkhorn}.

In this view the objective disintegrates exactly over the anchor, and the disintegration replaces the shared-initial-law requirement by an identity.

\begin{lemma}[Conditional decomposition of the objective]\label{lem:disintegrate}
Let $\mathbb{P}$ be an admissible law with $\mathbb{P}_A=\rho_{\mathrm{src}}$ and $X_0=A$ almost surely, and let $\mathbb{P}^{a}$ denote its conditional law given $A=a$. Then
\begin{equation}\label{eq:view-disintegrate}
\KL\bigl(\mathbb{P}\,\|\,\mathbb{P}^{\mathrm{ref}}\bigr)
=\int\rho_{\mathrm{src}}(\mathrm{d}a)\,
\KL\bigl(\mathbb{P}^{a}\,\|\,\mathbb{P}^{a}_{\mathrm{OU}}\bigr).
\end{equation}
The identity is exact, not approximate. Since both conditional laws start from the Dirac mass $\delta_a$, the right-hand side is finite whenever the conditional energy \eqref{eq:kl-energy} is finite, and no initial-density factor enters anywhere.
\end{lemma}

\begin{proof}
Both measures share the anchor marginal $\rho_{\mathrm{src}}$, and both put $X_0=A$ almost surely. Disintegrating with respect to the anchor gives $\mathbb{P}(\mathrm{d}a,\mathrm{d}X)=\rho_{\mathrm{src}}(\mathrm{d}a)\,\mathbb{P}^{a}(\mathrm{d}X)$, with $\mathbb{P}^{a}$ supported on the paths starting at $a$, and \eqref{eq:view-ref} for the reference. For any bounded measurable functional $F$ of $(A,X_{[0,1]})$,
\begin{align*}
\int F\,\mathrm{d}\mathbb{P}
&=\int\rho_{\mathrm{src}}(\mathrm{d}a)\int F\,\mathrm{d}\mathbb{P}^{a}\\
&=\int\rho_{\mathrm{src}}(\mathrm{d}a)\int F\,
\frac{\mathrm{d}\mathbb{P}^{a}}{\mathrm{d}\mathbb{P}^{a}_{\mathrm{OU}}}\,
\mathrm{d}\mathbb{P}^{a}_{\mathrm{OU}},
\end{align*}
so the Radon--Nikodym derivative of $\mathbb{P}$ with respect to $\mathbb{P}^{\mathrm{ref}}$ is the conditional derivative evaluated at the realized anchor,
\begin{equation*}
\frac{\mathrm{d}\mathbb{P}}{\mathrm{d}\mathbb{P}^{\mathrm{ref}}}(A,X)
=\frac{\mathrm{d}\mathbb{P}^{A}}{\mathrm{d}\mathbb{P}^{A}_{\mathrm{OU}}}(X).
\end{equation*}
Taking logarithms and integrating with respect to $\mathbb{P}^{\mathrm{ref}}$,
\begin{align*}
\KL\bigl(\mathbb{P}\,\|\,\mathbb{P}^{\mathrm{ref}}\bigr)
&=\int\rho_{\mathrm{src}}(\mathrm{d}a)\int
\log\frac{\mathrm{d}\mathbb{P}^{a}}{\mathrm{d}\mathbb{P}^{a}_{\mathrm{OU}}}
\,\mathrm{d}\mathbb{P}^{a}_{\mathrm{OU}}\\
&=\int\rho_{\mathrm{src}}(\mathrm{d}a)\,
\KL\bigl(\mathbb{P}^{a}\,\|\,\mathbb{P}^{a}_{\mathrm{OU}}\bigr),
\end{align*}
which is \eqref{eq:view-disintegrate}.
\end{proof}

Lemma~\ref{lem:disintegrate} makes the population problem and the instance problem the same question. 
The population objective decomposes into
the average of the conditional path-space
KL objectives. However, the optimization
problems of different anchors remain
coupled through the shared population
terminal constraint in
\eqref{eq:view-marginals}. Once the common
terminal potential is determined by the
anchor-averaged Schrödinger system, the
corresponding conditional Doob dynamics
can be constructed branch by branch.
The optimality of the population bridge
therefore does not require each individual
branch to attain the target marginal. In this view the control energy of Proposition~\ref{prop:kl-energy}, namely \eqref{eq:kl-energy}, becomes the population average
\begin{equation}\label{eq:view-energy}
\KL\bigl(\mathbb{P}\,\|\,\mathbb{P}^{\mathrm{ref}}\bigr)
=\frac{1}{4\lambda}\int_0^1
\mathbb{E}\bigl[\bigl\|u_t(X_t\mid A)+\kappa\,(X_t-A)\bigr\|^2\bigr]\,
\mathrm{d}t,
\end{equation}
with the pull-back $-\kappa(x-a)$ acting as the exact reference drift of each branch. Theorem~\ref{thm:girsanov} applies verbatim to every branch with $\theta_t=\bigl(u_t(\cdot\mid a)-b^a\bigr)/\sqrt{2\lambda}$ and $b^a(x)=-\kappa(x-a)$, and since both conditional laws start at $\delta_a$, the Girsanov equivalence holds per branch with no density factor at the initial endpoint. 
The first-variation and Feynman--Kac
representations can be conditioned on
a fixed anchor $A=a$, with the initial
condition interpreted as the Dirac measure
$\delta_a$. The conditional Doob transform
and its Girsanov representation also remain
valid under this conditioning.

However, the marginal-equivalence theorem
for the probability-flow ODE in
Section~\ref{app:pfode} requires an
absolutely continuous initial distribution
and a regular deterministic flow. It cannot
be transferred directly to a fixed-anchor
branch initialized at $X_0=a$. 
The deterministic sampler of FaithEdit is instead
interpreted as a few-step numerical
realization of an estimated bridge-inspired
drift field. The exact conditional Doob dynamics provide
the probabilistic reference for each anchor,
whereas the implemented deterministic
trajectory is evaluated as an approximate
numerical editing procedure. No exact
pathwise or conditional marginal equivalence
between these two objects is assumed. The available estimator bounds
characterize the Monte Carlo variability of
the paired observation, but do not establish
a uniform approximation bound between this
observation and the conditional optimal drift.
We therefore make no exact equivalence or
general quantitative error claim for the
deterministic branch flow relative to the
conditional OU-SDE.

The endpoints in this view are handled by the per-anchor Doob construction. In this view the transition kernel of Theorem~\ref{thm:ou-trans} and the parameters \eqref{eq:ou-params} become
\begin{equation}\label{eq:view-ou}
\begin{aligned}
    q^a_s(y\mid x)&=\mathcal{N}\bigl(y;\,m^a_s(x),\,\Sigma_s I\bigr),
\\
m^a_s(x)&=a+e^{-\kappa s}\,(x-a),
\\
\Sigma_s&=\frac{\lambda}{\kappa}\bigl(1-e^{-2\kappa s}\bigr),
\end{aligned}
\end{equation}
while $A_s=e^{-\kappa s}$ is unchanged. In this view the factor attached to the semigroup \eqref{eq:pref-op} is read per anchor,
\begin{equation}\label{eq:view-h}
\begin{aligned}
    \psi_t(x\mid a)&=\mathbb{E}^{a}_{\mathrm{OU}}\bigl[\psi_1(X_1)\mid X_t=x\bigr]\\
&=\int q^a_{1-t}(y\mid x)\,\psi_1(y)\,\mathrm{d}y,
\end{aligned}
\end{equation}
and the Doob statement of Lemma~\ref{lem:doob} becomes the conditional derivative
\begin{equation}\label{eq:view-doob}
\frac{\mathrm{d}\mathbb{P}^{\psi,a}}{\mathrm{d}\mathbb{P}^{a}_{\mathrm{OU}}}\bigg|_{\mathcal{F}_t}
=\frac{\psi_t(X_t\mid a)}{\psi_0(a\mid a)},
\qquad t\in[0,1],
\end{equation}
whose drift is $b^a+2\lambda\nabla\log\psi_t(\cdot\mid a)$ and whose initial marginal is $\delta_a$ for every positive datum $\psi_1$, the per-branch reading of the automatic invariance used in Remark~\ref{rem:bc-gap}. The conditional terminal law is
\begin{equation}\label{eq:view-terminal}
\begin{aligned}
    \rho_1^{\psi}(y\mid a)&=\frac{q^a_1(y\mid a)\,\psi_1(y)}{\psi_0(a\mid a)}\\
\psi_0(a\mid a)&=\int q^a_1(y\mid a)\,\psi_1(y)\,\mathrm{d}y,
\end{aligned}
\end{equation}
a probability in $y$ for every fixed $a$, and in general not $\rho_{\mathrm{tar}}$. What a single terminal factor cannot do, per branch as before, is to align the terminal law, and the alignment is a statement about the population marginal only.

\begin{corollary}[Population compatibility and the anchor-averaged Sinkhorn map]
\label{cor:pop-sinkhorn}

Define the anchor-averaged normalizer of a positive
terminal datum $\psi_1$ by
\begin{equation}
\label{eq:view-normalizer}
\begin{aligned}
    M_{\psi}(y)
    &=
    \int\rho_{\mathrm{src}}(\mathrm{d}a)\,
    \frac{q^a_1(y\mid a)}
    {\psi_0(a\mid a)},\\
    \psi_0(a\mid a)
    &=
    \int q^a_1(y\mid a)\,
    \psi_1(y)\,\mathrm{d}y.
\end{aligned}
\end{equation}
The population terminal marginal of the Doob mixture
is therefore
\[
\rho_1^{\psi}(y)=\psi_1(y)M_{\psi}(y).
\]

Consequently, the population endpoint constraint
$\rho_1^{\psi}=\rho_{\mathrm{tar}}$ holds if and only if
$\psi_1$ satisfies the fixed-point equation
\begin{equation}
\label{eq:view-sinkhorn}
\psi_1(y)
=
\frac{\rho_{\mathrm{tar}}(y)}
{M_{\psi}(y)}.
\end{equation}

Equivalently, define the anchor-averaged Sinkhorn map
\[
(\mathcal{T}^{\mathrm{an}}\psi)(y)
=
\frac{\rho_{\mathrm{tar}}(y)}
{M_{\psi}(y)}.
\]
The endpoint constraint is then characterized by
$\psi=\mathcal{T}^{\mathrm{an}}\psi$.

This is an algebraic characterization only.
The existence of an admissible positive fixed-point
factor, its uniqueness up to a multiplicative constant,
and convergence of the iterates are not asserted
under the assumptions stated here.

Starting from $\psi^{(0)}\equiv\mathbf{1}$,
the first update is
\[
\psi^{(1)}
=
\mathcal{T}^{\mathrm{an}}\mathbf{1}
=
\frac{\rho_{\mathrm{tar}}}
{\rho_1^{\mathrm{ref}}},
\]
where
\[
\rho_1^{\mathrm{ref}}(y)
=
\int\rho_{\mathrm{src}}(\mathrm{d}a)\,
q^a_1(y\mid a)
\]
is the anchor-averaged reference terminal density.

For any admissible positive datum $\psi_1$, define
the population tilt
\begin{equation}
\label{eq:view-tilt}
\begin{aligned}
    \rho_1^{\psi}(y)
    &=m_{\psi}(y)\rho_{\mathrm{tar}}(y),\\
    m_{\psi}(y)
    &=
    \frac{\psi_1(y)M_{\psi}(y)}
    {\rho_{\mathrm{tar}}(y)},\\
    \mathbb{E}_{\rho_{\mathrm{tar}}}[m_{\psi}]
    &=1.
\end{aligned}
\end{equation}
Whenever the relative entropy is well-defined,
\[
\mathrm{KL}\bigl(
\rho_1^{\psi}\,\|\,\rho_{\mathrm{tar}}
\bigr)
=
\mathbb{E}_{\rho_{\mathrm{tar}}}
[m_{\psi}\log m_{\psi}].
\]

In particular, for the first update,
\[
m_{\psi^{(1)}}(y)
=
\frac{M_{\psi^{(1)}}(y)}
{\rho_1^{\mathrm{ref}}(y)}.
\]
At an admissible fixed point, $m_{\psi}=1$.

\end{corollary}

\begin{proof}
The population terminal marginal of the mixture
\[
\int\rho_{\mathrm{src}}(\mathrm{d}a)\,
\mathbb{P}^{\psi,a}(\mathrm{d}X)
\]
is obtained by inserting \eqref{eq:view-terminal}
and averaging over $a$. This gives
\[
\rho_1^{\psi}(y)=\psi_1(y)M_{\psi}(y),
\]
with $M_{\psi}$ defined in \eqref{eq:view-normalizer}.
Therefore, the population endpoint constraint
$\rho_1^{\psi}=\rho_{\mathrm{tar}}$ is equivalent
to \eqref{eq:view-sinkhorn}.

We next distinguish the existence of an optimal
endpoint coupling from the existence of positive
Schr\"odinger factors. Define the anchor-averaged
reference coupling
\[
R_{\mathrm{av}}(\mathrm{d}a,\mathrm{d}y)
=
\rho_{\mathrm{src}}(\mathrm{d}a)
q^a_1(y\mid a)\,\mathrm{d}y.
\]
Consider the independent coupling
\[
\pi_0(\mathrm{d}a,\mathrm{d}y)
=
\rho_{\mathrm{src}}(\mathrm{d}a)
\rho_{\mathrm{tar}}(y)\,\mathrm{d}y.
\]

Since $q^a_1(y\mid a)$ is a strictly positive
Gaussian density, $\pi_0$ is absolutely continuous
with respect to $R_{\mathrm{av}}$ whenever
$\rho_{\mathrm{tar}}$ has a Lebesgue density.
Its relative entropy is
\[
\begin{aligned}
\mathrm{KL}(\pi_0\|R_{\mathrm{av}})
&=
\int
\rho_{\mathrm{src}}(\mathrm{d}a)
\mathrm{KL}\left(
\rho_{\mathrm{tar}}
\|
q^a_1(\cdot\mid a)
\right).
\end{aligned}
\]
Thus, finiteness of
\[
\int
\rho_{\mathrm{src}}(\mathrm{d}a)
\mathrm{KL}\left(
\rho_{\mathrm{tar}}
\|
q^a_1(\cdot\mid a)
\right)
<\infty
\]
is a sufficient condition for finite-entropy
feasibility of the population endpoint coupling
problem.

More generally, whenever at least one finite-entropy
feasible coupling exists, the set of couplings with
the prescribed marginals is tight and weakly closed.
Relative entropy is weakly lower semicontinuous
and strictly convex on its finite domain. Hence
the endpoint coupling minimization admits a unique
minimizer.

This is a coupling-level existence and uniqueness
statement. It does not by itself establish
factorization into a common positive terminal
Schr\"odinger potential, nor does it imply
convergence of the anchor-averaged Sinkhorn
iteration.

In particular, strict positivity of
$q^a_1(y\mid a)$ does not imply a finite Hilbert
projective diameter. For the Gaussian kernel,
consider the cross-ratio
\[
R_{\mathrm{an}}
=
\frac{
q^a_1(y\mid a)q^{a'}_1(y'\mid a')
}{
q^a_1(y'\mid a)q^{a'}_1(y\mid a')
}.
\]
Direct expansion of the Gaussian exponents gives
\[
\log R_{\mathrm{an}}
=
\frac{
\langle a-a',y-y'\rangle
}{\Sigma_1}.
\]
Taking
\[
a-a'=re_1,\qquad y-y'=re_1
\]
yields
\[
\log R_{\mathrm{an}}
=
\frac{r^2}{\Sigma_1}
\longrightarrow\infty.
\]
Consequently, the Hilbert projective diameter
of this kernel is infinite, and the Birkhoff--Hopf
theorem does not provide a strict contraction
on the full noncompact domain.

The hypotheses required for a separate
factor-existence or IPFP convergence theorem
are not established here. We therefore make
no general convergence claim for
$\mathcal{T}^{\mathrm{an}}$.

For $\psi\equiv\mathbf{1}$,
\[
\psi_0(a\mid a)=1,
\]
and hence
\[
M_{\mathbf{1}}(y)
=
\int
\rho_{\mathrm{src}}(\mathrm{d}a)
q^a_1(y\mid a)
=
\rho_1^{\mathrm{ref}}(y).
\]
This proves the first-update identity
\[
\mathcal{T}^{\mathrm{an}}\mathbf{1}
=
\frac{\rho_{\mathrm{tar}}}
{\rho_1^{\mathrm{ref}}}.
\]

Finally, the mean-one property in
\eqref{eq:view-tilt} follows from normalization
of the population terminal marginal:
\[
\int m_{\psi}(y)\rho_{\mathrm{tar}}(y)
\,\mathrm{d}y
=
\int\rho_1^{\psi}(y)\,\mathrm{d}y
=1.
\]
The relative-entropy identity is the definition
of the entropy of a mean-one tilt.
\end{proof}

Corollary~\ref{cor:pop-sinkhorn} gives the
anchor-averaged algebraic counterpart of
Propositions~\ref{prop:terminal-tilt} and
\ref{prop:schrodinger-fp}, and of
Corollary~\ref{cor:sinkhorn}. The algebraic
endpoint characterization carries over to the
population setting, whereas the existence and
convergence conclusions do not follow without
separate hypotheses. The anchor-averaged construction preserves the
distinction between the first-iterate and
fixed-point terminal data. The population
terminal marginal of the first-iterate
construction is characterized by the mean-one
tilt \eqref{eq:view-tilt}. If an admissible
positive solution of \eqref{eq:view-sinkhorn}
exists, its corresponding Doob mixture satisfies
the population endpoint constraint exactly. 

\begin{theorem}[Population derivative of the Doob law]\label{thm:pop-rn}
Let $\mathbb{P}^{\psi}$ denote the population law obtained by mixing the per-anchor Doob laws,
\begin{equation}\label{eq:view-mix}
\mathbb{P}^{\psi}(\mathrm{d}a,\mathrm{d}X)
=\rho_{\mathrm{src}}(\mathrm{d}a)\,\mathbb{P}^{\psi,a}(\mathrm{d}X).
\end{equation}
Then $\mathbb{P}^{\psi}$ is absolutely continuous with respect to the mixture reference \eqref{eq:view-ref}, with derivative
\begin{equation}\label{eq:view-rn}
\frac{\mathrm{d}\mathbb{P}^{\psi}}{\mathrm{d}\mathbb{P}^{\mathrm{ref}}}\bigg|_{\mathcal{F}_t}
=\frac{\psi_t(X_t\mid A)}{\psi_0(A\mid A)},
\qquad t\in[0,1].
\end{equation}
In particular at the horizon,
\begin{equation}\label{eq:view-rn-horizon}
\frac{\mathrm{d}\mathbb{P}^{\psi}}{\mathrm{d}\mathbb{P}^{\mathrm{ref}}}
=\frac{\psi_1(X_1)}{\psi_0(A\mid A)}
=\frac{\psi_1(X_1)}{\mathbb{E}\bigl[\psi_1(X_1)\mid A\bigr]},
\end{equation}
so the population law is the mixture reference reweighted by the terminal factor normalized per anchor, and the normalizer $\psi_0(a\mid a)$ is the only object through which the branches couple.
\end{theorem}

\begin{proof}
For any bounded measurable functional $F$ of the augmented path,
\begin{align*}
\int F\,\mathrm{d}\mathbb{P}^{\psi}
&=\int\rho_{\mathrm{src}}(\mathrm{d}a)\int F\,\mathrm{d}\mathbb{P}^{\psi,a}\\
&=\int\rho_{\mathrm{src}}(\mathrm{d}a)\int F\,
\frac{\psi_t(X_t\mid a)}{\psi_0(a\mid a)}\,
\mathrm{d}\mathbb{P}^{a}_{\mathrm{OU}},
\end{align*}
by \eqref{eq:view-doob}. Under $\mathbb{P}^{a}_{\mathrm{OU}}$ the anchor equals $a$, so $\psi_0(A\mid A)=\psi_0(a\mid a)$ and $\psi_t(X_t\mid A)=\psi_t(X_t\mid a)$ hold on the branch $\{A=a\}$, hence
\begin{equation*}
\int F\,\mathrm{d}\mathbb{P}^{\psi}
=\int F\,
\frac{\psi_t(X_t\mid A)}{\psi_0(A\mid A)}\,
\mathrm{d}\mathbb{P}^{\mathrm{ref}},
\end{equation*}
which is \eqref{eq:view-rn}. The horizon form \eqref{eq:view-rn-horizon} follows from \eqref{eq:view-h} at $t=0$ with $X_0=A$, namely $\psi_0(A\mid A)=\mathbb{E}\bigl[\psi_1(X_1)\mid A\bigr]$. Normalization is automatic, since
\begin{equation*}
\begin{aligned}
    \int\frac{\psi_1(X_1)}{\psi_0(A\mid A)}\,\mathrm{d}\mathbb{P}^{\mathrm{ref}}
&=\int\rho_{\mathrm{src}}(\mathrm{d}a)\,
\frac{\mathbb{E}^{a}_{\mathrm{OU}}\bigl[\psi_1(X_1)\bigr]}{\psi_0(a\mid a)}\\
&=\int\rho_{\mathrm{src}}(\mathrm{d}a)=1.
\end{aligned}
\end{equation*}
\end{proof}

Theorem~\ref{thm:pop-rn} is the anchor-averaged counterpart of Lemma~\ref{lem:doob}. Compared with \eqref{eq:doob-ratio}, the denominator is the per-anchor normalizer $\psi_0(A\mid A)$ rather than $\psi_0(X_0)$ evaluated under a single fixed-center reference, because in this view the initial latent and the reversion center are the same random object. The statement also shows that the two-potential Schr\"odinger system collapses to one potential per anchor, which is what allows every downstream object to be computed branch by branch.

The chain from the optimal drift to the realized field is then read branch by branch. In this view the optimal drift \eqref{eq:ustar-final} of Corollary~\ref{cor:ustar} becomes
\begin{equation}\label{eq:view-ustar}
u_t^*(x\mid a)=-\kappa\,(x-a)+2\lambda\nabla\log\psi_t(x\mid a),
\end{equation}
the barycentric identity \eqref{eq:barycentric} of Theorem~\ref{thm:barycentric} becomes
\begin{equation}\label{eq:view-barycentric}
\begin{aligned}
    &2\lambda\nabla\log\psi_{t}^{\mathrm{Exact}}(x\mid a)
=a_s\bigl[\mu^a_{\mathrm{tar},s}(x)-m^a_s(x)\bigr],
\\
&a_s=\frac{2\lambda A_s}{\Sigma_s}=\frac{\kappa}{\sinh(\kappa s)}
\to\frac{1}{s},
\end{aligned}
\end{equation}
where $\mu^a_{\mathrm{tar},s}(x)$ is the conditional mean of the bridge measure $\nu^{\mathrm{tar}}_{s}(\mathrm{d}y\mid x,a)=q^a_s(y\mid x)\,\psi_1^{\mathrm{tar}}(y)\,\mathrm{d}y/\psi^{\mathrm{FK}}_{s}(x\mid a)$ built from \eqref{eq:fk-objects} with the kernel \eqref{eq:view-ou}, and the paired difference \eqref{eq:paired-diff} of Corollary~\ref{cor:paired} reduces the estimation target to the mean shift
\begin{equation}\label{eq:view-paired}
u_{\mathrm{tar}}^*(x\mid a)-u_{\mathrm{src}}^*(x\mid a)
=a_s\bigl[\mu^a_{\mathrm{tar},s}(x)-\mu^a_{\mathrm{src},s}(x)\bigr],
\end{equation}
with the decomposition \eqref{eq:utar-decomp} becoming
\begin{equation}\label{eq:view-utar}
\begin{aligned}
    u_{\mathrm{tar}}^*(x\mid a)&=-\kappa\,(x-a)\\
    &+a_s\bigl[\mu^a_{\mathrm{tar},s}(x)-\mu^a_{\mathrm{src},s}(x)\bigr]+r^a_{\mathrm{src}}(x),
\\
r^a_{\mathrm{src}}(x):&=u_{\mathrm{src}}^*(x\mid a)-b^a(x).
\end{aligned}
\end{equation}

The decomposition \eqref{eq:view-utar} contains
two distinct contributions beyond the reference
drift. The conditional mean difference describes
the target-dependent bridge correction, while
$r^a_{\mathrm{src}}(x)$ accounts for the correction
induced by the source terminal factor. We retain
the latter explicitly and do not impose an
additional boundedness or smallness condition
on it.

For the numerical residual experiment, we
further distinguish the OU reference drift
from the deployed first-iterate source
Doob drift. Define
\[
u_{\mathrm{src}}^{(1)}(x\mid a)
=
-\kappa(x-a)
+
2\lambda\nabla_x
\log\psi_{\mathrm{src},t}^{(1)}(x\mid a),
\]
where $\psi_{\mathrm{src},t}^{(1)}$ is
propagated from the first-iterate
source-terminal datum used by the
implementation.

The deployment residual is then defined by
\[
r_{\mathrm{src}}^{a,\mathrm{dep}}(x)
=
u_{\mathrm{src}}^*(x\mid a)
-
u_{\mathrm{src}}^{(1)}(x\mid a).
\]
Using the exact paired identity
\eqref{eq:view-paired}, we obtain
\[
u_{\mathrm{tar}}^*(x\mid a)
=
u_{\mathrm{src}}^{(1)}(x\mid a)
+
a_s\big[
\mu_{\mathrm{tar},s}^a(x)
-
\mu_{\mathrm{src},s}^a(x)
\big]
+
r_{\mathrm{src}}^{a,\mathrm{dep}}(x).
\]

This is an exact decomposition relative
to the deployed first-iterate baseline.
It separates the target-dependent
correction from the error caused by
using the first-iterate source-terminal
factor in place of its converged
fixed-point counterpart.
The numerical validation in
Section~\ref{app:full-error}
uses this deployment-relative residual.

On the estimation side, the paired difference
\eqref{eq:Ft}, its Tweedie representation
\eqref{eq:Ft-tweedie}, and the observation proxy
\eqref{eq:R-intro} remain unchanged. Three
quantities must be distinguished throughout the
transport: the anchor $a=x_{\mathrm{src}}$,
the current state $x$, and the effective query
time $t_{\mathrm{eff}}$. The anchor specifies the
source-centered reference dynamics, the state
evolves along the transport trajectory, and
$t_{\mathrm{eff}}$ determines the noise level at
which the pretrained backbone is queried.

The observation $R(t,x)$ is constructed under the
backbone's forward noising process, whereas the
conditional endpoint mean difference is defined
under the source-anchored OU reference. Their
relationship is approximate and is not determined
by the barycentric identity. We therefore use
$R(t,x)$ as a practical, training-free observation
of the target-dependent editing information,
without asserting an exact scalar correspondence
to the conditional bridge mean difference.

The practical transport field is obtained by
applying the prescribed Gaussian smoothing and
the shrinkage weight $w_t$ to this observation,
together with the source-anchored pull-back term.
The global step size $\gamma$ controls the
numerical integration of the resulting field.
In particular, the effective multiplier on the
smoothed paired observation at step $k$ is
$\gamma w_{t_k}$. This is an implementation-level
description of the update and does not introduce
a time-dependent bridge calibration factor.

The source-anchored construction and the
population-level mixture construction are
consistent descriptions of the same reference
dynamics. Each branch retains its own source
anchor, while the population terminal constraint
couples the branches through the shared terminal
distribution. Whenever an admissible positive fixed-point
factor exists, the corresponding exact
fixed-point construction satisfies this
population constraint, whereas the first-iterate
construction retains the explicit terminal tilt
in \eqref{eq:view-tilt}.

\begin{proposition}[Population probability-flow equation
for the anchor mixture]
\label{prop:population-pf}

Consider the anchor-conditioned diffusion
\[
dX_t=u_t(X_t\mid A)\,dt+\sqrt{2\lambda}\,dW_t,
\qquad X_0=A,
\qquad A\sim\rho_{\mathrm{src}}.
\]
Let $\rho_t^a(x)$ denote the conditional
density of $X_t$ given $A=a$, and assume
that the conditional laws satisfy the
Fokker--Planck equation in the weak sense.

Define the population marginal
\[
\rho_t(x)=
\int \rho_t^a(x)\,\rho_{\mathrm{src}}(a)\,da.
\]
For $\rho_t(x)>0$, define the
conditional mean drift
\begin{equation}
\label{eq:population-mean-drift}
\bar u_t(x)
=
\mathbb{E}\left[
u_t(X_t\mid A)\mid X_t=x
\right].
\end{equation}

Assume the conditional drift is integrable
under the joint law of $(A,X_t)$, so that
$\bar u_t$ is well-defined
$\rho_t$-almost everywhere. Then the
population marginal satisfies
\begin{equation}
\label{eq:population-fp}
\partial_t\rho_t
=
-\nabla\cdot(\bar u_t\rho_t)
+\lambda\Delta\rho_t
\end{equation}
in the weak sense.

Consequently, defining
\begin{equation}
\label{eq:population-pf-velocity}
\bar v_t(x)
=
\bar u_t(x)-\lambda\nabla\log\rho_t(x),
\end{equation}
the population marginal satisfies the
continuity equation
\begin{equation}
\label{eq:population-continuity}
\partial_t\rho_t
=
-\nabla\cdot(\bar v_t\rho_t).
\end{equation}

If $\bar v_t$ admits a globally Lipschitz
extension in $x$, uniformly over $t\in[0,1]$,
then the deterministic ODE
\begin{equation}
\label{eq:population-pf-ode}
\dot Y_t=\bar v_t(Y_t),
\qquad Y_0\sim\rho_{\mathrm{src}},
\end{equation}
has the same one-time marginal distributions
as the anchor-mixture SDE.

\end{proposition}

\begin{proof}

For each fixed anchor $a$, the conditional
density satisfies
\[
\partial_t\rho_t^a
=
-\nabla\cdot
\big(u_t(\cdot\mid a)\rho_t^a\big)
+\lambda\Delta\rho_t^a.
\]

Integrating this equation with respect to
$\rho_{\mathrm{src}}(a)\,da$ gives
\[
\begin{aligned}
\partial_t\rho_t
={}&-\nabla\cdot
\left[
\int
u_t(x\mid a)\rho_t^a(x)
\rho_{\mathrm{src}}(a)\,da
\right]\\
&+\lambda\Delta\rho_t.
\end{aligned}
\]

By the definition of the conditional
mean drift in \eqref{eq:population-mean-drift},
\[
\int
u_t(x\mid a)\rho_t^a(x)
\rho_{\mathrm{src}}(a)\,da
=
\rho_t(x)\bar u_t(x).
\]
This proves \eqref{eq:population-fp}.

Using
\[
\lambda\Delta\rho_t
=
\lambda\nabla\cdot
(\rho_t\nabla\log\rho_t),
\]
we obtain
\[
\begin{aligned}
\partial_t\rho_t
&=-\nabla\cdot(\bar u_t\rho_t)
+\lambda\nabla\cdot
(\rho_t\nabla\log\rho_t)\\
&=-\nabla\cdot
\left[
(\bar u_t-\lambda\nabla\log\rho_t)
\rho_t
\right],
\end{aligned}
\]
which is \eqref{eq:population-continuity}.

Finally, under the stated regularity condition,
the continuity equation has a unique solution
for the initial density $\rho_{\mathrm{src}}$.
The ODE in \eqref{eq:population-pf-ode}
generates that solution, establishing
the equality of one-time marginals.

\end{proof}

\begin{remark}[Population versus instance-level flow]

The equivalence above is a population-level
marginal statement. It does not imply that
the conditional SDE given $A=a$ is reproduced
by a deterministic ODE initialized at $a$.

In particular, the population velocity
$\bar v_t(x)$ averages over the posterior
distribution of anchors conditioned on the
current state $X_t=x$. It is generally
different from the velocity associated with
a single conditional branch.

Therefore, the population probability-flow
ODE and the fixed-anchor deterministic
editing trajectory are distinct mathematical
objects. The former reproduces population
marginals under the stated assumptions,
whereas the latter is the numerical
realization used by FaithEdit.

\end{remark}

\begin{table*}[t]
\centering
\small
\caption{\textbf{Correspondence between the theoretical
construction and the practical FaithEdit algorithm.}
The table distinguishes exact probabilistic objects,
conditional approximations, and the numerical
realization used for image editing.}
\label{tab:theory-algorithm}
\setlength{\tabcolsep}{5pt}
\begin{tabular}{@{}p{0.19\textwidth}
p{0.31\textwidth}
p{0.18\textwidth}
p{0.24\textwidth}@{}}
\toprule
\textbf{Object}
&
\textbf{Mathematical characterization}
&
\textbf{Status}
&
\textbf{Role in FaithEdit}
\\
\midrule

OU reference
&
Source-conditioned OU dynamics
with reversion center $a$
&
Exact reference model
&
Provides the source-anchored
pull-back component
\\
\midrule
Schr\"odinger fixed-point
construction
&
Anchor-averaged Schr\"odinger system
with a population terminal constraint
&
Exact when an admissible
positive fixed point exists
&
Characterizes the
endpoint-constrained population bridge
\\
\midrule
First-iterate Doob transform
&
$\psi_1=\rho_{\mathrm{tar}}/
\rho_1^{\mathrm{ref}}$
&
Exact Doob transform for
the selected terminal datum;
generally not endpoint-exact
&
Provides the terminal datum
used by the practical construction
\\
\midrule
Conditional bridge drift
&
Barycentric decomposition
$b^a+D_t^a+r_{\mathrm{src}}^a$
&
Exact for the selected
conditional terminal factors
&
Provides the theoretical
drift decomposition
\\
\midrule
Paired denoiser observation
&
Forward-noising prediction
difference averaged under
$K_t(\cdot\mid x)$
&
Approximate observation;
not identical to the OU
bridge correction
&
Estimates target-directed
editing information
\\
\midrule
Realized velocity field
&
Smoothed and shrunk
paired observation with
an estimated score
&
Approximate field
&
Drives the practical
transport update
\\
\midrule
Population probability flow
&
ODE generated by the
anchor-averaged marginal velocity
&
Exact marginal equivalence
under the stated regularity conditions
&
Provides a population-level
deterministic representation,
not the per-instance sampler
\\
\midrule
Instance-level sampler
&
Fixed-anchor, finite-step
deterministic numerical updates
&
Numerical approximation
&
Produces the final edited latent
and refined image
\\

\bottomrule
\end{tabular}
\end{table*}

The correspondence in
Table~\ref{tab:theory-algorithm}
summarizes the logical relationship between
the variational formulation and the practical
editing procedure.

In particular, the fixed-point construction
characterizes the population endpoint constraint,
whereas the first-iterate construction used
in the practical method generally retains
a nontrivial terminal tilt. The paired denoiser
observation is an estimator of target-directed
editing information rather than an exact
evaluation of the conditional OU bridge
correction.

Finally, the population probability-flow
representation should be distinguished from
the fixed-anchor numerical sampler. The
former is a marginal equivalence result,
while the latter is an approximate
algorithmic realization evaluated through
the experiments in
Sections~\ref{app:validation-bridge}
and~\ref{app:validation-sb}.

\subsection{The Final Algorithms}\label{app:algo}

Both algorithms integrate the realized velocity field $\widetilde{v}_t$ of \eqref{eq:vtilde} and differ only in the parameterization of the pretrained backbone. Algorithm~\ref{alg:noise} assumes a \emph{noise-prediction} interface $\epsilon_\theta(z;t,c)$, under which the denoiser and the score are obtained as
\begin{equation}\label{eq:eps-primitives}
\begin{aligned}
    \hat{x}_0(z;t,c)&=\frac{z-\sigma(t)\,\epsilon_\theta(z;t,c)}{\alpha(t)},
\\
\nabla\log\rho_t(z)&\approx-\frac{\epsilon_\theta(z;t,c_{\mathrm{tar}})}{\sigma(t)}.
\end{aligned}
\end{equation}
Algorithm~\ref{alg:velocity} assumes a \emph{velocity-prediction} interface $v_\theta(z;t,c)$ (as in rectified-flow backbones), where $v_\theta$ predicts the time derivative of the interpolant $x_t=\alpha(t)x_0+\sigma(t)\epsilon$, i.e.\ $v_\theta(z;t,c)=\alpha'(t)x_0+\sigma'(t)\epsilon$. The same two primitives are then recovered through the schedule conversion
\begin{equation}\label{eq:v-primitives}
\begin{aligned}
    D(t)&=\alpha(t)\sigma'(t)-\sigma(t)\alpha'(t),\\
\hat{x}_0(z;t,c)&=\frac{\sigma'(t)\,z-\sigma(t)\,v_\theta(z;t,c)}{D(t)},\\
\epsilon_\theta(z;t,c)&=\frac{\alpha(t)\,v_\theta(z;t,c)-\alpha'(t)\,z}{D(t)},\\
\nabla\log\rho_t(z)&\approx-\frac{\epsilon_\theta(z;t,c_{\mathrm{tar}})}{\sigma(t)}\\
&=-\frac{\alpha(t)\,v_\theta(z;t,c_{\mathrm{tar}})-\alpha'(t)\,z}{D(t)\,\sigma(t)} .
\end{aligned}
\end{equation}
The last line is the score of \eqref{eq:eps-primitives} rewritten in terms of the velocity interface. It is the expression used in \eqref{eq:field} and in the algorithms below. The conversion is evaluated on the \emph{backbone's own} schedule: for the VP schedule of Section~\ref{app:toy-setting} ($\alpha(t)=\cos(\pi t/2)$, $\sigma(t)=\sin(\pi t/2)$) we have $D(t)=\pi/2$, whereas for a rectified-flow schedule ($\alpha(t)=1-t$, $\sigma(t)=t$) one has $D(t)=1$, throughout $D(t)\neq0$. The observation proxy $R$ is estimated by a single paired query with the shared anchor noise $\epsilon_0$ (the Monte Carlo estimator of \eqref{eq:mc-variance} with $M=1$), and the explicit-kernel smoothing $\mathcal{G}_{\beta\lambda s}*$ is realized as a spatial Gaussian blur of the particle field. The mixing weight $m(x)\in[0,1]$ of the render leg is the release mask: the per-step realized field $\widetilde{v}_k$ accumulated during transport is averaged over channels, smoothed by a Gaussian blur, quantile-normalized, and sharpened ($m\approx1$ on edited regions, where the model update is trusted. $m\approx0$ on background, where the anchored branch keeps the source trajectory). See Section~\ref{app:toy-setting}. 
In the transport leg, the global integration
step size is $\gamma$. Since the pull-back and
the smoothed paired observation are multiplied
by $w_{t_k}$ inside the realized field, their
effective per-step multiplier is
\begin{equation}
h_k:=\gamma w_{t_k}.
\end{equation}
This quantity describes the gain realized by
the numerical update and is not a calibration
of the observation against the exact OU bridge
correction. Both algorithms use the same
step-size parameter $\gamma$.

\begin{algorithm}[h]
\caption{FaithEdit --- noise-prediction realization}
\label{alg:noise}
\begin{algorithmic}[1]
\REQUIRE source sample $x_{\mathrm{src}}$; schedules $\alpha(t),\sigma(t)$; noise-prediction backbone $\epsilon_\theta(z;t,c)$; conditions $c_{\mathrm{src}},c_{\mathrm{tar}}$; parameters $\kappa,\lambda,\delta,\sigma_0,\gamma ,\tau,q_0,q_\gamma,\sigma_b$; clocks $t_{\mathrm{start}}>t_{\mathrm{end}}$; step counts $N,K$.
\STATE $x\gets x_{\mathrm{src}}$; $e\gets0$; draw $\epsilon_0\sim\mathcal{N}(0,I)$ and fix it; $\beta\gets4-\delta$.
\FOR{$n=0,\dots,N-1$, with $t_n$ decreasing from $t_{\mathrm{start}}$ to $t_{\mathrm{end}}$}
  \STATE $s\gets1-t_n$; solve $\sigma(t_{\mathrm{eff}})^2=\sigma(t_n)^2+\delta\lambda s$ for $t_{\mathrm{eff}}>t_n$, clipped to $t_{\mathrm{eff}}=1$ if no solution;
  \STATE $w\gets\dfrac{\sigma(t_{\mathrm{eff}})^2}{\sigma(t_{\mathrm{eff}})^2+\sigma_0^2}$;\quad $z\gets\alpha(t_{\mathrm{eff}})\,x+\sigma(t_{\mathrm{eff}})\,\epsilon_0$;
  \STATE $\hat{x}_0^{\mathrm{tar}}\gets\dfrac{z-\sigma(t_{\mathrm{eff}})\,\epsilon_\theta(z;t_{\mathrm{eff}},c_{\mathrm{tar}})}{\alpha(t_{\mathrm{eff}})}$;\quad $\hat{x}_0^{\mathrm{src}}\gets\dfrac{z-\sigma(t_{\mathrm{eff}})\,\epsilon_\theta(z;t_{\mathrm{eff}},c_{\mathrm{src}})}{\alpha(t_{\mathrm{eff}})}$;
  \STATE $\bar{R}\gets\mathcal{G}_{\beta\lambda s}*\big(\hat{x}_0^{\mathrm{tar}}-\hat{x}_0^{\mathrm{src}}\big)$;
  \STATE $\widetilde{v}\gets w\big(-\kappa(x-x_{\mathrm{src}})+\bar{R}\big)+\lambda\,\dfrac{\epsilon_\theta(z;t_{\mathrm{eff}},c_{\mathrm{tar}})}{\sigma(t_{\mathrm{eff}})}$;
  \STATE $e\gets e+|\widetilde{v}|$;\quad $x\gets x+\gamma \,\widetilde{v}$;
\ENDFOR
\STATE $\bar{e}\gets\mathrm{avg}_{\mathrm{ch}}(e)$;\quad $\bar{e}\gets\mathcal{G}_{\sigma_b^2}*\bar{e}$;\quad $r\gets\bar{e}/\mathrm{quantile}(\bar{e},q_\gamma)$;\quad $m\gets\dfrac{r^{2q_0}}{r^{2q_0}+1}$;
\STATE $z\gets\alpha(t_{\mathrm{end}})\,x+\sigma(t_{\mathrm{end}})\,\epsilon_0$;
\FOR{$k=0,\dots,K-1$, with $t_k$ decreasing from $t_{\mathrm{end}}$ to $0$}
  \STATE $\epsilon^{\mathrm{tar}}\gets\epsilon_\theta(z;t_k,c_{\mathrm{tar}})$;\quad $\hat{x}_0\gets\dfrac{z-\sigma(t_k)\,\epsilon^{\mathrm{tar}}}{\alpha(t_k)}$;
  \STATE $z^{\mathrm{model}}\gets\alpha(t_{k+1})\,\hat{x}_0+\sigma(t_{k+1})\,\epsilon^{\mathrm{tar}}$;\quad $z^{\mathrm{anch}}\gets\alpha(t_{k+1})\,x_{\mathrm{src}}+\sigma(t_{k+1})\,\epsilon_0$;
  \STATE $\omega\gets m+(1-m)\dfrac{\tau^2}{\tau^2+\sigma(t_k)^2}$;\quad $z\gets\omega\,z^{\mathrm{model}}+(1-\omega)\,z^{\mathrm{anch}}$;
\ENDFOR
\ENSURE edited sample $z$.
\end{algorithmic}
\end{algorithm}

\begin{algorithm}[h]
\caption{FaithEdit --- velocity-prediction realization}
\label{alg:velocity}
\begin{algorithmic}[1]
\REQUIRE source sample $x_{\mathrm{src}}$; schedules $\alpha(t),\sigma(t)$; velocity-prediction backbone $v_\theta(z;t,c)$; conditions $c_{\mathrm{src}},c_{\mathrm{tar}}$; parameters $\kappa,\lambda,\delta,\sigma_0,\gamma ,\tau,q_0,q_\gamma,\sigma_b$; clocks $t_{\mathrm{start}}>t_{\mathrm{end}}$; step counts $N,K$.
\STATE $x\gets x_{\mathrm{src}}$; $e\gets0$; draw $\epsilon_0\sim\mathcal{N}(0,I)$ and fix it; $\beta\gets4-\delta$; $D(t)\gets\alpha(t)\sigma'(t)-\sigma(t)\alpha'(t)$.
\FOR{$n=0,\dots,N-1$, with $t_n$ decreasing from $t_{\mathrm{start}}$ to $t_{\mathrm{end}}$}
  \STATE $s\gets1-t_n$; solve $\sigma(t_{\mathrm{eff}})^2=\sigma(t_n)^2+\delta\lambda s$ for $t_{\mathrm{eff}}>t_n$, clipped to $t_{\mathrm{eff}}=1$ if no solution;
  \STATE $w\gets\dfrac{\sigma(t_{\mathrm{eff}})^2}{\sigma(t_{\mathrm{eff}})^2+\sigma_0^2}$;\quad $z\gets\alpha(t_{\mathrm{eff}})\,x+\sigma(t_{\mathrm{eff}})\,\epsilon_0$;
  \STATE $\hat{x}_0^{\mathrm{tar}}\gets\dfrac{\sigma'(t_{\mathrm{eff}})\,z-\sigma(t_{\mathrm{eff}})\,v_\theta(z;t_{\mathrm{eff}},c_{\mathrm{tar}})}{D(t_{\mathrm{eff}})}$;\quad $\hat{x}_0^{\mathrm{src}}\gets\dfrac{\sigma'(t_{\mathrm{eff}})\,z-\sigma(t_{\mathrm{eff}})\,v_\theta(z;t_{\mathrm{eff}},c_{\mathrm{src}})}{D(t_{\mathrm{eff}})}$;
  \STATE $\epsilon^{\mathrm{tar}}\gets\dfrac{\alpha(t_{\mathrm{eff}})\,v_\theta(z;t_{\mathrm{eff}},c_{\mathrm{tar}})-\alpha'(t_{\mathrm{eff}})\,z}{D(t_{\mathrm{eff}})}$;
  \STATE $\bar{R}\gets\mathcal{G}_{\beta\lambda s}*\big(\hat{x}_0^{\mathrm{tar}}-\hat{x}_0^{\mathrm{src}}\big)$;
  \STATE $\widetilde{v}\gets w\big(-\kappa(x-x_{\mathrm{src}})+\bar{R}\big)+\lambda\,\dfrac{\epsilon^{\mathrm{tar}}}{\sigma(t_{\mathrm{eff}})}$;
  \STATE $e\gets e+|\widetilde{v}|$;\quad $x\gets x+\gamma \,\widetilde{v}$;
\ENDFOR
\STATE $\bar{e}\gets\mathrm{avg}_{\mathrm{ch}}(e)$;\quad $\bar{e}\gets\mathcal{G}_{\sigma_b^2}*\bar{e}$;\quad $r\gets\bar{e}/\mathrm{quantile}(\bar{e},q_\gamma)$;\quad $m\gets\dfrac{r^{2q_0}}{r^{2q_0}+1}$;
\STATE $z\gets\alpha(t_{\mathrm{end}})\,x+\sigma(t_{\mathrm{end}})\,\epsilon_0$;
\FOR{$k=0,\dots,K-1$, with $t_k$ decreasing from $t_{\mathrm{end}}$ to $0$}
  \STATE $\hat{x}_0\gets\dfrac{\sigma'(t_k)\,z-\sigma(t_k)\,v_\theta(z;t_k,c_{\mathrm{tar}})}{D(t_k)}$;\quad $\epsilon^{\mathrm{tar}}\gets\dfrac{\alpha(t_k)\,v_\theta(z;t_k,c_{\mathrm{tar}})-\alpha'(t_k)\,z}{D(t_k)}$;
  \STATE $z^{\mathrm{model}}\gets\alpha(t_{k+1})\,\hat{x}_0+\sigma(t_{k+1})\,\epsilon^{\mathrm{tar}}$;\quad $z^{\mathrm{anch}}\gets\alpha(t_{k+1})\,x_{\mathrm{src}}+\sigma(t_{k+1})\,\epsilon_0$;
  \STATE $\omega\gets m+(1-m)\dfrac{\tau^2}{\tau^2+\sigma(t_k)^2}$;\quad $z\gets\omega\,z^{\mathrm{model}}+(1-\omega)\,z^{\mathrm{anch}}$;
\ENDFOR
\ENSURE edited sample $z$.
\end{algorithmic}
\end{algorithm}

\section{Details of the Toy Experiment}
\label{app:toy-details}

The toy experiment isolates the contribution of the \emph{transport design} from model quality: source and target are 2D ``curved tube'' distributions (a manifold with Gaussian thickness) whose exact densities, scores, and denoisers are computed on a grid, so that every method consumes the same exact model bank and any performance difference can only come from the choice of reference measure, clock, and field.

\subsection{Quantitative Results}\label{app:toy-results}

Table~\ref{tab:toy} reports the fixed-configuration comparison of the three competitive methods, using the same four metrics as the main-text table: the mean target log-likelihood $\mathcal{L}_{\mathrm{mean}}$, its $10\%$ quantile $\mathcal{L}_{10}$, the squared maximum mean discrepancy $\mathrm{MMD}^2$, and the detour ratio. Ours achieves the lowest $\mathrm{MMD}^2$ and by far the best mean and $10\%$-quantile log-likelihood (the latter exposes the mode collapse of h-Flow), while ChordEdit attains the lowest detour at the cost of the weakest distributional fit, and h-Flow follows strongly detoured trajectories.

\subsection{Experimental Setting}\label{app:toy-setting}

\paragraph{Distributions.}
The source tube is the curve $x=-1.2+2.4\,s$, $y=0.20\sin(2\pi\cdot1.1\,s+0.35)$ for $s\in[0,1]$, thickened by isotropic Gaussian noise of width $\sigma_{\mathrm{src}}=0.045$. Its density is a mixture of $6000$ Gaussians along the curve with unit weight. The target tube modifies the source curve in two places: (i) a vertical lift of magnitude $B=0.42$ on the arc-parameter interval $s\in[0.34,0.60]$ with a smooth $\tanh$ ramp of width $0.035$. (ii) a high-density marker blob (weight $5.0$, width $0.030$) moved from $s_{\mathrm{marker}}^{\mathrm{src}}=0.80$ to $s_{\mathrm{marker}}^{\mathrm{tar}}=0.92$. The task is thus to \emph{lift the bump, slide the marker along the surface, and keep everything else unchanged}.

\paragraph{Exact model bank.}
All densities, scores, and denoisers are computed exactly on a $712\times646$ grid via FFT Gaussian smoothing under the normalized VP schedule $\alpha(t)=\cos(\pi t/2)$, $\sigma(t)=\sin(\pi t/2)$ for $t\in[0,1]$, so that $\sigma_{\max}=\sigma(1)=1$. The sampling clocks start at $t_{\mathrm{top}}=0.995$ ($\sigma\approx0.9999$) and $\sigma(t_{\mathrm{eff}})^2$ is clipped at $0.9999$, so the largest noise level actually realized coincides with $\sigma_{\max}=1$ and never exceeds it. No additional scale factor is applied to the schedule. Every method consumes the same exact denoisers $D_{\mathrm{src}}(z,t)$, $D_{\mathrm{tgt}}(z,t)$. There is no learned model, so any difference is attributable to the transport design.

\paragraph{Particles and reference set.}
$P=400$ particles are drawn from the source tube: $60\%$ uniformly along the curve ($s\sim\mathcal{U}[0.02,0.98]$) and $40\%$ concentrated at the source marker ($s=0.80+1.4\,\sigma_{\mathrm{marker}}$ Gaussian). All particles are perturbed by $\sigma_{\mathrm{src}}$ noise. A reference set of $1000$ exact i.i.d.\ target samples serves for the $\mathrm{MMD}^2$ computation.

\paragraph{Methods.}
All methods operate on the same particles with seed $0$.
\begin{itemize}
\item \textbf{h-Flow} ($w=2.0$): reverse diffusion under the VP schedule, sampled from the prior by ancestral sampling with a $16$-step budget, with the Doob h-transform guidance toward the source image folded into the denoiser as a displacement of the Tweedie estimate, restricted by a soft mask whose guidance vanishes inside the edited span (mask width $0.10$ around the source tube). The correspondence with the published algorithm is detailed in the baseline-fidelity paragraph below.
\item \textbf{ChordEdit} ($\gamma=4.0$): open-loop chord field with diffusion clock, $4$ nodes from $t_s=0.75$ to $t_e=0.30$, applying the two-point time-averaged expected paired-difference field scaled by $(\pi/2)\,\sigma(t)\,\Delta t$.
\item \textbf{Ours} (scale $=2.0$): Algorithm~\ref{alg:noise} with exact-model plug-ins. Transport leg: $4$ steps from $t_{\mathrm{start}}=0.50$ to $t_{\mathrm{end}}=0.28$ with $\kappa=0.25$, $\lambda=0.05$, effective time $\sigma(t_{\mathrm{eff}})^2=\sigma(t)^2+\delta\lambda(1-t)$ ($\delta=2.0$, clipped), explicit-kernel variance increment $(4-\delta)\lambda(1-t)=2\lambda(1-t)$ ($\beta=2$), MMSE weight $w_t=\sigma(t_{\mathrm{eff}})^2/(\sigma(t_{\mathrm{eff}})^2+\sigma_0^2)$ with $\sigma_0=0.6$, and the field scaled by $2.0$. Render leg: $8$ PF-ODE steps toward the target from $t_{\mathrm{end}}$, each blending the model update with an anchored branch $z_{\mathrm{anch}}=\alpha(t_n)x_{\mathrm{src}}+\sigma(t_n)\epsilon_0$ (reusing the transport-leg noise $\epsilon_0$), with the mixing weight derived from the blurred displacement-energy field ($\tau=0.6$, $q_0=3.0$, quantile $0.6$, blur $0.03$).
\end{itemize}

\paragraph{Baseline fidelity.}
Our h-Flow implementation follows the published algorithm component by component. h-Flow edits by sampling the h-transformed reverse diffusion from the prior: the score of the target process is augmented by the gradient of the source likelihood restricted to the preserve mask, $\log p(x_{\mathrm{src}}\mid z_t)\propto-\|z_t-\alpha(t)\,x_{\mathrm{src}}\|^2/2\sigma(t)^2$, which under the forward noising kernel is available in closed form. Our realization matches this design exactly: (i) sampling starts from the prior and proceeds by ancestral sampling, the standard discretization of the reverse process used in the reference implementation. (ii) the source-likelihood gradient is folded into the denoiser as a displacement of the Tweedie estimate, $D_{\mathrm{guided}}=D_{\mathrm{tgt}}+w\cdot\mathrm{soft}\cdot\big(\alpha(t)\,x_{\mathrm{src}}-z\big)$, which is the $x_0$-space form of the noise-space guidance of the reference implementation, the two being related by the standard reparameterization $\hat{x}_0=(z-\sigma\hat{\epsilon})/\alpha$, and (iii) the soft mask zeroes the guidance inside the edited span, so that the span is generated purely toward the target, matching the mask-interpolated conditioning of h-Flow. Two behaviors observed in Table~\ref{tab:toy} follow from this design rather than from our realization: sampling from the prior makes trajectories start away from the source, so the detour ratio is large whenever the output remains close to the source, and the guidance toward the source competes with the target score near the mask boundary, which strands a fraction of particles far from the target manifold and depresses $\mathcal{L}_{10}$. Our implementation introduces no additional transport machinery — no anchor field, no re-noising schedule — that could amplify either effect. Our ChordEdit implementation likewise follows its released description: an open-loop chord field with a diffusion clock, applying the two-point time-averaged expected paired-difference field.

\subsection{Metric Definitions}\label{app:toy-def}

Let $x_{\mathrm{in}}$ and $x_{\mathrm{out}}$ denote the initial and final positions of a particle and let $\{x_k\}_{k=0}^{K}$ be its trajectory. The four metrics match those of the main-text table.

\paragraph{Distributional fit.}
\begin{itemize}
\item \textbf{$\mathrm{MMD}^2$}: the unbiased maximum mean discrepancy between the output particles $\{x_{\mathrm{out}}^{(i)}\}_{i=1}^{n}$ and the exact target reference set $\{y_j\}_{j=1}^{m}$ ($m=1000$), with Gaussian kernel $k(a,b)=\exp(-\|a-b\|^2/2b_w^2)$ of bandwidth $b_w=0.25$,
\begin{equation}
\begin{aligned}
    &\frac{1}{n(n-1)}\sum_{i\ne i'}k\big(x_i,x_{i'}\big)+\frac{1}{m(m-1)}\sum_{j\ne j'}k\big(y_j,y_{j'}\big)\\
    &-\frac{2}{nm}\sum_{i,j}k\big(x_i,y_j\big).
\end{aligned}
\end{equation}
\item \textbf{mean $\log p_{\mathrm{tar}}$ ($\mathcal{L}_{\mathrm{mean}}$)}: the mean log-density of the \emph{exact} target distribution at the output particles,
\begin{equation}
\frac{1}{n}\sum_{i=1}^{n}\log p_{\mathrm{tar}}\big(x_{\mathrm{out}}^{(i)}\big).
\end{equation}
\item \textbf{10\% $\log p_{\mathrm{tar}}$ ($\mathcal{L}_{10}$)}: the $10\%$ quantile of the same log-densities. The mean alone can hide mode collapse (a fraction of particles stranded far from the target manifold), with the $10\%$ quantile exposing it. The large gap between the two quantities for h-Flow and ChordEdit in Table~\ref{tab:toy} is the signature of such a stranded fraction, while Ours keeps both quantities high.
\end{itemize}

\paragraph{Transport geometry.}
\begin{itemize}
\item \textbf{detour}: the mean ratio of the total path length to the net displacement,
\begin{equation}
\frac{1}{n}\sum_{i=1}^{n}\frac{\sum_{k=0}^{K-1}\|x_{k+1}^{(i)}-x_k^{(i)}\|}{\max\big(\|x_{\mathrm{out}}^{(i)}-x_{\mathrm{in}}^{(i)}\|,\,10^{-6}\big)}.
\end{equation}
A value of $1$ corresponds to motion along a straight segment. Large values indicate wandering trajectories (h-Flow reaches $35.8$ in Table~\ref{tab:toy}).
\end{itemize}

\section{Experiment Details}
\label{experiment_details}
\subsection{Experiment settings}
We search for the hyperparameters on PIE-Bench. The settings on noise-prediction model SD-Turbo have been shown in details in the paper. We will introduce the hyperparameters based on velocity-prediction models next. They performs similarly in some aspects. On both SD3-medium and SD-3.5 medium backbone, our experiment setting is $n_{\text{steps}}=8$,$t_{\text{start}}=0.95$, $t_{\text{end}}=0.67$, $\lambda=0.03$, $\kappa=0.2$,  $\sigma_0=0.6$, $\text{scale}=2.8$, $q_0=3$, $\tau=0.25$,$q_{\text{quant}}=0.45$, $\text{blur}=3$, $K=6$. This shows robustness among backbones. On Flux.dev-1, which is trained totally different from the Stable Diffusion family backbones, our experiment setting is 
$n_{\text{steps}}=10$,$t_{\text{start}}=0.95$, $t_{\text{end}}=0.85$, $\lambda=0.08$, $\kappa=0.3$,  $\sigma_0=0.5$, $\text{scale}=1.35$, $q_0=3$, $\tau=0.6$,$q_{\text{quant}}=0.8$, $\text{blur}=1$, $K=10$.

We adjust the hyperparameters on different backbones, but remain the hyperparameters same on different benchmarks. The former is due to the different prediction type and fundamental structural difference among different generative models, while the later shows robustness and extension on different types of editing tasks and different style of images across different benchmarks. The hyperparemeters are chosen for a balance between source preservation and prompt adherence. On this training-free task, there is no validation set for PIE-Bench or other benchmarks, and the famous training-free baselines adjust their hyperparameters on the benchmarks, which is different from the logic for training-based tasks. On the other hand, on different backbones, the recommended hyperpameters differ from each other, but more hyperpameters give users more freedom to choose, which provides them with greater autonomy in personalized selection. As a fast image editing method, users can quickly try different combinations of hyperparameters within short times. Code will be
released upon publication.

\subsection{Experiment results}
\begin{figure*}[t]
\centering
\includegraphics[width=1.0\textwidth]{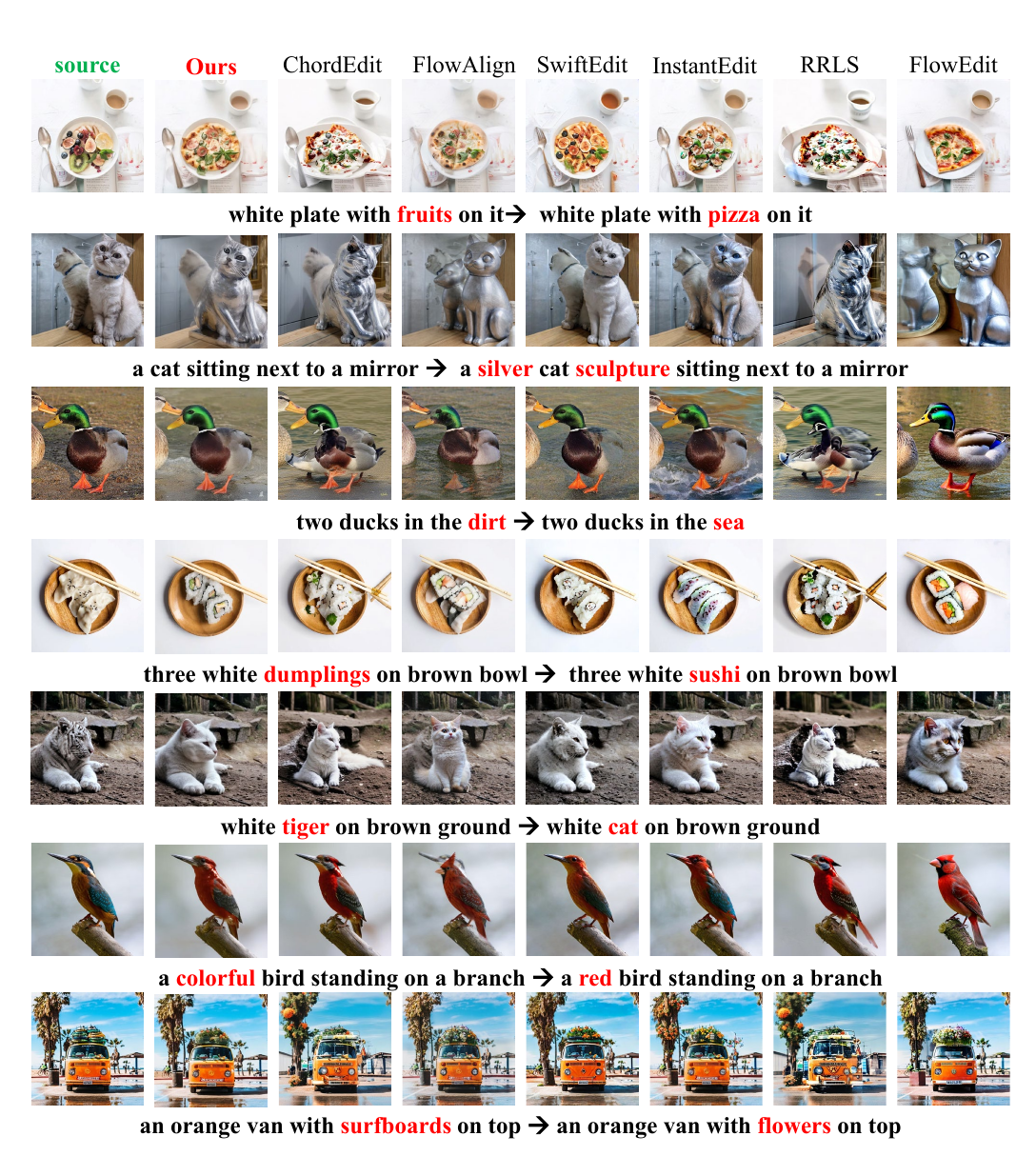}
\caption{Comparisons among different methods. }
\label{fig:contrast2}
\end{figure*}

We provide additional qualitative comparisons in Figure~\ref{fig:contrast2}. These examples further support the quantitative findings in the main paper.

Across a diverse set of editing prompts, our method consistently
produces high-fidelity results that adhere to the
target prompt while maintaining exceptional background
preservation.

As shown in Table~\ref{tab:detail}, our method achieves better results on Structure distance, background preservation and prompt adherence, while sharply reduced the VRAM and runtime consumptions compared with methods that achieves similar results on some aspects. This is due to fewer computational cost, as we don't need to compute the model output at different time levels $t$ and $t-\delta$ like ChordEdit and other improvement methods based on it. We need to point out that these training-free methods, including ours, is weaker than the training-based method SwiftEdit in background preservation, but stronger in prompt adherence. So we only compare our method with other training-free method in few and multi step settings across different backbone.

\begin{table*}[t]
\centering
\small
\caption{Quantitative comparison on PIE-Bench. All experiments are conducted on NVIDIA GeForce RTX 4080 SUPER. SwiftEdit serves as a training-based baseline. Other methods, all training-free, are evaluated under official parameter settings.}
\label{tab:detail}
\begin{tabular}{@{}l|l|c|cccc|cc|cc@{}}
\toprule
Backbone & Method
& \makecell{SD\\$_{\times10^3}\downarrow$}
& PSNR$\uparrow$
& \makecell{MSE\\$_{\times10^3}\downarrow$}
& \makecell{LPIPS\\$_{\times10^3}\downarrow$}
& \makecell{SSIM\\$_{\times10^2}\uparrow$}
& \makecell{CLIP\\-wh.$\uparrow$}
& \makecell{CLIP\\-ed.$\uparrow$}
& \makecell{Runtime\\(s)}
& \makecell{VRAM\\(MiB)} \\
\midrule
\multirow{1}{*}{SwiftBrush-v2}
 & SwiftEdit~\cite{Nguyen2025swiftedit} & 15.12 & 24.21 & 5.41 & 76.38 & 80.82 & 24.48 & 21.54 & 0.66 & 19628 \\
\midrule
\multirow{4}{*}{SD-Turbo}
 & ChordEdit~\cite{lu2026chordedit} & 28.80 & 22.63 & 7.99 & 122.66 & 76.19 & 24.82 & 22.16 & 0.34 & 7070 \\
 & ER-Chord~\cite{li2026erchord} & 28.85 & 22.64 & 7.98 & 122.57 & 76.21 & 24.82 & 22.14 & 0.34 & 7070 \\
 & RRLS~\cite{yi2026rrls} & 28.40 & 22.70 & 7.90 & 122.20 & 76.23 & 24.76 & 22.02 & 0.38 & 7648 \\
 & Ours(n=2) & 19.95 & 24.45 & 5.52 & 82.06 & 81.79 & 25.02 & 22.42 & 0.34 & 6462 \\
\midrule
\multirow{4}{*}{SD-Turbo}
 & TFinv~\cite{wu2026tfinv} & 39.06 & 21.16 & 11.38 & 125.53 & 77.66 & 25.83 & 22.68 & 132.06 & 24500 \\
 & WhereEdit~\cite{hu2026whereedit} & 31.03 & 24.04 & 7.97 & 108.22 & 80.14 & 25.17 & 22.64 & 0.41 & 7076 \\
 & ChordEdit~\cite{lu2026chordedit}(n=3) & 29.64 & 22.54 & 8.15 & 124.46 & 76.05 & 25.08 & 22.40 & 0.41 & 7070 \\
 & Ours(n=3) & 21.58 & 24.08 & 5.98 & 85.74 & 81.39 & 25.28 & 22.64 & 0.41 & 6462 \\
\bottomrule
\end{tabular}%
\end{table*}

Figure~\ref{fig:more_images} covers different editing tasks, including changing colour, changing objects, changing poses, changing materials, adding objects, deleting objects and changing background. It also includes different scenes, including indoors, outdoors, animals and humans. Moreover, both artificial and natural cases are included, showing that our method performs well across tasks, scenes and styles.

\begin{figure*}[t]
\centering
\includegraphics[width=1.0\textwidth]{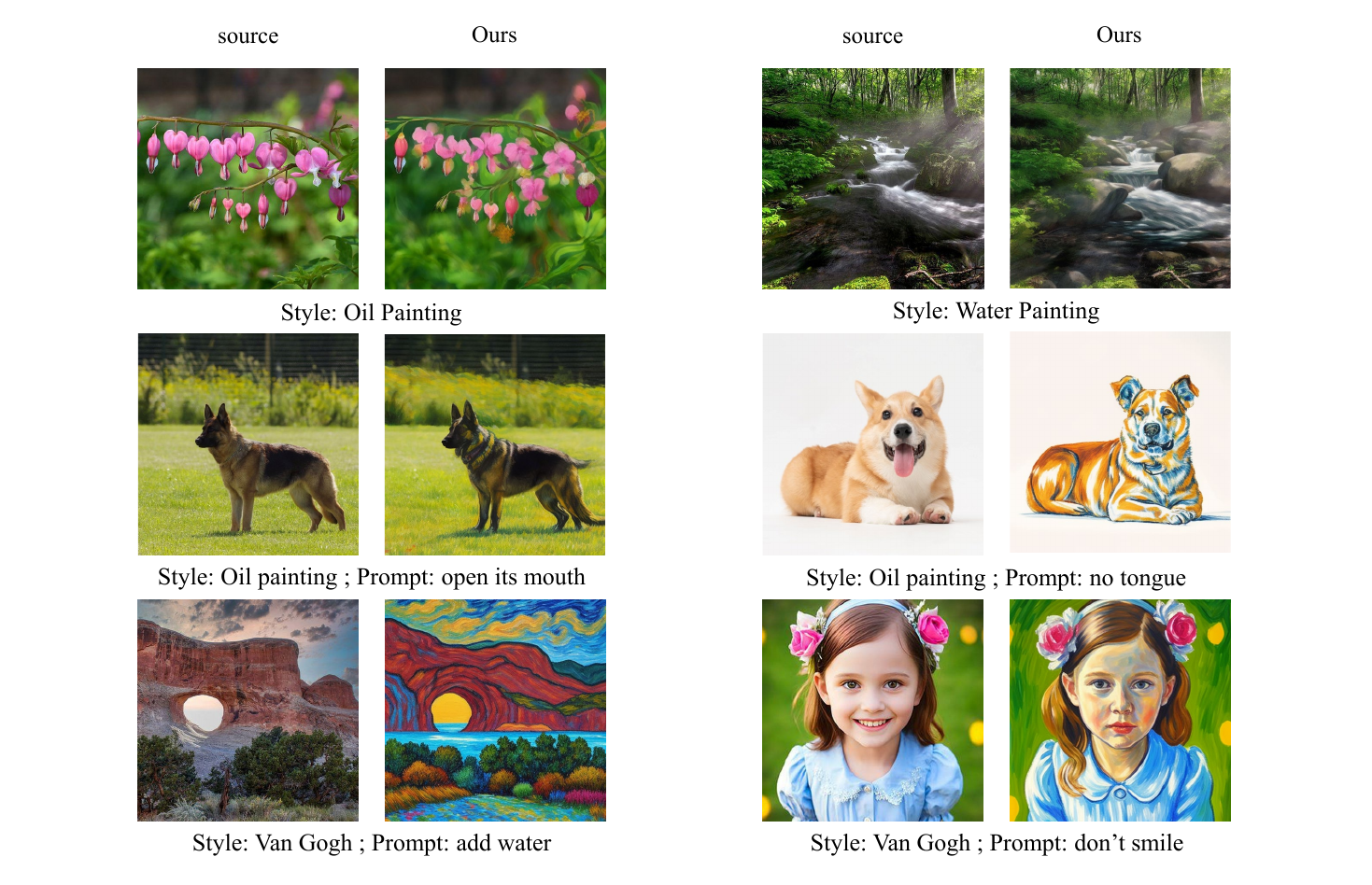}
\caption{\textbf{Style changing examples}. The first row stands for simple style changing tasks, while the second row is for multi-tasks like changing the style while satisfying the prompts. The third row tries more complicated instructions, asking for Van Gogh style while making other changes. Our experiments are based on SD-Turbo. }
\label{fig:style}
\end{figure*}

\begin{figure*}[t]
\centering
\includegraphics[width=1.0\textwidth]{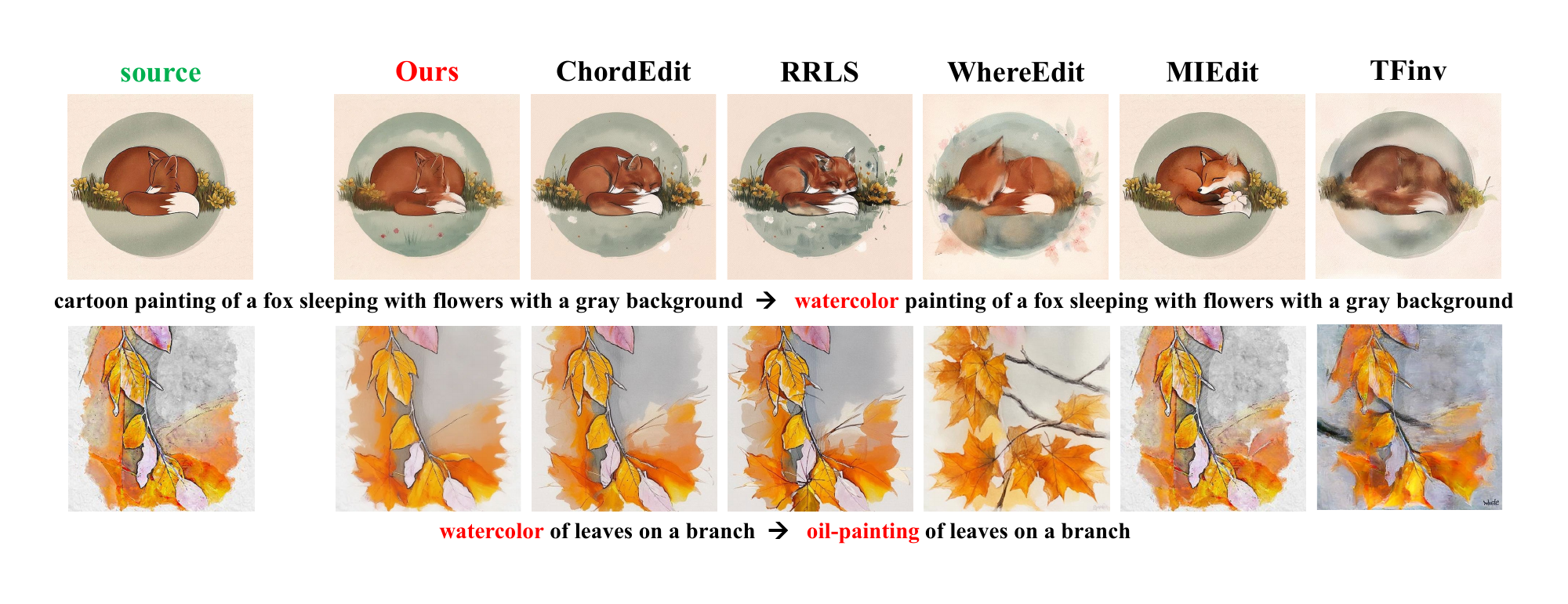}
\caption{\textbf{Style changing comparisons}. We compare different baselines on the task of style changing. All the methods are run on SD-Turbo. It can be shown that our method performs best on both style adherence and source preservation.}
\label{fig:compare_style}
\end{figure*}

We also give examples of style-changing tasks in Figure~\ref{fig:style} and \ref{fig:compare_style}. The figure indicates that both simple style-changing tasks like "converting the picture into oil/waterpainting style" and complicated ones like "converting the picture into Van Gogh style" while changing one thing into another are supported by the distilled simple model Stable-Diffusion Turbo. And this gives strong evidence that our algorithm is effective for both global and local editing tasks.

Table~\ref{tab:transport-only} isolates the contribution of the transport stage by
disabling refinement and running both methods as pure transport. FaithEdit is
better on every metric, indicating that the gains do not come from the refinement
stage: it lowers the structure distance by $18.6\%$ and the MSE by $23.0\%$,
raises PSNR by $1.23$~dB, and improves both CLIP scores, i.e.\ the edited region
follows the target prompt more closely while the unedited region is preserved
better at the same time.

\begin{table*}[ht]
\setlength{\abovecaptionskip}{0.6em}
\centering
\small
\caption{\textbf{Pure transport without refinement.} Both methods are run with the
refinement stage disabled ($K=0$), so the comparison only reflects the transport
field itself. SD/MSE/LPIPS are scaled by $10^3$. \textbf{Better} in bold. The results are consistent with those shown in Figure~\ref{figure_toy}.}
\label{tab:transport-only}
\setlength{\tabcolsep}{5pt}
\begin{tabular}{@{}lccccccc@{}}
\toprule
Method & SD$_{\times10^3}\downarrow$ & PSNR$\uparrow$ & MSE$_{\times10^3}\downarrow$ & LPIPS$_{\times10^3}\downarrow$ & SSIM$\uparrow$ & CLIP-wh.$\uparrow$ & CLIP-ed.$\uparrow$ \\
\midrule
ChordEdit~\cite{lu2026chordedit} & 21.99 & 23.89 & 6.46 & 88.41 & 0.808 & 23.69 & 20.84 \\
\textbf{FaithEdit} & \textbf{17.91} & \textbf{25.12} & \textbf{4.97} & \textbf{78.53} & \textbf{0.819} & \textbf{24.08} & \textbf{21.06} \\
\bottomrule
\end{tabular}
\end{table*}

\subsection{Analysis on computational cost}
We make detailed analysis on computational cost among different "one-step" editing methods. ChordEdit computes $\epsilon_{\theta}(x,T,c)$ on both $c_{\text{src}}$ and $c_{\text{tar}}$ at time $t$ and $t-\delta$ at a time. This gives rise to 4 times of computation. So do ER-Edit. RRLS computes $\epsilon_{\theta}(x,T,c)$ on both $c_{\text{src}}$ and $c_{\text{tar}}$ at time $t$ , $t-\delta$ and $t-2\delta$ at a time. This gives rise to 6 times of computation. WhereEdit additionally performs one AutoMask attention-extraction UNet forward. Our method only computes $\epsilon_{\theta}(x,T,c)$ on both $c_{\text{src}}$ and $c_{\text{tar}}$ at time $t$ in a single step, thus giving us the spare time to compute twice steps in 4 times of computational cost. Apart from time consumption, our method takes smaller VRAM cost as the result of less parallel computing.

\subsection{Experiment on PIE-Bench++}
We also evaluate our method and other methods on PIE-Bench++~\cite{huang2024piebenchpp}, a benchmark contains 700 images, with its prompt different from PIE-Bench. We compare our methods with ChordEdit, and we also test SwiftEdit on it as a training-based reference. We do not adjust the official parameters of ChordEdit, and we use the parameters we recommend in Section~\ref{sec:few-step-exp}, which is swept on PIE-Bench, to see the generalization of our method compared with other backbones. As shown in Table~\ref{tab:piebench++}, our method performs better compared with other training-free baseline and performs better than the training-based SwiftEdit in CLIP-Edited.
\begin{table}[ht]
\centering
\small
\setlength{\tabcolsep}{4pt}
\renewcommand{\arraystretch}{1}
\caption{\textbf{Quantitative comparison on PIE-Bench++}. SwiftEdit uses a training-based editing model SwiftBrush-v2~\cite{Dao2025SwiftBrushV2}. ChordEdit and ours are tested on SD-Turbo~\cite{sauer2024sdturbo}.}
\label{tab:piebench++}
  \begin{tabular}{@{}cccccc@{}}
    \toprule
    Baseline
      & \makecell{SD\\ $_{\times10^3}\downarrow$}
      & PSNR $\uparrow$ 
      & SSIM $_{\times10^2}\uparrow$
      & \makecell{LPIPS\\ $_{\times10^3}\downarrow$}
      & \makecell{CLIP-\\Edit$\uparrow$} \\ \midrule
    \makecell[l]{SwiftEdit~\cite{Nguyen2025swiftedit}}
      & 16.56 & 23.68 & 81.32 & 82.60 & 21.28 \\
    \midrule
    \makecell[l]{ChordEdit~\cite{lu2026chordedit}} 
      & 33.73 & 21.42 & 74.65 & 139.20 & 21.59 \\
    \makecell[l]{Ours} 
      & 23.48 & 23.17 & 80.65 & 94.21 & 21.60 \\
    \bottomrule
  \end{tabular}
\end{table}

\subsection{Experiment on MagicBrush}
\label{app:magicbrush}

To examine whether the advantage of our method persists beyond a
single benchmark, we further evaluate on
MagicBrush\cite{zhang2023magicbrush}
, a large-scale dataset of
manually annotated real-image editing cases. Different from
PIE-Bench, where the target prompt is
generated and the ground truth is synthesized by an editing model,
MagicBrush provides \emph{real} captured images before and after
human-conducted edits: each case consists of a source image, a
ground-truth edited image, a natural-language editing instruction,
and an edit-region mask, covering global changes such as colour and
style as well as local operations such as object addition,
removal, and replacement. 

The two metric groups in Table~\ref{tab:magic_combined} answer the two
requirements of editing separately. The \emph{vs.\ Ground Truth}
block compares the output with the real edited image and thus
measures prompt adherence under a fully supervised reference:
since the ground truth is a real photograph rather than a model
output, this comparison is stricter than prompt-based scores. The
\emph{vs.\ Source} block follows the protocol of
Section~\ref{sec:exp-4}: Structure Distance measures global
structural retention, PSNR/LPIPS/MSE/SSIM are computed within the
unedited region to measure local source preservation, and
CLIP-wh. measures the prompt alignment of the whole output. The
two blocks are complementary: a method can score high on one and
fail on the other, which is exactly the trade-off our method is
designed to avoid.

All methods use the parameter configuration recommended on
PIE-Bench without any re-tuning on MagicBrush: the smoothing
allocation $(\delta,\beta)=(2,2)$, the step scale $c=1.8$, and
the same stage boundaries as in the main experiments. ChordEdit
likewise adopts its official recommended settings. As shown in
Table~\ref{tab:magic_combined}, FaithEdit outperforms ChordEdit on all ten metrics across both blocks, confirming that the
configuration learned on PIE-Bench transfers to unseen editing
types, and that the preservation--adherence advantage of our
method is not an artifact of a particular benchmark.

\begin{table*}[t]
\setlength{\abovecaptionskip}{0.6em}
\centering
\scriptsize
\setlength{\tabcolsep}{2.2pt}
\renewcommand{\arraystretch}{1.05}
\caption{Quantitative comparison on MagicBrush. The left block compares outputs with the ground-truth edited image (prompt adherence). The middle block compares outputs with the source image, with PSNR/LPIPS/MSE/SSIM restricted to the unedited region (source preservation). The right block reports additional metrics. LPIPS/MSE/SD values are $\times10^3$. For the additional metrics, Consistent with the EmuEdit,
we use L1 distance, L2 distance, CLIP image similarity, DINO similarity and CLIP text-image similarity as metrics. All methods use the parameter configuration recommended on PIE-Bench. \textbf{Best} in bold.}
\resizebox{\textwidth}{!}{%
\begin{tabular}{@{}l|cccc|cccccc|ccccc@{}}
\toprule
\multirow{2}{*}{Method} &
\multicolumn{4}{c}{vs.\ Ground Truth} &
\multicolumn{6}{c}{vs.\ Source (unedited region)} &
\multicolumn{5}{c}{Additional metrics} \\
\cmidrule(lr){2-5}\cmidrule(lr){6-11}\cmidrule(lr){12-16}
& PSNR$\uparrow$ & LPIPS↓ & MSE↓ & SSIM↑
& SD↓ & PSNR↑ & LPIPS↓ & MSE↓ & SSIM↑ & CLIP-wh.↑
& L1↓ & L2↓ & CLIP-I↑ & DINO↑ & CLIP-T↑ \\
\midrule
ChordEdit~\cite{lu2026chordedit}
& 13.49 & 430.34 & 69.33 & 0.476
& 31.94 & 21.70 & 110.81 & 9.73 & 0.758 & 24.54
& 0.1740 & 0.0693 & 0.8201 & 0.6509 & 0.2277 \\
WhereEdit~\cite{hu2026whereedit}
& 13.24 & 432.26 & 68.26 & 0.480
& 34.11 & 21.10 & 116.83 & 10.64 & 0.768 & \textbf{24.67}
& 0.1733 & 0.0683 & 0.8121 & 0.5839 & 0.2266 \\
FaithEdit
& \textbf{14.11} & \textbf{395.93} & \textbf{64.68} & \textbf{0.525}
& \textbf{21.16} & \textbf{23.57} & \textbf{76.10} & \textbf{5.97} & \textbf{0.821} & \textbf{24.67}
& \textbf{0.1611} & \textbf{0.0647} & \textbf{0.8409} & \textbf{0.6727} & \textbf{0.2293} \\
\bottomrule
\end{tabular}%
}
\label{tab:magic_combined}
\end{table*}

\section{Ablation Details}
\subsection{Analysis on $\kappa$}
We changed our pull-back strength parameter $\kappa$ from $0$ and $0.5$. Results in Table~\ref{tab:kappa_ablation} show that there exhibits a clear Pareto trade-off between source preservation and prompt adherence, and this gives users sufficient output space to choose from in specific situations.
\begin{table*}
\centering
\small
\caption{Effect of the OU reference strength \(\kappa\) on PIE-Bench. The baseline \(\kappa=0\) degenerates to the no-reference transportation. As \(\kappa\) increases, the source preservation metrics (Struct. Dist., PSNR, LPIPS, SSIM) consistently improve, while the edit fidelity (CLIP-Edit) slightly decreases. We set \(\kappa=0.25\) as the default to strike a balance. The source CLIP similarity is a constant (26.07) across all settings as it only depends on the source image and prompt, thus omitted for clarity.}
\label{tab:kappa_ablation}
\begin{tabular}{lccccccc}
\toprule
Method / \(\kappa\) & Struct. Dist. \(\downarrow\) & PSNR \(\uparrow\) & LPIPS \(\downarrow\) & MSE \(\downarrow\) & SSIM \(\uparrow\) & CLIP-Whole \(\uparrow\) & CLIP-Edit \(\uparrow\) \\
\midrule
\(\kappa = 0\) & 0.0232 & 23.71 & 0.0881 & 6.52e-3 & 0.811 & 25.09 & 22.57 \\
\(\kappa = 0.05\)    & 0.0226 & 23.85 & 0.0871 & 6.32e-3 & 0.812 & 25.08 & 22.55 \\
\(\kappa = 0.10\)    & 0.0220 & 23.99 & 0.0859 & 6.12e-3 & 0.814 & 25.08 & 22.54 \\
\(\kappa = 0.15\)    & 0.0213 & 24.13 & 0.0847 & 5.92e-3 & 0.815 & 25.04 & 22.50 \\
\(\kappa = 0.20\)    & 0.0206 & 24.29 & 0.0834 & 5.72e-3 & 0.816 & 25.04 & 22.50 \\
\(\kappa = 0.25\)    & 0.0199 & 24.45 & 0.0821 & 5.52e-3 & 0.818 & 25.02 & 22.42 \\
\(\kappa = 0.30\)    & 0.0193 & 24.61 & 0.0807 & 5.31e-3 & 0.819 & 24.95 & 22.36 \\
\(\kappa = 0.35\)    & 0.0187 & 24.79 & 0.0793 & 5.11e-3 & 0.821 & 24.92 & 22.31 \\
\(\kappa = 0.40\)    & 0.0183 & 24.97 & 0.0779 & 4.91e-3 & 0.822 & 24.88 & 22.25 \\
\(\kappa = 0.45\)    & 0.0175 & 25.17 & 0.0763 & 4.72e-3 & 0.824 & 24.85 & 22.20 \\
\(\kappa = 0.50\)    & 0.0169 & 25.39 & 0.0748 & 4.53e-3 & 0.825 & 24.78 & 22.07 \\
\bottomrule
\end{tabular}

\end{table*}
The heat-kernel approximation admits two distinct closed-form envelopes on the OU sweep of Table~\ref{tab:val-heat}. First, for the smoothing-kernel \emph{width}---the bridge-conditioned variance, worst case over the elapsed time $s$---the error is quadratic, $\max_s \mathrm{err}(\kappa,s)\approx 8.2\,\kappa^2\%$, with the ratio $\mathrm{err}/\kappa^2$ flat at $0.08$ over the whole grid $\kappa\in[0.05,2]$. A $1\%$ width accuracy therefore admits $\kappa\lesssim 0.35$ (and $\kappa\lesssim 0.78$ at a $5\%$ precision). The deployed $\kappa=0.25$ sits at $0.51\%$, i.e.\ right at the half-percent line. Second, and separately, the drift consumes the Feynman--Kac gradient $\nabla\log\psi_s$, whose error is only first order in $\kappa s$: the direct probe of Section~\ref{app:validation-heat} measures $7.2\%$ at the operating point, with a log--log slope of $0.96$ against $\kappa s$. The naive unconditional variance error likewise grows linearly, $\mathrm{err}\approx\kappa s$, and leaves a $5\%$ band already at $\kappa s=0.048$. The bridge conditioning cancels this linear term for the kernel width but \emph{not} for $\nabla\log\psi_s$. The residual is exactly the $O(\lambda\kappa s)$ term that Proposition~\ref{prop:drift-approx} charges when the correction $A_s$ is omitted, and it is a budgeted, not a vanishing, error
at the operating configuration. The error is insensitive to $\lambda$: over $\lambda\in[0.005,1]$ the variance error is identical to four decimals at every $\kappa s$, so Table~\ref{tab:val-heat} does not bound $\lambda$. The admissible $\lambda$ is instead set by the spectral check of Section~\ref{app:deviation} ($L_1$ transfer-function error $\leq0.63\%$ at $\lambda=0.03$) and by the smoothing scale that the two-stage cascade is meant to realize.

\subsection{Analysis on noise samples}
\begin{figure*}[t]
\centering
\includegraphics[width=1.0\textwidth]{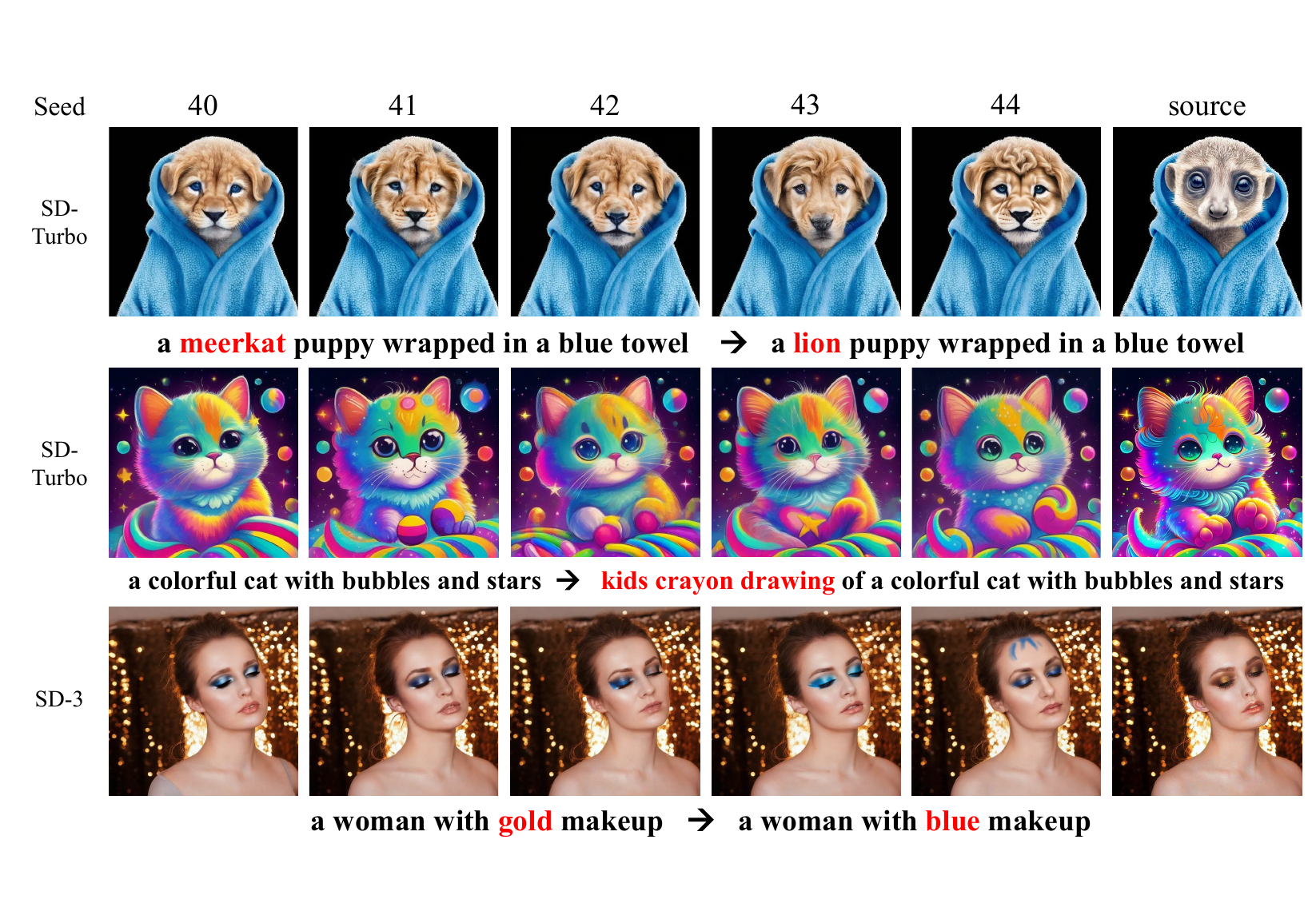}
\caption{\textbf{Ablation on noise samples}. We conduct experiments on noise samples 40 to 44 and keep other parameters fixed as reported in the paper. Results below show that our method achieves similarly well-done but various performances as the noise samples change. The first two are conducted on SD-Turbo, while the third is conducted on SD-3-medium. This shows that our method is robust to seeds regardless of the backbones.}
\label{fig:noise_samples}
\end{figure*}

We change the noise samples from the well-known No.42 seed to seeds ranging from 40 to 44. Results in Figure~\ref{fig:noise_samples} show that our method demonstrates robustness to the seeds. In each situation, our method performs well on both source preservations and prompt adherence, while exhibiting diversity in the outputs as the seed changes.

We also evaluate the performance of our method on PIE-Bench using different seeds. Table~\ref{tab:seed} shows that our algorithm get similar results under different seeds.
\begin{table*}[t]
\setlength{\abovecaptionskip}{1em}
\centering
\small
\caption{Quantitative results on PIE-Bench for FaithEdit under different seeds.}
\label{tab:seed}
\setlength{\tabcolsep}{8pt}
\begin{tabular}{@{}lccccccc@{}}
\toprule
Seed & SD$\downarrow$ & PSNR$\uparrow$ & MSE$\downarrow$ & LPIPS$\downarrow$ & SSIM$\uparrow$ & CLIP-W.$\uparrow$ & CLIP-E.$\uparrow$ \\
\midrule
40 & 0.0200 & 24.38 & 0.0057 & 0.083 & 0.817 & 24.95 & 22.41 \\
41 & 0.0207 & 24.10 & 0.0058 & 0.086 & 0.816 & 24.94 & 22.33 \\
42 & 0.0199 & 24.45 & 0.0055 & 0.082 & 0.818 & 25.02 & 22.42 \\
43 & 0.0205 & 24.19 & 0.0058 & 0.085 & 0.816 & 24.98 & 22.39 \\
44 & 0.0204 & 24.20 & 0.0058 & 0.084 & 0.817 & 24.99 & 22.34 \\
\midrule
Average & 0.0203 & 24.26 & 0.0057 & 0.084 & 0.817 & 24.98 & 22.38 \\
$\pm$ & 0.0004 & 0.17 & 0.0002 & 0.002 & 0.001 & 0.04 & 0.04 \\
\bottomrule
\end{tabular}
\end{table*}

\subsection{Analysis on $\beta$ and $\delta$}
In Section~\ref{sec:proxy}, we proposed two smoothing strategy of the estimated field, including an inner operation of time $t$ and an outer smoothing of Gaussian kernel $\mathcal{G}$ on the editing field. We conduct experiments on the strength of two smoothing strategy $\beta$ and $\delta$, with $\beta+\delta=4$ in mind, and search for a choice. The experiments are conducted on PIE-Bench using SD-Turbo. The results show that the CLIP-Edited maximizes at $\beta=2$, with the PNSR increases slowlier when $\beta$ is getting close to $4$. The Pareto trade-off between LPIPS and CLIP-Edited-Parts also show the same conclusion. Thus we choose $\beta=\delta=2$ for a balance between source preservation and prompt adherence.

\begin{figure}[t]
\centering
\includegraphics[width=0.48\textwidth]{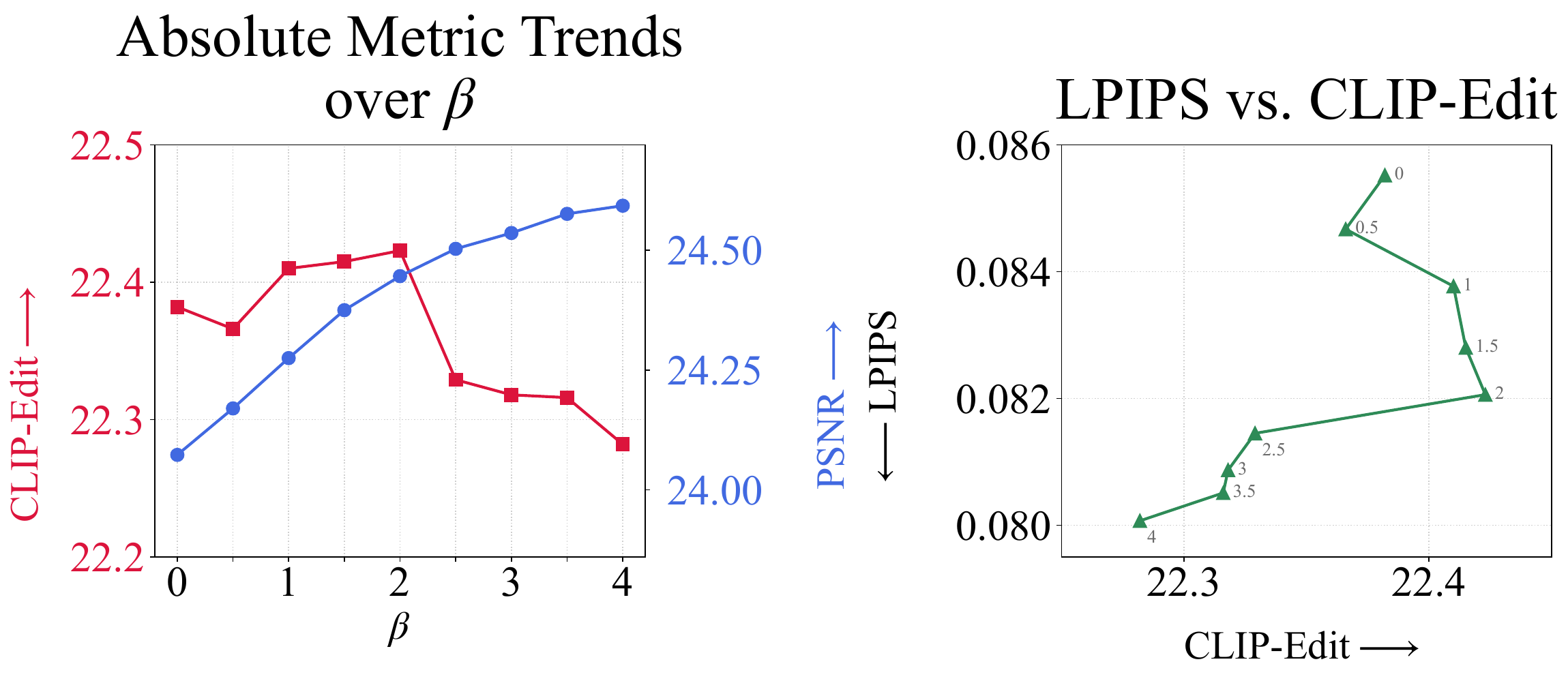}
\caption{\textbf{Analysis on $\beta$ and $\delta$}. We conduct experiments on the strength of two smoothing strategy $\beta$ and $\delta$, with $\beta+\delta=4$. }
\label{fig:beta_curve}
\end{figure}

\subsection{Analysis on $t_{start}$ and $t_{end}$}
\begin{figure*}[t]
\centering
\includegraphics[width=\textwidth]{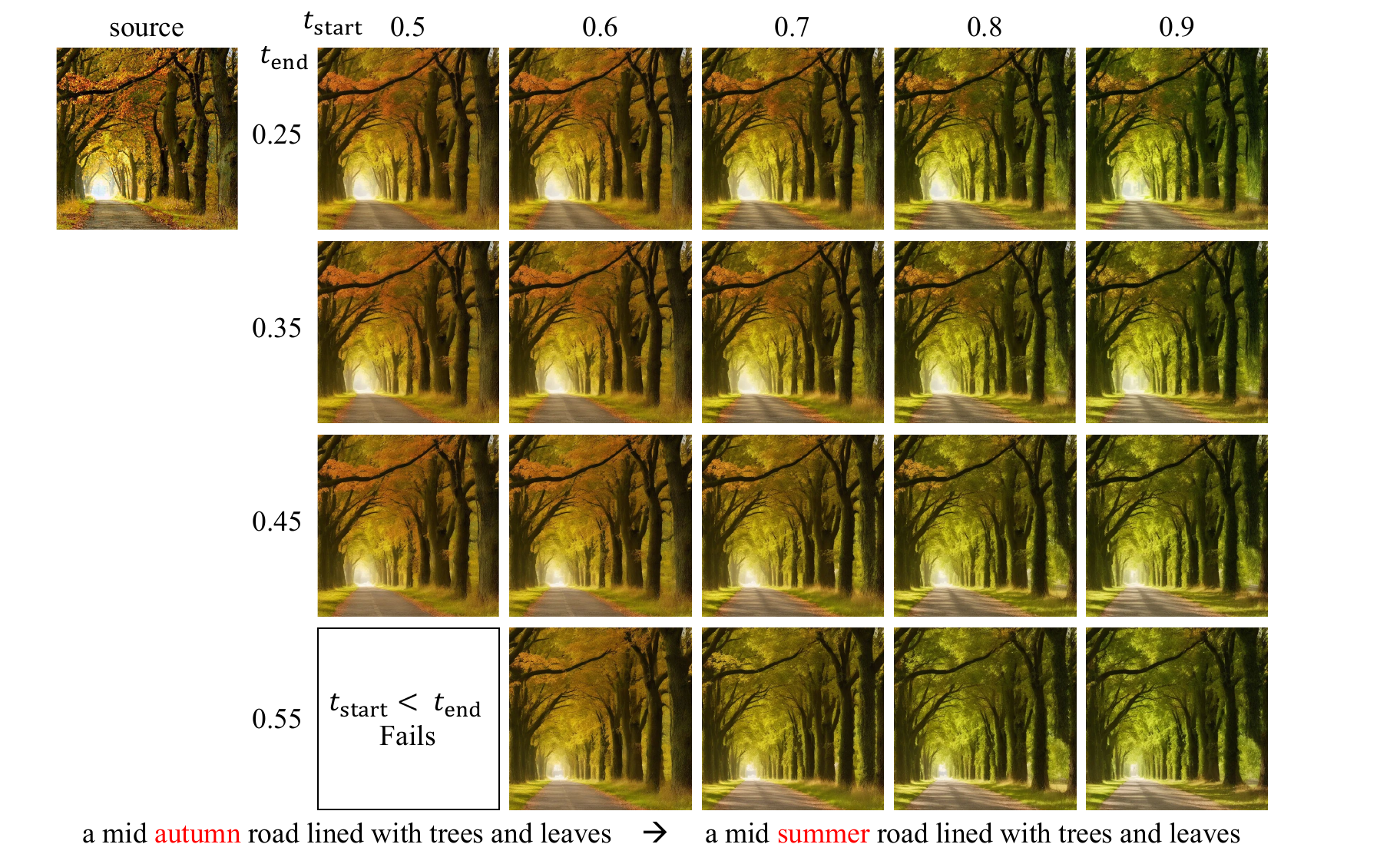}
\caption{\textbf{Ablation on $t_{start}$ and $t_{end}$}. We conduct experiments on $t_{start}$ from 0.5 to 0.9, $t_{end}$ from 0.25 to 0.55 and keep other parameters fixed as reported in the paper. Results below show that there exists a Pareto trade-off between source preservation and prompt adherence.}
\label{fig:start_end}
\end{figure*}

We conduct experiments on $t_{start}$ from 0.5 to 0.9, $t_{end}$ from 0.25 to 0.55 and keep other parameters fixed as reported in the paper. As shown in Figure~\ref{fig:start_end}, for larger $t_{start}$ and $t_{end}$, the prompt adherence increases sharply, as the trees turns from red to green from the upper-left to the bottom-right, while the source preservation decreases, like the shape of trees and shadows changes sharply from the source image.

Thus this proves that our choice for $t_{start}$ and $t_{end}$ meets the balance between source preservation and prompt adherence. We recommend users to choose individually to meet their needs.


\subsection{Analysis on transport steps}
\begin{figure*}[t]
\centering
\includegraphics[width=1.0\textwidth]{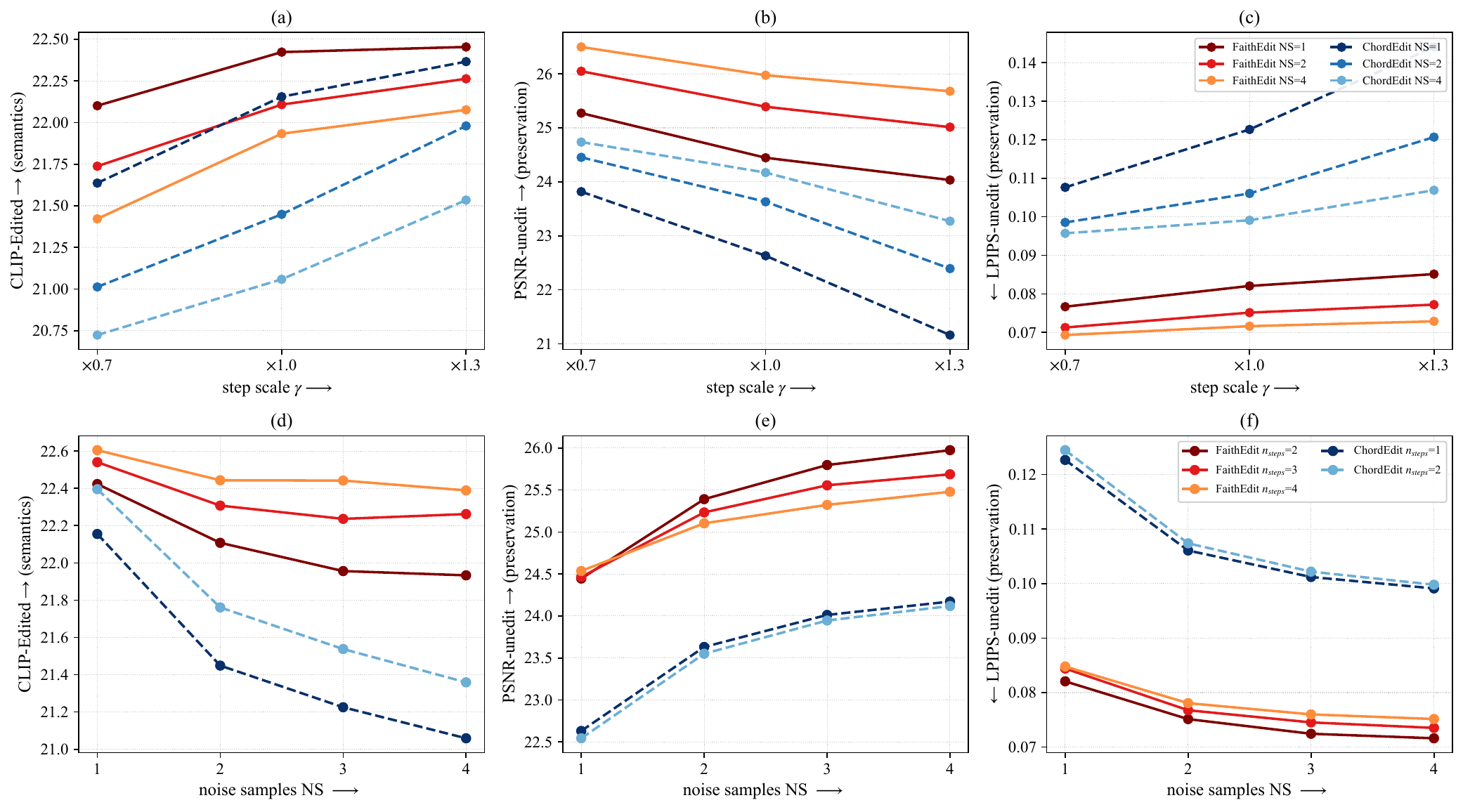}
\caption{\textbf{Analysis on $\gamma$, which stands for step scale,  NS, which stands for noise samples, and $n_{\mathrm{steps}}$, which stands for step number}. We sweep $\gamma$ from 0.7 times to 1.3 times the official step scale, and NS from 1 to 4, to see the results of CLIP, PSNR and LPIPS.}
\label{fig:steps}
\end{figure*}

We sweep $\gamma$ from 0.7 times to 1.3 times the official step scale in ours and ChordEdit, and NS from 1 to 4, to see the results of CLIP, PSNR and LPIPS of the unedited parts. All metrics are evaluated on PIE-Bench using SD-Turbo as the backbone. As shown in Figure~\ref{fig:steps}, our method gets better performances on both source preservation and prompt adherence scores, and remain robust to step scale $\gamma$ and noise samples NS. Compared with FaithEdit, ChordEdit collapses sharply when $\gamma$ and NS changes.

\subsection{Analysis on refinement steps}
\begin{figure*}[t]
\centering
\includegraphics[width=1.0\textwidth]{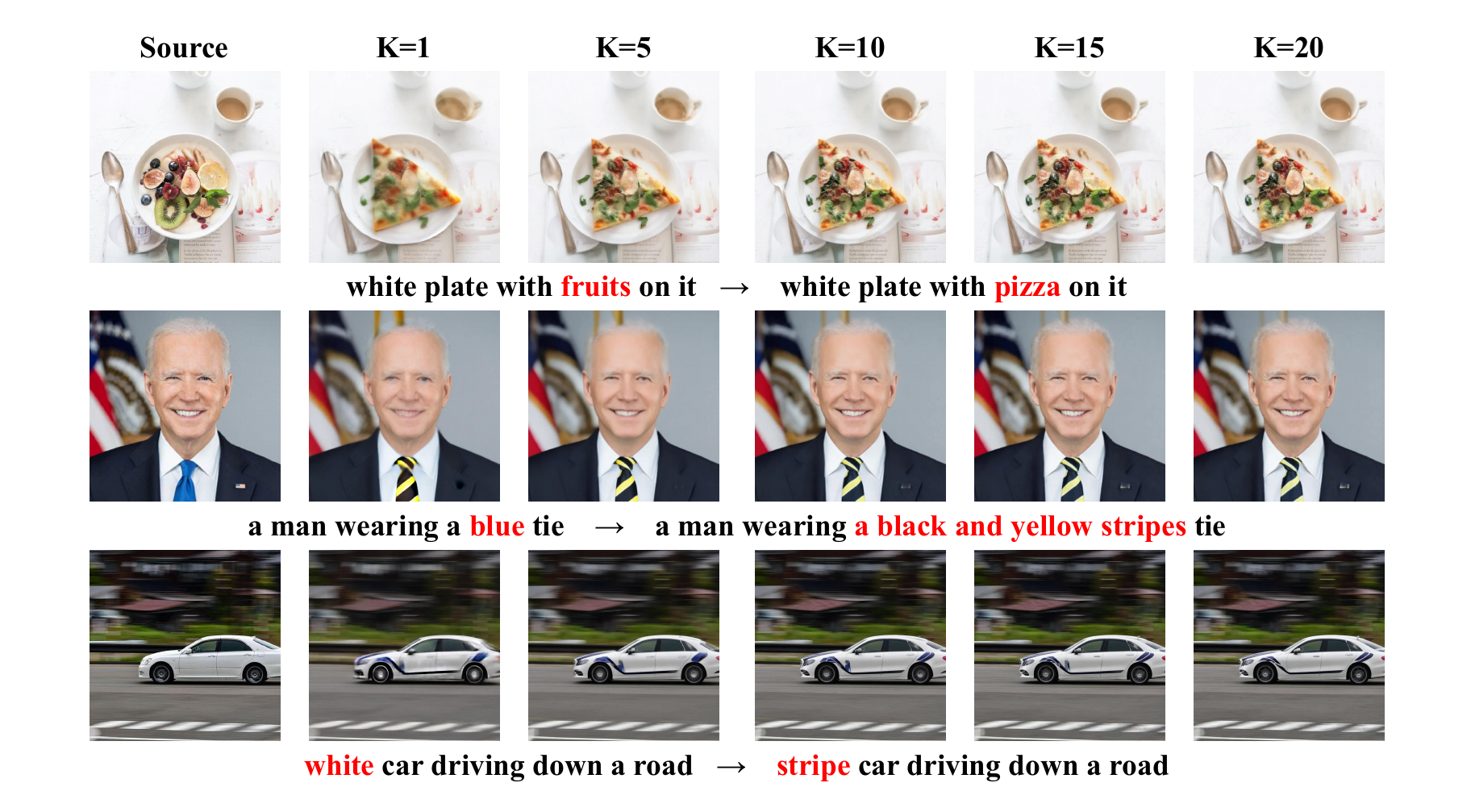}
\caption{\textbf{Analysis on refinement step number $K$}. We demonstrate the results of different refinement steps with the transportation parameters fixed.}
\label{fig:Ksteps}
\end{figure*}

We try different refinement step numbers to find a balance between quality and speed of editing. As shown in Figure~\ref{fig:Ksteps}, with the transport stage fixed, the number of refinement steps have influence on the quality of the overall image. The experiment is conducted on Flux. For insufficient refinement steps such as $K=1$, the result shows that our transport stage has achieved proper prompt adherence while preserving the source structure, and with the increase of refinement step $K$, the sample-level fidelity rises quickly. The result also shows that around 10 steps of refinement step is enough for this backbone. More steps can also slightly increase the overall quality of the image, but this does not deserve the increasing time consumption, thus $K=10$ is recommended for Flux.

\subsection{Analysis of Computation Cost}
In Section~\ref{sec:exp-4}, we proposed a type of method to compute NFE. It is computed as batched forward-pass count across different baselines. Here we describe another way of computing NFE different from that in Table~\ref{tab:multi} to meet another statistical scope, which is also broadly used as a reference. We count the number of denoiser evaluations at the level of branches. When the model is queried under the source condition $c_{\mathrm{src}}$ and the target condition $c_{\mathrm{tar}}$, each condition contributes one evaluation, even if the two queries are concatenated into a single forward pass. The unconditional branch of classifier-free guidance is folded into its conditional prediction and adds nothing. Evaluations repeated inside an optimization loop, a fixed-point iteration or a regularization term are counted one by one, while backward passes, the VAE and the text encoders are excluded, because all methods pay them in essentially the same way. Both methods to compute NFE is reasonable. Some methods only compute the target branch, so their NFE meets, while others differ from those in Table~\ref{tab:multi} for this reason.

This branch-level counting is what makes methods that query both conditions comparable with methods that query only the target. If batched passes were counted as one, a method could keep a live source branch at no reported cost, and an editing scheme that only evaluates $\varepsilon_{\theta}(\cdot, c_{\mathrm{tar}})$ would appear as expensive as one that also evaluates $\varepsilon_{\theta}(\cdot, c_{\mathrm{src}})$ at every step. Under our convention every method is charged by the branches it actually evaluates, so the two families can be placed on the same scale.

We list the NFEs of all methods we experimented with. In the few-step setting of Table~\ref{tab:few} and Table~\ref{tab:detail}, SwiftEdit~\cite{Nguyen2025swiftedit} costs 1 NFE, since its trained inversion assistant is an auxiliary network rather than the denoiser and the editing pass queries the target prompt once. ChordEdit~\cite{lu2026chordedit} and ER-Chord~\cite{li2026erchord} evaluate both conditions at two adjacent time points during transport and follow it with one refinement pass on the target condition, which gives $2\times 2+1=5$ NFEs. RRLS~\cite{yi2026rrls} extends the chord to three time points during transport and also appends one refinement pass on the target condition, giving $2\times 3+1=7$. WhereEdit~\cite{hu2026whereedit} shares the 4 transport evaluations of ChordEdit, and its AutoMask stage issues one attention-extraction query under each of the two conditions, which are batched into a single forward pass and count as 2, while its cleanup stage queries the target condition once more, so it costs 7 in total. TFInv~\cite{wu2026tfinv} is dominated by its inversion stage, the iterative noise alignment performs 600 update steps and every update step queries the denoiser once per inversion timestep, which already exceeds 600 evaluations before editing, and the editing pass packs the source and target queries into one batch and counts as 2. Our few-step configuration runs 2 transport steps with a single refinement step, that is $2\times 2+1=5$ NFEs, and the $n=3$ variant uses $3\times 2+1=7$.

For the multistep setting of Table~\ref{tab:multi}, our method on SD3 and SD3.5~\cite{esser2024sd3} uses 8 transport steps and 6 refinement steps, that is $8\times 2+6=22$ NFEs within 3.71 seconds per image, and on FLUX~\cite{black2024flux1dev} 10 transport steps and 10 refinement steps, in total 30. iRFDS~\cite{yang2025irfds} spends 2801 evaluations in its guidance loop plus 15 on sampling, in total 2816. FlowEdit~\cite{kulikov2025flowedit} keeps both branches alive for 33 steps on SD3 and 24 steps on FLUX, giving 66 and 48. UniEdit-Flow~\cite{jiao2026unieditflow} costs 42, as its inversion stage queries a single branch for 14 steps while its editing stage evaluates both branches for 14 steps. FlowCycle~\cite{wang2026flowcycle} optimizes the transport for 100 epochs, each epoch solving a 33-step ODE on both branches, and spends 33 more on the final sampling, in total 6633. FTEdit~\cite{Xu2025ftedit} uses 3 evaluations per step for 30 fixed-point inversion steps and 2 evaluations per step for 30 editing steps, in total 150. FlowAlign~\cite{flowalign2026} performs 33 editing steps with one extra regularization evaluation per step, giving 66. DirectEdit~\cite{directedit2026} runs 30 inversion steps and 30 editing steps with two branches, in total 90. RF-Inversion~\cite{rout2025rf-inv} inverts and samples for 28 steps each without classifier-free guidance, giving 56. h-Flow~\cite{guo2026hflow} uses 24 steps for partial inversion and 28 for generation, giving 52. All the numbers are taken from the official code and paper.

\section{Verifying the Modeling Assumptions}\label{app:validation}

FaithEdit is built on a small set of assumptions that are convenient for the derivation but not automatically true of a real diffusion model: the OU transition is replaced by a heat kernel, the paired difference is taken as a stand-in of the bridge posterior, the observation proxy $R(t,x)$ is treated as signal plus near-white residual, the shrinkage weight $w_t$ is fixed by a single scalar, the pull-back term is claimed to keep the background still, and the accumulated edit energy is trusted as a mask. Checking these claims through final PSNR numbers alone is impossible, because a working pipeline can compensate for a wrong assumption in many ways. We therefore run six small controlled probes, one per assumption, and report them in this section. Each probe states the claim being tested first, then how the ground truth for the comparison is obtained \emph{without} relying on the pipeline itself, then the measured numbers. Unless stated otherwise, all probes use the pre-trained SD-Turbo backbone in fp32 on PIE-Bench images with the recommended configuration ($\lambda=0.03$, $\beta=2$, $\kappa=0.25$, $t\in[0.7,0.45]$, step scale $1.8$, $n_{\mathrm{steps}}=2$).

\begin{table*}[t]
\centering
\small
\caption{\textbf{Summary of approximation sources
and their empirical validation.}
Each probe evaluates a specific modeling
approximation or implementation component.
The reported evidence should be interpreted
within the scope of the corresponding experiment,
rather than as a universal error guarantee.}
\label{tab:approximation-summary}
\setlength{\tabcolsep}{4pt}
\begin{tabular}{@{}p{0.17\textwidth}
p{0.25\textwidth}
p{0.31\textwidth}
p{0.19\textwidth}@{}}
\toprule
\textbf{Approximation}
&
\textbf{Potential discrepancy}
&
\textbf{Validation and empirical evidence}
&
\textbf{Detailed section}
\\
\midrule

OU-to-heat approximation
&
Replacing the exact OU
semigroup and Feynman--Kac
gradient with their
heat-kernel counterparts
&
Direct evaluation of the
Feynman--Kac gradient error.
The measured error is
$7.2\%$--$12.9\%$ at the
two operating noise levels
for a point-mass terminal
&
Section~\ref{app:validation-heat}
\\
\midrule
Paired denoiser observation
&
Mismatch between the
forward-noising posterior
and the OU bridge posterior;
pretrained denoiser error
&
Directional consistency,
relative magnitude, and
split-half reliability.
The cosine is
$0.81\pm0.11$ at $t=0.70$
and $0.72\pm0.09$ at $t=0.45$
&
Section~\ref{app:validation-bridge}
\\
\midrule
Observation smoothing
&
Suppression of useful
signal together with
high-frequency residuals
&
Spectral analysis of the
observation proxy and
the transfer function
of the smoothing cascade
&
Section~\ref{app:validation-psd}
\\
\midrule
Shrinkage
&
Attenuation of the
estimated editing field
and sensitivity to
the calibrated amplitude
&
Risk-model analysis,
empirical shrinkage
measurements, and
end-to-end fidelity--strength
trade-off
&
Sections~\ref{app:validation-mmse}
and~\ref{app:validation-endtoend}
\\
\midrule
Source pull-back
&
Residual semantic force
and finite-step background
displacement
&
Per-step contraction,
background displacement,
PSNR, and LPIPS
&
Section~\ref{app:validation-bg}
\\
\midrule
Release mask
&
False-positive and
false-negative activations
in the refinement region
&
Mask consistency:
IoU $=0.859$.
Against the benchmark
region: precision $=0.57$,
recall $=0.68$, and
background FPR $=0.167$
&
Section~\ref{app:validation-mask}
\\
\midrule
Source-bridge residual
&
Replacing the converged
source-terminal Doob factor
with the deployed first-iterate
source factor
&
Independent fixed-point
solves; gauge-invariant
consistency check;
four-time residual statistics;
CRN terminal comparison
&
Section~\ref{app:full-error}
\\
\midrule
Combined approximation
&
Interaction among the
estimated drift, score
substitution, and numerical
integration
&
Comparison with the
computable exact bridge.
The total endpoint deviation
is $W_2=0.016$,
compared with the full
transport distance $0.292$
&
Section~\ref{app:validation-sb}
\\

\bottomrule
\end{tabular}
\end{table*}

\subsection{Accuracy of the Heat-Kernel Approximation}
\label{app:validation-heat}

\paragraph{Claim.}
The implementation smooths the editing field with a Gaussian of variance $2\lambda s$, where $s$ is the remaining OU horizon. By \eqref{eq:ou-params} and \eqref{eq:expand-sigma}, the exact OU variance is $\Sigma_s=\tfrac{\lambda}{\kappa}(1-e^{-2\kappa s})=2\lambda s\,(1-\kappa s+O((\kappa s)^2))$, so the two agree only to first order in $\kappa s$. This raises two distinct questions that are easy to conflate. \emph{(i)}~Does the Gaussian of width $2\lambda s$ match the variance of the kernel that is convolved with the field? \emph{(ii)}~Is the resulting error in the Feynman--Kac object $\psi_t$ and in the drift $2\lambda\nabla\log\psi_t$ that the sampler actually consumes small? The claim we test is the second, because it is the object the derivation uses. It is not settled by the first: as Theorem~\ref{thm:small-kappa} shows, $\psi_t^{\mathrm{Exact}}=\psi_t^{\mathrm{Heat}}+\kappa A_t(x)+O(\kappa^2(1-t)^2)$ with the correction $A_t$ of \eqref{eq:As-def}, so a first-order error of size $\kappa s$ is expected unless $A_t$ is retained. The probe below confirms this. The bridge-conditioned variance, by contrast, is $O(\kappa^2)$ and stays below $0.6\%$ at the operating point, but it measures only the kernel \emph{width} and does not bound the error of $\psi_t$ or $\nabla\log\psi_t$.

\paragraph{Design.}
All sides of the comparison are closed-form, so the probe carries no Monte-Carlo error: we sweep $(\kappa,\lambda,s)$ on a grid ($\kappa\in[0.05,5]$, $\lambda\in[0.005,1]$, $s\in[0.02,0.96]$, horizon $T=1$) and report three errors.
(a)~The naive unconditional variance error $\lvert\Sigma_s-2\lambda s\rvert/\Sigma_s$.
(b)~The bridge-conditioned variance error, comparing $\Sigma_s\Sigma_{T-s}/\Sigma_T$ for the exact OU bridge against $2\lambda s(T-s)/T$ for its heat-kernel version. This is a genuine but \emph{narrower} statement: it tests the width of the smoothing kernel, not the object the drift consumes.
(c)~The error of the object that actually enters the drift. For a terminal factor $g$, the exact Feynman--Kac gradient obeys the barycentric identity $\nabla_x\log\psi_s=(A_s/\Sigma_s)(\mu^a_{g,s}(x)-m^a_s(x))$ of \eqref{eq:log-fk-chain} and \eqref{eq:ou-params}, with $m^a_s(x)=a+e^{-\kappa s}(x-a)$ and $A_s=e^{-\kappa s}$. The heat-kernel version replaces $m^a_s(x)\to x$ and $\Sigma_s\to2\lambda s$. We evaluate both on an $x$ grid and report the normalized relative $L_2$ error $\lVert\nabla\log\psi^{\mathrm{exact}}-\nabla\log\psi^{\mathrm{heat}}\rVert/\lVert\nabla\log\psi^{\mathrm{heat}}\rVert$ for a point-mass terminal $g=\delta_{y_1}$ (the pure fixed-endpoint case) and for Gaussian terminals of width $0.5$ and $1.0$. Since $\lambda$ is a constant multiplier, the drift $2\lambda\nabla\log\psi$ has the same relative error. For the approximation to be safe, the unconditional error must stay small and the Feynman--Kac gradient error must follow $\kappa s$. The bridge-variance error alone cannot certify either.

\begin{figure*}[h]
\centering
\includegraphics[width=\textwidth]{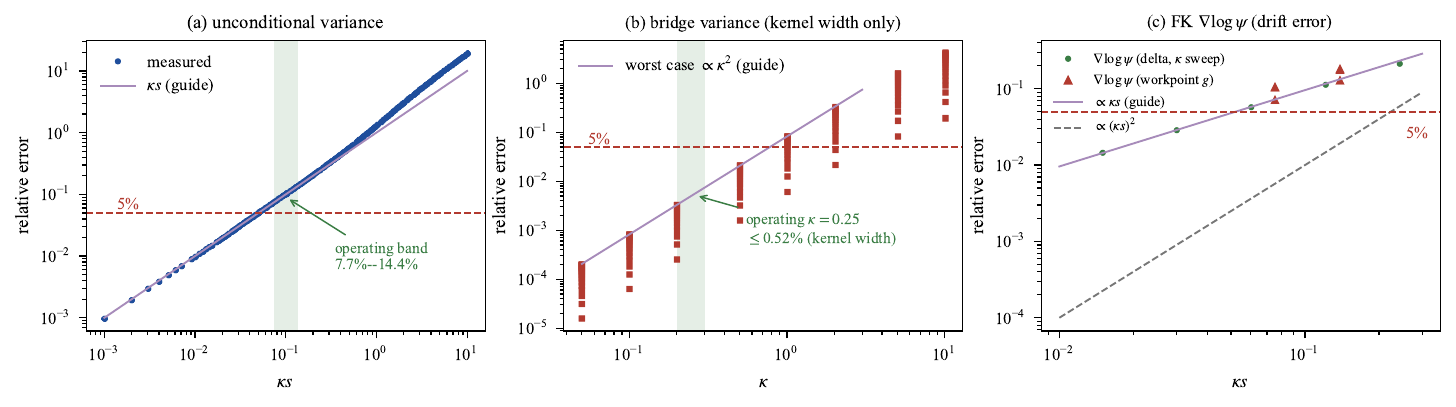}
\caption{\textbf{Error of the heat-kernel approximation over the swept grid.} (a) The unconditional variance error grows linearly in $\kappa s$ (grey guide) and leaves the $5\%$ band already at $\kappa s\approx0.05$. The operating band sits at $7.7\%$--$14.4\%$. (b) The bridge-conditioned variance error scales as $O(\kappa^2)$ (grey guide) and stays below $0.6\%$ in the operating window (green band). This certifies the smoothing-kernel \emph{width} only. (c) The object the drift actually consumes: the direct Feynman--Kac gradient error $\lVert\nabla\log\psi^{\mathrm{exact}}-\nabla\log\psi^{\mathrm{heat}}\rVert/\lVert\nabla\log\psi^{\mathrm{heat}}\rVert$ follows the $\kappa s$ guide (fitted slope $0.96$), not the $(\kappa s)^2$ guide, and exceeds $5\%$ throughout the operating window.}
\label{fig:val-heat}
\end{figure*}

\paragraph{Results.}
Table~\ref{tab:val-heat} lists representative rows and Figure~\ref{fig:val-heat} shows the full sweep. The unconditional error follows the $\kappa s$ guide line to three significant digits and leaves the $5\%$ band already at $\kappa s\approx0.048$. At the operating configuration it measures $7.7\%$ and $14.4\%$.

The bridge-conditioned error at the very same two configurations is $0.44\%$ and $0.52\%$. Over the whole grid its worst case over $s$ follows the envelope $8.2\kappa^2\%$, so it stays below $2\%$ whenever $\kappa\le0.49$ and below $5\%$ whenever $\kappa\le0.78$. This confirms that the \emph{kernel width} is reproduced to second order.

The Feynman--Kac gradient, however, does not inherit this cancellation. For the point-mass terminal it measures $7.2\%$ and $12.9\%$ at the two operating configurations, and $4.9\%$--$9.7\%$ on the remaining grid rows. For Gaussian terminals of width $0.5$ and $1.0$ it reaches $10.3\%$--$10.5\%$ and $17.4\%$--$18.1\%$ at $s=0.30$ and $s=0.55$ respectively. A log--log fit over $\kappa\in[0.05,0.8]$ gives a slope of $0.96$ against $\kappa s$, i.e.\ the error is first order with coefficient $\approx0.96$, roughly an order of magnitude above what $(\kappa s)^2$ would give at the operating point ($0.075$ vs $0.0056$) and of the same order as the unconditional column. Panel~(c) of Figure~\ref{fig:val-heat} shows this. The $O(\kappa^2)$ bridge guide lies well below the measured points.

\begin{table}[h]
\centering
\small
\caption{\textbf{Heat-kernel approximation error.} The unconditional variance error degrades like $\kappa s$. The bridge-conditioned variance error scales as $\kappa^2$ and stays below $0.6\%$ at the pipeline configuration, but it certifies only the smoothing-kernel \emph{width}. The last column reports the error of the Feynman--Kac gradient $\nabla\log\psi_s$ (point-mass terminal $g=\delta_{y_1}$) that the drift $2\lambda\nabla\log\psi_s$ actually consumes. It is first order in $\kappa s$ and reaches $7.2\%$ and $12.9\%$ at the operating point, with Gaussian terminals of width $0.5$/$1.0$ reaching $10.3\%$--$18.1\%$ (not tabulated). The first two rows are the operating point ($\kappa=0.25$, $t\in[0.7,0.45]$). The remaining rows sample the grid. The errors do not depend on $\lambda$.}
\label{tab:val-heat}
\setlength{\tabcolsep}{3.5pt}
\begin{tabular}{@{}cccccc@{}}
\toprule
\makecell{$\kappa$} & \makecell{$s$} & \makecell{$\kappa s$} & \makecell{err.\\ (uncond.)} & \makecell{err.\\ (bridge var.)} & \makecell{err.\\ (FK $\nabla\log\psi_s$)} \\
\midrule
0.25 & 0.30 & 0.075 & 7.7\%  & 0.44\% & 7.2\% \\
0.25 & 0.55 & 0.138 & 14.4\% & 0.52\% & 12.9\% \\
\midrule
0.1  & 0.51 & 0.051 & 5.2\%  & 0.08\% & 5.0\% \\
0.2  & 0.51 & 0.102 & 10.3\% & 0.33\% & 9.7\% \\
0.5  & 0.10 & 0.051 & 5.1\%  & 0.75\% & 4.9\% \\
1.0  & 0.06 & 0.061 & 6.2\%  & 1.81\% & 5.8\% \\
5.0  & 0.02 & 0.100 & 10.3\% & 8.13\% & 9.5\% \\
\bottomrule
\end{tabular}
\end{table}

\paragraph{Interpretation.}
The probe separates two statements that are often conflated. The bridge-conditioned variance error is indeed $O(\kappa^2)$ and below $0.6\%$, but it certifies only that a Gaussian of width $2\lambda s$ matches the \emph{kernel width}. It is a statement about the free two-endpoint posterior, not about the Feynman--Kac object $\psi_t$ or its gradient. The object the drift $2\lambda\nabla\log\psi_t$ consumes is the latter, and its error is first order in $\kappa s$: $7.2\%$--$12.9\%$ for a point-mass terminal and up to $18\%$ for broader terminals at the operating configuration. This is exactly the residual that Proposition~\ref{prop:drift-approx} charges as $O(\lambda\kappa s)$ when the correction $A_t$ is dropped, and the ablation's mild sensitivity to $\kappa$ is consistent with it. The heat kernel is therefore a first-order approximation, not a second-order one. It is safe as a budgeted modelling term at the operating configuration, and it can be made second order by retaining the explicit correction $2\lambda\kappa\,\nabla(A_t/\psi_t^{\mathrm{Heat}})$ in the drift. The present implementation does not apply this correction, so we report the approximation as accurate to $O(\kappa s)$, not to $O(\kappa^2)$.


\subsection{Empirical Analysis of the Paired Observation Field}
\label{app:validation-bridge}

\paragraph{Objective.}
The barycentric identity characterizes the optimal
bridge correction through a conditional endpoint mean
difference under the OU reference dynamics. FaithEdit
approximates the target-dependent editing information
using the paired denoiser observation $R(t,x)$.
Since the two quantities are defined under different
transition kernels, their equality is not assumed.

We instead examine three empirical properties of the
paired observation field: (i) its directional
consistency with an independently estimated
conditional prediction difference, (ii) its magnitude
and variation across noise levels and editing samples,
and (iii) the effect of input and output smoothing on
the resulting field.

\paragraph{Reference construction.}
We construct an empirical reference using samples
from the pretrained backbone. For each prompt, we
generate $J=256$ samples with DDIM and fit a shrunk
diagonal Gaussian to the resulting latent distribution.
We then combine this fitted distribution with the
backbone's forward noising kernel
\begin{equation}
z_t=\alpha(t)x_0+\sigma(t)\epsilon,
\qquad
\epsilon\sim\mathcal N(0,I),
\end{equation}
whose Gaussian posterior mean can be evaluated
analytically.

The difference between the target-conditioned and
source-conditioned posterior means provides an
independent reference for the conditional prediction
change represented by the paired denoiser field.
This reference is associated with the pretrained
backbone's forward noising process. It is not the
conditional endpoint mean difference of the OU
Schr\"odinger bridge.

To reduce Monte-Carlo variation in the reference
construction, the two prompt conditions share the
same initial random seeds. We also use split-half
estimates to assess the reliability of the reference.

\paragraph{Evaluation protocol.}
We evaluate the paired observation at three levels:
\begin{enumerate}
\item The reference-level observation uses $M=256$
paired noise samples at the original timestep.
\item The finite-query observation uses $M=16$
paired noise samples at the original timestep.
\item The effective-time observation uses $M=16$
paired noise samples at $t_{\mathrm{eff}}$, matching
the query configuration used by the pipeline.
\end{enumerate}

For each level, we measure the cosine similarity
between the observation field and the empirical
conditional prediction difference, their norm ratio,
and the variability across editing samples.
We additionally evaluate the field after the
smoothing operations used by FaithEdit.

These measurements characterize the information
preserved by the paired observation and the effect
of the practical query configuration. They do not
constitute a direct estimate of the error between
the observation field and the exact OU bridge drift.

\paragraph{Results.}
Table~\ref{tab:val-bridge} reports the directional
similarity and relative magnitude of the paired
observation at three noise levels. The split-half
reliability of the empirical reference is $0.78$.
The measured cosine similarity is
$0.91\pm0.05$, $0.81\pm0.11$, and $0.72\pm0.09$
at $t=0.90$, $0.70$, and $0.45$, respectively.
The corresponding split-half disattenuated values
are $0.93\pm0.04$, $0.84\pm0.10$, and $0.74\pm0.12$.

The norm ratio varies with the noise level, taking
values of $1.72\pm0.41$, $0.98\pm0.46$, and
$0.49\pm0.30$, respectively. Thus, the paired
observation preserves substantial directional
information across the evaluated noise levels,
while its relative magnitude is strongly
time-dependent. In particular, the magnitude is
closest to the empirical reference at $t=0.70$,
which lies within the transport window used by
the default configuration.

At $t=0.45$, the observation has a smaller norm
relative to the empirical reference. This indicates
that the paired prediction difference becomes a
more conservative estimate of the conditional
prediction change at this noise level. The
variation across samples also shows that the
quality of the observation depends on the editing
instance.

The results support the use of the paired denoiser
difference as an informative observation field
under the tested backbone and configurations.
They do not establish a universal scalar calibration
or a pointwise approximation guarantee for the
OU bridge correction.

\begin{table*}[h]
\centering
\small
\caption{\textbf{Directional and magnitude analysis of the
paired observation field.} The empirical reference is
constructed from the pretrained backbone's forward
noising process. The cosine measures directional
consistency, while the norm ratio measures relative
magnitude.}
\label{tab:val-bridge}
\setlength{\tabcolsep}{5pt}
\begin{tabular}{@{}cccc@{}}
\toprule
$t$
& Cosine similarity
& Disattenuated cosine
& Norm ratio\\
\midrule
0.90
& $0.91\pm0.05$
& $0.93\pm0.04$
& $1.72\pm0.41$\\
0.70
& $0.81\pm0.11$
& $0.84\pm0.10$
& $0.98\pm0.46$\\
0.45
& $0.72\pm0.09$
& $0.74\pm0.12$
& $0.49\pm0.30$\\
\bottomrule
\end{tabular}
\end{table*}

\paragraph{Effect of the smoothing operations.}
We further compare the raw paired observation with
the field obtained after the two-stage smoothing
cascade. The purpose is to examine whether smoothing
removes unstable high-frequency components while
retaining the dominant directional information.

The results show that the smoothing operations
preserve the principal directional structure of
the paired observation under the recommended
configuration. This supports their use as a
regularization mechanism for the estimated editing
field. The detailed spectral measurements are
reported in Appendix~\ref{app:validation-psd}.


\subsection{Spectral Structure of the Observation Proxy}
\label{app:validation-psd}

\paragraph{Objective.}
The paired denoiser observation may contain both
task-relevant editing information and prediction
variations that are less useful for the transport.
The smoothing operations in FaithEdit are designed
to suppress unstable high-frequency components
while retaining the dominant editing structure.

We empirically examine the spectral characteristics
of the observation field and its residual component.
The purpose is to assess whether the observed
frequency structure is consistent with the proposed
smoothing strategy.

\paragraph{Design.}
We conduct the analysis on 16 PIE samples at
$t\in\{0.70,0.55,0.45\}$, using $M=256$ shared
noise samples to estimate the paired observation.

For each sample and timestep, we decompose the
observation into a reference editing component
$\mathcal S$ and a residual component $\mathcal R$,
using the same decomposition procedure as in the
original implementation. We then measure:
(i) the absolute cosine similarity between the two
components, (ii) the log-PSD slope of the editing
component, (iii) the spectral flatness of the
residual, and (iv) the difference between the
realized smoothing response and an oracle Wiener
filter constructed from the empirical spectra.

The oracle Wiener filter is used as a frequency-domain
reference. It is not assumed to be exactly realized
by the Gaussian smoothing cascade.

\paragraph{Results.}
Table~\ref{tab:val-psd} summarizes the measurements.
The mean absolute cosine similarity between the
editing component and the residual ranges from
$0.005$ to $0.008$ across the three timesteps.
The estimated signal PSD slopes range from
$-1.22$ to $-1.42$, indicating a stronger
concentration of editing energy at lower
frequencies.

The residual spectral flatness decreases from
$1.03$ at $t=0.70$ to $0.40$ at $t=0.45$.
This indicates that the residual is not uniformly
white across the operating window. In particular,
the residual retains structured frequency content
at the beginning of the transport window.

The realized smoothing cascade has a correlation
of $0.574$--$0.723$ with the empirical Wiener
response. Its low-frequency $L^1$ error ranges
from $0.35\%$ to $0.63\%$. These results indicate
that the proposed cascade captures part of the
frequency-selective behavior of the empirical
Wiener reference in the low-frequency range.
The agreement is weaker when the entire
frequency response is considered.

\begin{table*}[h]
\centering
\small
\caption{\textbf{Spectral statistics of the paired
observation field.} The measurements are averaged
over 16 PIE samples with $M=256$ shared noise
samples. The final two columns compare the
realized smoothing response with the empirical
Wiener reference.}
\label{tab:val-psd}
\setlength{\tabcolsep}{5pt}
\begin{tabular}{@{}cccccc@{}}
\toprule
$t$
& $|\cos(\mathcal S,\mathcal R)|$
& Signal slope
& Residual flatness
& Correlation
& Low-frequency $L^1$ error\\
\midrule
0.70 & 0.005 & $-1.42$ & 1.03 & 0.574 & 0.35\%\\
0.55 & 0.008 & $-1.31$ & 0.59 & 0.647 & 0.52\%\\
0.45 & 0.006 & $-1.22$ & 0.40 & 0.723 & 0.63\%\\
\bottomrule
\end{tabular}
\end{table*}

\paragraph{Interpretation.}
The measurements reveal two characteristics of
the paired observation. First, its dominant
editing component exhibits a low-frequency
tendency. Second, the residual has a
timestep-dependent spectral structure and
cannot be regarded as uniformly white noise.

The smoothing cascade is therefore motivated
by the observed spectral behavior of the
observation field. It attenuates high-frequency
variations while preserving much of the
low-frequency editing information.

The comparison with the empirical Wiener
reference provides additional evidence that
the chosen smoothing configuration is
reasonable in the low-frequency range.
However, the Gaussian cascade remains a
practical fixed filter rather than an exact
realization of the frequency-dependent
Wiener optimum.

\subsection{Empirical Analysis of the Shrinkage Weight}
\label{app:validation-mmse}

\paragraph{Objective.}
We study the behavior of the schedule-dependent
shrinkage weight and the role of the hyperparameter
$\sigma_0$. Since the actual
editing signal and residual need not follow the
assumed Gaussian statistics exactly, we evaluate
its effectiveness through empirical comparisons
and end-to-end fidelity--strength trade-offs.

\paragraph{Design.}
We reuse the exact paired differences of the previous probe and evaluate two policies for the error level on the same footing: the plug-in gain $\sigma_{\eff}^2(t)/(\sigma_{\eff}^2(t)+\operatorname{var}(\mathcal{R}))$, which ties the error level to the schedule, and the paper weight $a^{*}$ with the fixed operating $\sigma_0=0.6$. Since the realized loss $(1-a)^2\operatorname{var}(\mathcal{S})+a^2\operatorname{var}(\mathcal{R})$ is exactly the main-text expression evaluated with realized moments, ranking the two gains by it requires no downstream run.

\begin{figure}[h]
\centering
\includegraphics[width=0.48\textwidth]{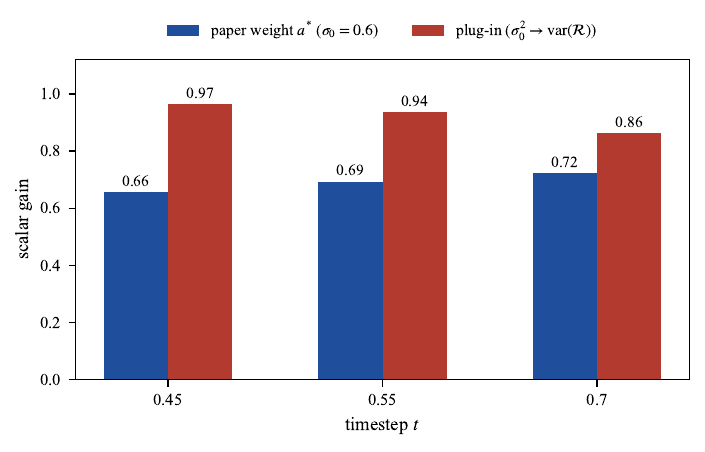}
\caption{\textbf{Comparison of error-level policies.} The plug-in gain (red) tracks the schedule and stays near $0.9$, close to no shrinkage at all, while the paper weight $a^{*}$ (blue) holds a constant middle position across the operating window.}
\label{fig:val-mmse}
\end{figure}

\paragraph{Results.}
Table~\ref{tab:val-gains} and Figure~\ref{fig:val-mmse} report the two gains. The realized ranking is unambiguous: the plug-in gain sits at $0.86$--$0.96$, i.e., almost no shrinkage at late $t$ where the residual is most structured, and incurs $1.4$--$2.0$ times the realized MSE of $a^{*}$; $a^{*}$ itself moves by less than $0.07$ across the window while $\sigma_{\eff}^2(t)$ varies by $36\%$. The choice of the operating value of $\sigma_0$ is examined empirically in the main-text ablation, and its end-to-end effect is certified by the contraction check of the probe below.

\begin{table}[h]
\centering
\small
\caption{\textbf{Two error-level policies at matched timesteps} (16 PIE samples, $M{=}256$ shared noises, mean over samples). 'MSE ratio' is the realized MSE of the plug-in gain relative to $a^{*}$.}
\label{tab:val-gains}
\setlength{\tabcolsep}{6pt}
\begin{tabular}{@{}lccc@{}}
\toprule
$t$ & plug-in & $a^{*}$ ($\sigma_0{=}0.6$) & MSE ratio \\
\midrule
0.70 & 0.863 & 0.722 & 1.4 \\
0.55 & 0.935 & 0.693 & 1.8 \\
0.45 & 0.965 & 0.656 & 2.0 \\
\bottomrule
\end{tabular}
\end{table}

\paragraph{Interpretation.}
The previous spectral probe shows that the
editing component and the residual exhibit
very small absolute cosine similarity under
the tested configurations. This provides
empirical support for approximate
decorrelation, although it does not establish
the exact moment conditions or statistical
independence assumed by the Gaussian estimation
model.

The schedule-tied plug-in is uniformly inferior
to the fixed $\sigma_0$ under the measured
second-moment comparison. This supports the
practical choice of a fixed error-level
hyperparameter and motivates its end-to-end
evaluation.

Section~\ref{app:validation-endtoend} completes the picture from the deployment side: it calibrates the amplitude of $w_t$ on the end-to-end fidelity--strength trade-off, shows why measured moments cannot supply it, and verifies the schedule-derived form across backbones.

\subsubsection{End-to-End Validation of the Shrinkage Weight}
\label{app:validation-endtoend}

\paragraph{Claim.}
The derivation fixes the shape of $w_t$ and leaves one scalar, $\sigma_0$, to
calibration. Three consequences are testable end-to-end. (i) Pricing the weight
by measured moments is not viable: the realized second moment depends on what
is counted as the signal, and admissible definitions disagree by an order of
magnitude, while the realized error level follows the query noise level in
direction but not in proportion. (ii) The operating value $\sigma_0=0.6$ must
place the default amplitude ($\bar w\approx0.69$) in the editing-strength
plateau around the peak of the
fidelity--strength trade-off, and the trade-off must be governed by the
amplitude -- the window-averaged weight -- rather than by the schedule shape.
(iii) Because $\sigma_{\eff}^2(t)$ is schedule-derived, one and the same
$\sigma_0$ must re-target the weight automatically across backbones.

\paragraph{Design.}
Three measurements on PIE-Bench. (i) \emph{Moment sensitivity}: we measure the
per-coordinate second moment of the editing signal under two admissible
definitions: the low-frequency component of the single-step paired field
($M{=}64$ shared noises, full-field decomposition with the pull-back restored)
and the total edit displacement (VAE encodings of $256$ output--source pairs,
the pipeline preprocessing). Then we compare both with the nominal
$\sigma_{\eff}^2(t)$. The full-field probe additionally tracks how the residual
level varies with $t$ over the window. (ii) \emph{Amplitude sweep}: three
weight families -- the paper shape $w_t$, the measured-MMSE schedule (the
realized optimal gains of the full-field probe), and a constant weight -- are
rescaled to the same five window-averaged amplitudes
$\bar w\in\{0.2,0.4,0.6,0.8,1.0\}$ and evaluated on $700$ PIE samples (seed
$42$, full category list). Plotting PSNR on the unedited region against CLIP
similarity on the edited region yields a fidelity--strength curve per family.
(iii) \emph{Cross-backbone transfer}: with the shared $\sigma_0=0.6$, $w_t$ is
evaluated on each backbone's own schedule (SD-Turbo: DDPM; SD3 and FLUX:
rectified flow with shifts $3.0$ and $3.1$) over the shared window
$[0.45,0.70]$.

\begin{figure}[h]
\centering
\includegraphics[width=0.48\textwidth]{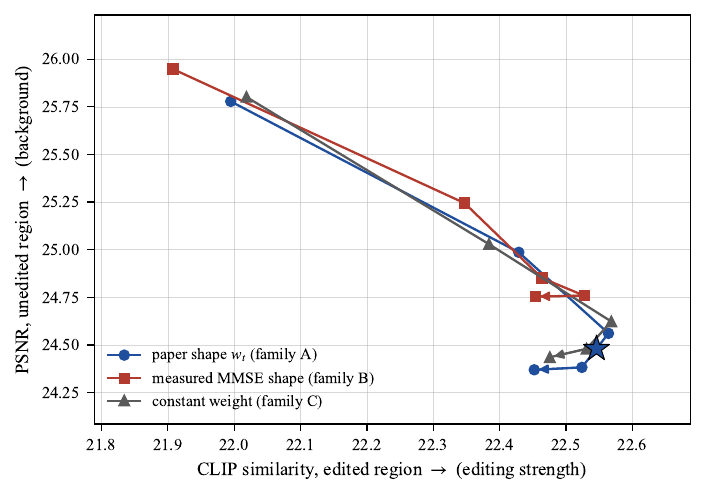}
\caption{\textbf{Fidelity--strength trade-off of three weight families.} Each
curve rescales one schedule shape to the same window-averaged amplitudes
$\bar w\in[0.2,1.0]$ (arrow: increasing $\bar w$). Amplitude moves the
operating point along the trade-off. The three shapes are nearly
indistinguishable. The star marks the paper default ($\sigma_0=0.6$,
$\bar w\approx0.69$), which sits within $0.04$ CLIP of the editing-strength
peak of its family.}
\label{fig:val-pareto}
\end{figure}

\paragraph{Results.}
(i) The two measured definitions differ by an order of magnitude
($\approx\!0.02$ vs $\approx\!0.20$ per coordinate) and neither matches the
nominal $\sigma_{\eff}^2(t)=0.69$--$0.93$. The implied optimal gains range from
$0.09$--$0.37$ to $0.55$--$0.83$ depending on the definition. The full-field
residual level does follow the query noise level in direction: its variance
drops from $0.165$ to $0.041$ per coordinate as $t$ moves from $0.70$ to
$0.45$, but not in proportion ($\operatorname{var}(E)/\sigma_{\eff}^2(t)$
varies by $\approx\!3\times$ over the window), which is precisely why a
schedule-tied gain tracks the wrong quantity. (ii) Figure~\ref{fig:val-pareto}
shows the three trade-off curves. Amplitude moves the operating point by
$+0.6$ CLIP and $-1.5$\,dB PSNR along a curve, while the three families differ
by less than $0.05$ CLIP at their respective peaks: at end-to-end scale the
shape is nearly irrelevant and the amplitude is what matters. The paper shape
peaks at $\bar w=0.6$, and the operating default ($\bar w\approx0.69$ at
$\sigma_0=0.6$) sits within $0.04$ CLIP of that peak. The
measured-MMSE shape needs a $3.3\times$ rescaling to reach its own peak and
still falls $0.03$ CLIP short of the paper peak. The constant weight is
statistically indistinguishable from the paper shape (peak gap $<0.01$ CLIP).
Table~\ref{tab:val-pareto} collects the best-of-family numbers. (iii)
Table~\ref{tab:val-transfer} shows the automatic re-targeting: the same
$\sigma_0=0.6$ yields a window-averaged weight of $0.69$ on SD-Turbo and
$0.65$ on SD3/FLUX, because the flow-matching schedules place less noise in
the shared window. Carrying the SD-Turbo-tuned constant $0.69$ over instead
over-prices the weight by up to $16\%$ at the early end of the window.

\begin{table*}[h]
\centering
\small
\caption{\textbf{Best-of-family on the fidelity--strength trade-off} ($700$
PIE samples, seed $42$; $\bar w$ is the window-averaged weight and $g$ the
rescaling applied to the family). Peaks differ by less than $0.05$ CLIP across
families.}
\label{tab:val-pareto}
\setlength{\tabcolsep}{5pt}
\begin{tabular}{@{}lcccc@{}}
\toprule
family & peak $\bar w$ & gain $g$ & CLIP edit $\uparrow$ & PSNR unedit \\
\midrule
paper shape ($\sigma_0{=}0.6$) & 0.6 & $0.87$ & 22.56 & 24.56 \\
measured-MMSE schedule & 0.8 & 3.3 & 22.53 & 24.76 \\
constant & 0.6 & -- & 22.57 & 24.62 \\
\bottomrule
\end{tabular}
\end{table*}

\begin{table}[h]
\centering
\small
\caption{\textbf{Automatic re-targeting of $w_t$ across backbones} ($\sigma_0=
0.6$ shared. Each row evaluated on the backbone's own noise schedule, shared
window $[0.45,0.70]$).}
\label{tab:val-transfer}
\setlength{\tabcolsep}{6pt}
\begin{tabular}{@{}lccc@{}}
\toprule
backbone & $w_t$ at $0.45$ & $w_t$ at $0.575$ & $w_t$ at $0.70$ \\
\midrule
SD-Turbo (DDPM) & 0.656 & 0.700 & 0.722 \\
SD3 (shift $3.0$) & 0.599 & 0.650 & 0.685 \\
FLUX (shift $3.1$) & 0.603 & 0.653 & 0.687 \\
\bottomrule
\end{tabular}
\end{table}

\paragraph{Interpretation.}
Together with the schedule-tied plug-in of the previous subsection, the picture is complete. The weight cannot be priced by moments under any admissible definition of the signal, since the single-step definition under-prices it by an order of magnitude, and even the most generous one (the accumulated edit displacement) leaves a four-fold gap and an opposite trend across the window, and it does not need to be priced: the trade-off is governed by the
amplitude, which the single calibrated scalar $\sigma_0$ controls, and the schedule-derived form transfers that scalar across backbones for free. The operating $\sigma_0=0.6$ places the default amplitude in the editing-strength plateau of the trade-off. This is the operational content of the MMSE ratio: it fixes a relative error level $\sigma_0^2/\sigma_{\eff}^2(t)\in[0.39,0.52]$ whose amplitude is calibrated once and requires no per-backbone retuning, and whose structure, contraction of the pull-back with the factor $1-h\,w_t\kappa$, is what the background probe below certifies at numerical precision.

\subsection{Background Stability of the Pull-Back Term}
\label{app:validation-bg}

\paragraph{Claim.}
Prop.~\ref{prop:background} predicts that in background regions, where the prompt-dependent energy $\zeta$ is small, the full editing drift reduces to the pure pull-back $-w_t\kappa(x-x_{\mathrm{src}})$, and consequently: (i) the decomposition identity closes at numerical precision. (ii) each step contracts the background displacement by the factor $1-h\,w_t\kappa$, which evaluates to $0.675$ at $t=0.7$ and $0.705$ at $t=0.45$ for the pipeline weights $w_t=0.722$ and $w_t=0.656$. (iii) the accumulated displacement stays below the bound $\delta_{\mathrm{bg}}/(w_{\min}\kappa)$ of \eqref{eq:background-bound}. (iv) removing the pull-back strictly worsens background preservation.

\paragraph{Design.}
We run the full pipeline on 32 PIE samples, two steps ($t=0.7\to0.45$), and record the background displacement $d_k=\|x_k^{\mathrm{bg}}-x_{\mathrm{src}}^{\mathrm{bg}}\|$ before and after every update, once with the pull-back active and once with it removed, all other terms and noises identical. Identity (i) needs no statistical margin: any residual above $\sim10^{-5}$ would indicate a wrong implementation rather than noise. For (ii) the measured contraction factors must match $1-h\,w_t\kappa$ to within a few percent. 
For (iii), using the measured uniform residual
bound $\delta_{\mathrm{bg}}=0.197$ and
$w_{\min}=0.656$, $\kappa=0.25$, the
steady-state bound is
\[
B_\infty=
\frac{\delta_{\mathrm{bg}}}{w_{\min}\kappa}
=1.201.
\]
Since the experiment starts from
$x_0=x_{\mathrm{src}}$ and uses two transport
steps, the corresponding finite-step bound is
\[
B_2=
\frac{\delta_{\mathrm{bg}}}{w_{\min}\kappa}
\left[1-(1-hw_{\min}\kappa)^2\right]
=0.605,
\]
with $h=1.8$. We use this finite-step bound
to evaluate the observed final background
displacement.
 For (iv) any stabilization ratio above $1$ confirms the effect, and we additionally check that it survives into image space as a PSNR gain on the unedited region.

\paragraph{Results.}
Table~\ref{tab:val-bg} collects the aggregate numbers and Table~\ref{tab:val-bg-steps} the per-step trajectory. The decomposition residual is $5.96\times10^{-8}$ per sample ($1.9\times10^{-7}$ at worst), i.e., pure float32 rounding. The measured per-step contraction is $0.675$ and $0.705$, matching the prediction to three digits. The final background displacement is $0.469$ with the pull-back versus $0.615$ without it, a per-sample stabilization ratio of $1.22$ on average. In image space this corresponds to $+0.90$\,dB PSNR and $-0.011$ LPIPS on the unedited region. The mean final background displacement is
$0.469$, compared with the two-step
theoretical bound $B_2=0.605$. The
mean displacement-to-bound ratio is
approximately $0.78$. Re-evaluating the
per-sample ratios using the finite-step
bound gives a mean of approximately
$0.75$ and a standard deviation of
approximately $0.22$, with a maximum
of approximately $0.89$. Thus, all
32 samples remain within the corrected
finite-step bound, although the empirical
safety margin is substantially smaller
than suggested by the previous steady-state
comparison.

\begin{table}[h]
\centering
\small
\caption{\textbf{Background stability under the pull-back} (32 PIE samples, 2 steps, $\kappa{=}0.25$, $h{=}1.8$). The bound $1.20$ of \eqref{eq:background-bound} uses the measured $\bar\zeta=0.197$ and $w_{\min}=0.656$.}
\label{tab:val-bg}
\setlength{\tabcolsep}{5pt}
\begin{tabular}{@{}lcc@{}}
\toprule
Quantity & predicted / bound & measured \\
\midrule
decomposition residual (max) & $0$ (float level) & $1.9\times10^{-7}$ \\
\makecell[l]{contraction,\\ step 1 ($t{=}0.7$)} & 0.675 & 0.675 \\
\makecell[l]{contraction,\\ step 2 ($t{=}0.45$)} & 0.705 & 0.705 \\
\makecell[l]{background displacement,\\ with / without} & --- & 0.469 / 0.615 \\
\makecell[l]{stabilization ratio \\ (per-sample mean) } & $>1$ & 1.22 \\
\makecell[l]{final displacement \\ two-step bound} & $\le1$ & $0.21\pm0.06$ \\
\makecell[l]{PSNR$_{\mathrm{bg}}$,\\ with / without (dB)} & --- & 28.63 / 27.73 \\
\makecell[l]{LPIPS$_{\mathrm{bg}}$,\\ with / without} & --- & 0.121 / 0.132 \\
\bottomrule
\end{tabular}
\end{table}

\begin{table}[h]
\centering
\small
\caption{\textbf{Per-step background trajectory} (means over 32 PIE samples). The measured displacement $d_k=\|x_k^{\mathrm{bg}}-x_{\mathrm{src}}^{\mathrm{bg}}\|$ follows the recursion $d_{k+1}=(1-h\,w_t\kappa)\,d_k+h\,\zeta_k$ to three digits at both steps. Without the pull-back, the second step grows instead of contracting. The last column is the predicted contraction factor $1-h\,w_t\kappa$.}
\label{tab:val-bg-steps}
\setlength{\tabcolsep}{4.5pt}
\begin{tabular}{@{}lccccc@{}}
\toprule
step & $t$ & w/o pull-back & measured & predicted & $1-h\,w_t\kappa$ \\
\midrule
1 & 0.70 & 0.525 & 0.525 & 0.525 & 0.675 \\
2 & 0.45 & 0.615 & 0.469 & 0.469 & 0.705 \\
\bottomrule
\end{tabular}
\end{table}

\paragraph{Interpretation.}
All four predictions hold, and two of them hold at an accuracy that leaves little room for alternative explanations. The decomposition identity closes at float32 precision, so the background dynamics really are the pure pull-back and nothing else. The measured contraction reproduces
$1-h\,w_t\kappa$ to three digits, confirming
that the implemented background update follows
the predicted discrete recursion under the
selected shrinkage weights. This validates
the implementation of the pull-back mechanism,
rather than establishing the statistical
optimality of $w_t$. The bound of Prop.~\ref{prop:background} is conservative by a factor of four to five in practice, which is the desired direction: it certifies safety rather than tightness. The stabilization ratio of $1.22$ in latent space may look modest, but it compounds favorably in image space ($+0.90$\,dB on untouched regions), consistent with the ablation of Table~\ref{tab:ablation} where removing the pull-back costs the most on background metrics.

\subsection{Quality of the Release Mask}
\label{app:validation-mask}

\paragraph{Claim.}

The release mask $m(x)$ is constructed
from the accumulated editing energy
$e=\sum_k|\widetilde v_k|$ and is intended
to identify regions with substantial
editing activity.

It is a data-dependent soft selection
mechanism rather than a calibrated
probabilistic segmentation output. We
therefore evaluate it in terms of its
agreement with the benchmark editing
regions, its precision and recall, and
the false-positive rate on the background.

The threshold is deliberately permissive
to favor recall in the few-step setting.
False-positive activations may cause
unnecessary refinement of background
regions. Although the source-anchored
refinement can mitigate their impact,
such activations are not assumed to be
harmless.

\paragraph{Design.}
On 24 PIE samples we compute both mask definitions per image (latent grid $64^2$ and pixel level $512^2$) and compare them against the ground-truth editing regions provided by PIE-Bench: the IoU between the two definitions, precision and recall of the runtime mask against the ground truth, and the false-positive rate on the ground-truth background. No learned reference is involved, so the expected ranges follow from the construction alone: the two definitions share the same accumulation field up to a monotone map, so their IoU should exceed $0.8$. The permissive threshold should push recall above precision, and the background FPR should stay below $\sim0.25$.

Throughout, the runtime mask is the accumulated edit-energy mask defined
in the main text: the per-step correction magnitudes $\sum_k|\hat{u}_k|$
are averaged over channels, smoothed with the heat kernel
($\sigma=2$ latent pixels), normalized at the $70\%$ quantile, and
sharpened by the Wiener sigmoid ($p=3$). It is applied at the cleanup
stage. The displacement-based variant is a probe-side equivalent used
only as a cross-check of the definition.

\paragraph{Results.}
The two mask definitions agree at IoU $0.859$, so their interchangeable use in the implementation is justified empirically. Against the ground truth, the runtime mask reaches recall $0.68$ and precision $0.57$, with a background FPR of $0.167$. See Table~\ref{tab:val-mask}.

\begin{table}[h]
\centering
\small
\caption{\textbf{Release mask quality on PIE-Bench} (24 samples). The first row compares the two mask definitions (accumulated edit energy vs.\ final displacement). The remaining rows compare the runtime mask against the PIE ground-truth editing region.}
\label{tab:val-mask}
\setlength{\tabcolsep}{6pt}
\begin{tabular}{@{}lc@{}}
\toprule
Metric & value \\
\midrule
IoU (energy mask, displacement mask) & 0.859 \\
precision (vs.\ GT) & 0.57 \\
recall (vs.\ GT) & 0.68 \\
background FPR & 0.167 \\
\bottomrule
\end{tabular}
\end{table}

\paragraph{Interpretation.}
The numbers match the construction intent. Recall dominates precision ($0.68$ vs.\ $0.57$), which is what the permissive quantile threshold is for: the mask is meant to err on the side of refining, and the anchor makes that error cheap. The background FPR of $0.167$ would be high for a segmentation output, but here a background pixel caught by the mask is still pulled toward $x_{\mathrm{src}}$ by the same pull-back term verified in the previous probe. The high agreement between the two definitions closes a potential consistency worry: whichever path builds the mask, the refined region is essentially the same. We need to point out that the precision of our mask is tied with our few step settings, which is difficult for other mask built methods with extremely high precision. The results have shown that our method to build mask has performed well in few step settings.

\paragraph{Interpretation.}

The measured results are consistent with
the intended high-recall design of the
release mask. Its recall of $0.68$ exceeds
its precision of $0.57$, indicating that
the permissive threshold captures a
substantial portion of the benchmark
editing regions while also activating
some background locations. The background false-positive rate of
$0.167$ shows that the mask is not a
high-precision segmentation output.
Similarly, the IoU of $0.859$ between
the energy-based and displacement-based
definitions demonstrates consistency
between the two constructions, but does
not establish their agreement with the
ground-truth editing region.

The source-anchored refinement provides
a mechanism for mitigating the effect
of false-positive activations by retaining
a source-directed component in the
refinement update. However, it does not
eliminate their potential influence on
the final image. The measured precision,
recall, and background false-positive
rate should therefore be interpreted
as the empirical operating characteristics
of the proposed few-step release mask. Overall, the mask serves as a practical
high-recall refinement heuristic rather
than a precise semantic segmentation
or a calibrated posterior estimator.
Its effectiveness is evaluated through
the resulting editing and preservation
metrics rather than an assumption of
perfect region identification.

\subsection{Fidelity of the Approximate Bridge Against the Exact Reference}
\label{app:validation-sb}

\paragraph{Claim.}
As stated above, an exact implementation of the Schr\"odinger Bridge on real images is not achievable in a training-free few-step regime, and no training-based precise baseline exists for image editing. The realized field \eqref{eq:vtilde} differs from the exact bridge velocity $v_t^{\star}=u_t^{\star}-\lambda\nabla\log\rho_t^{\star}$ in two structural respects. First, the bridge marginal score $\nabla\log\rho_t^{\star}$, namely the score of the intermediate marginal of the anchored bridge, is replaced by the pretrained target score of \eqref{eq:tweedie-score}, which estimates the score of the target diffusion marginal at the matched noise level $t_{\mathrm{eff}}$ and is not the bridge marginal score. Second, the drift core is realized by the shrunk paired-difference estimator. The stability bound of Corollary~\ref{cor:stability} applies to the realized field as a whole, so both gaps enter its $\varepsilon$, and this subsection instantiates that $\varepsilon$ by measurement on the toy problem of Section~\ref{app:toy-def}, where the exact bridge is computable.

\paragraph{Design.}
On the toy problem the exact densities, scores and denoisers are available on a grid, so the terminal factor $\psi_1^{\star}$ can be obtained by iterating the Sinkhorn map until the terminal tilt error reaches $10^{-5}$. This turns the anchored bridge into a fully specified exact reference. We probe the score substitution directly by comparing the two score terms pointwise along the exact transport trajectory, namely the bridge marginal score $\nabla\log\rho_t^{\star}(x)$ and the target score $\nabla\log\rho^{\mathrm{target}}(x;t_{\mathrm{eff}})$ actually used, reporting their direction cosine and magnitude ratio. We then transport the same $P=400$ source particles with the same two transport steps as the real editing schedule, once under the exact bridge velocity built from the converged factor and once under the realized proxy field, and we compare the transported distributions with $W_2$ and $\mathrm{MMD}^2$. The error is decomposed by replacing one ingredient at a time: the score replacement isolates the field-level error $\Delta_s(x,t)=\lambda\big(\nabla\log\rho^{\mathrm{target}}(x;t_{\mathrm{eff}})-\nabla\log\rho_t^{\star}(x)\big)$ while keeping the drift core unchanged, and the discretization check compares the two-step schedule against a hundred-step integration of the same field.

\paragraph{Results.}
This probe targets the score terms only, a different component from the drift core certified in Table~\ref{tab:val-bridge}, so the two tables answer different questions and their cosine levels are not comparable. The two score terms are moderately aligned in direction, with the cosine rising from $0.37$ to $0.64$ along the transport as the bridge marginal approaches the target law. The pretrained target score has about $0.2$ times the magnitude of the bridge marginal score, a gap that reflects the anchor pull-back dominating the latter. The realized field does not need to reproduce that pull-back through a score estimate, because the OU reference term $-\kappa(x-x_{\mathrm{src}})$ already supplies it explicitly, so the pretrained score only has to carry the target-directed component. What must be bounded is the endpoint effect of the whole assembly. Table~\ref{tab:val-sb} reports the decomposition. The score replacement alone shifts the endpoint distribution by $W_2=0.041$, which is $14\%$ of the full source-to-target transport distance $0.292$, with $\mathrm{MMD}^2=0.0002$. The discretization error is essentially zero, so the two-step schedule loses nothing relative to a fine-grained integration of the same field. The total deviation between the exact bridge transport and the realized algorithm, covering both the score substitution and the drift-core estimator, is $W_2=0.016$ with $\mathrm{MMD}^2\approx0$, which amounts to $5.4\%$ of the full transport distance. The realized transport also matches the exact one in magnitude, with mean displacements of $0.016$ vs.\ $0.019$.

The approximation errors are not necessarily
additive. In particular, the score substitution,
the paired drift-core estimator, and the smoothing
operations may interact and partially compensate
for one another. Therefore, the endpoint deviation
of the complete realized field need not equal or
exceed the deviation induced by any individual
component. We report the component-wise probes
to characterize their individual effects, while
the full-algorithm comparison provides the
empirical measure of the combined approximation.

\begin{table*}[h]
\centering
\small
\caption{\textbf{Error decomposition of the realized transport against the exact Schr\"odinger Bridge} on the toy problem, under the same two transport steps as the real editing schedule. $W_2$ and $\mathrm{MMD}^2$ are computed between the transported particle sets, with the same kernel bandwidth as in Section~\ref{app:toy-setting}. The full source-to-target transport distance is $W_2=0.292$, so the total deviation amounts to $5.4\%$ of the entire edit.}
\label{tab:val-sb}
\setlength{\tabcolsep}{6pt}
\begin{tabular}{@{}lcc@{}}
\toprule
Error source & $W_2\,\downarrow$ & $\mathrm{MMD}^2\,\downarrow$ \\
\midrule
score replacement (pretrained target score in place of bridge marginal score) & 0.041 & 0.0002 \\
discretization (2 steps vs.\ 100 steps of the same field) & 0.002 & $\approx 0$ \\
\midrule
total (exact bridge transport vs.\ realized algorithm) & \textbf{0.016} & $\approx 0$ \\
\bottomrule
\end{tabular}
\end{table*}

\paragraph{Interpretation.}
The stability mechanism of Corollary~\ref{cor:stability} is thus instantiated rather than left abstract. The reading is structural. The bridge marginal score blends an anchor pull-back with a target-directed component, the realized field supplies the pull-back explicitly through the OU reference term and lets the pretrained score carry only the target-directed part, and the endpoint experiment certifies the assembly as a whole at a few percent of the transport distance, with the few-step schedule contributing negligibly. The alignment of the two scores improves as the transport approaches the terminal leg, consistent with the bridge marginal concentrating on the target law. The pretrained score is therefore not asked to be a pointwise estimator of the bridge marginal score. The probe demonstrates close endpoint
agreement between the realized transport
and the exact bridge in the tested toy
configuration. This is an empirical
finite-particle comparison rather than
a uniform approximation guarantee.
The source-terminal residual experiment
in Section~\ref{app:full-error} further
isolates one component of the conditional
drift approximation, allowing its
component-wise magnitude and population
endpoint effect to be assessed separately.

\subsection{Source-Terminal Residual and Its Endpoint Effect}
\label{app:full-error}

\paragraph{Claim.}
The target-bridge drift admits the exact
decomposition
\begin{equation}
\label{eq:source-residual-decomp}
u_{\mathrm{tar}}^*(x\mid a)
=
u_{\mathrm{src}}^{(1)}(x\mid a)
+
D_t^a(x)
+
r_{\mathrm{src}}^{a,\mathrm{dep}}(x),
\end{equation}
where $u_{\mathrm{src}}^{(1)}$ is the deployed
source-conditioned Doob drift constructed
using the first-iterate terminal factor,
$D_t^a=u_{\mathrm{tar}}^*-u_{\mathrm{src}}^*$
is the exact target-directed bridge correction,
and
\begin{equation}
\label{eq:source-residual-definition}
r_{\mathrm{src}}^{a,\mathrm{dep}}(x)
:=
u_{\mathrm{src}}^*(x\mid a)
-
u_{\mathrm{src}}^{(1)}(x\mid a)
\end{equation}
is the residual between the converged
source-terminal bridge and the deployed
first-iterate construction.

The decomposition is an algebraic identity.
The practical question is whether the
source-terminal residual is sufficiently
small in the relevant sense to justify
using the first-iterate source drift.
We therefore evaluate its magnitude,
directional effect, and influence on the
terminal population distribution separately.

More generally, let $\widehat D_t$ denote
the realized target-directed correction.
The drift error admits the exact identity
\begin{equation}
\label{eq:full-drift-error}
\begin{aligned}
\widetilde u_t-u_{\mathrm{tar}}^*
&=
(\widehat D_t-D_t)
-r_{\mathrm{src}}^{\mathrm{dep}}\\
&=:e_{\mathrm{obs},t}
-r_{\mathrm{src}}^{\mathrm{dep}}.
\end{aligned}
\end{equation}
The observation error can be further
decomposed by introducing intermediate
fields corresponding to the finite-query
estimate, denoiser approximation, kernel
substitution, smoothing, and shrinkage.
Such a decomposition is an algebraic
bookkeeping identity; it does not imply
that the individual terms are independent
or that their endpoint effects are additive.

Consequently,
\[
\|\widetilde u_t-u_{\mathrm{tar}}^*\|
\le
\|e_{\mathrm{obs},t}\|
+
\|r_{\mathrm{src}}^{\mathrm{dep}}\|,
\]
whenever the two terms are evaluated
under the same norm and measure.
This conservative bound separates the
two principal sources of drift error,
while their combined effect must be
evaluated using the complete realized
dynamics.

\paragraph{Design.}
We use the two-dimensional curved-tube
problem of Section~\ref{app:toy-details}, where
the source and target densities, reference
transition kernels, and conditional bridge
quantities are available on a numerical grid.

The target-terminal factor $\psi_1^*$
is obtained by independently running the
anchor-averaged Sinkhorn iteration
of \eqref{eq:view-sinkhorn} until convergence.
It converges after $k^*=73$ iterations,
with a terminal KL residual of
$5.2\times10^{-13}$.

The source-terminal factor is not obtained
by reusing the target iteration. Instead,
we independently solve the corresponding
source-terminal fixed-point problem on
the grid using its own mirror iteration.
We then check the consistency of the two
numerical paths through a gauge-invariant
ratio. The resulting spread is
$4.5\times10^{-5}$.
The source-potential increment reaches
approximately $7\times10^{-6}$, where
the iteration enters the numerical
plateau of float64 arithmetic. We report
this plateau separately from the
fixed-point residual and do not interpret
it as an additional convergence guarantee.

For each anchor $a$ and evaluation time,
we compute the converged source-terminal
drift $u_{\mathrm{src}}^*(x\mid a)$ and
the deployed first-iterate Doob drift
$u_{\mathrm{src}}^{(1)}(x\mid a)$.
Their difference gives
$r_{\mathrm{src}}^{a,\mathrm{dep}}(x)$
according to \eqref{eq:source-residual-definition}.
The target-directed component $D_t^a$
is computed independently from the exact
anchor-conditioned bridge quantities in
\eqref{eq:view-paired}. All spatial
derivatives are evaluated on the grid,
with the corresponding analytic mixture
gradient included in the density-score
calculation.

We evaluate four quantities at
$\tau\in\{0.250,0.500,0.750,0.917\}$
using all $400$ source anchors:

(i) the relative residual magnitude
$E_{\mathrm{src}}$

(ii) the RMS residual magnitude
$E_{\mathrm{abs}}$

(iii) the cosine similarity between the
full target drift and the approximation
that omits the residual

(iv) the per-anchor residual norm,
reported as mean and standard deviation.

All reported statistics aggregate over
the complete anchor set at each evaluation
time, rather than selecting an individual
anchor or a single time point.

Finally, we isolate the terminal effect
of the residual through a paired
common-random-number (CRN) experiment.
For every anchor, the two SDEs use the
same diffusion strength, time grid,
particle count, and Brownian increments.
One dynamics includes the residual and
the other omits it. Their terminal
population distributions are compared
using $W_2$. An additional independent-noise
experiment under the same dynamics provides
a finite-sample sampling-floor reference.

The residual-free dynamics is a controlled
comparison model rather than the exact
Schr\"odinger bridge. This experiment
therefore measures the incremental effect
of the residual under matched stochastic
conditions, not an unconditional claim
that the residual-free process is itself
an exact bridge.

\begin{table}[t]
\centering
\small
\caption{\textbf{Independent fixed-point solves}
for the target- and source-terminal systems.
The gauge-invariant spread checks consistency
between the independently computed numerical paths.}
\label{tab:residual-fixedpoint}
\setlength{\tabcolsep}{5pt}
\begin{tabular}{@{}lc@{}}
\toprule
Quantity & Value\\
\midrule
Target Sinkhorn iterations $k^*$ & 73\\
Target terminal KL residual & $5.2\times10^{-13}$\\
Gauge-invariant ratio spread & $4.5\times10^{-5}$\\
Source potential increment at plateau & $\sim 7\times10^{-6}$\\
Arithmetic precision & float64\\
Number of anchors & 400\\
\bottomrule
\end{tabular}
\end{table}

\begin{table*}[t]
\centering
\small
\caption{\textbf{Source-terminal residual measurements}
on the two-dimensional curved-tube toy problem.
All statistics are evaluated over $400$ anchors.
The cosine compares the full target drift with
the approximation omitting the deployment
source-terminal residual.}
\label{tab:source-residual}
\setlength{\tabcolsep}{7pt}
\begin{tabular}{@{}ccccc@{}}
\toprule
$\tau$
&
$E_{\mathrm{src}}$
&
$E_{\mathrm{abs}}$ (RMS)
&
Cosine $\uparrow$
&
$\|r_{\mathrm{src}}\|$ (mean $\pm$ std)
\\
\midrule
0.250 & 0.197 & 0.058 & 0.9931 & $0.049\pm0.032$\\
0.500 & 0.256 & 0.066 & 0.9927 & $0.053\pm0.039$\\
0.750 & 0.234 & 0.071 & 0.9962 & $0.057\pm0.043$\\
0.917 & 0.189 & 0.084 & 0.9983 & $0.070\pm0.046$\\
\bottomrule
\end{tabular}
\end{table*}

\paragraph{Results.}
Table~\ref{tab:source-residual} reports
the component-wise residual measurements.
The relative residual magnitude ranges
from $0.189$ to $0.256$ across the four
evaluation times. Its RMS magnitude
increases from $0.058$ to $0.084$,
while the mean per-anchor residual norm
increases from $0.049$ to $0.070$.

The cosine similarity between the full
target drift and its residual-free
approximation ranges from $0.9927$ to
$0.9983$. Thus, the two fields are
strongly aligned in the tested setting,
although the residual is not identically
zero and the directional discrepancy
remains measurable.

The terminal CRN comparison gives
\[
W_2(\mathrm{with}\ r_{\mathrm{src}},
    \mathrm{without}\ r_{\mathrm{src}})
=0.0767.
\]
The corresponding independent-noise
sampling-floor reference is $0.0744$.
The difference between these two measured
values is $0.0023$, placing the observed
terminal discrepancy at a scale comparable
to the finite-sample baseline.

The mean and standard deviation of the
per-anchor CRN terminal displacement are
$0.048\pm0.082$. This confirms that the
residual can induce nonzero changes at
the individual-trajectory level, even
when its additional effect on the
population terminal distribution is
not clearly resolved beyond the
sampling-floor reference.

\begin{table}[t]
\centering
\small
\caption{\textbf{Terminal population discrepancy}
induced by omitting the source-terminal residual.
The residual-free dynamics is a controlled
comparison model, not an exact bridge.
The independent-noise reference estimates
the finite-sample sampling floor.}
\label{tab:residual-endpoint}
\setlength{\tabcolsep}{5pt}
\begin{tabular}{@{}lc@{}}
\toprule
Quantity & $W_2$\\
\midrule
With vs. without residual (CRN) & 0.0767\\
Independent-noise sampling floor & 0.0744\\
Difference between the two & 0.0023\\
\midrule
Per-anchor CRN terminal displacement
& $0.048\pm0.082$\\
\bottomrule
\end{tabular}
\end{table}

\paragraph{Interpretation.}
The experiment supports a distinction
between component-wise drift error and
population-level endpoint sensitivity.
The source-terminal residual has a
measurable magnitude, amounting to
approximately $19\%$--$26\%$ of the
reference target-directed component
under the reported relative-norm metric.
Nevertheless, the full and residual-free
drift fields remain strongly aligned,
and their terminal population discrepancy
is comparable to the measured sampling
floor under the current experimental
resolution.

These observations support the use of
the first-iterate source-conditioned
Doob drift as a practical approximation
in the tested toy setting. They do not
establish that the residual vanishes,
that the two vector fields are identical,
or that the residual has asymptotically
second-order magnitude.

In particular, the endpoint comparison
does not prove that the residual has
zero effect on the population law:
the measured $W_2$ values are finite-sample
quantities, and the CRN experiment only
isolates the residual under the prescribed
discretization and noise coupling.

Overall, the results show that the
source-terminal residual is a secondary
but nonzero correction in the tested
configuration. Its effect is more visible
at the drift-component level than at
the resolved population endpoint level.
This provides an empirical justification
for the deployed first-iterate construction
without identifying it with the exact
source-terminal Schr\"odinger fixed point.

\section{User Study}\label{app:userstudy}
To complement our quantitative analyses, we conducted a formal user study to assess how the editing results are perceived by human observers. Automated metrics such as PSNR, LPIPS and CLIP similarity quantify preservation and adherence separately, but they do not capture the holistic quality of an edit, nor the balance between the two competing requirements that defines faithful editing in Section~\ref{sec:intro}. The study was therefore designed to assess whether FaithEdit produces edits that are not only semantically accurate, but also perceived as more faithful to the source than competing methods. An example of the evaluation form shown to participants is provided in Figure~\ref{fig:user_study}.

\textbf{Setup.} We recruited 50 participants with diverse backgrounds. Each trial of the web-based interface presents a source image, its source prompt and editing instruction, and four anonymized results labeled A--D, produced by FaithEdit, ChordEdit, WhereEdit and RRLS. All the four methods are based on the same backbone SD-Turbo, and the settings are the same as the official code and paper. The positions of the four results are randomized in every trial to prevent bias. The study covers 10 representative editing cases drawn from PIE-Bench, spanning object replacement, attribute change and background change. For each trial, participants rate every one of the four results on a scale from 1 (poor) to 5 (excellent) under the three questions described below, judging each image independently. Each question thus accumulates 500 ratings per method (50 participants $\times$ 10 cases).

\textbf{Rating questions.} The three questions follow the two requirements of faithful editing and their balance. 

The first measures whether instruction-relevant content is modified precisely as indicated, from 1 (fails completely) to 5 (perfectly achieved).

The second question, \textit{source preservation}, carries the definition of faithfulness, measuring how instruction-irrelevant source information is preserved precisely, including not only regions outside the edit but also global source characteristics unrelated to the instruction. Concretely, when an orange cat is requested to become black, the desired result is the same cat whose pose, expression, texture and gaze remain unchanged, with only the requested attribute modified. Likewise, background content and spatial layout should not be regenerated to satisfy prompts that do not change between source and target. Figure~\ref{fig:methods}(1)\&(2) of the main paper explain this issue. The scale ranges from 1 (heavily altered) to 5 (fully preserved).

The third question considers the naturalness and plausibility of the image, the absence of artifacts or unwanted changes, and how well the edit integrates with the rest of the content, from 1 (very poor) to 5 (excellent).

\begin{figure*}[t]
\centering
\includegraphics[width=1.0\textwidth]{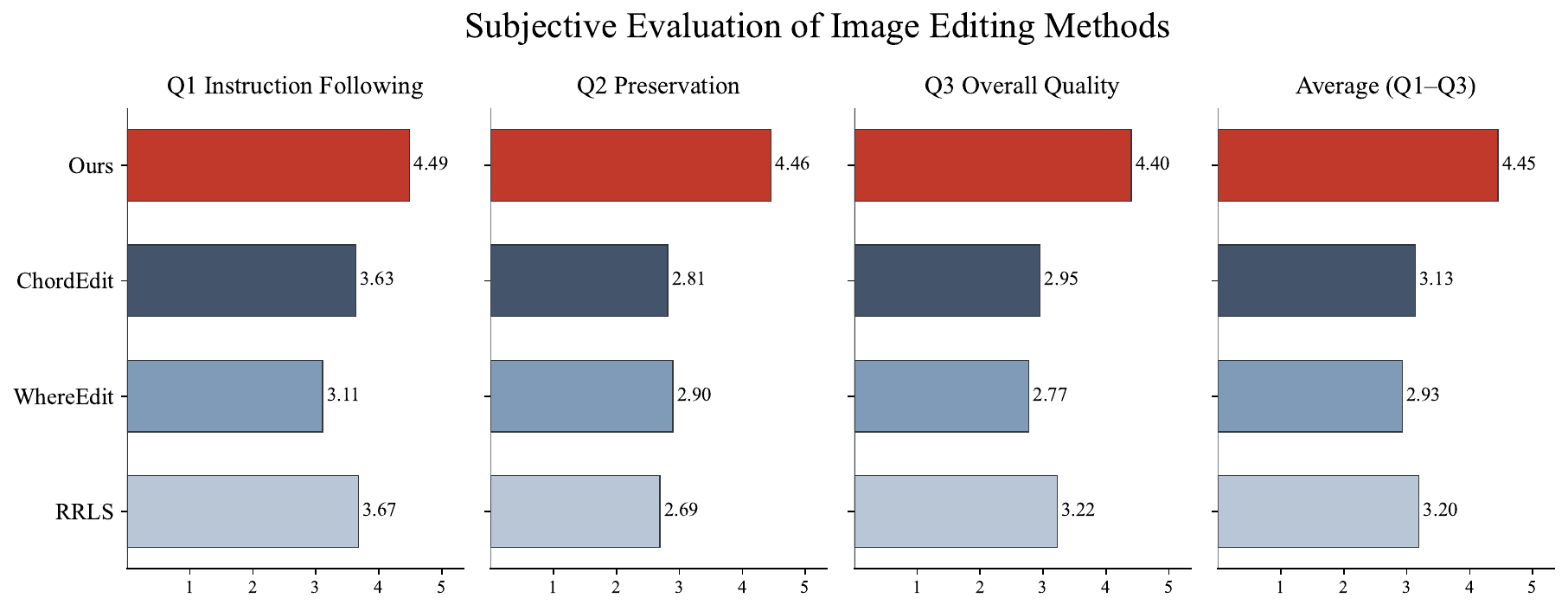}
\caption{\textbf{User study results}. Mean scores over 50 participants on 10 editing cases (1--5 scale), for each rating question and their average. FaithEdit ranks first on all three questions. All baselines are run on SD-Turbo.}
\label{fig:user_study_bar}
\end{figure*}

\begin{figure*}[t]
\centering
\includegraphics[width=0.9\textwidth]{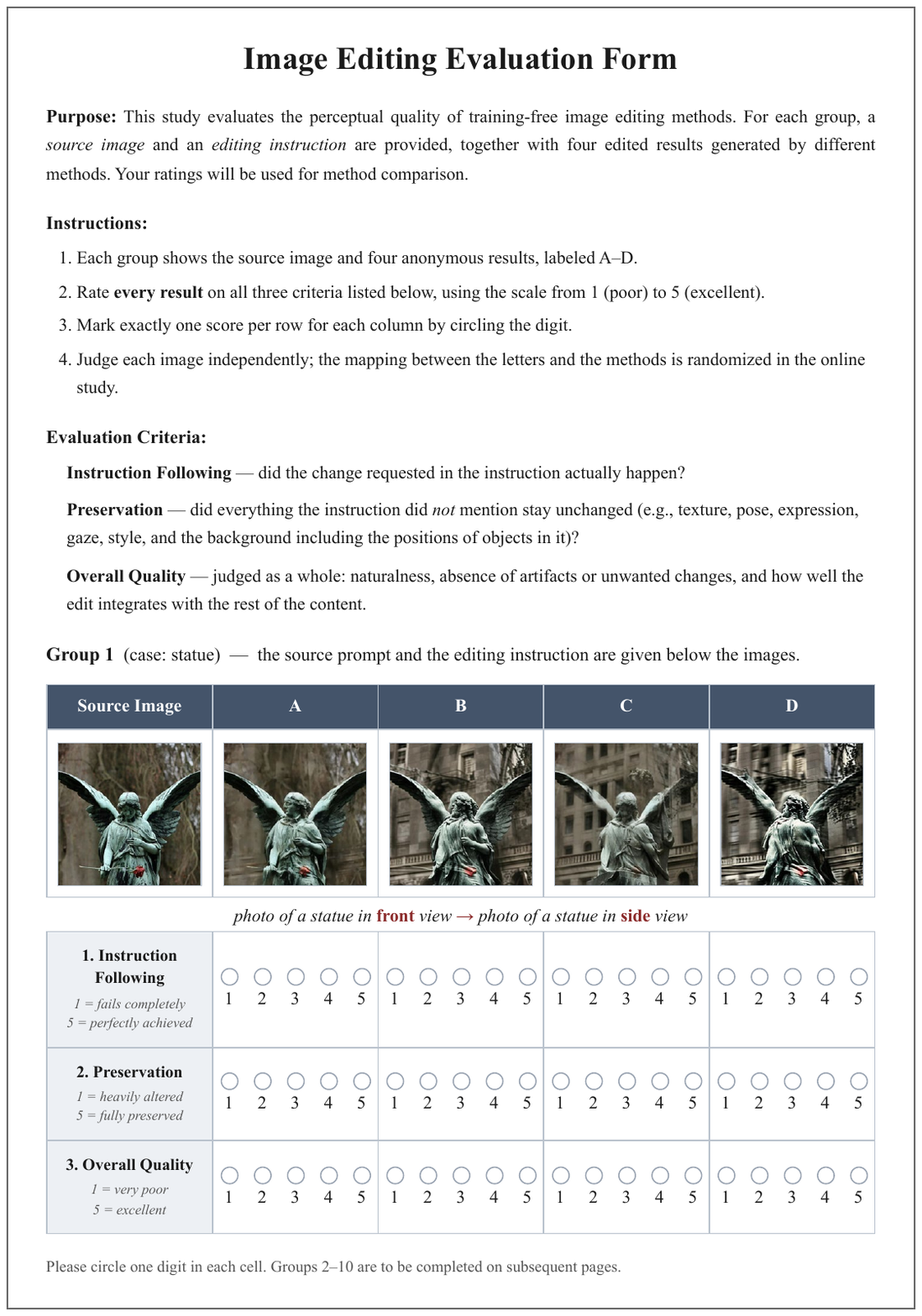}
\caption{\textbf{User Study Form Example}.}
\label{fig:user_study}
\end{figure*}

\textbf{Results.} Figure~\ref{fig:user_study_bar} summarizes the mean scores over all 50 participants. FaithEdit ranks first on all three questions, with 4.49 on prompt adherence, 4.46 on source preservation and 4.40 on overall quality, and an average of 4.45. It is the only method that exceeds 4 on any question, while none of the baselines exceeds 3.7: RRLS attains the highest adherence among baselines (3.67) yet scores the lowest preservation (2.69), since it realizes the requested edit while re-synthesizing more of the scene than the instruction asks for. ChordEdit is comparable in adherence (3.63) but also low in preservation (2.81), indicating edits that spill over into instruction-irrelevant content. WhereEdit is middling on all three questions (2.77--3.11). The averages are 3.20, 3.13 and 2.93 for RRLS, ChordEdit and WhereEdit, respectively, so FaithEdit leads the strongest baseline by 1.25 points on a 5-point scale. All point estimates are stable under rater resampling: bootstrap over the 50 participants (10{,}000 resamples) yields a 95\% confidence interval of $[4.38, 4.52]$ for the average score of FaithEdit, versus $[3.11, 3.28]$ for RRLS, $[3.04, 3.23]$ for ChordEdit and $[2.84, 3.02]$ for WhereEdit, and the paired differences between FaithEdit and every baseline are strictly positive ($1.25$ $[1.17, 1.35]$, $1.32$ $[1.25, 1.38]$ and $1.52$ $[1.46, 1.60]$ for RRLS, ChordEdit and WhereEdit, respectively), so no two intervals of ours overlap with other methods and the ranking is significant at the 5\% level.

Inter-rater agreement, measured by ordinal Krippendorff's $\alpha$ over all $120$ rating units (10 cases $\times$ 4 methods) $\times$ 3 questions, is $\alpha = 0.37$ overall ($0.36$ on prompt adherence, $0.39$ on source preservation, $0.32$ on overall quality), i.e., fair-to-moderate agreement, which is in the range commonly observed for absolute ratings of perceptual image quality. We therefore rely on the aggregated means over 500 ratings per method rather than on individual scores. Under this aggregation the confidence intervals above show that the observed gaps are far larger than the rater-induced uncertainty.

The failure pattern of each baseline is consistent with its formulation and with our quantitative results. ChordEdit transports the source with a no-reference optimal-transport field and does not anchor instruction-irrelevant content, which human observers penalize under the preservation question. RRLS realizes the requested edit yet re-synthesizes larger portions of the scene than requested, discarding source context that the instruction never intended to change. WhereEdit improves adherence only moderately while its background drifts without a reference. In contrast, FaithEdit is the only method rated first on all three questions. This confirms that the source-anchored OU reference and the self-masked editing field translate directly into perceived faithfulness: human observers see the requested change happen while everything else, from the texture and pose of the edited object to the layout of the background, stays as it was.

\section{Limitations}
\begin{figure*}[t]
\centering
\includegraphics[width=1.0\textwidth]{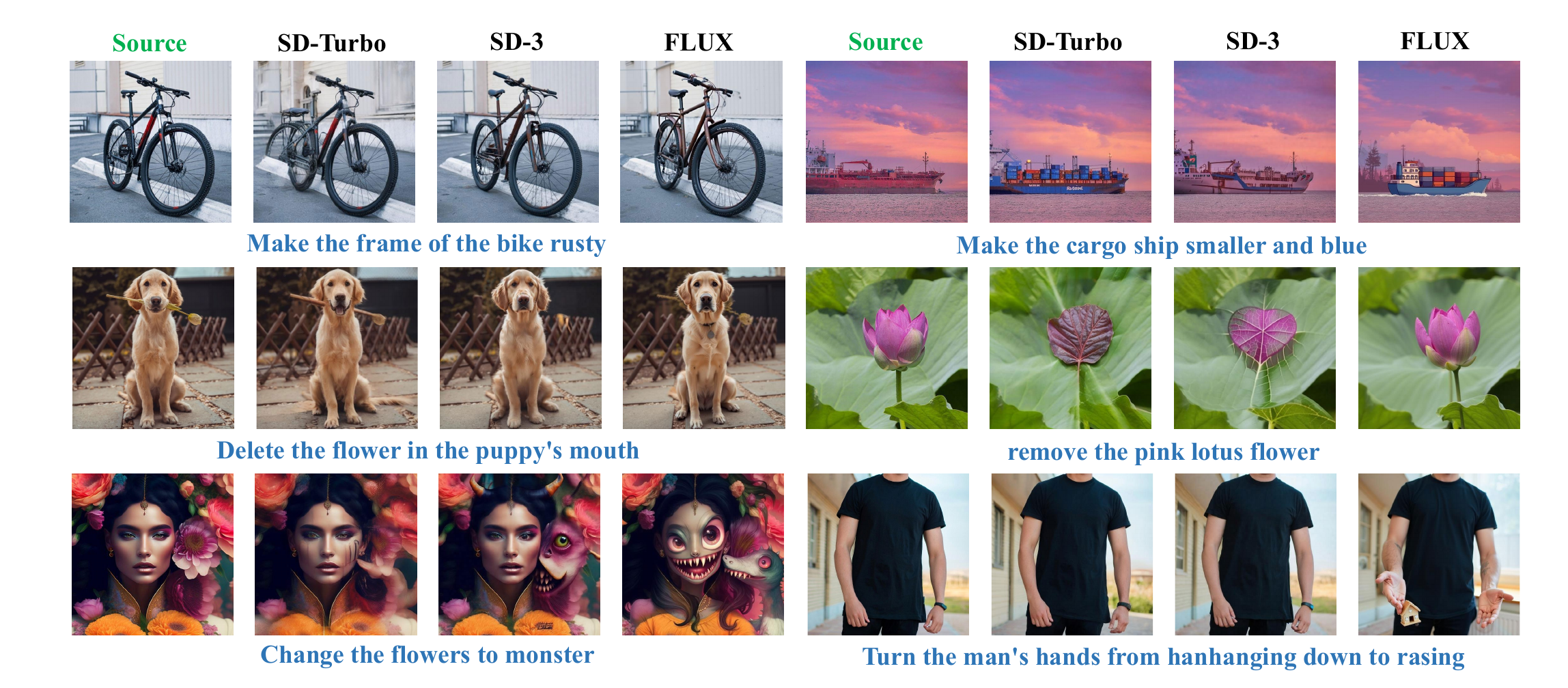}
\caption{\textbf{Examples of failure cases}. }
\label{fig:failure}
\end{figure*}

FaithEdit excels in source preserving edits, and is therefore sometimes limited in its ability to make substantial modifications
to large regions of the image, especially in specific backbones whose ability in prompt understanding is limited. Figure~\ref{fig:failure} shows several failure cases. In these cases, across the three backbones mentioned, FaithEdit sometimes fails to adhere with the prompt. But different with previous methods such as FlowEdit, according to Figure~\ref{fig:style}, FaithEdit is excellent in style changing tasks across backbones. Thus the limitations usually lie in deleting objects or changing colour in a large area. In such situations, the Schr\"odinger Bridge needs more randomness for proper transportation, thus as shown in Figure8 in Section~\ref{sec:ablation-study-4.3}, it is possible to increase $\lambda$.

\begin{figure*}[t]
\centering
\includegraphics[width=1.0\textwidth]{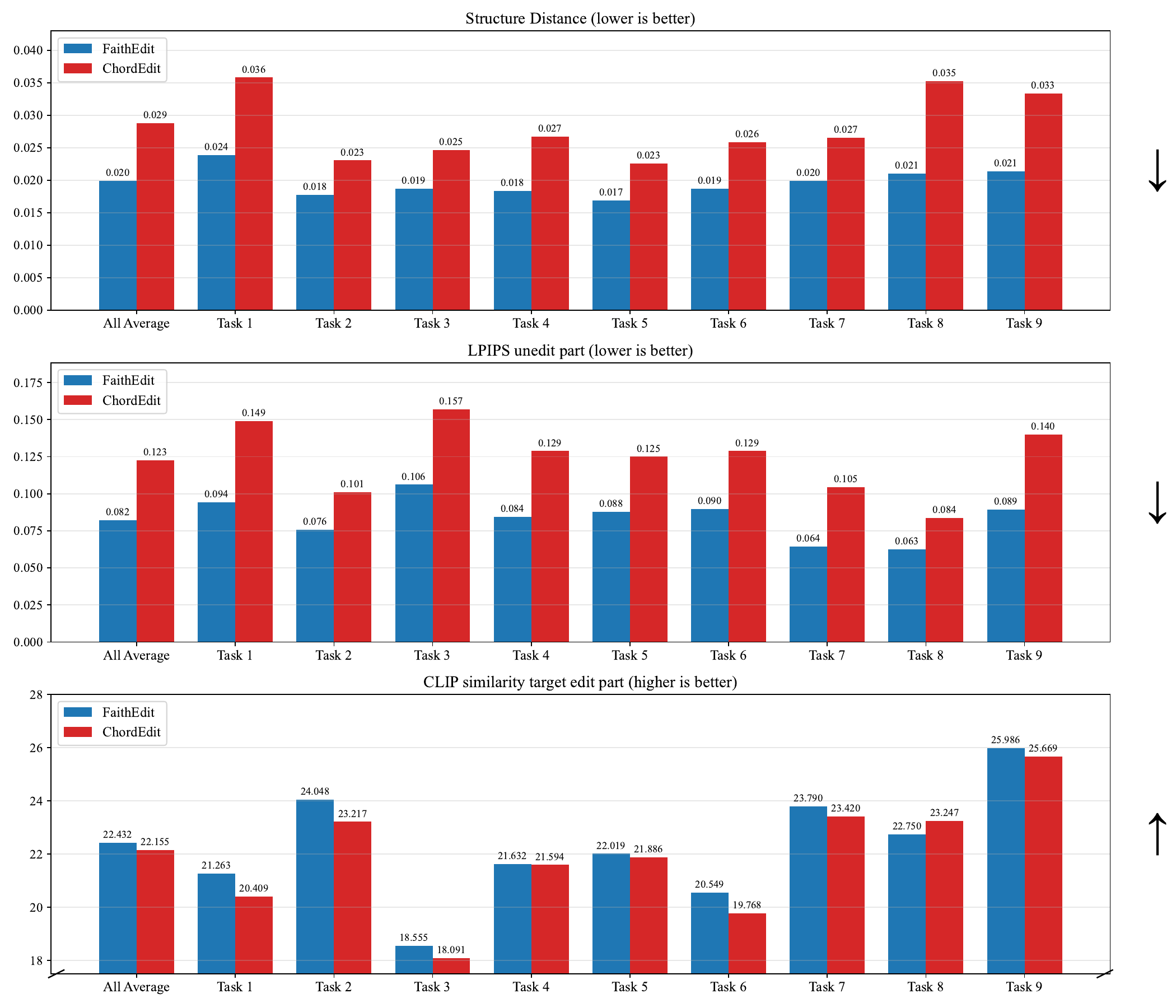}
\caption{\textbf{Comparisons of different types of tasks}. Task 1-9 stands for changing objects, adding objects, deleting objects, changing attribute content, changing attribute pose, changing attribute color, changing attribute material, changing background and changing style. The first column shows the average performance on the whole benchmark.}
\label{fig:faithedit_vs_chordedit}
\end{figure*}

\begin{figure*}[t]
\centering
\includegraphics[width=1.0\textwidth]{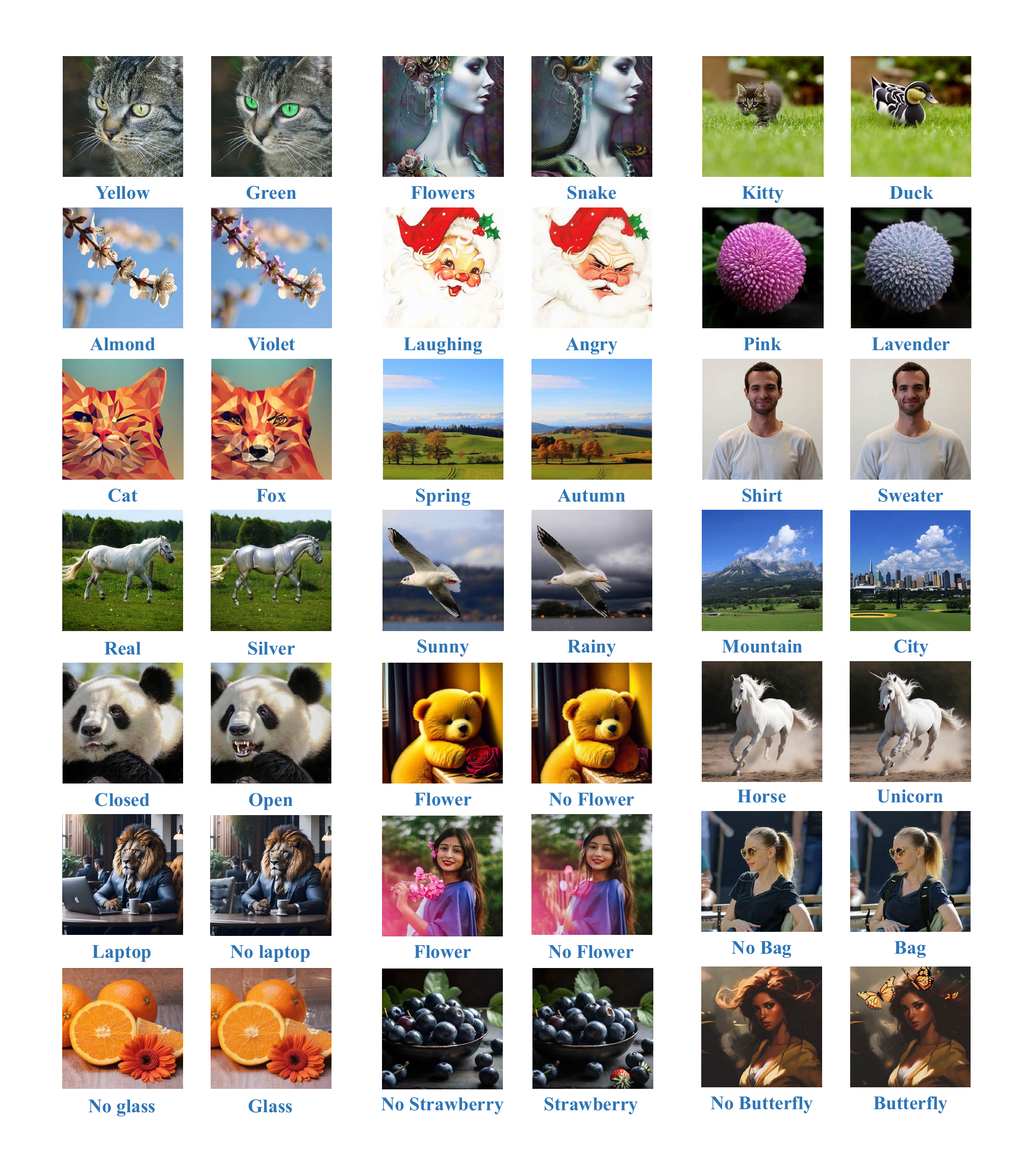}
\caption{\textbf{More Editing Results}. Such examples cover different tasks and different scenes.}
\label{fig:more_images}
\end{figure*}

Figure~\ref{fig:faithedit_vs_chordedit} gives a detailed comparison between the performance of ChordEdit and our's method across 9 different types of editing tasks. Task 1 is for changing objects. Task 2 is for adding objects. Task 3 is for deleting objects. Task 4 is for changing attribute content. Task 5 is for changing attribute pose. Task 6 is for changing attribute color. Task 7 is for changing attribute material. Task 8 is for changing background. Task 9 is for changing style. It shows that our method performs better than ChordEdit, the baseline based on pure transport on most tasks in both source preservation and prompt adherence. But it can also be shown that our method is a bit conservative in deleting objects compared with other types of tasks. The mean reverting reference may pulls the image back to the object to be deleted, thus weakening the results to some extent, but the CLIP score of our method is still higher than that of ChordEdit, revealing that despite these limitations, there is still improvement of performances. 

\section{Symbols Table}\label{app:symbols}

Table~\ref{tab:symbol_glossary} collects the symbols used throughout the appendix, grouped into processes and measures, the observation proxy and smoothing, and gains and implementation.

\onecolumn
\begin{longtable}{@{}p{0.25\textwidth} p{0.7\textwidth}@{}}
\caption{Symbols Table} \label{tab:symbol_glossary} \\
\toprule
\textbf{Symbol} & \textbf{Description} \\
\midrule
\endfirsthead

\multicolumn{2}{c}%
{{\tablename\ \thetable{} -- continued from previous page}} \\
\toprule
\textbf{Symbol} & \textbf{Description} \\
\midrule
\endhead

\bottomrule
\multicolumn{2}{r}{{Continued on next page}} \\
\endfoot

\endlastfoot
$\kappa$ & The reversion rate of the reference OU process, defining the reference drift $b_t(x)=-\kappa(x-x_{\mathrm{src}})$. \\
$\lambda$ & The diffusion parameter; the controlled SDE has noise strength $\sqrt{2\lambda}$, i.e., $\sigma\sigma^\top=2\lambda I$. \\
$\mu$ & The reversion center in the OU definition, taken as the source point $x_{\mathrm{src}}$. \\
$W_t$ & Brownian motion. \\
$\mathbb{P},\mathbb{P}_{\mathrm{ref}}^{\mathrm{OU}}$ & The path law of the controlled and the reference OU process. \\
$\mathbb{Q}$ & The path measure after the Girsanov transform. \\
$\theta_t$ & The Girsanov drift (compensation) process, $(u_t-b_t)/\sqrt{2\lambda}$. \\
$u_t$ & The controlled drift. \\
$u_t^*$ & The optimal drift minimizing the relative-entropy objective. \\
$\rho_t$ & The marginal density of the process at time $t$. \\
$\rho_{\mathrm{src}}$ & The source conditional $p(\cdot\mid c_{\mathrm{src}})$, serving as the initial marginal $\rho_0$. \\
$\rho_{\mathrm{tar}}$ & The target conditional $p(\cdot\mid c_{\mathrm{tar}})$, serving as the terminal marginal $\rho_1$. \\
$\rho_1^{\mathrm{ref}}$ & The marginal of the reference process at $t=1$. \\
$\varphi$ & A smooth compactly supported test function. \\
$\phi_t$ & The HJB value function, i.e., the Lagrange multiplier of the constrained problem, with $\phi_t=2\lambda\log\psi_t$. \\
$\psi_t$ & The log-transform factor $\exp(\phi_t/2\lambda)$. \\
$\psi_t^{\mathrm{Exact}}$ & The exact solution of the backward Kolmogorov equation. \\
$\psi_t^{\mathrm{Heat}}$ & The heat-kernel approximation of $\psi_t^{\mathrm{Exact}}$, corresponding to the $\kappa=0$ limit. \\
$\psi_1$ & The terminal factor used in the main text, $\psi_1=\rho_{\mathrm{tar}}/\rho_1^{\mathrm{ref}}$. It is the first iterate of the Sinkhorn map \eqref{eq:sinkhorn-map}. \\
$\psi_0(a\mid a)$ & The denominator of the anchor-conditioned Doob ratio, $\psi_0(a\mid a)=\int q^a_1(y\mid a)\psi_1(y)\,dy$. It fixes the conditional initial law. \\

$\psi_1^{\star}$ & An admissible positive terminal factor satisfying the population fixed-point equation \eqref{eq:view-sinkhorn}, if such a factor exists; it makes the population terminal marginal equal to $\rho_{\mathrm{tar}}$ (Corollary~\ref{cor:pop-sinkhorn}). \\
$q^a_1(y\mid a)$ & The horizon-one anchor-conditioned transition density, with $\rho_1^{\mathrm{ref}}(y)=\int q^a_1(y\mid a)\rho_{\mathrm{src}}(a)\,da$. \\
$\omega$ & The mean-one population terminal tilt of the first iterate, with $\mathbb{E}_{\rho_{\mathrm{tar}}}[\omega]=1$. \\
$\psi_1^{\mathrm{src}}$ & The source-bridge terminal factor, $\psi_1^{\mathrm{src}}=\rho_{\mathrm{src}}/\rho_1^{\mathrm{ref}}$. Again the first iterate $\mathcal{T}\mathbf{1}$. \\
$\psi_s^{\mathrm{FK}}$ & The conditional-mean representation $\int q^a_s\,g\,\mathrm{d}y$ of a terminal factor $g$. For $g=\psi_1$ it equals $\psi_t^{\mathrm{Exact}}$ up to a constant. \\
$\mathcal{A}_a$ & The generator of the anchor-conditioned reference process, $-\kappa(x-a)\cdot\nabla+\lambda\Delta$. \\
$s=1-t$ & The remaining time. Here $s$ always denotes time, while $\mathrm{tar}/\mathrm{src}$ label the two bridges. \\
$m^a_s(x)$ & The mean of the anchor-conditioned OU transition over duration $s$, $m^a_s(x)=a+e^{-\kappa s}(x-a)$. \\
$\Sigma_s$ & The variance of the OU transition, $\Sigma_s=\frac{\lambda}{\kappa}(1-e^{-2\kappa s})$. \\
$\delta^a_s(x)$ & The spatial shift of the transition mean, $m^a_s(x)-x$. \\
$\Delta\Sigma$ & The variance increment $\Sigma_s-2\lambda s$. \\
$\varepsilon=\kappa s$ & The small parameter of the kernel expansion. \\
$\varepsilon'=\kappa(1-t)$ & The small parameter of the drift expansion. \\
$A^a_{t}(x)$ & The first-order $\kappa$-correction in \eqref{eq:As-def}: the transport term $(1-t)(a-x)\cdot\nabla\psi_t^{\mathrm{Heat}}$ plus the variance term $-\lambda(1-t)^{2}\Delta\psi_t^{\mathrm{Heat}}$. \\
$q^a_s(y\mid x)$ & The transition density of the anchor-conditioned reference OU process. \\
$A_s$ & The slope of the transition mean, $e^{-\kappa s}$. \\
$a_s$ & The barycentric coefficient $2\lambda A_s/\Sigma_s=\kappa/\sinh(\kappa s)$, with $a_s\to1/s$ as $\kappa\to0$. \\
$\mu^a_{\diamond,s}$ & The conditional endpoint mean of the anchor-conditioned bridge labeled by $\diamond\in\{\mathrm{tar},\mathrm{src}\}$. \\
$\nu^a_{\diamond,s}$ & The conditional endpoint measure of the anchor-conditioned bridge labeled by $\diamond$. \\
$\delta_\diamond$ & The $W_1$ bound between the mixture posterior and the bridge measure. \\
$\bar\pi_{\diamond,t}^{x}$ & The mixture of denoiser posteriors under $z\sim K_t(\cdot\mid x)$. \\
$u_{\mathrm{tar}}^*(\cdot\mid a)$ & The optimal drift of the anchor-conditioned target bridge. \\
$u_{\mathrm{src}}^*(\cdot\mid a)$ & The optimal drift of the anchor-conditioned source bridge. \\
$u_{\mathrm{src}}^{(1)}$
& The deployed source-conditioned Doob drift
constructed using the first-iterate source-terminal
factor. \\
$r_{\mathrm{src}}^{a,\mathrm{OU}}$
& The source-bridge residual relative to the
OU reference drift,
$u_{\mathrm{src}}^*(\cdot\mid a)-b_{\mathrm{OU}}^a$. \\
$r_{\mathrm{src}}^{a,\mathrm{dep}}$
& The deployment-relative source-terminal
residual,
$u_{\mathrm{src}}^*(\cdot\mid a)-u_{\mathrm{src}}^{(1)}(\cdot\mid a)$. \\
$D_t^a$
& The exact target-directed correction,
$u_{\mathrm{tar}}^*(\cdot\mid a)-u_{\mathrm{src}}^*(\cdot\mid a)$,
equivalently given by the barycentric identity
\eqref{eq:view-paired}. \\
$v_t(\cdot\mid a)$ & The probability-flow velocity $u_t^*(\cdot\mid a)-\lambda\nabla\log\rho^a_t$. \\
$\Phi_t$ & The flow of the probability-flow ODE. \\
$J_t$ & The Jacobian determinant of the flow. \\
$\tilde\mu^a_t$ & The probability measure induced
by the deterministic flow,
$(\Phi_t^a)_\#\delta_a$. \\
$\rho_t^a$ & The conditional density of the
anchor-conditioned SDE given $A=a$. \\
$B_t$ & The invertible matrix in Jacobi's formula. \\
$h_k$ & The realized per-step gain of the sampler,
$h_k=\gamma w_{t_k}$, where $\gamma$ is the
global step size and $w_{t_k}$ is the
schedule-dependent shrinkage weight. \\
$C_t$ & The per-query covariance of the paired difference. \\
$M$ & The number of paired queries. \\
$\widehat{R}$ & The mean of $M$ independent paired queries. \\

$K_t(z\mid x)$ & The forward noising kernel $\mathcal{N}(z;\alpha(t)x,\sigma(t)^2I)$. \\
$\alpha(t)$ & The drift coefficient of the VP schedule. \\
$\sigma(t)$ & The noise level of the VP schedule, strictly increasing in $t$. \\
$c_{\mathrm{src}}$ & The source condition. \\
$c_{\mathrm{tar}}$ & The target condition. \\
$D_c$ & The ideal denoiser $\mathbb{E}[X_0\mid Z=z,\,c]$. \\
$\hat{x}_0$ & The model denoiser, an approximation of $D_c$. \\
$F_t$ & The paired difference $\hat{x}_0(\cdot;c_{\mathrm{tar}},t)-\hat{x}_0(\cdot;c_{\mathrm{src}},t)$. \\
$\widetilde{F}_t$ & The scaled paired difference $F_t(\alpha(t)x)$. \\
$R(t,x)$ & The observation proxy, i.e., the conditional expectation of the paired difference under $K_t$. \\
$\eta_t(x)$ & The zero-mean noise field of the deviation--variance decomposition. \\
$\bar r_t$ & The input (state-space) smoothing variance $\sigma(t)^2/\alpha(t)^2$. \\
$\mathcal{G}_v$ & The Gaussian kernel of variance $v$; $\mathcal{G}_v*f$ denotes the convolution (smoothing) operator. \\
$\tau^2$ & A generic smoothing variance in the weak-tilt argument. \\
$\vartheta$ & The tilt function, $\vartheta=e^{\varepsilon f}$. \\
$\Lambda_t$ & The Hessian bound of $\widetilde{F}_t$ on the relevant neighborhood. \\
$P_s(\xi)$ & The power spectrum of the signal $\nabla\log\psi_t^{\mathrm{Heat}}$. \\
$P_\eta$ & The covariance kernel of $\eta_t$; its Fourier transform is the noise power spectrum. \\
$H^{*}(\xi)$ & The Wiener filter. \\
$H_{\mathrm{total}}$ & The total effective filter. \\
$\delta$ & The implicit smoothing variance allocation coefficient. \\
$\beta$ & The explicit smoothing variance allocation coefficient, with $\delta+\beta=4$. \\
$\Sigma_{\mathrm{SOT}}^2$ & The explicit kernel smoothing variance, $2\lambda(1-t)$. \\
$\Sigma_{\mathrm{obs}}^2$ & The variance increment of the observational kernel smoothing for $t\to t_{\mathrm{eff}}$. \\
$t_{\mathrm{eff}}$ & The effective query time, solving $\sigma(t_{\mathrm{eff}})^2=\sigma(t)^2+\delta\lambda(1-t)$. \\
$\widetilde{R}(t,\cdot)$ & The explicitly smoothed observation field $\mathcal{G}_{2\lambda(1-t)}*R$. \\
$Y$ & The observation field to be shrunk, $-\kappa(x-x_{\mathrm{src}})+\widetilde{R}(t,x)$. \\
$V$ & The true signal component of $Y$. \\
$E$ & The residual high-frequency error of $Y$. \\
$\sigma_0^2$ & The observation-noise variance. \\
$w_t$ & The MMSE shrinkage weight $\sigma(t_{\mathrm{eff}})^2/(\sigma(t_{\mathrm{eff}})^2+\sigma_0^2)$. \\
$\epsilon_\theta(z;t,c)$ & The noise prediction of the pretrained denoiser. \\
$\widetilde{u}_t$ & The realized drift field $w_t\,Y$. \\
$\widetilde{v}_t$ & The ODE velocity field actually integrated. \\
$h$ & The integration step size. \\
$\zeta_k$ & The background semantic residual at step $k$. \\
$\delta_{\mathrm{bg}}$ & The bound of the background residual. \\
$d_k$ & The background distance $\|x_k^{\mathrm{bg}}-x_{\mathrm{src}}^{\mathrm{bg}}\|$. \\
$x_k^{\mathrm{bg}}$ & The background coordinate component of the iterate at step $k$. \\
$\mathbb{E}$ & Expectation. \\
$\mathrm{KL}$ & The Kullback--Leibler divergence. \\
$\mathcal{N}$ & The normal density. \\
$W_1$ & The 1-Wasserstein distance. \\
\bottomrule
\end{longtable}

\end{document}